%% file: main.tex
\documentclass{article}

\ifdefined\pdfminorversion\pdfminorversion=7\relax\fi
\usepackage{iclr2027_conference,times}

\usepackage{amsmath}
\usepackage{amssymb}
\usepackage{array}
\usepackage{booktabs}
\usepackage{capt-of}
\usepackage{float}
\usepackage{placeins}
\usepackage{graphicx}
\usepackage{multirow}
\usepackage{pgfplots}
\usepackage{tabularx}
\usepackage{xcolor}
\usepackage{colortbl}
\usepackage{xspace}
\usepackage{url}
\usepackage{hyperref}
\usepackage[most]{tcolorbox}
\usepackage{listings}
\usepackage[T1,OT1]{fontenc}
\usepackage{textcomp}
\usepackage{upquote}
\input{sections/appendix_styles}
\hypersetup{hidelinks}
\pgfplotsset{compat=1.18}

\newcommand{\method}{\textsc{MatDuet}\xspace}
\newcolumntype{Y}{>{\raggedright\arraybackslash}X}
\newcolumntype{C}{>{\centering\arraybackslash}X}
\definecolor{tablebest}{HTML}{FFB3B3}
\definecolor{tablesecond}{HTML}{FFDAB3}
\definecolor{tablethird}{HTML}{FFFFCC}
\newcommand{\bestscore}[1]{\cellcolor{tablebest}#1}
\newcommand{\secondscore}[1]{\cellcolor{tablesecond}#1}
\newcommand{\thirdscore}[1]{\cellcolor{tablethird}#1}
\newcommand{\papertablestyle}[1][\small]{%
  #1%
  \setlength{\tabcolsep}{4pt}%
  \renewcommand{\arraystretch}{1.10}%
  \setlength{\arrayrulewidth}{0.35pt}%
  \setlength{\heavyrulewidth}{0.08em}%
  \setlength{\lightrulewidth}{0.04em}%
  \arrayrulecolor{black}}
\title{MatDuet: Agentic Procedural Material\\Extraction from Generative Video Models}

\author{%
Chong Zeng\textsuperscript{1}\quad
Xuanda Yang\textsuperscript{2}\quad
Lvmin Zhang\textsuperscript{1}\quad
{\fontencoding{T1}\selectfont Milo\v{s} Ha\v{s}an}\textsuperscript{3}\quad
Maneesh Agrawala\textsuperscript{1}\\[0.5ex]
\normalfont\textsuperscript{1}Stanford University\quad
\textsuperscript{2}University of California, San Diego\quad
\textsuperscript{3}NVIDIA}
\hypersetup{%
  pdftitle={MatDuet: Agentic Procedural Material Extraction from Generative Video Models},
  pdfauthor={Chong Zeng, Xuanda Yang, Lvmin Zhang, Milo\v{s} Ha\v{s}an, Maneesh Agrawala}}
\iclrfinalcopy

\begin{document}

\maketitle

\begin{abstract}
\input{sections/00_abstract}
\end{abstract}

\input{sections/01_introduction}
\input{sections/02_related_work}
\input{sections/03_method}
\input{sections/04_experiments}
\input{sections/06_conclusion}
\input{sections/07_statements}

\input{main.bbl}
\appendix
\input{sections/appendix}

\end{document}

%% file: sections/appendix_styles.tex
\definecolor{promptink}{HTML}{34495E}
\definecolor{promptpaper}{HTML}{F7F9FB}
\definecolor{promptborder}{HTML}{C7D1DC}
\definecolor{prompttitle}{HTML}{E8EEF4}
\newtcolorbox{promptbox}[2][]{%
  enhanced, breakable, colback=promptpaper, colframe=promptborder,
  colbacktitle=prompttitle, coltitle=promptink,
  fonttitle=\small\sffamily\bfseries, fontupper=\small\raggedright,
  title={#2}, title after break={#2\enspace\textnormal{(continued)}},
  boxrule=0.45pt, arc=1.5mm, left=9pt, right=9pt, top=7pt, bottom=7pt,
  toptitle=5pt, bottomtitle=5pt, before skip=10pt, after skip=10pt,
  pad at break*=5pt, parbox=false, #1}
\lstdefinestyle{appendixpython}{%
  language=Python, basicstyle=\small\fontencoding{T1}\ttfamily\color{black},
  keywordstyle=\color{promptink}\bfseries,
  commentstyle=\color{black!55}\itshape, stringstyle=\color{black!80},
  columns=fullflexible, keepspaces=true, showstringspaces=false,
  breaklines=true, breakatwhitespace=false, tabsize=4, upquote=true,
  aboveskip=0pt, belowskip=0pt}

%% file: sections/00_abstract.tex
Procedural materials are editable programs that generate surface appearance at arbitrary resolution, but authoring them requires substantial expertise. Generating them automatically is a challenging problem that involves both discrete program design and continuous parameter fitting. We introduce \method, which generates executable procedural shader programs from an image of a material and/or a text prompt. In our full pipeline, a finetuned video generator acts as a ``virtual gonioreflectometer'', converting the image or text prompt into an 81-frame sequence under prescribed illuminations and viewpoints. From this sequence, we select six frontal relightings and six oblique views that instantiate a plausible target material. \method then alternates discrete and continuous optimization. A coding agent writes an executable Blender program and declares its continuous parameters, which a differentiable renderer fits to the virtual gonioreflectometer relightings while holding the program fixed. The resulting program, its rendered images, matching scores, and visual critique are fed back to the coding agent, allowing fitting residuals to guide subsequent program revisions. The output is resolution-independent Blender source code whose structure and parameters remain available for rendering and editing. Across synthetic materials, authored Blender and Substance materials, and real photographs, \method reduces LPIPS by 9.3--26.1\% relative to the strongest baseline on each dataset. Ablations analyze input augmentation, agentic search, differentiable refinement, and test-time scaling. Our code, data, and additional results are available at \url{https://matduet-agent.github.io/}.

%% file: sections/01_introduction.tex
\section{Introduction}
\label{sec:introduction}

Procedural materials represent surface appearance as executable programs. Unlike a fixed stack of texture maps, a procedural program can generate texture detail at an arbitrary resolution, expose parameters for editing, and be reused across assets and renderers. These advantages make procedural materials a powerful representation, but authoring them remains difficult: a high-quality material may combine many patterns, filters, masks, and shading operations whose interactions must be designed and tuned by an expert. 

How about generating procedural materials automatically? The key challenge is easiest to see in a single-image setting. Given one image of a material, under known lighting, the goal is to write a program whose render matches the image. This problem combines two qualitatively different kinds of optimization. The program must first choose what to compute; for example, which procedural primitives, layers, and material channels should explain the observed structure. This is a discrete program synthesis problem. Once the program is fixed, its numerical parameters, such as colors, scales, and roughness values, form a continuous fitting problem. Prior work has addressed program generation and fixed-program parameter optimization ~\citep{shi2020match,guerrero2022matformer,hu2023gen,ICLR2025_5393eaf0}. However, when continuous fitting is applied only after a program has been generated, the remaining error arrives too late to inform the program itself. A missing layer or an incorrect pattern cannot generally be repaired by tuning numerical parameters alone.

Moreover, a single image reveals appearance under only one lighting and one view. Many programs can explain that image while producing very different highlights, view-dependent responses, or surface relief under new conditions. We therefore formulate procedural material reconstruction from a variable-size set of target images, with single-image fitting as a special case. In the full pipeline, we adopt the frozen video model and capture trajectory of VideoNeuMat~\citep{xue2026videoneumat}. We view the model as a \emph{virtual generative gonioreflectometer}: from a text or image prompt, it synthesizes an 81-frame sequence depicting one plausible material instance under prescribed lighting and camera trajectories. We select six frontal lighting views and six oblique views from this sequence. The former support numerical fitting under varied illumination; the latter give the program-synthesis agent evidence about view-dependent appearance, occlusion, and relief. We then turn the material instance expressed by the video into an explicit procedural program.

\begin{figure}[tb]
  \centering
  \includegraphics[width=\linewidth]{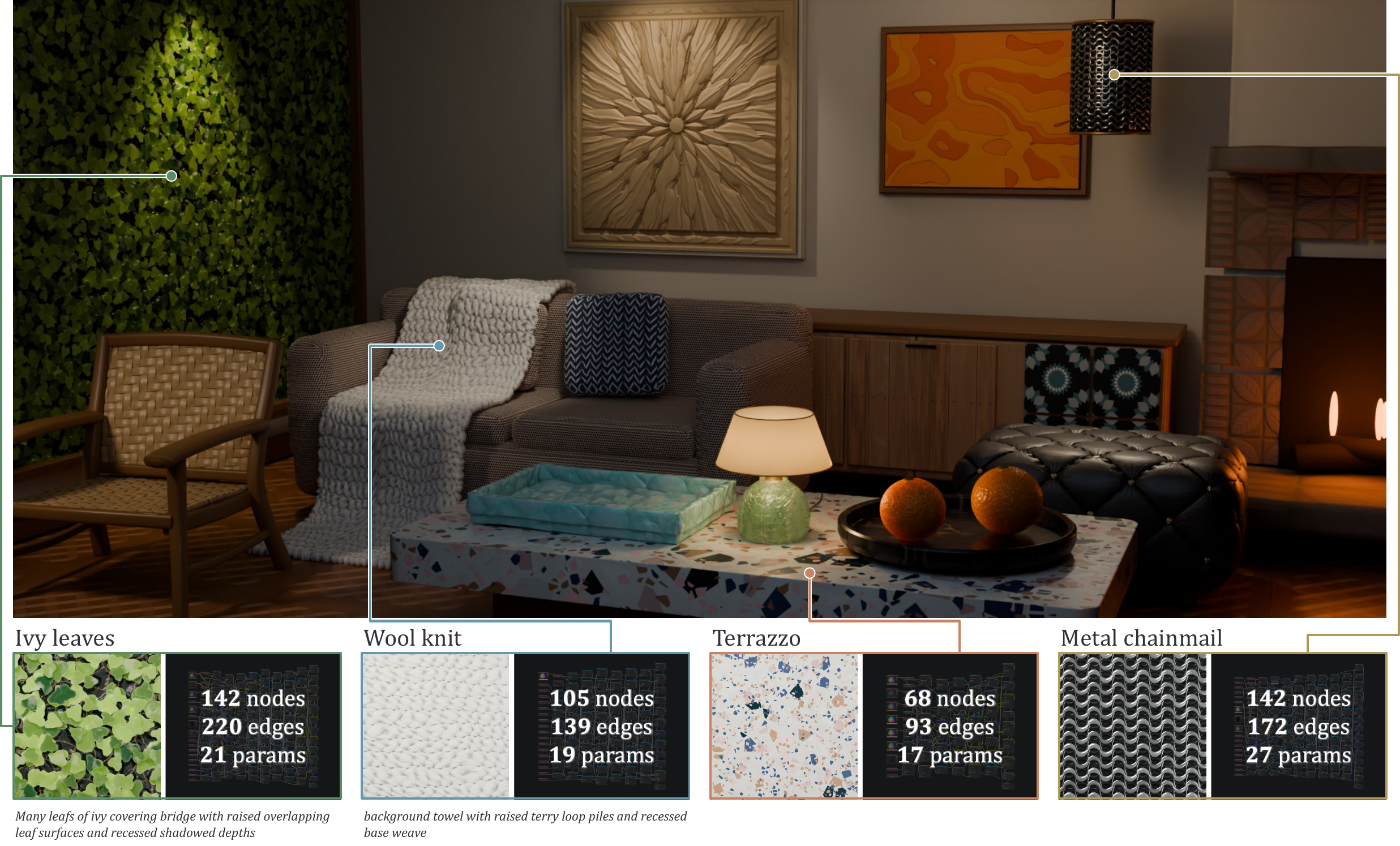}
  \caption{All materials shown in this figure are procedural materials generated
  by \method. Insets show ivy leaves,
  wool knit, terrazzo, and metal chainmail alongside their shader node graphs;
  callouts indicate their placement in the scene. The graph annotations report
  the numbers of nodes, edges, and adjustable parameters (params).
  The two examples on the left
  (ivy leaves and wool knit) are generated from text prompts (text-to-material),
  while the two on the right (terrazzo and metal chainmail) are generated from
  reference images (image-to-material).}
  \label{fig:teaser}
\end{figure}

We introduce \method, which takes a material image and/or a text prompt and produces an executable Blender shader program by coupling these two forms of optimization in an iterative agent-gradient loop. In each round, a coding agent examines the target images and writes an executable Blender material program. The agent determines the program structure and declares the continuous parameters that may be optimized. Holding the program fixed, a differentiable renderer then adjusts those parameters to match the six relighting targets using our Blender-node implementation of MATch's numerical refinement stage~\citep{shi2020match}. The original and refined programs are rendered in Blender Cycles, and the better valid candidate is retained. Its source code, renders, matching scores, and visual error analysis are supplied to the next agent round. The agent can preserve a successful construction or revise the program (e.g., by adding a missing component, changing how patterns are composed, or exposing a different set of parameters) before continuous fitting runs again. Consequently, optimization residuals can influence later program design rather than serving only as final adjustment. We view this finite, alternating procedure as a practical form of bilevel optimization: the outer agent searches over programs, while the inner gradient-based solver fits the continuous parameters of each proposed program.

The final output is Blender source code, arguably more valuable than a generated video, a fixed set of texture maps, or an opaque neural representation. It can be executed at a requested resolution, inspected and modified by an artist, and rendered under new conditions. Our experiments evaluate both the general reconstruction method and the benefit of the video-augmented configuration. Across source-rendered synthetic materials, authored Blender and Substance materials, and real photographs, \method obtains the lowest LPIPS among the compared procedural-material methods. Ablations compare a single target image with generated multi-view and multi-light evidence, isolate the roles of the agent and numerical refinement, and study additional test-time rounds. We further demonstrate direct edits to parameters of the recovered programs.

Our contributions are:

\begin{itemize}
  \item We formulate procedural material reconstruction from a variable-size set of target images, encompassing conventional single-image fitting and a full pipeline that uses a generated video as a {\em virtual gonioreflectometer}. The latter converts a text or image prompt into plausible observations under prescribed conditions before producing an explicit procedural asset.
  \item We introduce an agent-gradient optimization loop that interleaves discrete program synthesis with differentiable fitting of declared continuous parameters. Fitted programs, production renders, and their residual errors become inputs to later agent rounds, allowing numerical fitting to guide subsequent program revisions.
  \item We evaluate the resulting executable Blender programs across synthetic, artist-authored, real-image, and generated-video inputs, compare against prior procedural-material methods, analyze the system's main components and test-time scaling, and demonstrate resolution-independent rendering and parameter editing.
\end{itemize}

%% file: sections/02_related_work.tex
\section{Related Work}
\label{sec:related-work}

\paragraph{Inverse procedural material fitting.}
Inverse procedural texture methods estimate parameters within prescribed texture families~\citep{Qin_2002,LVLD2010PISTBE,GLLD2012GNBE,Guo:2020:Bayesian}. Other approaches use material selection, decomposition, and differentiable texture representations~\citep{Hu_2019,hu2022inverse,Baldi_2023,10.1145/3658195}. MATch first selects and initializes a graph from a material library, then optimizes its parameters through differentiable evaluation~\citep{shi2020match}. Differentiable proxies extend fitting to non-differentiable graph operators~\citep{hu2022diff}, and DiffMat v2 supports production graphs with continuous and discrete parameters~\citep{li2023end}. ProcMatRL also retrieves a graph before predicting its parameters~\citep{li2024procedural}. Following MATch's differentiable fitting approach, we implement a library of Blender-compatible procedural operators and a differentiable rendering proxy. This allows us to optimize the declared parameters of agent-generated Blender shaders while keeping their program structure fixed.

\paragraph{Procedural material program generation.}
Earlier procedural program search covered evolved expressions, solid textures, and semantic model retrieval~\citep{Sims_1991,Sims1993,Wiens_2002,Hewgill_2004,dong2017proceduraltexturegenerationframework}. MatFormer generates complete graphs~\citep{guerrero2022matformer}. Conditional MatFormer adds text and image conditioning, ranking, and differentiable refinement~\citep{hu2023gen}, while VLMaterial emits executable Blender material programs from one image~\citep{ICLR2025_5393eaf0}. MultiMat conditions node generation on intermediate graph and visual state and uses constrained search, execution repair, and backtracking. Its MultiMat+ variant applies DiffMat after generation~\citep{belouadi2026multimatmultimodalprogramsynthesis}. Other approaches combine graph generation or material retrieval with parameter optimization~\citep{Lv2025,Dang2025}. \method interleaves program synthesis and parameter fitting across rounds: the selected shader, its Cycles renders, and matching feedback return to the coding agent, allowing the outcome of numerical fitting to guide later changes to program structure and adjustable parameters.

\paragraph{Generated video and neural material extraction.}
Semi-procedural priors, neural materials, and procedural training data provide other material representations and generation strategies~\citep{zhou2023semi,10.1145/3721238.3730746,10.1145/3799902.3811210}. VideoNeuMat generates material images under prescribed lighting and camera trajectories and reconstructs a relightable neural material from the resulting sequence~\citep{xue2026videoneumat}. \method adopts its pretrained video model for input augmentation, expanding a text or image prompt into images under multiple lighting conditions and viewpoints. The video model remains frozen, and the augmented images guide synthesis and iterative refinement of an editable Blender shader.

\paragraph{Graphics agents and procedural abstractions.}
Language and vision-language models can synthesize, invert, and edit structured 3D scenes and Blender programs~\citep{kulits2024rethinking,pmlr-v235-hu24g,Sun_2025,Wang_2026_WACV}. BlenderAlchemy searches edits with visual proposals and evaluation~\citep{10.1007/978-3-031-73024-5_18}. LL3M combines planning, retrieval, generation, execution, and repair~\citep{lu2025ll3mlargelanguage3d}. VIGA interleaves code generation, rendering, and visual inspection to guide program edits~\citep{yin2026visionasinversegraphicsagentinterleavedmultimodal}. Material Apprentice retrieves tutorial expertise for Blender materials~\citep{gupta2026materialapprentice}; BlenderGym benchmarks graphics editing~\citep{Gu_2025_CVPR}; and ProcFunc supplies typed, composable functions and graph transpilation for VLM-authored programs~\citep{raistrick2026procfuncfunctionorientedabstractionsprocedural}. \method combines visual critique with differentiable fitting of semantically meaningful parameters declared by the coding agent. These parameters serve both as user-editable controls and as optimization variables, with fitted values written back into the shader program for subsequent agent revisions.

%% file: sections/03_method.tex
\section{Method}
\label{sec:method}

\subsection{Overview}

\begin{figure}[H]
  \centering
  \includegraphics[width=\linewidth]{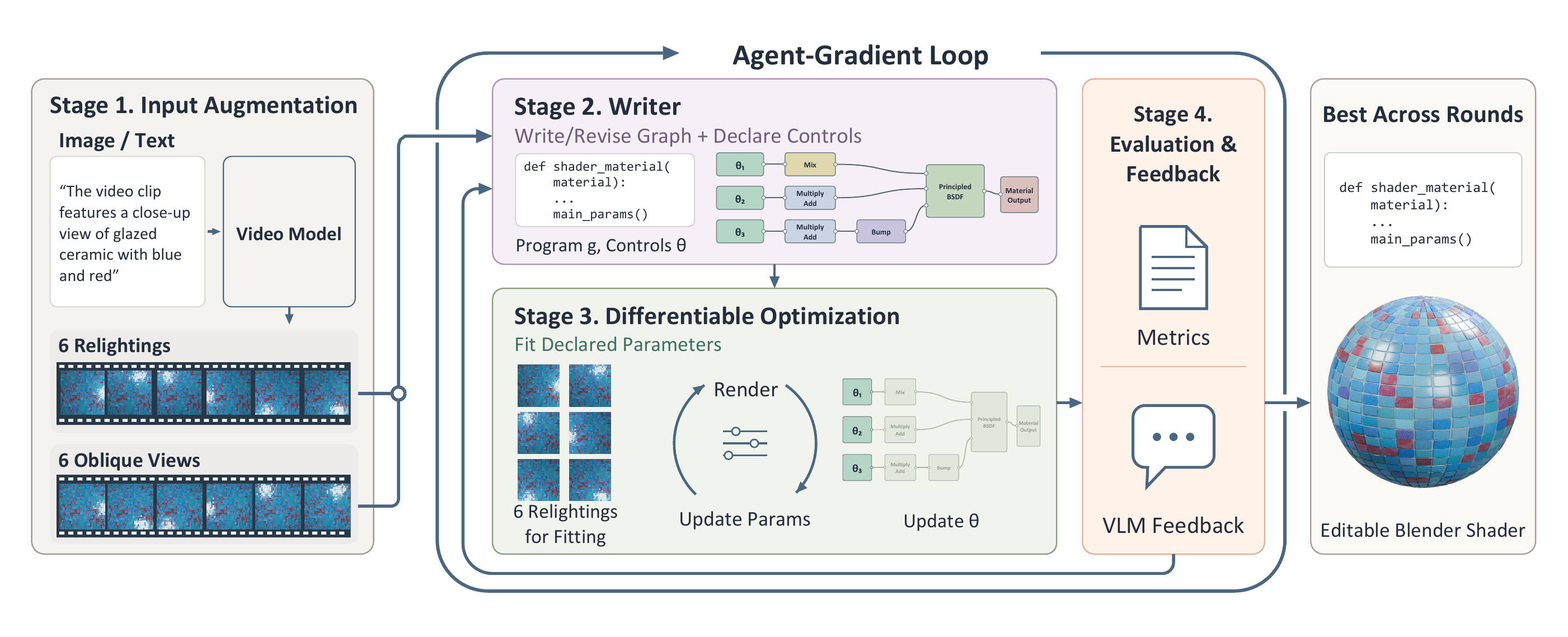}
  \caption{Method overview. A frozen video model augments the input with
  relightings and oblique views. The writer and differentiable optimizer alternate,
  with Cycles evaluation and visual feedback guiding the next round.}
  \label{fig:method}
\end{figure}

\method takes a material image and/or a text prompt as input and produces an executable procedural shader program compatible with Blender. Figure~\ref{fig:method} summarizes the four stages. In Stage~1, a frozen video model generates a sequence of images of the material under different lighting conditions and viewpoints \citep{xue2026videoneumat}. In Stage~2, a vision-language coding agent (which we term the \emph{writer}) uses these images to synthesize a shader program and declare its adjustable continuous parameters. In Stage~3, differentiable rendering with a perceptual loss refines these parameters while holding the program structure fixed; this is similar to MATch \citep{shi2020match} but with our new Blender-compatible differentiable operators. In Stage~4, Blender's Cycles renders the candidates for evaluation and selection, and another agent, the \emph{evaluator}, provides scores and visual critique, which return to the writer agent for the next round. Stages~2--4 repeat for a fixed number of rounds, after which the best valid program is exported.

\subsection{Stage 1: Input augmentation}
\label{sec:video-observations}

Our input prompt $p$ is a text description or a reference image of a material. Such an input leaves the material's response to changes in lighting and viewpoint ambiguous: text does not specify its exact appearance, while an image shows only one combination of illumination and view. We therefore augment $p$ with generated images under a prescribed set of lighting conditions and viewpoints.

We use the pretrained video model $\mathcal{V}_{\psi}$ from VideoNeuMat~\citep{xue2026videoneumat}, keeping its weights frozen. Given $p$, it generates an 81-frame video $\mathcal{V}_{\psi}(p)$ following a fixed two-phase trajectory learned during training: a small light source completes a circular orbit around the material sample at a fixed elevation, then the light stays fixed and the camera completes a circular orbit at the same elevation.

We use a fixed budget of twelve reference images, selecting six frontal images under different lighting conditions and six oblique views under fixed overhead lighting. Denoting this frame selection by $\mathcal{E}$, the augmented image sets are
\nopagebreak[4]
\begin{equation}
\begin{aligned}
  \mathcal{O}&=\mathcal{E}(\mathcal{V}_{\psi}(p))
    =\mathcal{O}_{\mathrm{light}}\cup\mathcal{O}_{\mathrm{view}},\\
  \mathcal{O}_{\mathrm{light}}
    &=\{(I_i^{\ell},s_i^{\ell})\}_{i=1}^{6}, &
  \mathcal{O}_{\mathrm{view}}
    &=\{(I_j^{v},s_j^{v})\}_{j=1}^{6}.
\end{aligned}
\label{eq:observations}
\end{equation}
Here, each $I$ is a generated image, and $s$ specifies its corresponding camera and lighting configuration from the prescribed trajectory (Appendix~\ref{app:videoneumat-rig}). These twelve images form the augmented input to shader program synthesis.

Generated oblique views can contain more pronounced synthesis errors than frontal relightings. We therefore use the frontal relightings for continuous parameter optimization and candidate scoring, while the oblique views provide auxiliary evidence for the agent to reason about surface relief, parallax, and displacement.

\subsection{Stage 2: Shader program synthesis}
\label{sec:outer-agent}

We use Claude Code with Opus~5 as our vision-language coding agent to construct a procedural shader from the twelve augmented images introduced in Section~\ref{sec:video-observations}. In the first round, the agent creates an initial program. In subsequent rounds, it revises the program selected after the preceding optimization and evaluation stage, using the augmented images and feedback from earlier rounds.

The output is a Python function that constructs a Blender material node graph through a restricted subset of Blender's node API. The available Blender operations include coordinate transformations, procedural textures such as Noise and Voronoi, mathematical operations, color mixing, and surface shading. The agent composes these operations (i.e. it connects their corresponding nodes) to produce shaders that can compute base color, roughness, metallic response, and displacement.

We instruct the agent to match the dominant pattern and scale in the input images before refining tone and detail, and to render and inspect its candidates. In later rounds, it receives numerical diagnostics, a natural-language critique, and a history of earlier scores and suggested fixes, with saved programs available for reuse. Appendix~\ref{app:agent-prompts} presents the writer instructions and visual-critic prompts.

We instruct the agent to expose explicit, semantically meaningful controls, such as palette colors, pattern scale, roughness, and relief strength. We represent the program as $P=(g,m,\theta)$, where $g$ is the node graph, $\theta$ contains its continuous values, and $m$ identifies the explicitly declared parameters used for both user editing and continuous optimization. These controls are represented by labeled scalar, color, or vector input nodes, with initial values collected in a \texttt{main\_params()} function. Restricting optimization to these declared parameters enables reliable write-back to the generated free-form Python program, while the graph structure and all undeclared constants remain fixed.

\subsection{Stage 3: Continuous parameter optimization}
\label{sec:inner-optimizer}

Following MATch's approach to parameter optimization~\citep{shi2020match}, we build a differentiable rendering proxy for Blender material programs. The proxy evaluates the agent-generated node graph using our PyTorch~\citep{10.1145/3620665.3640366} library of differentiable procedural and shading operations, allowing image-matching errors to be backpropagated to the declared continuous parameters. Starting from the agent's initial values, we optimize these parameters against the six generated lighting images while keeping the graph structure and the set of optimized parameters fixed. We then write the optimized values back to the Blender program. Appendix~\ref{app:proxy-implementation} describes the proxy implementation.

The objective combines multiscale texture statistics with a low-resolution color loss, following the texture descriptor used in~\citep{li2024procedural}. We use a Gram-matrix loss to compare overall texture statistics without requiring pixelwise alignment. This is important for procedural materials, whose patterns may be perceptually similar to the reference while differing in their exact spatial arrangement. Pixelwise L1 or L2 losses, as well as spatially aligned measures such as SSIM and LPIPS, can be sensitive to these differences and provide less useful gradients for matching texture appearance. The low-resolution color term complements the texture loss by anchoring global color and low-frequency variation, reducing color discrepancies that may persist when matching texture statistics alone.

Let $\widetilde I_i=\widetilde{\mathcal{R}}(g,\theta;s_i^{\ell})$ denote the proxy render under lighting configuration $s_i^{\ell}$. We minimize
\begin{equation}
  \mathcal{L}_{\mathrm{inner}}(\theta;g,\mathcal{O}_{\mathrm{light}})
  =\frac{1}{6}\sum_{i=1}^{6}\left[
  \left\|\operatorname{TD}_{2}(\widetilde I_i)
    -\operatorname{TD}_{2}(I_i^{\ell})\right\|_1
  +\lambda_{\mathrm{tone}}
  \left\|\mathcal{B}_{16}(\widetilde I_i)-\mathcal{B}_{16}(I_i^{\ell})\right\|_1
  \right].
  \label{eq:inner-loss}
\end{equation}
Here $\operatorname{TD}_{2}$ concatenates spatially normalized Gram matrices from the outputs of all five pooling stages of a fixed, ImageNet-pretrained VGG-19 network, with max pooling replaced by average pooling, at image scales $1$, $1/2$, and $1/4$, following neural texture synthesis~\citep{NIPS2015_a5e00132}. $\mathcal{B}_{16}$ downsamples an image to $16\!\times\!16$ pixels.  The weight $\lambda_{\mathrm{tone}}$ balances these terms, and $\|\cdot\|_1$ denotes the mean absolute difference. Appendix~\ref{app:loss-details} gives the descriptor and downsampling definitions.

The refined values are written back into the shader source, and the resulting program is rendered in Cycles for evaluation.

\subsection{Stage 4: Evaluation and feedback}
\label{sec:production-feedback}

The evaluator checks each program against the restricted shader interface and verifies that it executes successfully in Blender Cycles and produces a non-degenerate render. For valid programs, we compute mean LPIPS~\citep{Zhang_2018_CVPR} over the six lighting conditions. Let $\mathcal{R}_{\mathrm{prod}}(g,\theta;s)$ denote the Cycles render under camera and lighting configuration $s$. The lighting score is
\begin{equation}
  F_{\mathrm{light}}(g,\theta;\mathcal{O}_{\mathrm{light}}) =
  \frac{1}{6}\sum_{i=1}^{6}
  d_{\mathrm{LPIPS}}\!\left(
    \mathcal{R}_{\mathrm{prod}}(g,\theta;s_i^{\ell}), I_i^{\ell}
  \right).
  \label{eq:light-objective}
\end{equation}
$d_{\mathrm{LPIPS}}$ denotes the frozen LPIPS distance, evaluated with the AlexNet backbone at 256-pixel resolution.

The inner optimizer minimizes a texture-and-color loss using a differentiable proxy, which does not guarantee an improvement in Cycles LPIPS. We therefore accept the refined program only if it passes the validity checks and strictly reduces $F_{\mathrm{light}}$ relative to the agent-generated program; otherwise, we retain the original program.

After selection, the evaluator renders the selected program under the six oblique conditions and reports mean view LPIPS as $D_{\mathrm{view}}$. This score is provided as feedback and does not affect candidate selection.
\begin{equation}
  D_{\mathrm{view}}(g,\theta;\mathcal{O}_{\mathrm{view}}) =
  \frac{1}{6}\sum_{j=1}^{6}
  d_{\mathrm{LPIPS}}\!\left(
    \mathcal{R}_{\mathrm{prod}}(g,\theta;s_j^{v}), I_j^{v}
  \right).
  \label{eq:view-diagnostic}
\end{equation}

For visual feedback, a vision-language model compares the generated reference images with renders of the selected shader. It identifies mismatches in pattern, color, and surface relief, highlights aspects that already match, and suggests which changes to prioritize. The evaluator returns the rendered images, lighting LPIPS $F_{\mathrm{light}}$, view LPIPS $D_{\mathrm{view}}$, and the visual critique to guide the coding agent's revisions in the next round.

After the final round, we export the valid shader with the lowest $F_{\mathrm{light}}$ across all rounds. This preserves the best result even if a later revision performs worse.

%% file: sections/04_experiments.tex
\section{Experiments}
\label{sec:main-results}
\label{sec:released-results}

\begin{figure}[!t]
  \centering
  \input{figures/qualitative/layouts/comparison_main_5}
  \caption{Qualitative comparisons across five datasets. The first column shows ground-truth (GT) references in the first four rows and a VideoNeuMat-generated frame in the last row; the remaining columns show rendered procedural materials. Material Apprentice and VLMaterial miss the Substance tread pattern; BlenderAlchemy and VIGA reproduce recognizable patterns but differ in scale, color, or surface appearance. \method captures painted-metal bands and rust, raised tread, and ornamental relief.}
  \label{fig:qualitative-results}
\end{figure}
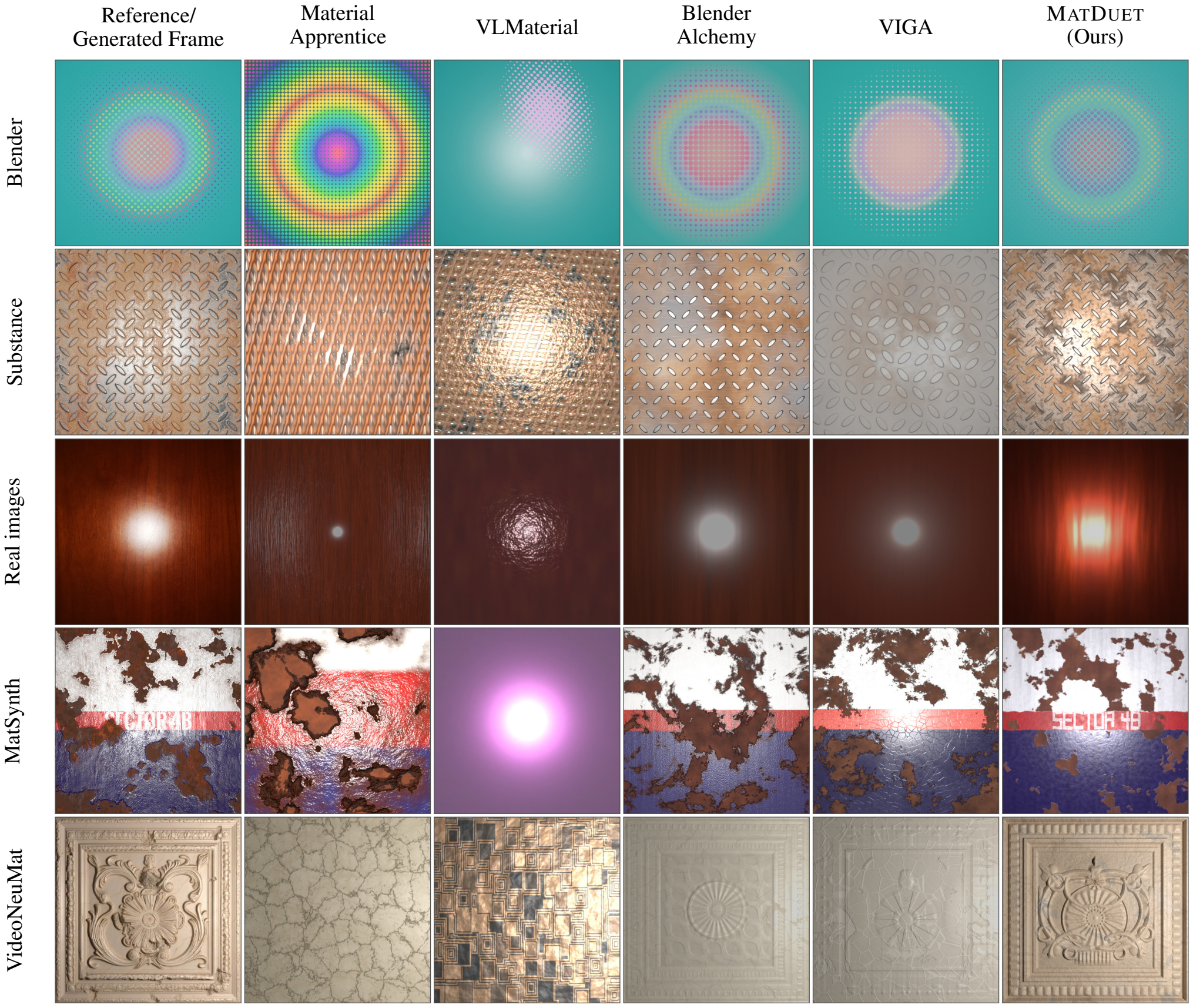

\paragraph{Datasets.}
Following VLMaterial~\citep{ICLR2025_5393eaf0}, we evaluate on real photographs (Real images), Substance procedural materials, and Blender procedural materials, with 64, 64, and 44 cases, respectively. We additionally evaluate on 89 materials from MatSynth~\citep{Vecchio_2024_CVPR}.
We also use 112 generated material sequences from VideoNeuMat~\citep{xue2026videoneumat},
primarily for qualitative analysis.

\paragraph{Inputs and evaluation targets.}
Our pipeline fits generated relightings and views from one canonical image.
MatSynth-I2V, Blender, and Substance are scored against source-material renders;
Real images against the input photograph. Single input fits only the canonical
image and uses the same MatSynth source-GT evaluation.
Baselines use their released single-image or image-plus-text
interfaces. For datasets with ground-truth materials, we report metrics averaged
over six lighting conditions and six viewpoints. For real images, we use the
single input photograph as the reference.

\paragraph{Baselines.}
We compare with Material Apprentice~\citep{gupta2026materialapprentice}
and VLMaterial~\citep{ICLR2025_5393eaf0} for material generation, and
BlenderAlchemy~\citep{10.1007/978-3-031-73024-5_18} and
VIGA~\citep{yin2026visionasinversegraphicsagentinterleavedmultimodal} for visual program editing.
These baselines provide public implementations and pretrained weights.
We evaluate their executable, editable Blender programs in the same Cycles pipeline.
For a fair comparison, we use Opus~5 with the reasoning effort set to
\texttt{xhigh} for all agent-based methods. We configure a maximum context window
of 1M tokens and increase output-token limits to accommodate extended reasoning
and code generation. VLMaterial uses its released fine-tuned checkpoint.
We use Harbor~\citep{Harbor_Framework} to manage the containerized execution of
\method; Appendix~\ref{app:execution-config} gives the execution settings.

\paragraph{Evaluation metrics.}
\label{sec:evaluation-metrics}
To measure perceptual similarity between images rendered from generated material
programs and their references, we use five metrics: LPIPS, DreamSim, style loss, sliced
Wasserstein distance (SWD), and CLIP cosine similarity.
LPIPS~\citep{Zhang_2018_CVPR} compares spatially aligned deep features, while
DreamSim~\citep{NEURIPS2023_9f09f316} captures human judgments of color, layout,
and semantic similarity. Following VLMaterial~\citep{ICLR2025_5393eaf0}, we compute
style loss as the $L_1$ difference between VGG feature Gram
matrices~\citep{NIPS2015_a5e00132} plus the $L_1$ difference between
$16\!\times\!16$ downsampled images, weighted by 0.1.
SWD~\citep{Bonneel2015} compares distributions of local RGB patches by averaging
one-dimensional Wasserstein distances over random projections.
CLIP cosine similarity~\citep{pmlr-v139-radford21a} measures semantic resemblance
between the rendered and reference images in a shared image-embedding space.

We additionally use a VLM judge inspired by
LLM-as-a-Verifier~\citep{kwok2026llmasaverifiergeneralpurposeverificationframework}
to assess overall material appearance, considering color, pattern, surface
detail, and response to lighting.
We average three sampled ratings per material.
Appendix~\ref{app:vlm-judge} specifies the VLM judge configuration and prompt.

\FloatBarrier
\input{tables/released_main_results}

\paragraph{Results.}
\label{sec:qualitative-results}

We report quantitative comparisons in Table~\ref{tab:main-results} and qualitative
examples in Figure~\ref{fig:qualitative-results}. \method achieves the lowest
LPIPS and DreamSim on all four test datasets, reducing LPIPS by 9.3--26.1\%
relative to the strongest baseline on each dataset. It leads all six reported
metrics on MatSynth and Substance and receives the highest VLM judge scores on
all three source-rendered datasets, while for Blender and
real photographs, \method performs on par with the strongest baselines.

\begin{figure}[!t]
  \centering
  \input{figures/qualitative/layouts/showcase_main_14}
  \caption{Selected \method materials under varied lighting. Video-generation prompts are shortened where needed; the final example uses an image input.}
  \label{fig:matduet-lighting-showcase}
\end{figure}
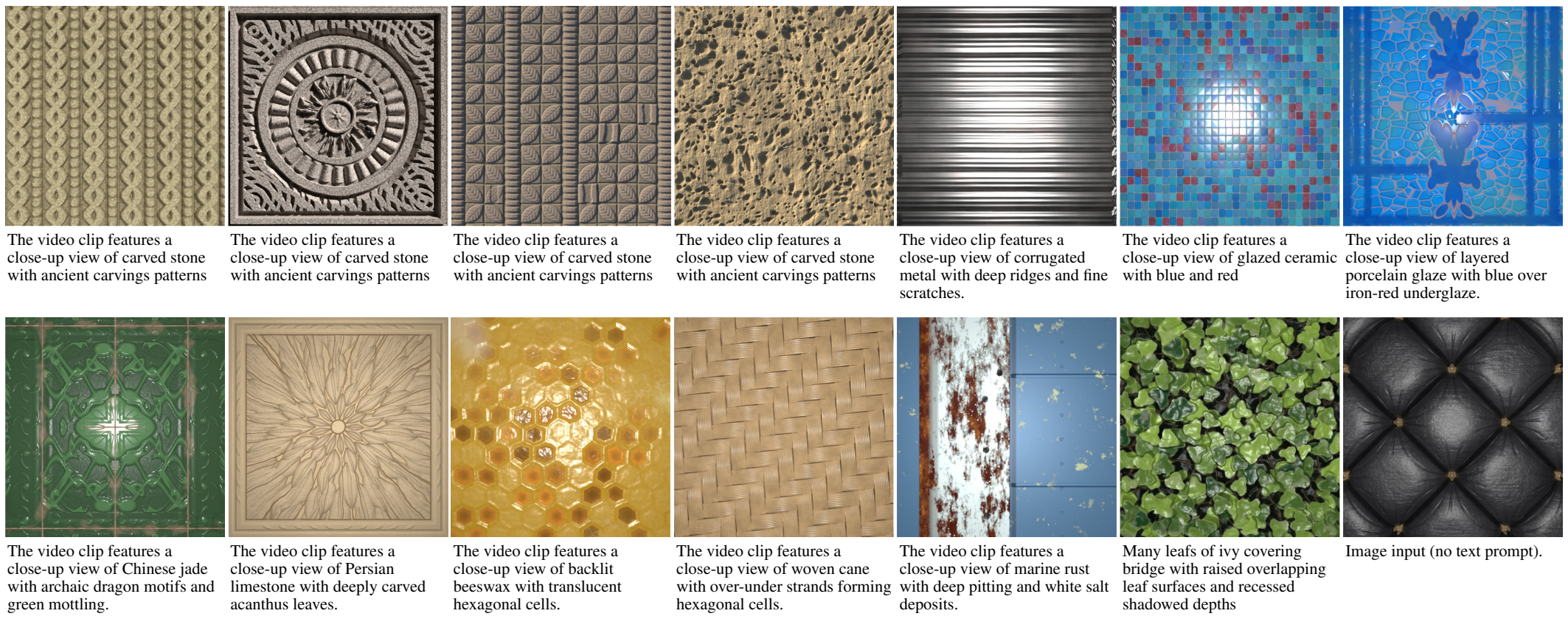

Figure~\ref{fig:matduet-lighting-showcase} illustrates
additional generated materials, including ornamental relief and woven patterns,
rendered under varied lighting. Further examples appear in the appendix.

\input{tables/released_interleaving}

\paragraph{Ablation experiments.}
\label{sec:interleaving-ablation}

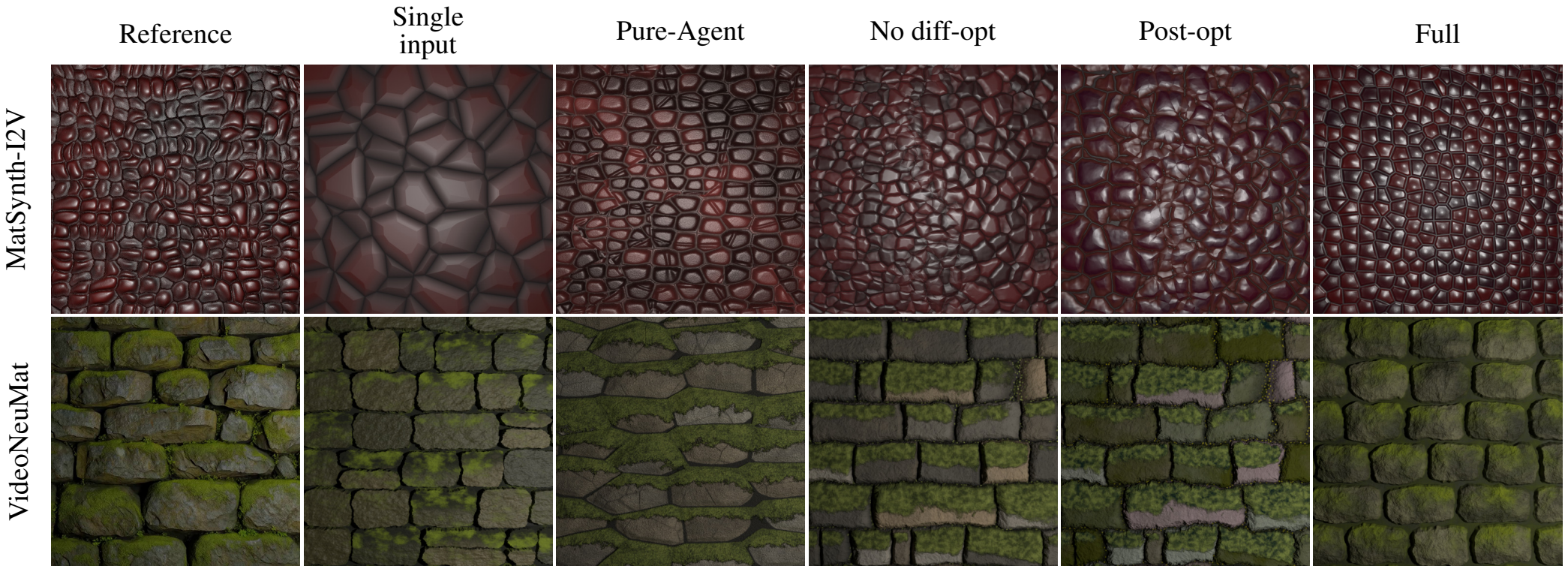
\begin{figure}[H]
  \centering
  \begin{minipage}{\linewidth}
  \input{figures/qualitative/layouts/ablation_main_2}
  \end{minipage}
  \caption{Examples from ablations on MatSynth-I2V (top) and VideoNeuMat (bottom).}
  \label{fig:ablation-qualitative}
\end{figure}

In Table~\ref{tab:interleaving-results} and Figure~\ref{fig:ablation-qualitative},
we evaluate video augmentation and the interaction between agent search and
differentiable optimization. To match the full method's number of agent rounds
and optimization runs, Post-opt optimizes the shader produced in every round of
No diff-opt after agent search finishes, then selects the best shader from all
original and optimized versions across rounds.
Interleaving agent revisions with optimization outperforms
this sequential strategy on all five metrics. This suggests that optimization
helps guide subsequent agent revisions, in addition to improving individual
programs. The full pipeline also outperforms Single input, supporting the benefit
of video-based observation augmentation. Pure-Agent provides a reference for the
base model's capabilities in an uninterrupted coding-agent session, while
No diff-opt retains our round-based loop without parameter optimization.
Appendix~\ref{app:extended-ablations} provides additional ablations and examples.

%% file: figures/qualitative/layouts/comparison_main_5.tex
\begin{minipage}{0.92\linewidth}
  \makebox[\linewidth][c]{%
    \setlength{\unitlength}{\linewidth}%
    \begin{picture}(0,0)%
      \put(-0.032,0.744897959){\makebox(0,0){\rotatebox{90}{\fontsize{7}{7}\selectfont Blender}}}%
      \put(-0.032,0.579081633){\makebox(0,0){\rotatebox{90}{\fontsize{7}{7}\selectfont Substance}}}%
      \put(-0.032,0.413265306){\makebox(0,0){\rotatebox{90}{\fontsize{7}{7}\selectfont Real images}}}%
      \put(-0.032,0.247448980){\makebox(0,0){\rotatebox{90}{\fontsize{7}{7}\selectfont MatSynth}}}%
      \put(-0.032,0.081632653){\makebox(0,0){\rotatebox{90}{\fontsize{7}{7}\selectfont VideoNeuMat}}}%
    \end{picture}%
    \vbox{\offinterlineskip
      \input{figures/qualitative/layouts/comparison_header}%
      \hbox{\includegraphics[width=\linewidth,viewport=0.00 126.24 376.32 187.68,clip]{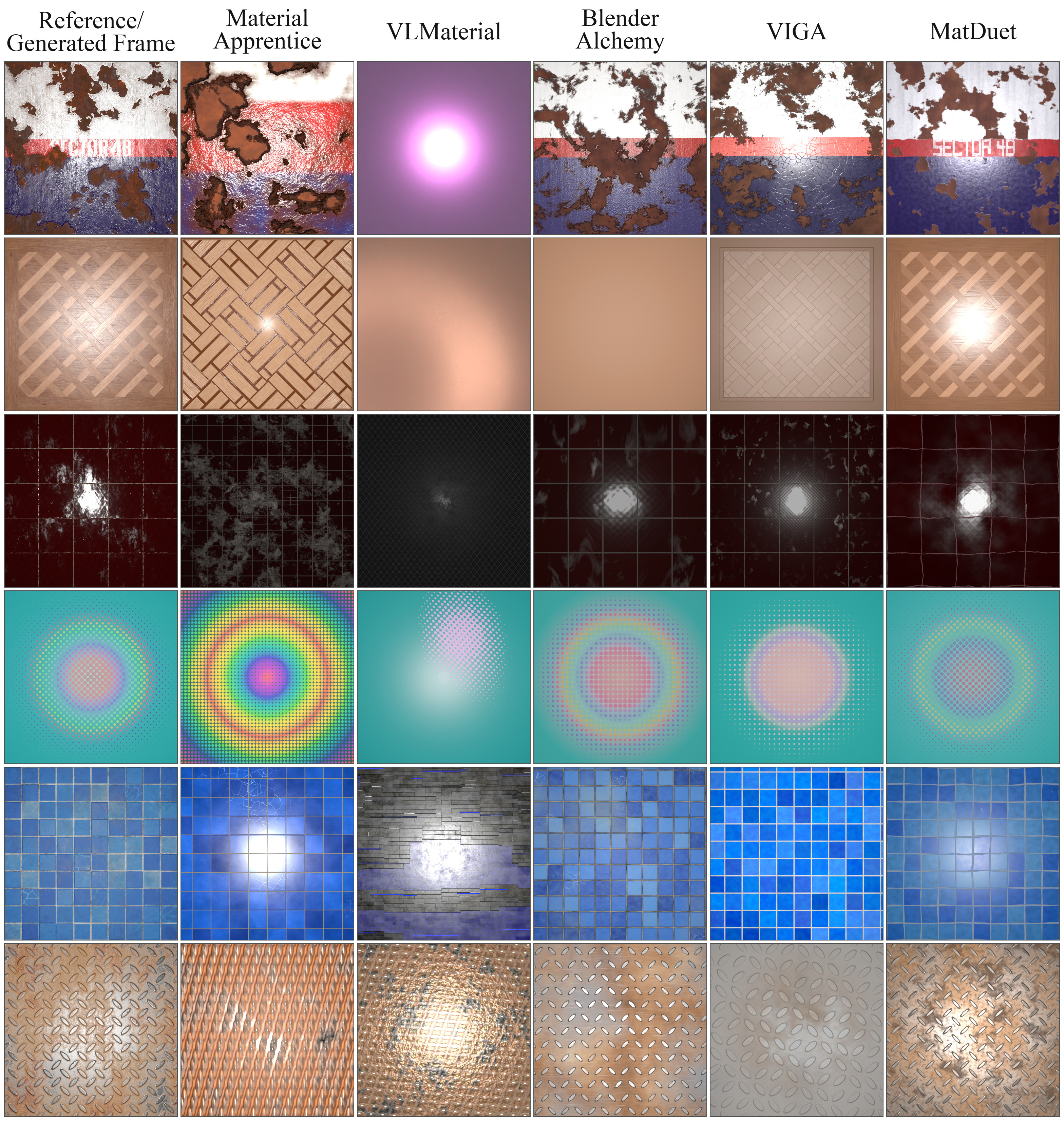}}%
      \kern0.002551020\linewidth%
      \hbox{\includegraphics[width=\linewidth,viewport=0.00 1.44 376.32 62.88,clip]{figures/qualitative/table1_main_6.jpg}}%
      \kern0.002551020\linewidth%
      \hbox{\includegraphics[width=\linewidth,viewport=0.00 1.44 376.32 62.88,clip]{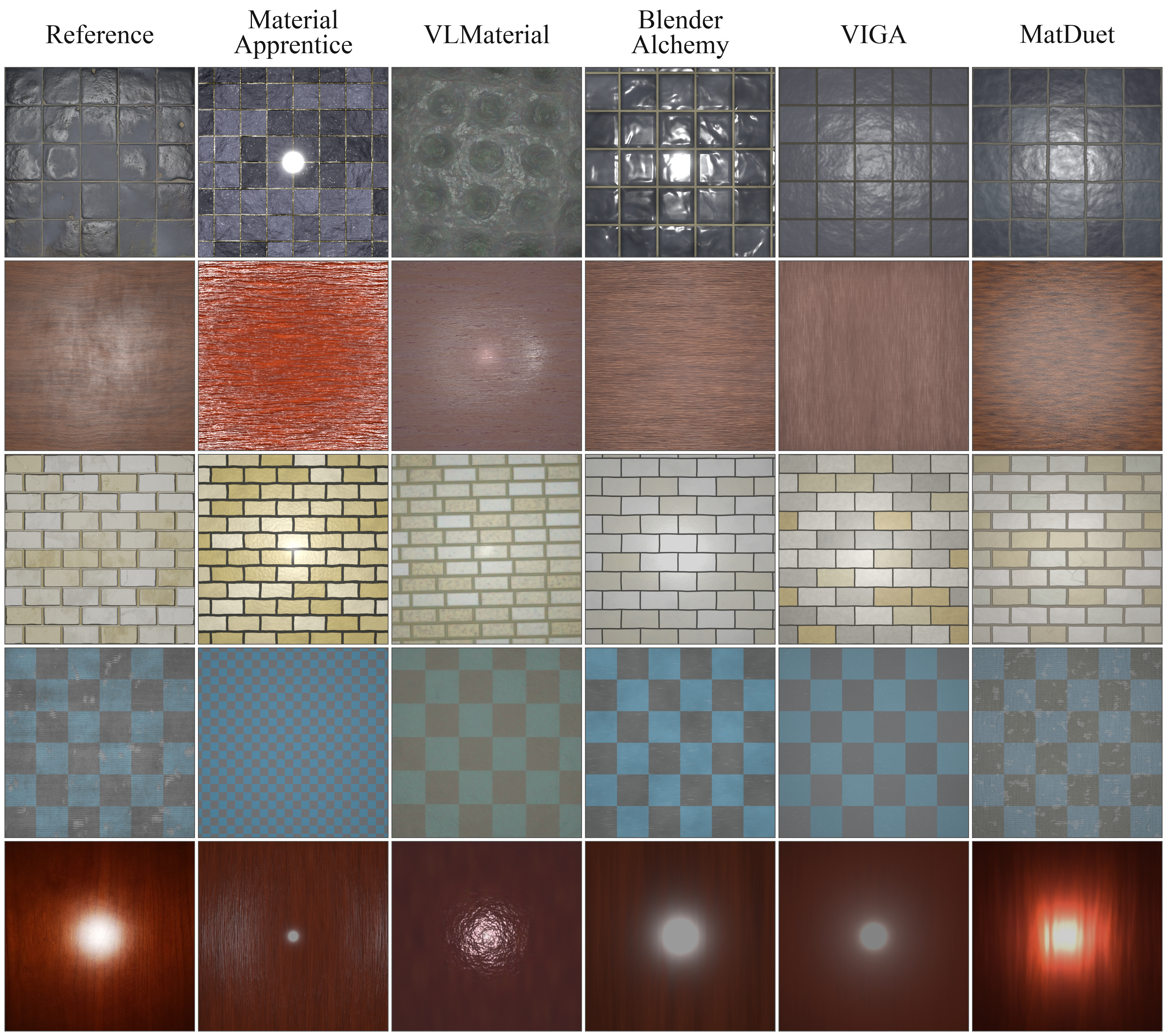}}%
      \kern0.002551020\linewidth%
      \hbox{\includegraphics[width=\linewidth,viewport=0.00 313.44 376.32 374.88,clip]{figures/qualitative/table1_main_6.jpg}}%
      \kern0.002551020\linewidth%
      \hbox{\includegraphics[width=\linewidth,viewport=0.00 251.04 376.32 312.48,clip]{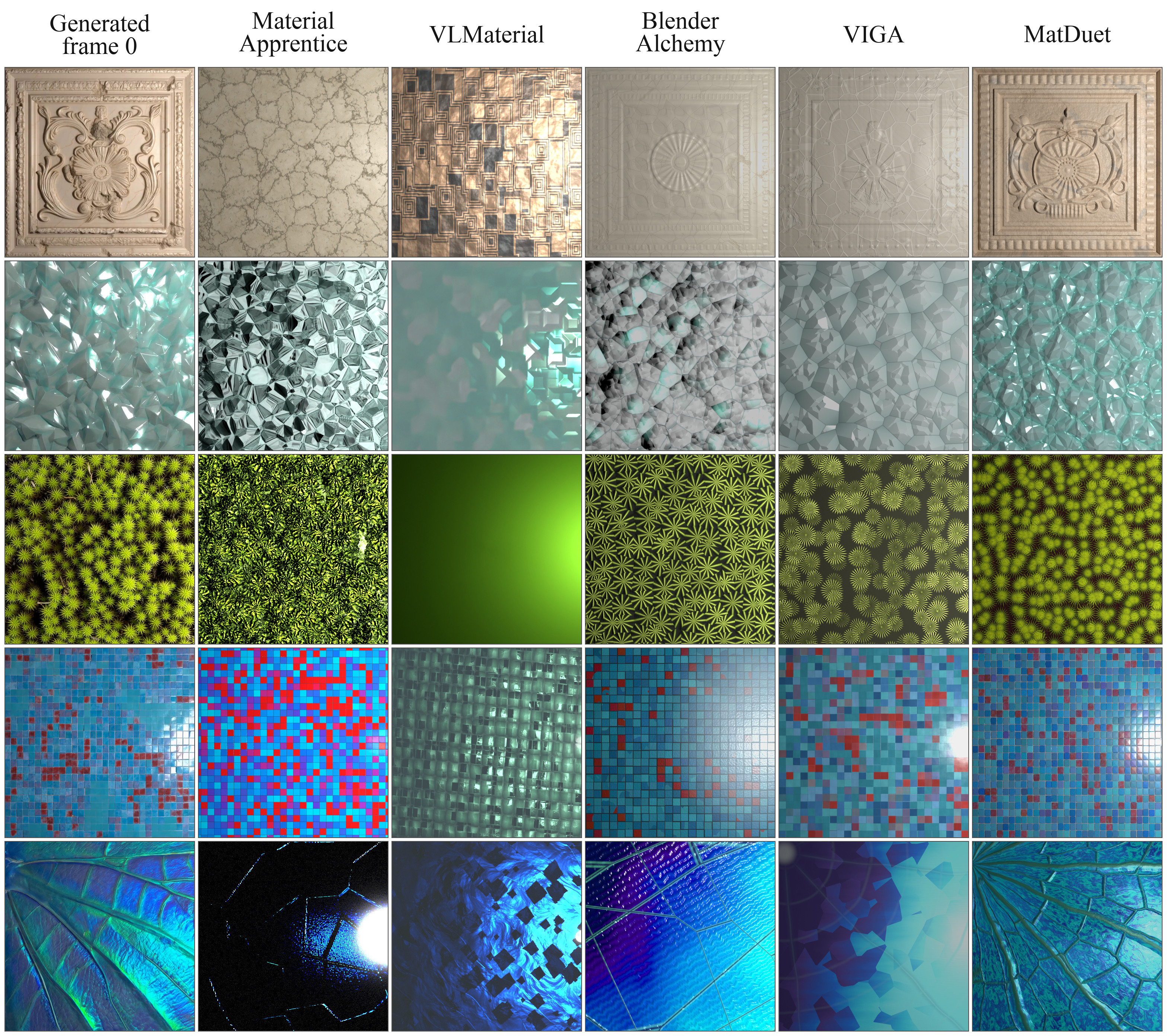}}%
    }%
  }
\end{minipage}

%% file: tables/released_main_results.tex
\begin{table}[!htbp]
  \centering
  \papertablestyle[\footnotesize]
  \renewcommand{\arraystretch}{1.0}
  \setlength{\tabcolsep}{1.2pt}
  \begin{tabularx}{\linewidth}{@{}c|l|CCCCC|C}
    \toprule
    Dataset & Method & {\fontsize{8}{9}\selectfont\mbox{LPIPS$\downarrow$}} & {\fontsize{8}{9}\selectfont\mbox{DreamSim$\downarrow$}} & {\fontsize{8}{9}\selectfont\mbox{Style loss$\downarrow$}} & {\fontsize{8}{9}\selectfont\mbox{SWD$\downarrow$}} & {\fontsize{8}{9}\selectfont\mbox{CLIP$\uparrow$}} & {\fontsize{8}{9}\selectfont\mbox{VLM judge$\uparrow$}} \\
    \midrule
    \multicolumn{8}{@{}l}{\textbf{Source-rendered GT}} \\
    \cmidrule(lr){1-8}
    \multirow{5}{*}{MatSynth} & Material Apprentice & 0.5271 & 0.3200 & 0.0366 & 0.0576 & 0.8914 & 7.02 \\
     & VLMaterial & 0.5528 & 0.4074 & 0.0262 & 0.0512 & 0.8685 & 4.73 \\
     & BlenderAlchemy & \thirdscore{0.4323} & \secondscore{0.2384} & \thirdscore{0.0250} & \secondscore{0.0366} & \secondscore{0.9123} & \secondscore{8.45} \\
     & VIGA & \secondscore{0.4323} & \thirdscore{0.2481} & \secondscore{0.0237} & \thirdscore{0.0381} & \thirdscore{0.9087} & \thirdscore{8.00} \\
     & \method\ (Ours) & \bestscore{0.3195} & \bestscore{0.1718} & \bestscore{0.0186} & \bestscore{0.0249} & \bestscore{0.9274} & \bestscore{9.87} \\
    \cmidrule(lr){1-8}
    \multirow{5}{*}{Blender} & Material Apprentice & 0.5129 & 0.2903 & 0.0354 & 0.0619 & 0.9002 & 7.36 \\
     & VLMaterial & \secondscore{0.3900} & \secondscore{0.2216} & \bestscore{0.0203} & \bestscore{0.0394} & \thirdscore{0.9269} & \secondscore{9.02} \\
     & BlenderAlchemy & \thirdscore{0.4146} & \thirdscore{0.2246} & \thirdscore{0.0240} & \thirdscore{0.0499} & \secondscore{0.9296} & \thirdscore{8.44} \\
     & VIGA & 0.4204 & 0.2439 & 0.0258 & 0.0559 & 0.9196 & 7.58 \\
     & \method\ (Ours) & \bestscore{0.3399} & \bestscore{0.1897} & \secondscore{0.0208} & \secondscore{0.0403} & \bestscore{0.9303} & \bestscore{9.64} \\
    \cmidrule(lr){1-8}
    \multirow{5}{*}{Substance} & Material Apprentice & 0.4884 & 0.2879 & 0.0260 & 0.0439 & 0.9084 & 7.24 \\
     & VLMaterial & 0.4841 & 0.3132 & \secondscore{0.0181} & \secondscore{0.0407} & 0.8947 & 6.60 \\
     & BlenderAlchemy & \secondscore{0.4086} & \secondscore{0.2328} & 0.0204 & \thirdscore{0.0422} & \secondscore{0.9204} & \secondscore{8.59} \\
     & VIGA & \thirdscore{0.4115} & \thirdscore{0.2488} & \thirdscore{0.0201} & 0.0480 & \thirdscore{0.9146} & \thirdscore{8.24} \\
     & \method\ (Ours) & \bestscore{0.3234} & \bestscore{0.1815} & \bestscore{0.0171} & \bestscore{0.0378} & \bestscore{0.9319} & \bestscore{9.51} \\
    \midrule
    \multicolumn{8}{@{}l}{\textbf{Real Photo Input}} \\
    \cmidrule(lr){1-8}
    \multirow{5}{*}{Real images} & Material Apprentice & 0.5540 & 0.3737 & 0.0289 & 0.0615 & 0.8453 & 7.47 \\
     & VLMaterial & 0.5187 & 0.3667 & \bestscore{0.0211} & \thirdscore{0.0532} & 0.8381 & 6.42 \\
     & BlenderAlchemy & \secondscore{0.4533} & \secondscore{0.2683} & 0.0232 & \secondscore{0.0488} & \bestscore{0.8774} & \bestscore{9.88} \\
     & VIGA & \thirdscore{0.4625} & \thirdscore{0.2878} & \thirdscore{0.0227} & 0.0542 & \thirdscore{0.8682} & \secondscore{9.33} \\
     & \method\ (Ours) & \bestscore{0.4110} & \bestscore{0.2569} & \secondscore{0.0216} & \bestscore{0.0482} & \secondscore{0.8771} & \thirdscore{9.32} \\
    \bottomrule
  \end{tabularx}
  \caption{Comparison with procedural material baselines. The \colorbox{tablebest}{\strut best}, \colorbox{tablesecond}{\strut second-best}, and \colorbox{tablethird}{\strut third-best} values within each dataset are highlighted.}
  \label{tab:main-results}
\end{table}

%% file: figures/qualitative/layouts/showcase_main_14.tex
\begingroup
\newcommand{\showcaseprompt}[1]{%
  \parbox[t]{0.140969163\linewidth}{%
    \fontsize{4.25}{4.5}\selectfont\raggedright
    \leftskip=0.6pt\rightskip=0.6pt plus 1fil\relax
    #1\par}}%
\begin{minipage}{\linewidth}
  \vbox{\offinterlineskip
    \hbox{%
      \includegraphics[width=0.140969163\linewidth,viewport=0 1040 512 1552,clip]{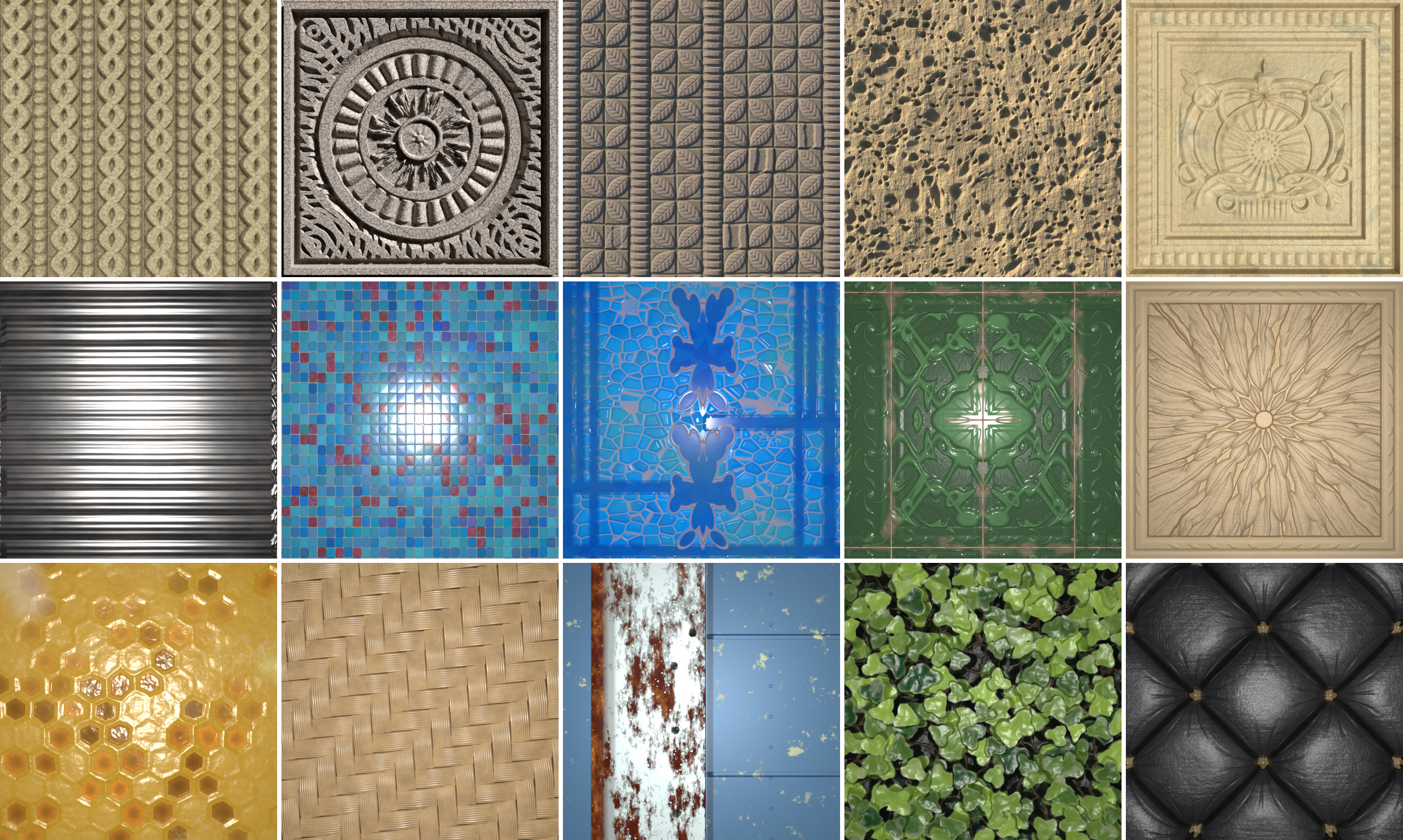}%
      \kern0.002202643\linewidth%
      \includegraphics[width=0.140969163\linewidth,viewport=520 1040 1032 1552,clip]{figures/qualitative/videoneumat_matduet_showcase_15.jpg}%
      \kern0.002202643\linewidth%
      \includegraphics[width=0.140969163\linewidth,viewport=1040 1040 1552 1552,clip]{figures/qualitative/videoneumat_matduet_showcase_15.jpg}%
      \kern0.002202643\linewidth%
      \includegraphics[width=0.140969163\linewidth,viewport=1560 1040 2072 1552,clip]{figures/qualitative/videoneumat_matduet_showcase_15.jpg}%
      \kern0.002202643\linewidth%
      \includegraphics[width=0.140969163\linewidth,viewport=0 520 512 1032,clip]{figures/qualitative/videoneumat_matduet_showcase_15.jpg}%
      \kern0.002202643\linewidth%
      \includegraphics[width=0.140969163\linewidth,viewport=520 520 1032 1032,clip]{figures/qualitative/videoneumat_matduet_showcase_15.jpg}%
      \kern0.002202643\linewidth%
      \includegraphics[width=0.140969163\linewidth,viewport=1040 520 1552 1032,clip]{figures/qualitative/videoneumat_matduet_showcase_15.jpg}%
    }%
    \kern2pt%
    \hbox{%
      \showcaseprompt{The video clip features a close-up view of carved stone with ancient carvings patterns}%
      \kern0.002202643\linewidth%
      \showcaseprompt{The video clip features a close-up view of carved stone with ancient carvings patterns}%
      \kern0.002202643\linewidth%
      \showcaseprompt{The video clip features a close-up view of carved stone with ancient carvings patterns}%
      \kern0.002202643\linewidth%
      \showcaseprompt{The video clip features a close-up view of carved stone with ancient carvings patterns}%
      \kern0.002202643\linewidth%
      \showcaseprompt{The video clip features a close-up view of corrugated metal with deep ridges and fine scratches.}%
      \kern0.002202643\linewidth%
      \showcaseprompt{The video clip features a close-up view of glazed ceramic with blue and red}%
      \kern0.002202643\linewidth%
      \showcaseprompt{The video clip features a close-up view of layered porcelain glaze with blue over iron-red underglaze.}%
    }%
    \kern4pt%
    \hbox{%
      \includegraphics[width=0.140969163\linewidth,viewport=1560 520 2072 1032,clip]{figures/qualitative/videoneumat_matduet_showcase_15.jpg}%
      \kern0.002202643\linewidth%
      \includegraphics[width=0.140969163\linewidth,viewport=2080 520 2592 1032,clip]{figures/qualitative/videoneumat_matduet_showcase_15.jpg}%
      \kern0.002202643\linewidth%
      \includegraphics[width=0.140969163\linewidth,viewport=0 0 512 512,clip]{figures/qualitative/videoneumat_matduet_showcase_15.jpg}%
      \kern0.002202643\linewidth%
      \includegraphics[width=0.140969163\linewidth,viewport=520 0 1032 512,clip]{figures/qualitative/videoneumat_matduet_showcase_15.jpg}%
      \kern0.002202643\linewidth%
      \includegraphics[width=0.140969163\linewidth,viewport=1040 0 1552 512,clip]{figures/qualitative/videoneumat_matduet_showcase_15.jpg}%
      \kern0.002202643\linewidth%
      \includegraphics[width=0.140969163\linewidth,viewport=1560 0 2072 512,clip]{figures/qualitative/videoneumat_matduet_showcase_15.jpg}%
      \kern0.002202643\linewidth%
      \includegraphics[width=0.140969163\linewidth,viewport=2080 0 2592 512,clip]{figures/qualitative/videoneumat_matduet_showcase_15.jpg}%
    }%
    \kern2pt%
    \hbox{%
      \showcaseprompt{The video clip features a close-up view of Chinese jade with archaic dragon motifs and green mottling.}%
      \kern0.002202643\linewidth%
      \showcaseprompt{The video clip features a close-up view of Persian limestone with deeply carved acanthus leaves.}%
      \kern0.002202643\linewidth%
      \showcaseprompt{The video clip features a close-up view of backlit beeswax with translucent hexagonal cells.}%
      \kern0.002202643\linewidth%
      \showcaseprompt{The video clip features a close-up view of woven cane with over-under strands forming hexagonal cells.}%
      \kern0.002202643\linewidth%
      \showcaseprompt{The video clip features a close-up view of marine rust with deep pitting and white salt deposits.}%
      \kern0.002202643\linewidth%
      \showcaseprompt{Many leafs of ivy covering bridge with raised overlapping leaf surfaces and recessed shadowed depths}%
      \kern0.002202643\linewidth%
      \showcaseprompt{Image input (no text prompt).}%
    }%
  }%
\end{minipage}
\endgroup

%% file: tables/released_interleaving.tex
\begin{table}[H]
  \centering
  \papertablestyle[\footnotesize]
  \renewcommand{\arraystretch}{1.0}
  \setlength{\tabcolsep}{2pt}
  \begin{tabularx}{\linewidth}{@{}l|CCCCC}
    \toprule
    Method & LPIPS$\downarrow$ & DreamSim$\downarrow$ & Style loss$\downarrow$ & SWD$\downarrow$ & CLIP$\uparrow$ \\
    \midrule
    Single input & \secondscore{0.3563} & 0.1977 & 0.0231 & 0.0625 & 0.9197 \\
    Pure-Agent & 0.3759 & \bestscore{0.1687} & \secondscore{0.0191} & \secondscore{0.0264} & \bestscore{0.9280} \\
    No diff-opt & 0.3696 & 0.1876 & 0.0197 & 0.0309 & \thirdscore{0.9259} \\
    Post-opt & \thirdscore{0.3570} & \thirdscore{0.1837} & \thirdscore{0.0192} & \thirdscore{0.0282} & 0.9235 \\
    \method\ (Full) & \bestscore{0.3195} & \secondscore{0.1718} & \bestscore{0.0186} & \bestscore{0.0249} & \secondscore{0.9274} \\
    \bottomrule
  \end{tabularx}
  \caption{Ablation on MatSynth-I2V. The \colorbox{tablebest}{\strut best}, \colorbox{tablesecond}{\strut second-best}, and \colorbox{tablethird}{\strut third-best} values are highlighted.}
  \label{tab:interleaving-results}
\end{table}

%% file: figures/qualitative/layouts/ablation_main_2.tex
\begingroup
\newcommand{\ablationheader}[1]{%
  \parbox[c][0.039828431\linewidth][c]{0.156862745\linewidth}{%
    \centering\fontsize{7}{7}\selectfont #1\par}}
\begin{minipage}{\linewidth}
  \makebox[\linewidth][c]{%
    \setlength{\unitlength}{\linewidth}%
    \begin{picture}(0,0)%
      \put(0.022058824,0.237745098){\makebox(0,0){\rotatebox{90}{\fontsize{7}{7}\selectfont MatSynth-I2V}}}%
      \put(0.022058824,0.078431373){\makebox(0,0){\rotatebox{90}{\fontsize{7}{7}\selectfont VideoNeuMat}}}%
    \end{picture}%
    \vbox{\offinterlineskip
      \hbox{%
        \kern0.042892157\linewidth%
        \ablationheader{Reference}%
        \kern0.002450980\linewidth%
        \ablationheader{Single\\input}%
        \kern0.002450980\linewidth%
        \ablationheader{Pure-Agent}%
        \kern0.002450980\linewidth%
        \ablationheader{No diff-opt}%
        \kern0.002450980\linewidth%
        \ablationheader{Post-opt}%
        \kern0.002450980\linewidth%
        \ablationheader{Full}%
        \kern0.003676471\linewidth%
      }%
      \hbox{%
        \kern0.042892157\linewidth%
        \includegraphics[width=0.156862745\linewidth]{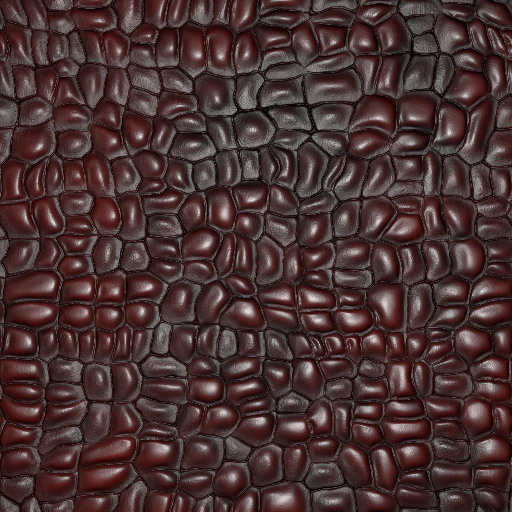}%
        \kern0.002450980\linewidth%
        \includegraphics[width=0.156862745\linewidth]{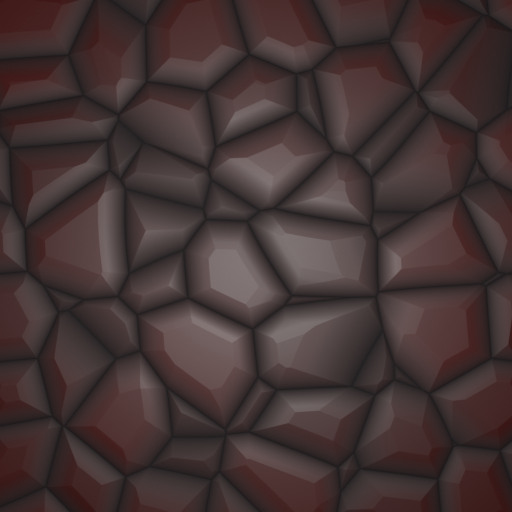}%
        \kern0.002450980\linewidth%
        \includegraphics[width=0.156862745\linewidth]{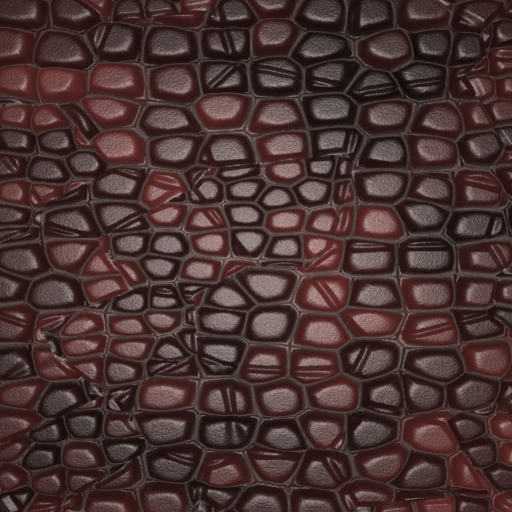}%
        \kern0.002450980\linewidth%
        \includegraphics[width=0.156862745\linewidth]{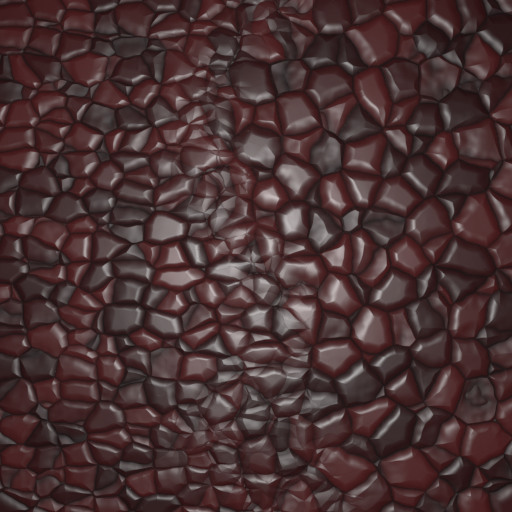}%
        \kern0.002450980\linewidth%
        \includegraphics[width=0.156862745\linewidth]{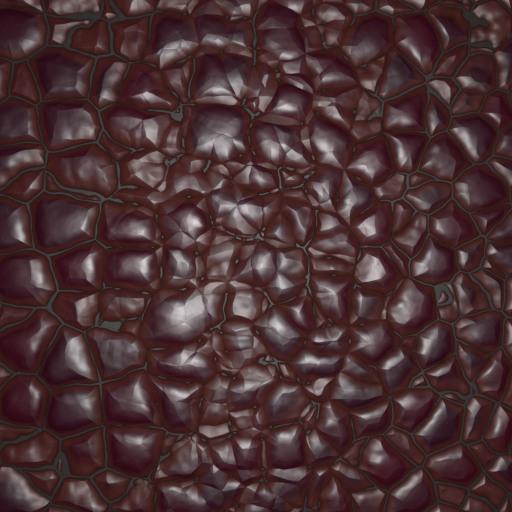}%
        \kern0.002450980\linewidth%
        \includegraphics[width=0.156862745\linewidth]{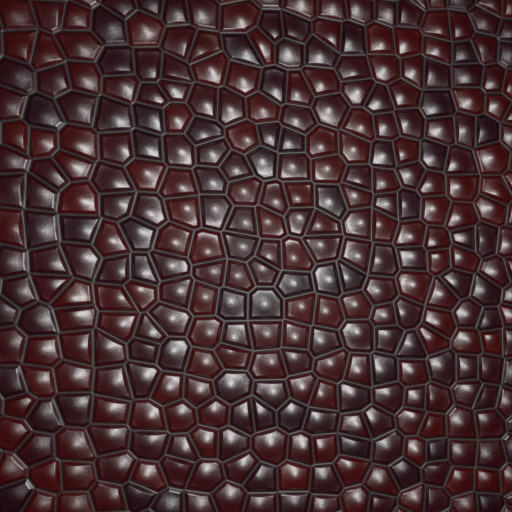}%
        \kern0.003676471\linewidth%
      }%
      \kern0.002450980\linewidth%
      \hbox{%
        \kern0.042892157\linewidth%
        \includegraphics[width=0.156862745\linewidth]{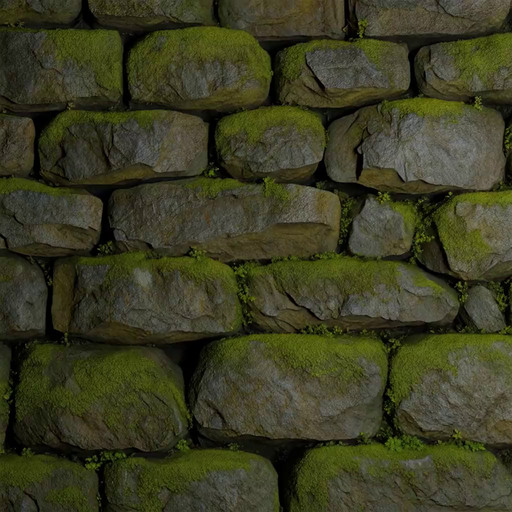}%
        \kern0.002450980\linewidth%
        \includegraphics[width=0.156862745\linewidth]{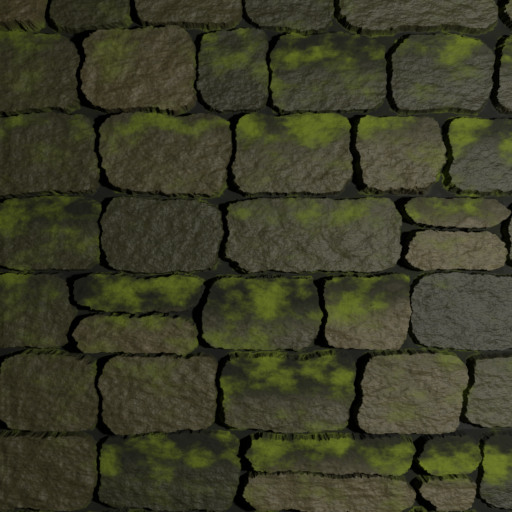}%
        \kern0.002450980\linewidth%
        \includegraphics[width=0.156862745\linewidth]{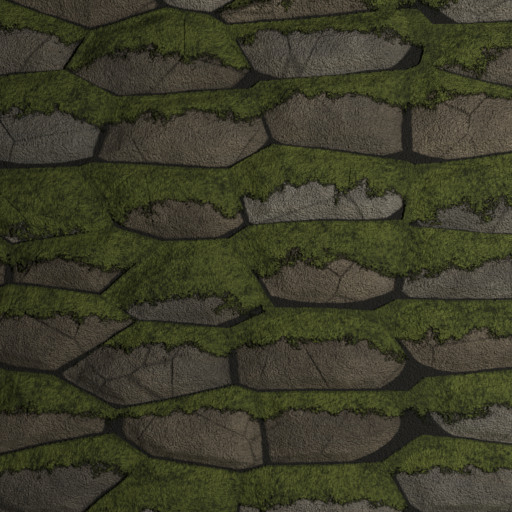}%
        \kern0.002450980\linewidth%
        \includegraphics[width=0.156862745\linewidth]{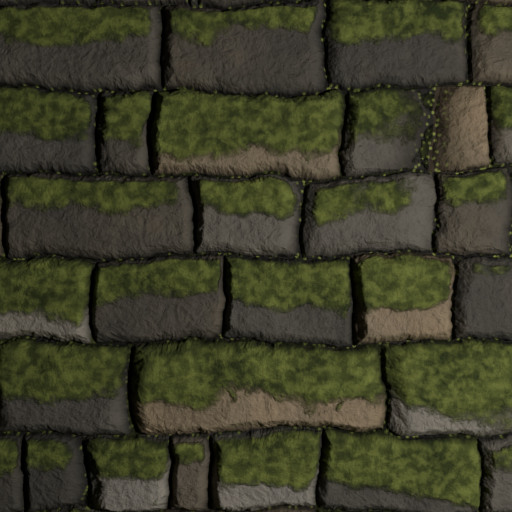}%
        \kern0.002450980\linewidth%
        \includegraphics[width=0.156862745\linewidth]{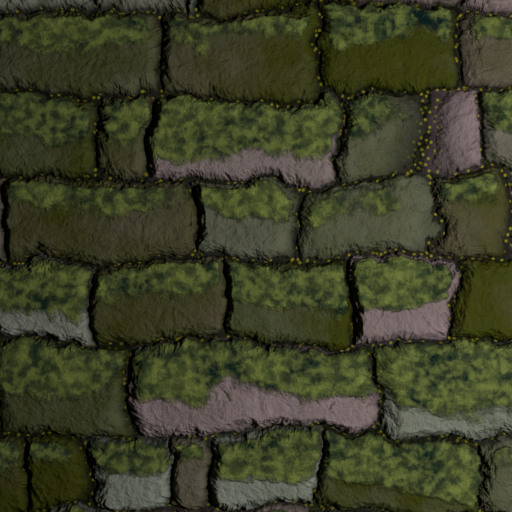}%
        \kern0.002450980\linewidth%
        \includegraphics[width=0.156862745\linewidth]{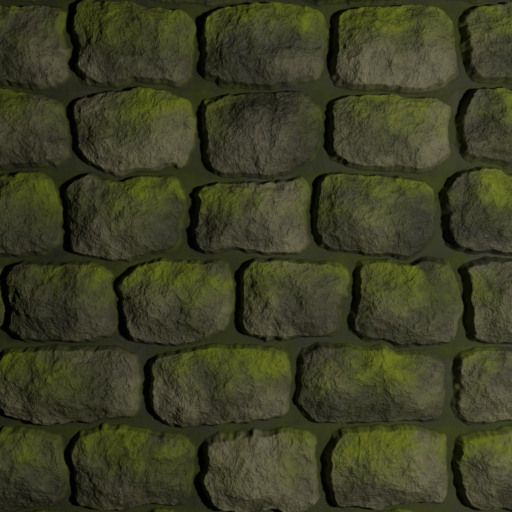}%
        \kern0.003676471\linewidth%
      }%
    }%
  }
\end{minipage}
\endgroup

%% file: sections/06_conclusion.tex
\section{Conclusion}
\label{sec:conclusion}

We presented \method, which produces editable Blender shader programs from text or image prompts by combining video-based input augmentation with interleaved program synthesis and differentiable parameter fitting. Our ablations show benefits from both input augmentation and allowing fitted programs to inform subsequent agent revisions. While \method reconstructs a range of materials, complex patterns remain challenging, and some reconstructions require large shader graphs. Future directions include incorporating bitmap textures into procedural programs to expand their expressive range and extending the framework to procedural modeling of 3D objects.

%% file: sections/07_statements.tex
\subsection*{AI Use Statement}

We used generative AI tools to assist with implementing the differentiable
renderer and with manuscript drafting and language editing. The authors manually
inspected and checked the AI-assisted renderer implementation and its outputs,
and tested it on a large collection of examples to validate its correctness.
AI-assisted manuscript text was reviewed and revised by the authors. Model calls
that form part of the research method and their configurations are described in
Section~\ref{sec:method} and Appendices~\ref{app:execution-config}
and~\ref{app:vlm-judge}. The authors take responsibility for the final
implementation, manuscript, experimental results, and conclusions.

\subsection*{Ethics Statement}

This work studies procedural material extraction from generated videos and
involves neither human-subject research nor sensitive personal data. We have
identified no ethical issues requiring specific discussion.

\subsection*{Reproducibility Statement}

We describe the system workflow in Section~\ref{sec:method}, the experimental
setup and evaluation metrics in Section~\ref{sec:main-results}, the VLM judging
procedure in Appendix~\ref{app:vlm-judge}, and the execution configuration and shader
interface in Appendix~\ref{app:implementation-details}. Details of the
differentiable renderer, parameter optimization, and agent prompts appear in
Appendices~\ref{app:proxy-implementation}, \ref{app:loss-details},
and~\ref{app:agent-prompts}, respectively. The
\href{https://matduet-agent.github.io/}{project page} provides
additional visual results and downloadable material files.
We have released the complete implementation as open source,
including the differentiable renderer, differentiable optimization modules,
and agent workflow orchestration code. For experiments using external model
APIs, model configurations are reported in Appendices~\ref{app:execution-config}
and~\ref{app:vlm-judge}. Subsequent service updates and stochastic generation
may lead to differences across repeated runs.

\subsubsection*{Acknowledgments}

We thank Bowen Xue and Saeed Hadadan for sharing the VideoNeuMat data.
Chong Zeng was supported by the Stanford Graduate Fellowship.
This work was partially supported by the Brown Institute for Media Innovation
at Stanford University and the Stanford HAI Hoffman-Yee Research Grant
(Integrating Intelligence).

%% file: sections/appendix.tex
\clearpage
\raggedbottom
\renewcommand{\floatpagefraction}{0.8}
\makeatletter
\setlength{\@fptop}{0pt}
\setlength{\@fpsep}{12pt}
\setlength{\@fpbot}{0pt plus 1fil}
\makeatother

\input{sections/appendix_implementation}
\input{sections/appendix_renderer}
\input{sections/appendix_optimization}
\input{sections/appendix_results}
\input{sections/appendix_limitations}
\input{sections/appendix_agent}

%% file: sections/appendix_implementation.tex
\section{Implementation Details}
\label{app:implementation-details}

This section describes the execution loop, shader interface, and VideoNeuMat
camera and lighting configuration. Renderer internals
and parameter fitting are separated into Appendices~\ref{app:proxy-implementation}
and~\ref{app:loss-details}; agent instructions appear in
Appendix~\ref{app:agent-prompts}.

\subsection{Execution and configuration}
\label{app:execution-config}

Our standard configuration uses Claude Code with Opus~5 at \texttt{xhigh}
reasoning effort, running in Docker containers managed by Harbor~\citep{Harbor_Framework}.
We allocate six outer rounds, with a 45-minute writer timeout and a 50-minute
refinement-and-evaluation timeout per round. Cycles rendering and differentiable
parameter optimization run on a single NVIDIA RTX PRO 5000 GPU. Each round starts a fresh writer
context with the reference images and, after the first round, the current shader
and preceding evaluation report; saved programs and an append-only history carry
state between rounds. A Gemini~3.1 Pro visual critic compares each of the six lighting
pairs and six oblique-view pairs separately, then merges the per-image reports
into feedback for the next round. Our implementation uses Blender 5.2.0 LTS.
Cycles evaluation uses
$512\!\times\!512$ images and 64 samples per pixel, with
adaptive subdivision and both bump and true displacement enabled.

\subsection{Shader-program interface}
\label{app:shader-interface}

The output language is Python using a restricted subset of Blender's node API.
Each program defines \texttt{shader\_material(material)}, enables material nodes,
creates nodes with \texttt{nodes.new("ShaderNode...")}, sets node properties and
socket values, and connects outputs to inputs with \texttt{links.new(...)}.
A Material Output node must be wired explicitly. The program may import only
\texttt{bpy} and \texttt{math}; image-texture nodes, external file reads, and access
through \texttt{bpy.ops}, \texttt{bpy.context}, or \texttt{bpy.data} are prohibited.
Camera, illumination, mesh subdivision, and rendering are supplied separately by
the rendering setup.

Table~\ref{tab:allowed-shader-nodes} lists the complete node-type set from the
saved task's validator. The differentiable proxy implements all 42 listed node
types, with the shading and geometry approximations described in
Appendix~\ref{app:proxy-implementation}.

\begin{table}[!htbp]
  \centering
  \small
  \setlength{\tabcolsep}{5pt}
  \renewcommand{\arraystretch}{1.2}
  \begin{tabularx}{\linewidth}{@{}lY@{}}
    \toprule
    Function & Node types (the common \texttt{ShaderNode} prefix is omitted) \\
    \midrule
    Coordinates and geometry & TexCoord, Mapping, NewGeometry, ObjectInfo \\
    Procedural textures & TexChecker, TexNoise, TexVoronoi, TexWave, TexBrick, TexGradient, TexMagic \\
    Arithmetic and components & Math, VectorMath, SeparateXYZ, CombineXYZ, SeparateColor, CombineColor, MapRange, Clamp \\
    Color and mixing & ValToRGB, MixRGB, Mix, RGB, Value, RGBCurve, HueSaturation, Invert, Gamma, BrightContrast \\
    Surface relief & Bump, NormalMap, Displacement, VectorDisplacement \\
    Shading and output & Emission, BsdfPrincipled, BsdfDiffuse, BsdfGlossy, MixShader, AddShader, Fresnel, LayerWeight, OutputMaterial \\
    \bottomrule
  \end{tabularx}
  \caption{The 42 allowed Blender shader-node types in the documented task.}
  \label{tab:allowed-shader-nodes}
\end{table}

\paragraph{Declaring adjustable parameters.}
Each control is a directly created \texttt{p\_*} Value, RGB, or CombineXYZ node,
labeled \texttt{PARAM } and connected to at least one consumer. A zero-argument
\texttt{main\_params()} function nested inside \texttt{shader\_material} assigns
literal numbers or tuples/lists, with no arithmetic, variable references, loops,
or conditionals. Its call is the builder's last substantive statement. The
validator requires at least three parameter nodes; more than 16 or missing
semantic comments produces warnings. These declarations identify rewritable
values while preserving shared connections and undeclared constants, as
illustrated in Figure~\ref{fig:shader-parameter-example}.

\begin{figure}[!htbp]
  \begin{promptbox}[breakable=false,before skip=0pt,after skip=0pt]{Source excerpt. Parameter nodes, their consumers, and stored values}
\begin{lstlisting}[style=appendixpython,gobble=4,breakindent=1.5em]
    p_base = nodes.new("ShaderNodeRGB")
    p_base.label = "PARAM base color"

    p_rough = nodes.new("ShaderNodeValue")
    p_rough.label = "PARAM roughness"

    # ... (intervening source omitted)

    p_scale = nodes.new("ShaderNodeCombineXYZ")
    p_scale.label = "PARAM grain scale"

    # ... (intervening source omitted)

    mapping = nodes.new("ShaderNodeMapping")
    mapping.vector_type = "POINT"
    links.new(texco.outputs["UV"], mapping.inputs["Vector"])
    links.new(p_scale.outputs[0], mapping.inputs["Scale"])

    # ... (intervening source omitted)

    bsdf = nodes.new("ShaderNodeBsdfPrincipled")
    bsdf.inputs["IOR"].default_value = 1.5
    links.new(p_base.outputs[0], bsdf.inputs["Base Color"])
    links.new(p_rough.outputs[0], bsdf.inputs["Roughness"])

    # ... (intervening source omitted)

    def main_params():
        p_base.outputs[0].default_value = (0.722, 0.232, 0.600, 1.0)  # pink paint base color
        p_rough.outputs[0].default_value = 0.62  # surface roughness
        p_metal.outputs[0].default_value = 0.0  # metallic
        p_spec.outputs[0].default_value = 0.05  # specular level
        p_scale.inputs["X"].default_value = 10.0  # grain scale U
        p_scale.inputs["Y"].default_value = 10.0  # grain scale V
        p_scale.inputs["Z"].default_value = 10.0  # grain scale W
        p_macro.outputs[0].default_value = 0.40  # macro relief amount
        p_disp.outputs[0].default_value = 0.015  # displacement scale
        p_bump.outputs[0].default_value = 0.35  # bump strength

    main_params()
\end{lstlisting}
  \end{promptbox}
  \caption{An example shader excerpt showing scalar, color,
  and vector controls. Node positions are omitted; comments mark other skipped code.}
  \label{fig:shader-parameter-example}
\end{figure}

\subsection{VideoNeuMat camera and lighting configuration}
\label{app:videoneumat-rig}

We implement the prescribed VideoNeuMat~\citep{xue2026videoneumat} camera and
lighting trajectory in Blender Cycles to render procedural candidates.
Coordinates below are in Blender scene units. The material lies in the $xy$-plane
at $z=0$, centered at the origin with normal $+z$. The plane spans $[-6,6]^2$,
with its central $4\!\times\!4$ region mapped to UV coordinates $[0,1]^2$.
The perspective camera always looks at the origin, with $+y$ as its reference
up direction and the field of view specified horizontally.

\paragraph{Lighting phase.}
For zero-based video frames $f=0,\ldots,39$, the camera remains at $(0,0,6)$
with a $37^\circ$ field of view. The light follows
\[
  \ell_f=(4\cos\theta_f,\;4\sin\theta_f,\;6),
  \qquad \theta_f=\frac{2\pi f}{39}.
\]
The light orbit has radius 4 and height 6, corresponding to an elevation of
$56.31^\circ$ above the material plane.

\paragraph{View phase.}
For frames $f=40,\ldots,80$, the light remains at $(0,0,6)$ and the camera follows
\[
  c_f=(4\cos\phi_f,\;-4\sin\phi_f,\;6),
  \qquad \phi_f=\frac{2\pi(f-40)}{40}.
\]
The camera has a $30^\circ$ field of view and the same orbit radius, height, and
elevation as the moving light in the first phase.

\paragraph{Illumination and frame selection.}
We use a Cycles point light with radius $0.25$ and no environment illumination.
We set the light power to $2058.17$\,W during the relighting phase and
$1424.89$\,W during the view phase. We select lighting frames $0,7,13,20,26,33$ and view
frames $40,47,53,60,67,73$, giving six observations per phase at approximately
$60^\circ$ azimuth intervals. Frames 39 and 80 close their respective orbits and
are excluded to avoid repeating the initial pose.

%% file: sections/appendix_renderer.tex
\section{Differentiable Renderer}
\label{app:proxy-implementation}

This section describes how our differentiable rendering proxy evaluates shader
graphs and approximates material appearance. A gallery of paired
proxy and full Blender Cycles renders, using identical material parameters and
camera and lighting settings, illustrates how closely our proxy matches Blender
Cycles.

\subsection{Graph evaluation and shading}

We execute the shader program in Blender's Python environment to construct its
material node graph, then convert this graph into an intermediate representation
that separates node types, connections, and discrete operation modes from the
continuous material parameters. Node groups are expanded during conversion.
The proxy evaluates the nodes contributing to the material output in topological
order using PyTorch~\citep{10.1145/3620665.3640366} tensor operations. These
operations form an automatic differentiation graph through which image losses
propagate to the selected material parameters; the node topology and discrete
modes remain fixed during parameter refinement.

Evaluation takes place on a regular grid of samples on a plane. Each sample
provides texture coordinates, object and world positions, a geometric normal,
and a viewing direction. Coordinate transformations, procedural textures, and
arithmetic and color operations produce scalar, vector, or color fields, with
implicit socket conversions following Blender's conventions. Procedural
textures are evaluated through tensor implementations of their coordinate,
hash, noise, and interpolation operations. This preserves the procedural
representation throughout optimization, without replacing the material with
baked texture maps.

BSDF nodes produce shading closures that store surface properties, including
base color, roughness, metallic weight, and shading normals. An analytic
shading model derived from Blender's implementation combines Lambertian
diffuse reflection with GGX specular reflection, Fresnel terms, and microfacet
multiple-scattering energy compensation. Principled materials additionally
combine coat, sheen, and emission contributions. Mix Shader and Add Shader
combine the radiance of their child closures. Specular reflection is isotropic
in this configuration, and thin-film interference is not modeled.
During fitting, a single graph
evaluation is reused across the six fixed lighting configurations, with
illumination and shading evaluated separately for each light.

Bump details are represented by perturbing shading normals using spatial
derivatives of the height field and surface position. For high-frequency
height fields, the evaluator recomputes the height subgraph at coordinate
offsets determined by the derivative filter width.
Displacement connected to Material Output is likewise converted into a normal
perturbation. The proxy therefore approximates the local shading effect of
displacement while retaining the fixed plane geometry. Geometric displacement,
its associated visibility changes, and scene-level light transport are handled
by the full Blender Cycles renderer used to evaluate the refined shader.

\subsection{Alignment with Blender Cycles}
\label{app:renderer-alignment}

\begin{figure}[!htbp]
  \centering
  \input{figures/qualitative/layouts/renderer_alignment}
  \caption{Alignment of the differentiable proxy with Blender Cycles.
  Each triplet shows Cycles, the proxy, and five times their absolute RGB
  difference. All images use the same sRGB display transform.
  MAE is measured over the full image in floating-point
  sRGB before image quantization; error images use a shared scale.
  The circuit board includes bump and output displacement.}
  \label{fig:renderer-alignment}
\end{figure}
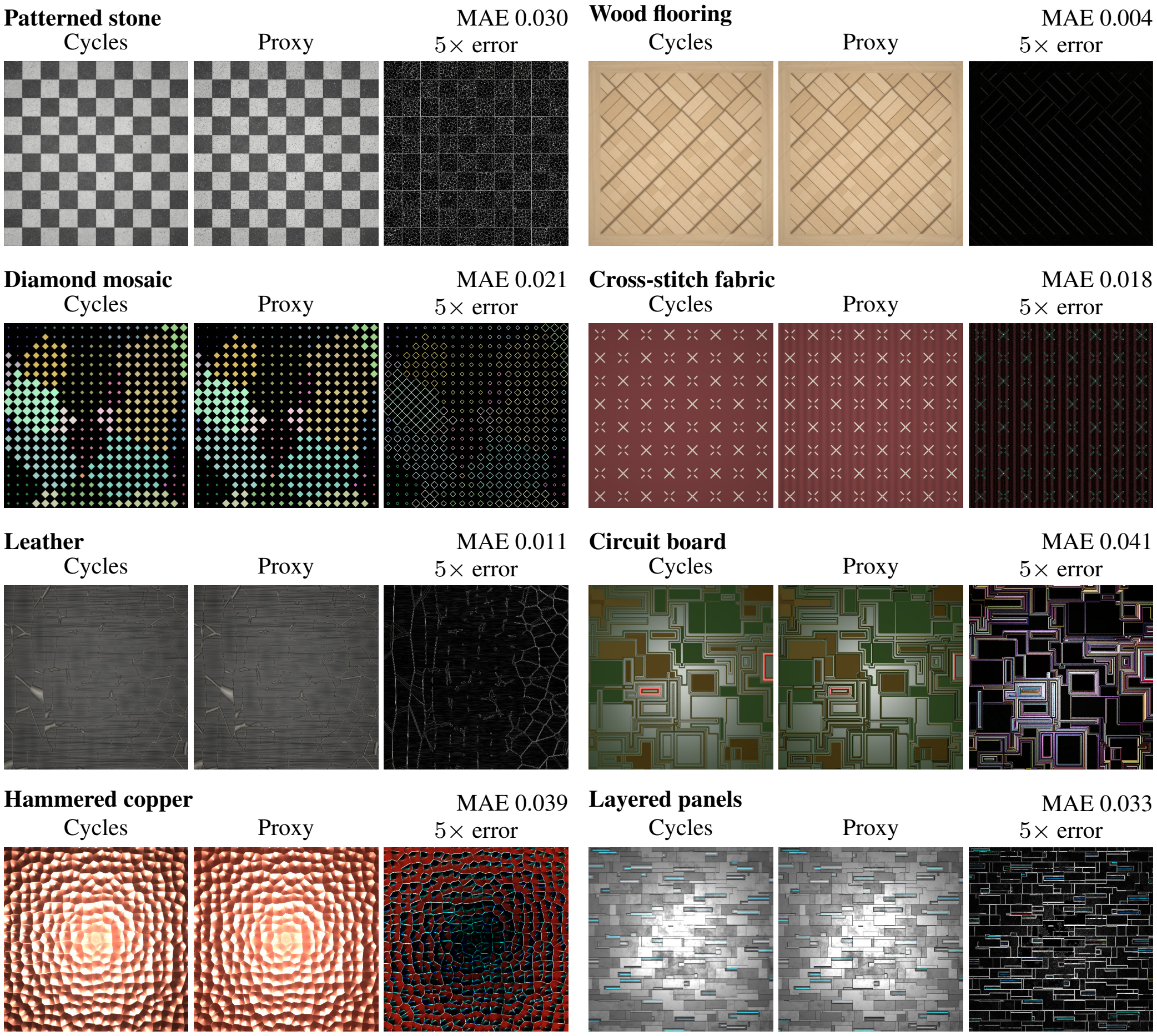

Figure~\ref{fig:renderer-alignment} compares our proxy with Blender Cycles on
eight complete material graphs selected from our implementation gallery to
cover procedural patterns, roughness, metallic reflection, bump, and
displacement. Each pair uses the same shader and material parameters, without
parameter refinement. Both renderers use a frontal orthographic camera, a
plane of side length 2, a point light at $(0,0,2.8)$ with power 300\,W and zero
radius, and a black environment. Images are rendered at $512\times512$.
Cycles uses 64 samples per pixel, a
Blackman--Harris filter of width 1.5, and no denoising. Adaptive subdivision
and both bump and true displacement are enabled. The proxy uses its default
single-sample evaluation and represents displacement through shading normals.
The comparison therefore includes differences in sampling and geometry as
well as surface shading.

%% file: figures/qualitative/layouts/renderer_alignment.tex
\begingroup
\setlength{\unitlength}{\linewidth}
\begin{picture}(1,0.899244332)
  \put(0.010075567,0.869437448){\makebox(0,0)[lb]{\fontsize{8}{8}\selectfont\bfseries Patterned stone}}%
  \put(0.491183879,0.869437448){\makebox(0,0)[rb]{\fontsize{8}{8}\selectfont MAE 0.030}}%
  \put(0.088581024,0.844668346){\makebox(0,0)[b]{\fontsize{8}{8}\selectfont Cycles}}%
  \put(0.010075567,0.681780017){\makebox(0,0)[lb]{\includegraphics[width=0.157010915\linewidth]{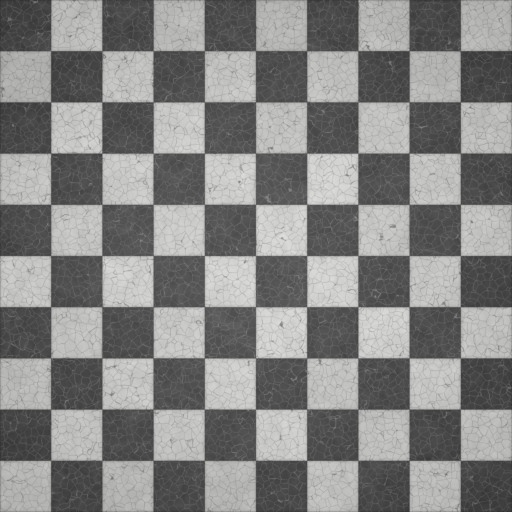}}}%
  \put(0.250629723,0.844668346){\makebox(0,0)[b]{\fontsize{8}{8}\selectfont Proxy}}%
  \put(0.172124265,0.681780017){\makebox(0,0)[lb]{\includegraphics[width=0.157010915\linewidth]{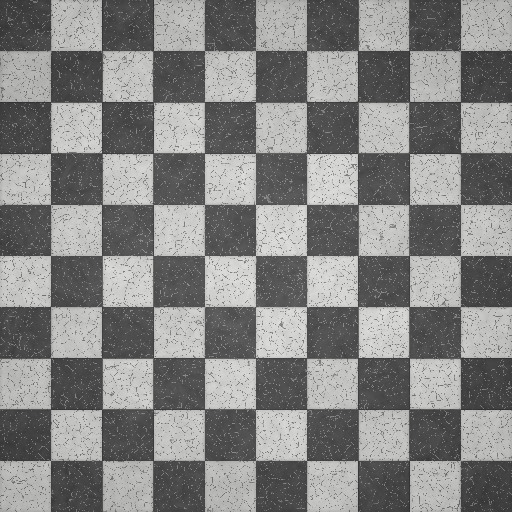}}}%
  \put(0.412678421,0.844668346){\makebox(0,0)[b]{\fontsize{8}{8}\selectfont $5\times$ error}}%
  \put(0.334172964,0.681780017){\makebox(0,0)[lb]{\includegraphics[width=0.157010915\linewidth]{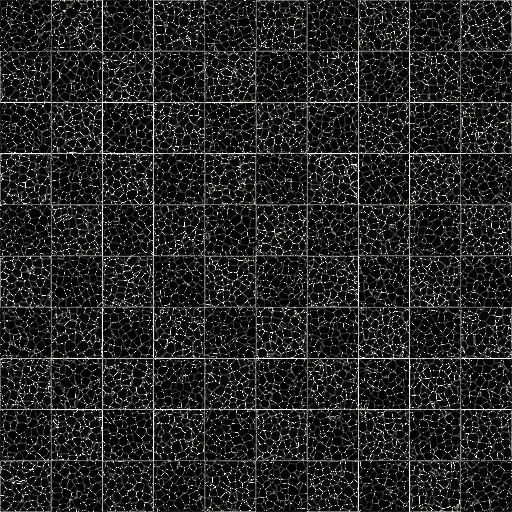}}}%
  \put(0.508816121,0.869437448){\makebox(0,0)[lb]{\fontsize{8}{8}\selectfont\bfseries Wood flooring}}%
  \put(0.989924433,0.869437448){\makebox(0,0)[rb]{\fontsize{8}{8}\selectfont MAE 0.004}}%
  \put(0.587321579,0.844668346){\makebox(0,0)[b]{\fontsize{8}{8}\selectfont Cycles}}%
  \put(0.508816121,0.681780017){\makebox(0,0)[lb]{\includegraphics[width=0.157010915\linewidth]{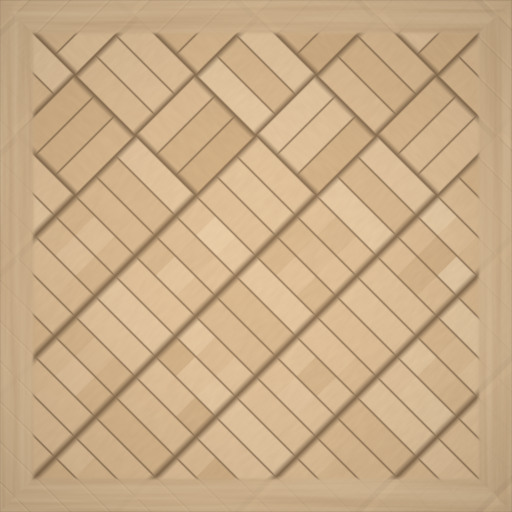}}}%
  \put(0.749370277,0.844668346){\makebox(0,0)[b]{\fontsize{8}{8}\selectfont Proxy}}%
  \put(0.670864819,0.681780017){\makebox(0,0)[lb]{\includegraphics[width=0.157010915\linewidth]{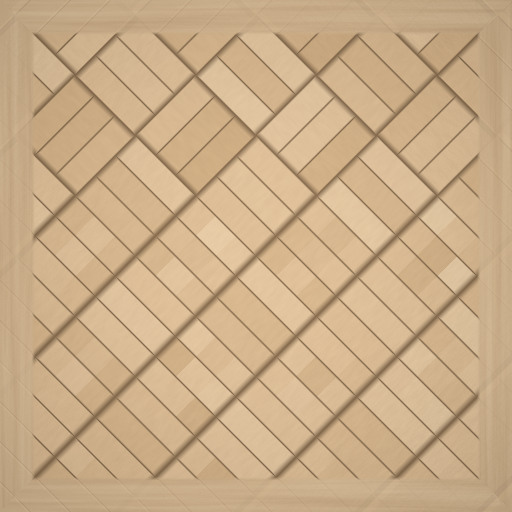}}}%
  \put(0.911418976,0.844668346){\makebox(0,0)[b]{\fontsize{8}{8}\selectfont $5\times$ error}}%
  \put(0.832913518,0.681780017){\makebox(0,0)[lb]{\includegraphics[width=0.157010915\linewidth]{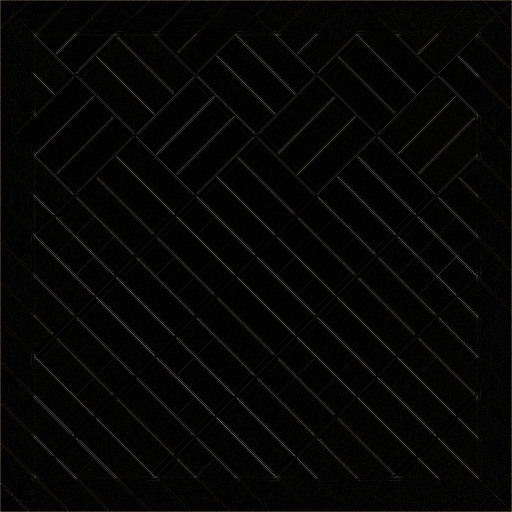}}}%
  \put(0.010075567,0.646095718){\makebox(0,0)[lb]{\fontsize{8}{8}\selectfont\bfseries Diamond mosaic}}%
  \put(0.491183879,0.646095718){\makebox(0,0)[rb]{\fontsize{8}{8}\selectfont MAE 0.021}}%
  \put(0.088581024,0.621326616){\makebox(0,0)[b]{\fontsize{8}{8}\selectfont Cycles}}%
  \put(0.010075567,0.458438287){\makebox(0,0)[lb]{\includegraphics[width=0.157010915\linewidth]{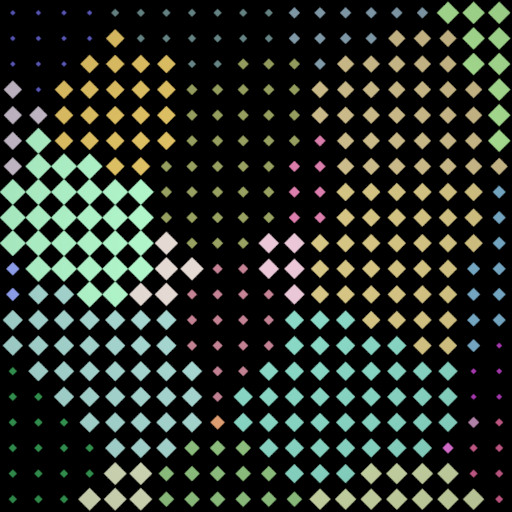}}}%
  \put(0.250629723,0.621326616){\makebox(0,0)[b]{\fontsize{8}{8}\selectfont Proxy}}%
  \put(0.172124265,0.458438287){\makebox(0,0)[lb]{\includegraphics[width=0.157010915\linewidth]{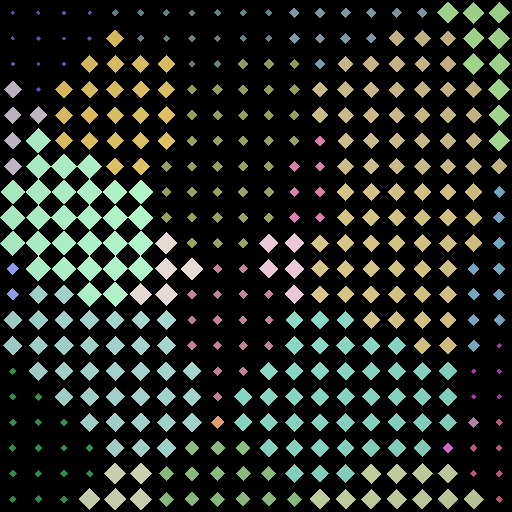}}}%
  \put(0.412678421,0.621326616){\makebox(0,0)[b]{\fontsize{8}{8}\selectfont $5\times$ error}}%
  \put(0.334172964,0.458438287){\makebox(0,0)[lb]{\includegraphics[width=0.157010915\linewidth]{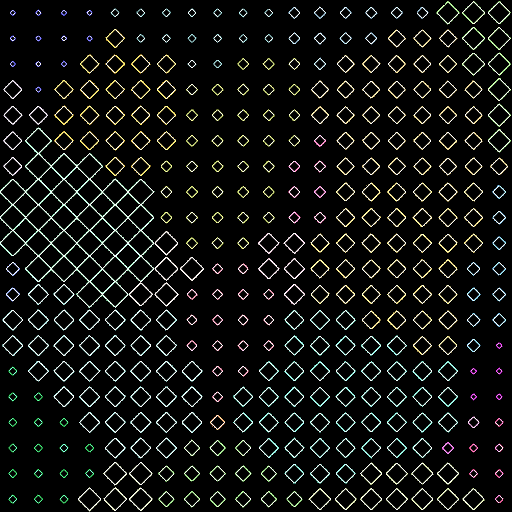}}}%
  \put(0.508816121,0.646095718){\makebox(0,0)[lb]{\fontsize{8}{8}\selectfont\bfseries Cross-stitch fabric}}%
  \put(0.989924433,0.646095718){\makebox(0,0)[rb]{\fontsize{8}{8}\selectfont MAE 0.018}}%
  \put(0.587321579,0.621326616){\makebox(0,0)[b]{\fontsize{8}{8}\selectfont Cycles}}%
  \put(0.508816121,0.458438287){\makebox(0,0)[lb]{\includegraphics[width=0.157010915\linewidth]{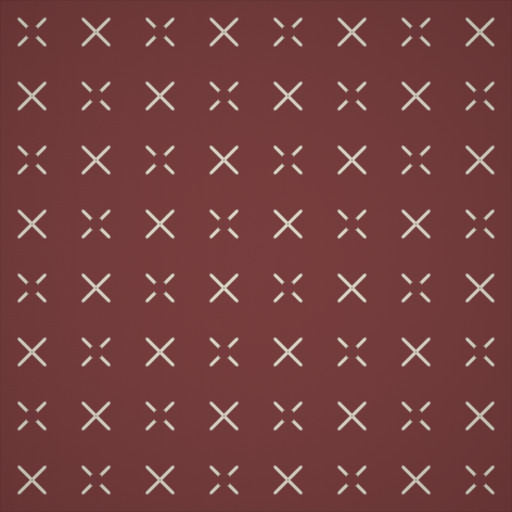}}}%
  \put(0.749370277,0.621326616){\makebox(0,0)[b]{\fontsize{8}{8}\selectfont Proxy}}%
  \put(0.670864819,0.458438287){\makebox(0,0)[lb]{\includegraphics[width=0.157010915\linewidth]{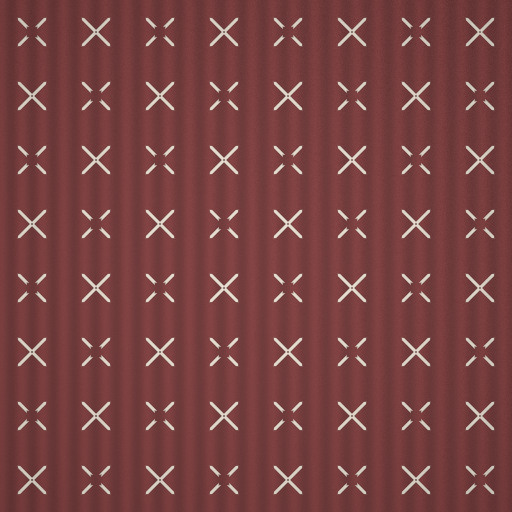}}}%
  \put(0.911418976,0.621326616){\makebox(0,0)[b]{\fontsize{8}{8}\selectfont $5\times$ error}}%
  \put(0.832913518,0.458438287){\makebox(0,0)[lb]{\includegraphics[width=0.157010915\linewidth]{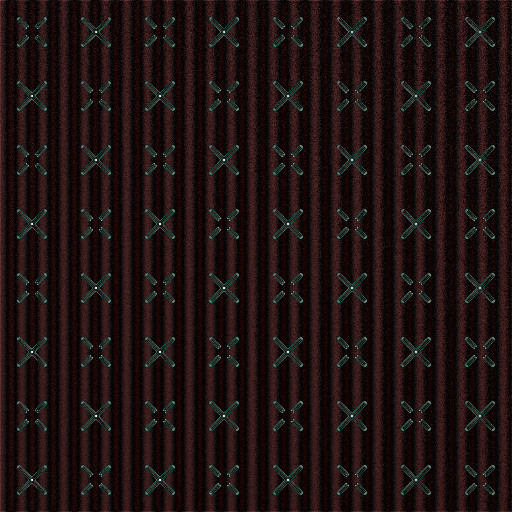}}}%
  \put(0.010075567,0.422753988){\makebox(0,0)[lb]{\fontsize{8}{8}\selectfont\bfseries Leather}}%
  \put(0.491183879,0.422753988){\makebox(0,0)[rb]{\fontsize{8}{8}\selectfont MAE 0.011}}%
  \put(0.088581024,0.397984887){\makebox(0,0)[b]{\fontsize{8}{8}\selectfont Cycles}}%
  \put(0.010075567,0.235096558){\makebox(0,0)[lb]{\includegraphics[width=0.157010915\linewidth]{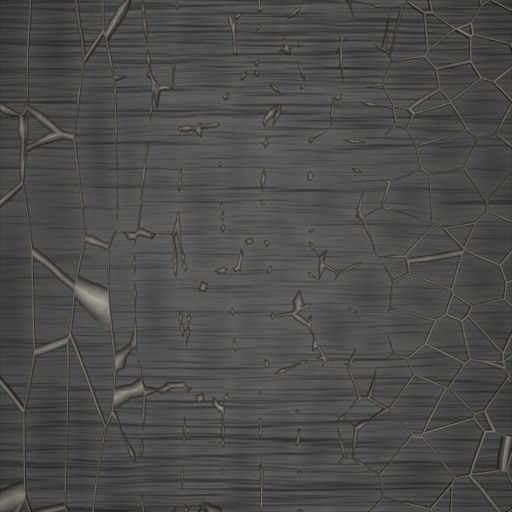}}}%
  \put(0.250629723,0.397984887){\makebox(0,0)[b]{\fontsize{8}{8}\selectfont Proxy}}%
  \put(0.172124265,0.235096558){\makebox(0,0)[lb]{\includegraphics[width=0.157010915\linewidth]{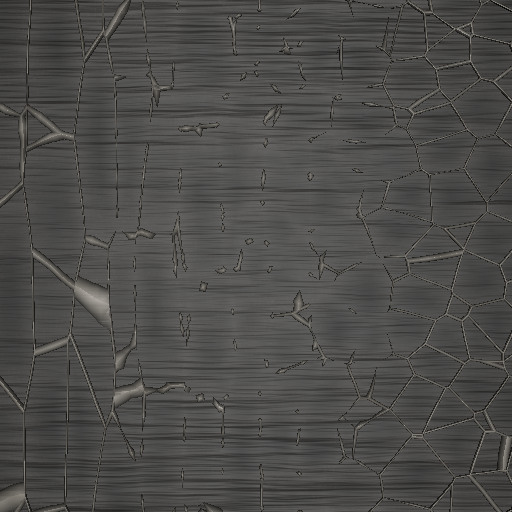}}}%
  \put(0.412678421,0.397984887){\makebox(0,0)[b]{\fontsize{8}{8}\selectfont $5\times$ error}}%
  \put(0.334172964,0.235096558){\makebox(0,0)[lb]{\includegraphics[width=0.157010915\linewidth]{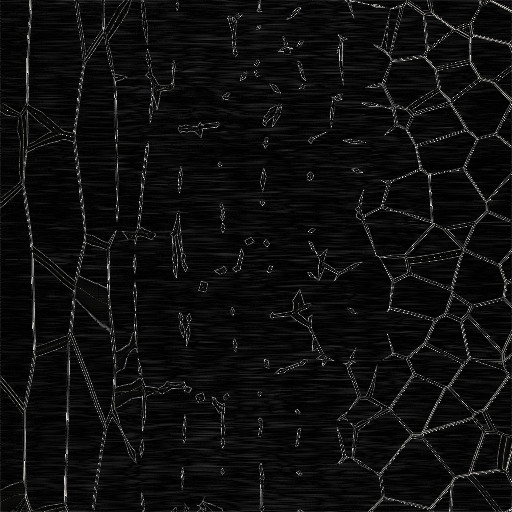}}}%
  \put(0.508816121,0.422753988){\makebox(0,0)[lb]{\fontsize{8}{8}\selectfont\bfseries Circuit board}}%
  \put(0.989924433,0.422753988){\makebox(0,0)[rb]{\fontsize{8}{8}\selectfont MAE 0.041}}%
  \put(0.587321579,0.397984887){\makebox(0,0)[b]{\fontsize{8}{8}\selectfont Cycles}}%
  \put(0.508816121,0.235096558){\makebox(0,0)[lb]{\includegraphics[width=0.157010915\linewidth]{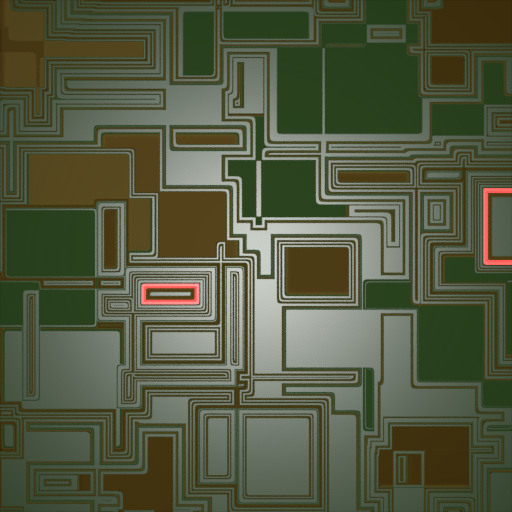}}}%
  \put(0.749370277,0.397984887){\makebox(0,0)[b]{\fontsize{8}{8}\selectfont Proxy}}%
  \put(0.670864819,0.235096558){\makebox(0,0)[lb]{\includegraphics[width=0.157010915\linewidth]{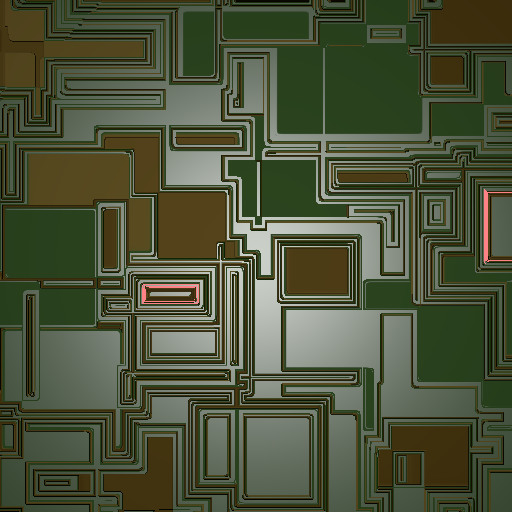}}}%
  \put(0.911418976,0.397984887){\makebox(0,0)[b]{\fontsize{8}{8}\selectfont $5\times$ error}}%
  \put(0.832913518,0.235096558){\makebox(0,0)[lb]{\includegraphics[width=0.157010915\linewidth]{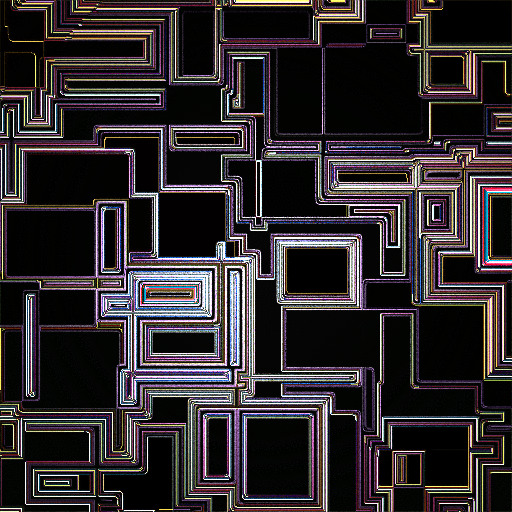}}}%
  \put(0.010075567,0.199412259){\makebox(0,0)[lb]{\fontsize{8}{8}\selectfont\bfseries Hammered copper}}%
  \put(0.491183879,0.199412259){\makebox(0,0)[rb]{\fontsize{8}{8}\selectfont MAE 0.039}}%
  \put(0.088581024,0.174643157){\makebox(0,0)[b]{\fontsize{8}{8}\selectfont Cycles}}%
  \put(0.010075567,0.011754828){\makebox(0,0)[lb]{\includegraphics[width=0.157010915\linewidth]{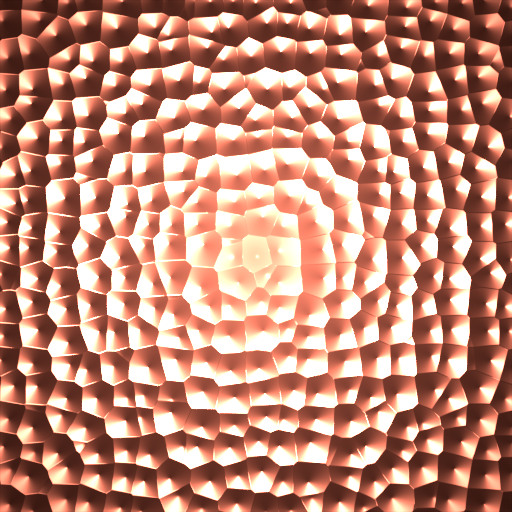}}}%
  \put(0.250629723,0.174643157){\makebox(0,0)[b]{\fontsize{8}{8}\selectfont Proxy}}%
  \put(0.172124265,0.011754828){\makebox(0,0)[lb]{\includegraphics[width=0.157010915\linewidth]{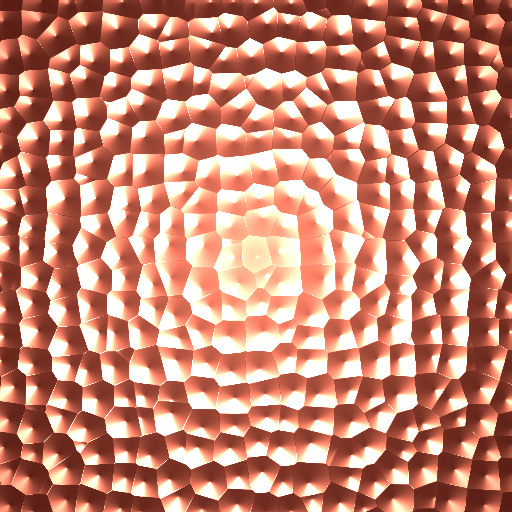}}}%
  \put(0.412678421,0.174643157){\makebox(0,0)[b]{\fontsize{8}{8}\selectfont $5\times$ error}}%
  \put(0.334172964,0.011754828){\makebox(0,0)[lb]{\includegraphics[width=0.157010915\linewidth]{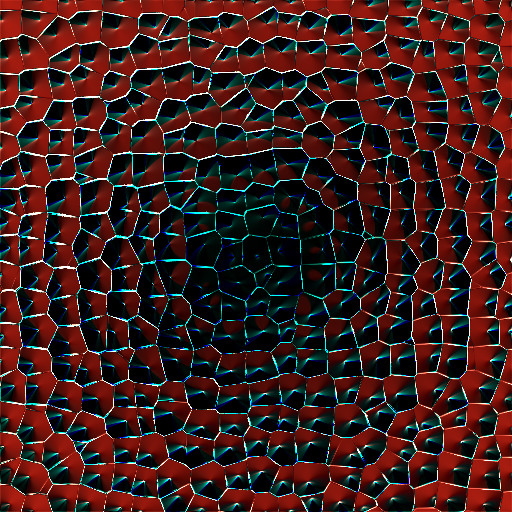}}}%
  \put(0.508816121,0.199412259){\makebox(0,0)[lb]{\fontsize{8}{8}\selectfont\bfseries Layered panels}}%
  \put(0.989924433,0.199412259){\makebox(0,0)[rb]{\fontsize{8}{8}\selectfont MAE 0.033}}%
  \put(0.587321579,0.174643157){\makebox(0,0)[b]{\fontsize{8}{8}\selectfont Cycles}}%
  \put(0.508816121,0.011754828){\makebox(0,0)[lb]{\includegraphics[width=0.157010915\linewidth]{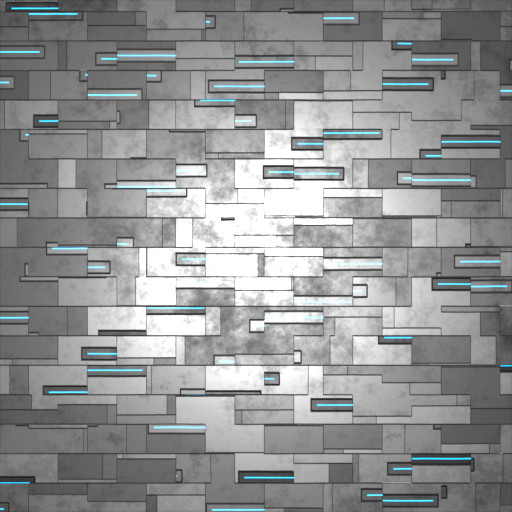}}}%
  \put(0.749370277,0.174643157){\makebox(0,0)[b]{\fontsize{8}{8}\selectfont Proxy}}%
  \put(0.670864819,0.011754828){\makebox(0,0)[lb]{\includegraphics[width=0.157010915\linewidth]{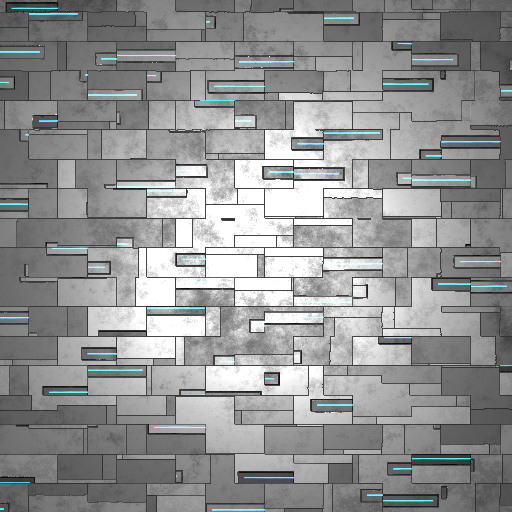}}}%
  \put(0.911418976,0.174643157){\makebox(0,0)[b]{\fontsize{8}{8}\selectfont $5\times$ error}}%
  \put(0.832913518,0.011754828){\makebox(0,0)[lb]{\includegraphics[width=0.157010915\linewidth]{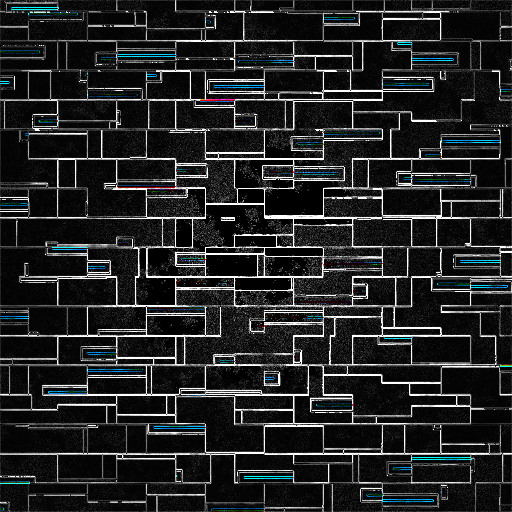}}}%
\end{picture}
\endgroup

%% file: sections/appendix_optimization.tex
\section{Loss and Parameter Optimization}
\label{app:loss-details}

This section expands the objective in Eq.~\ref{eq:inner-loss} and its application
to the declared shader parameters. The differentiable renderer itself is described
in Appendix~\ref{app:proxy-implementation}.

\subsection{Multiscale texture and tone losses}

We use torchvision VGG-19~\citep{simonyan2015deepconvolutionalnetworkslargescale}
with frozen \texttt{IMAGENET1K\_V1} weights and replace every max-pooling layer
with $2\!\times\!2$ average pooling of stride 2. The feature set $\mathcal{L}$
contains the outputs of all five pooling stages: zero-based indices
$4,9,18,27,36$ in \texttt{vgg19(...).features}, following
\texttt{relu1\_2}, \texttt{relu2\_2}, \texttt{relu3\_4},
\texttt{relu4\_4}, and \texttt{relu5\_4}, respectively.
For each image scale, RGB inputs in $[0,1]$ are normalized channelwise using
mean $(0.485,0.456,0.406)$ and standard deviation $(0.229,0.224,0.225)$.
The half- and quarter-resolution inputs use bilinear interpolation with
\texttt{align\_corners=True}.

For an image $I$, let $F_{k,r}(I)$ flatten the spatial dimensions of feature
stage $k$ after rescaling $I$ by $r$ and applying the channel normalization
above. Following the Gram statistics of neural texture
synthesis~\citep{NIPS2015_a5e00132}, the implemented texture descriptor
concatenates five spatially normalized Gram matrices across three scales:
\begin{equation}
  \operatorname{TD}_{2}(I)=
  \underset{r\in\{1,\frac12,\frac14\},\,k\in\mathcal{L}}{\operatorname{concat}}
  \operatorname{vec}\!\left(
    \frac{F_{k,r}(I)F_{k,r}(I)^{\mathsf T}}{H_{k,r}W_{k,r}}
  \right),
  \qquad |\mathcal{L}|=5.
  \label{eq:td2}
\end{equation}
In Eq.~\ref{eq:inner-loss}, $\|\cdot\|_1$ is the mean absolute difference over concatenated entries. $\mathcal{B}_{16}$ applies antialiased bicubic downsampling to $16\!\times\!16$ and clamps both images to $[0,1]$. The tone term adapts DiffMat's downsampled pixel metric, adding antialiasing to reduce phase sensitivity in high-frequency detail. We set $\lambda_{\mathrm{tone}}=0.05$ in our refinement objective.

\subsection{Parameter updates and source write-back}

For $P=(g,m,\theta)$, we hold $g$, $m$, and all undeclared values fixed and
initialize $\theta^m$ from the coding agent's program. In our standard
configuration, each pass minimizes the mean loss over the six lighting images at $128\!\times\!128$
resolution using Adam with a fixed learning rate of $2\!\times\!10^{-3}$ for
at most 1,000 steps. Scalar and vector controls are optimized directly in
Blender units without additional bounds. RGB controls are projected after
each update to $[0,1]$, with this interval widened when necessary to contain
their initial values.

We stop after 150 consecutive steps without a relative loss decrease greater
than $10^{-3}$ over the preceding best loss, or when the optimization loop
exceeds 900 seconds, checked after each update. The state with the lowest
fitting loss, including the initial and final states, is restored. Its values
are written back to the corresponding literal assignments in
\texttt{main\_params()}. The resulting program is checked and rendered in
Cycles, and retained only if it is valid and has lower six-light LPIPS than
the agent's original program (Section~\ref{sec:production-feedback}). If
refinement fails or produces an invalid program, we retain the original.

\subsection{Optimization curves and visual changes}
\label{app:optimization-examples}

We conduct controlled fitting experiments on three existing shader programs
with ceramic, fabric, and wood patterns. For each program, its original Cycles
renders under the six standard lights serve as targets. We perturb selected
palette colors, roughness, and continuous pattern controls using one fixed
random seed per material. RGB components receive uniform noise in $[-0.2,0.2]$
and are clipped to $[0,1]$; selected positive scalars receive log-uniform
multipliers in $[2/3,3/2]$, with perturbed roughness clipped to $[0.04,0.95]$.
Starting from these perturbed values, we optimize all declared controls using
the settings above, keeping the shader graph fixed.

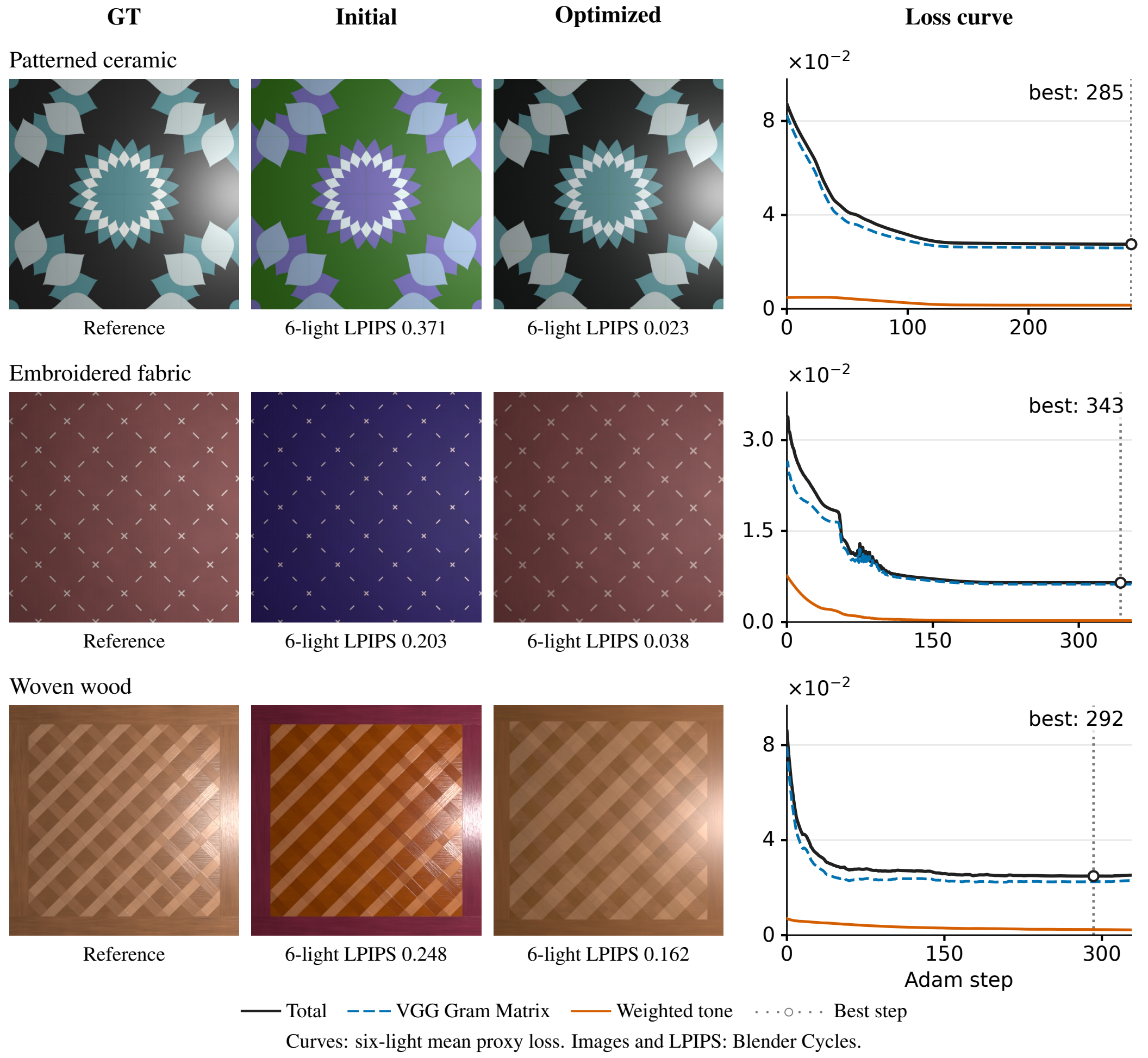
\begin{figure}[!htbp]
  \centering
  \input{figures/qualitative/layouts/parameter_recovery}
  \caption{Controlled parameter refinement with fixed shader graphs.
  Targets are Cycles renders of the original programs; all image columns show
  the same lighting condition. LPIPS values are averaged over all six lights.
  Curves show the total proxy objective, its VGG Gram-matrix term, and its weighted
  tone term without smoothing; markers identify the restored minimum-loss state.}
  \label{fig:parameter-recovery}
\end{figure}

Figure~\ref{fig:parameter-recovery} shows the Cycles appearance before and
after refinement alongside the fitting losses recorded at every optimization
step. Each optimized program uses the state with the lowest fitting loss.
All three examples improve six-light Cycles LPIPS, while the wood retains
visible differences in highlights and fine detail.

\paragraph{Fitting generated video frames.}
We also refine unmodified writer programs from \emph{No-diff-opt} runs
directly against six generated video frames from
VideoNeuMat~\citep{xue2026videoneumat}. We use the settings above and the
prescribed camera and lighting, keeping each shader graph fixed. No ground-truth
shader or target images rendered from a known shader are required.

\begin{figure}[!htbp]
  \centering
  \input{figures/qualitative/layouts/video_frame_refinement}
  \caption{Selected examples of parameter refinement against generated video frames.
  The target column shows VideoNeuMat frames; the initial and optimized columns
  show Cycles renders under the corresponding lighting condition.
  LPIPS is measured against the video frames and averaged over all six lights.
  Curves show the total proxy objective, VGG Gram-matrix term, and weighted tone term;
  markers identify the restored minimum-loss state.}
  \label{fig:video-frame-refinement}
\end{figure}
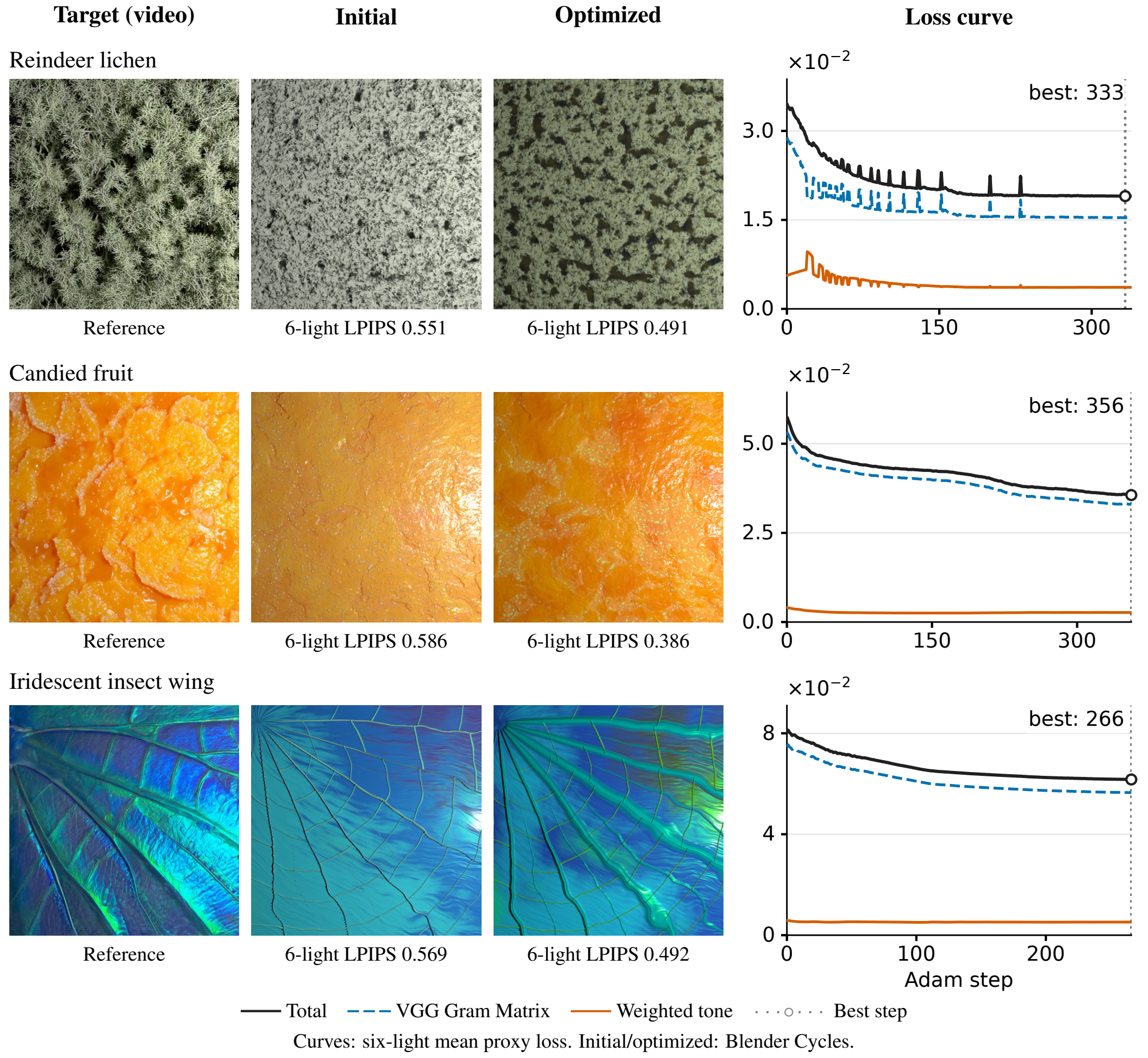

Figure~\ref{fig:video-frame-refinement} presents three selected examples in which
refinement reduces six-light Cycles LPIPS. The curves record the objective at
every optimization step, and the rendered outputs use the minimum-loss
parameter state.

%% file: figures/qualitative/layouts/parameter_recovery.tex
\begingroup
\setlength{\unitlength}{\linewidth}
\begin{picture}(1,0.930909091)
  \put(0.108181818,0.907272727){\makebox(0,0)[]{\fontsize{8.2}{9}\selectfont\bfseries GT}}%
  \put(0.319090909,0.907272727){\makebox(0,0)[]{\fontsize{8.2}{9}\selectfont\bfseries Initial}}%
  \put(0.530000000,0.907272727){\makebox(0,0)[]{\fontsize{8.2}{9}\selectfont\bfseries Optimized}}%
  \put(0.835454545,0.907272727){\makebox(0,0)[]{\fontsize{8.2}{9}\selectfont\bfseries Loss curve}}%
  \put(0.008181818,0.862727273){\makebox(0,0)[lb]{\fontsize{8.1}{9}\selectfont Patterned ceramic}}%
  \put(0.008181818,0.652727273){\makebox(0,0)[lb]{\includegraphics[width=0.2\linewidth]{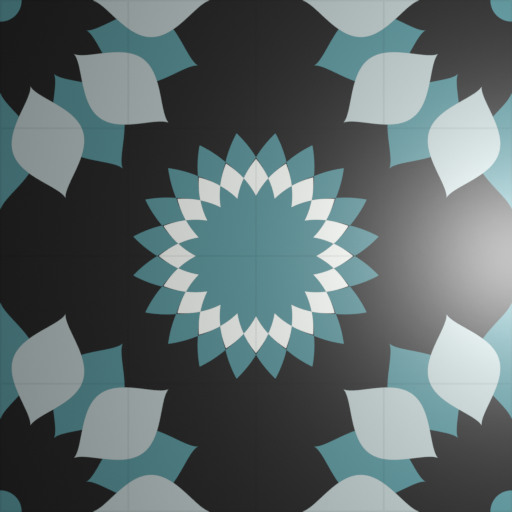}}}%
  \put(0.108181818,0.642727273){\makebox(0,0)[t]{\fontsize{7}{8}\selectfont Reference}}%
  \put(0.219090909,0.652727273){\makebox(0,0)[lb]{\includegraphics[width=0.2\linewidth]{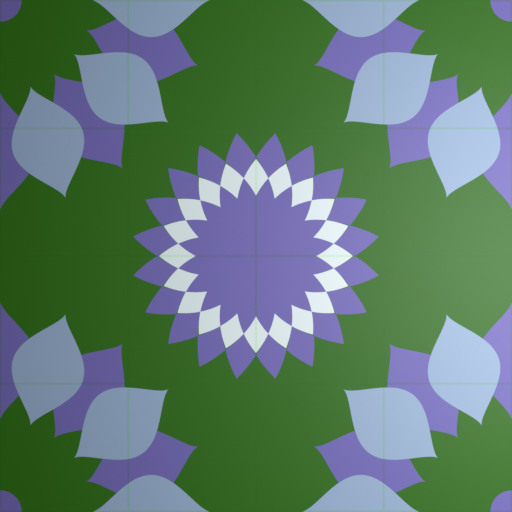}}}%
  \put(0.319090909,0.642727273){\makebox(0,0)[t]{\fontsize{7}{8}\selectfont 6-light LPIPS 0.371}}%
  \put(0.430000000,0.652727273){\makebox(0,0)[lb]{\includegraphics[width=0.2\linewidth]{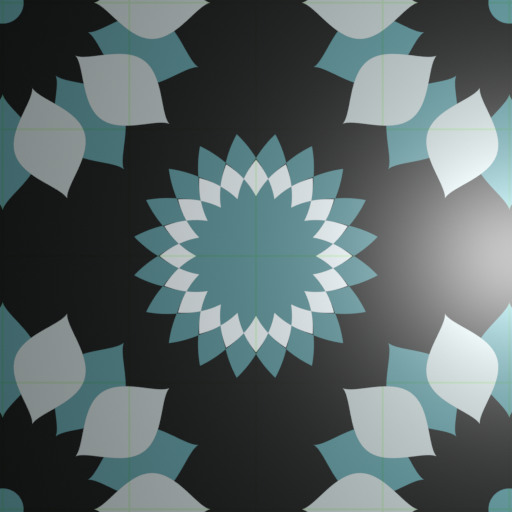}}}%
  \put(0.530000000,0.642727273){\makebox(0,0)[t]{\fontsize{7}{8}\selectfont 6-light LPIPS 0.023}}%
  \put(0.630909091,0.601818182){\makebox(0,0)[lb]{\includegraphics[width=0.367272727\linewidth]{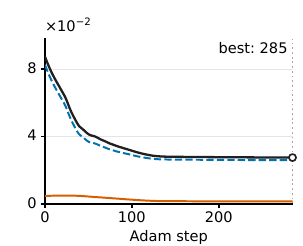}}}%
  \put(0.008181818,0.590000000){\makebox(0,0)[lb]{\fontsize{8.1}{9}\selectfont Embroidered fabric}}%
  \put(0.008181818,0.380000000){\makebox(0,0)[lb]{\includegraphics[width=0.2\linewidth]{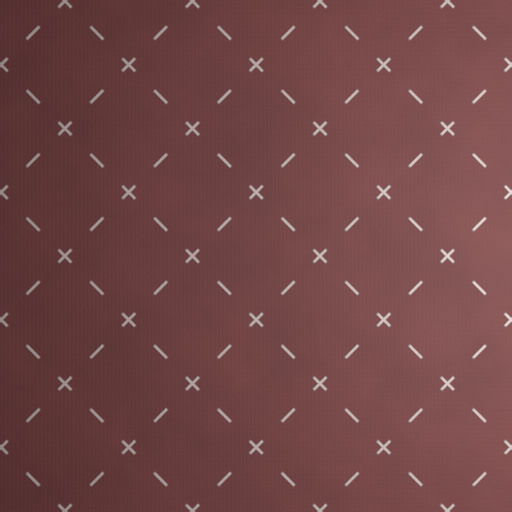}}}%
  \put(0.108181818,0.370000000){\makebox(0,0)[t]{\fontsize{7}{8}\selectfont Reference}}%
  \put(0.219090909,0.380000000){\makebox(0,0)[lb]{\includegraphics[width=0.2\linewidth]{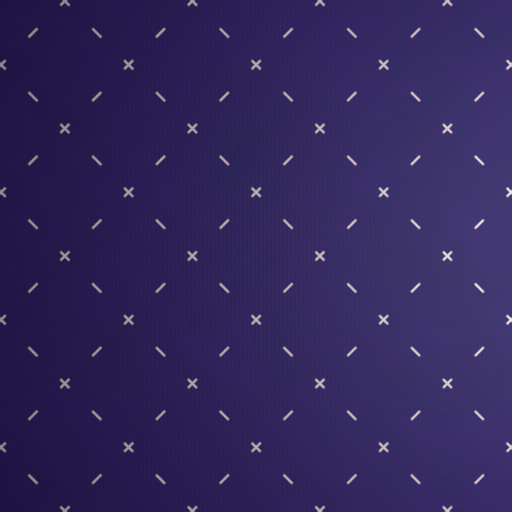}}}%
  \put(0.319090909,0.370000000){\makebox(0,0)[t]{\fontsize{7}{8}\selectfont 6-light LPIPS 0.203}}%
  \put(0.430000000,0.380000000){\makebox(0,0)[lb]{\includegraphics[width=0.2\linewidth]{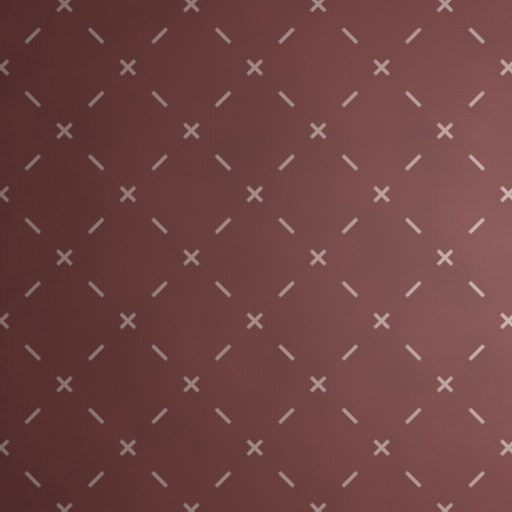}}}%
  \put(0.530000000,0.370000000){\makebox(0,0)[t]{\fontsize{7}{8}\selectfont 6-light LPIPS 0.038}}%
  \put(0.630909091,0.329090909){\makebox(0,0)[lb]{\includegraphics[width=0.367272727\linewidth]{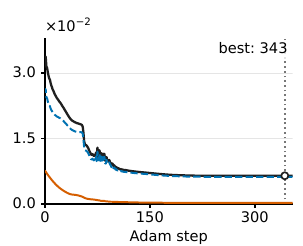}}}%
  \put(0.008181818,0.317272727){\makebox(0,0)[lb]{\fontsize{8.1}{9}\selectfont Woven wood}}%
  \put(0.008181818,0.107272727){\makebox(0,0)[lb]{\includegraphics[width=0.2\linewidth]{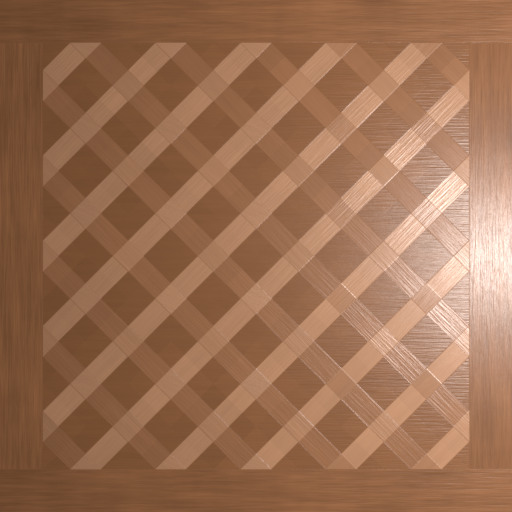}}}%
  \put(0.108181818,0.097272727){\makebox(0,0)[t]{\fontsize{7}{8}\selectfont Reference}}%
  \put(0.219090909,0.107272727){\makebox(0,0)[lb]{\includegraphics[width=0.2\linewidth]{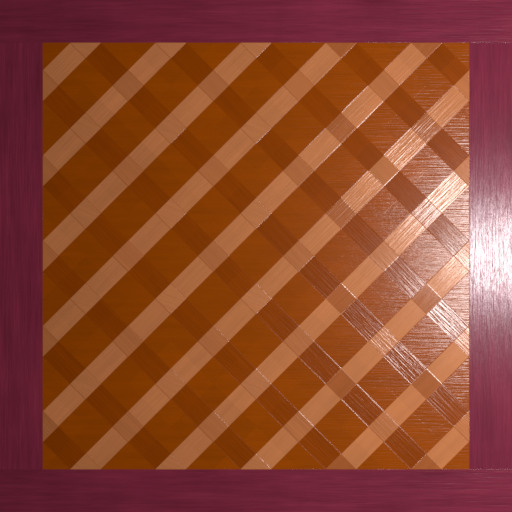}}}%
  \put(0.319090909,0.097272727){\makebox(0,0)[t]{\fontsize{7}{8}\selectfont 6-light LPIPS 0.248}}%
  \put(0.430000000,0.107272727){\makebox(0,0)[lb]{\includegraphics[width=0.2\linewidth]{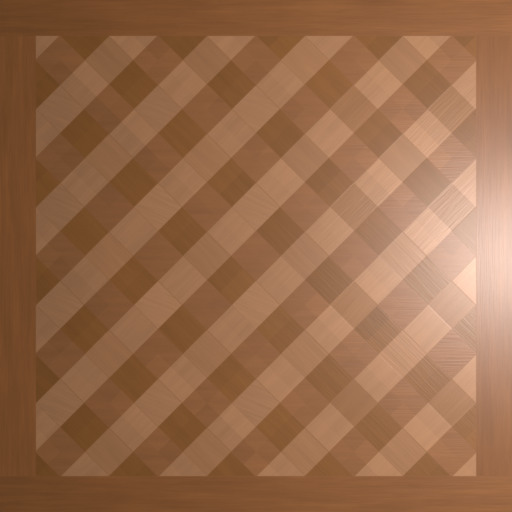}}}%
  \put(0.530000000,0.097272727){\makebox(0,0)[t]{\fontsize{7}{8}\selectfont 6-light LPIPS 0.162}}%
  \put(0.630909091,0.056363636){\makebox(0,0)[lb]{\includegraphics[width=0.367272727\linewidth]{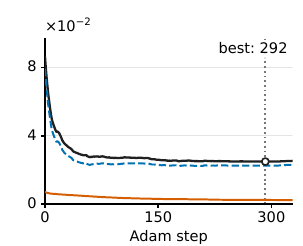}}}%
  \put(0.500000000,0.040000000){\makebox(0,0)[]{\fontsize{7}{8}\selectfont \textcolor[HTML]{202020}{\rule[1.7pt]{14pt}{0.8pt}}~Total\quad \textcolor[HTML]{0072B2}{\rule[1.7pt]{4pt}{0.7pt}\hspace{1.5pt}\rule[1.7pt]{4pt}{0.7pt}\hspace{1.5pt}\rule[1.7pt]{4pt}{0.7pt}}~VGG Gram Matrix\quad \textcolor[HTML]{D55E00}{\rule[1.7pt]{14pt}{0.7pt}}~Weighted tone\quad \textcolor[HTML]{777777}{$\cdots\!\circ\!\cdots$}~Best step}}%
  \put(0.500000000,0.013636364){\makebox(0,0)[]{\fontsize{7}{8}\selectfont Curves: six-light mean proxy loss. Images and LPIPS: Blender Cycles.}}%
\end{picture}
\endgroup

%% file: figures/qualitative/layouts/video_frame_refinement.tex
\begingroup
\setlength{\unitlength}{\linewidth}
\begin{picture}(1,0.930909091)
  \put(0.108181818,0.907272727){\makebox(0,0)[]{\fontsize{8.2}{9}\selectfont\bfseries Target (video)}}%
  \put(0.319090909,0.907272727){\makebox(0,0)[]{\fontsize{8.2}{9}\selectfont\bfseries Initial}}%
  \put(0.530000000,0.907272727){\makebox(0,0)[]{\fontsize{8.2}{9}\selectfont\bfseries Optimized}}%
  \put(0.835454545,0.907272727){\makebox(0,0)[]{\fontsize{8.2}{9}\selectfont\bfseries Loss curve}}%
  \put(0.008181818,0.862727273){\makebox(0,0)[lb]{\fontsize{8.1}{9}\selectfont Reindeer lichen}}%
  \put(0.008181818,0.652727273){\makebox(0,0)[lb]{\includegraphics[width=0.2\linewidth]{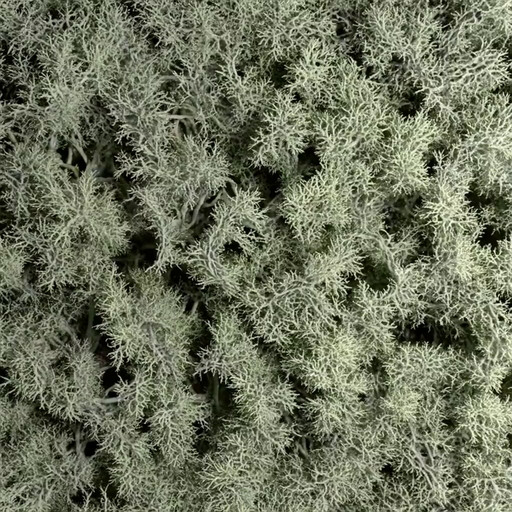}}}%
  \put(0.108181818,0.642727273){\makebox(0,0)[t]{\fontsize{7}{8}\selectfont Reference}}%
  \put(0.219090909,0.652727273){\makebox(0,0)[lb]{\includegraphics[width=0.2\linewidth]{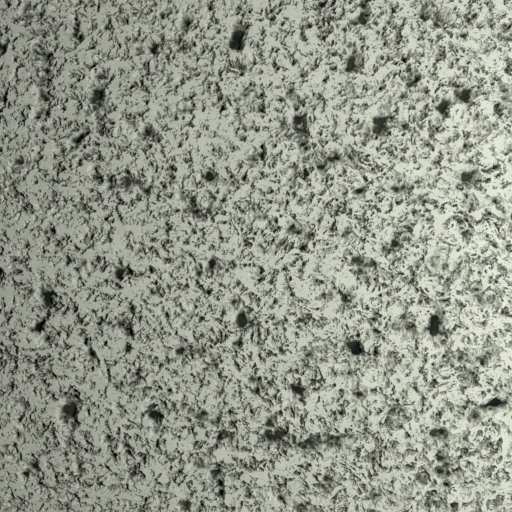}}}%
  \put(0.319090909,0.642727273){\makebox(0,0)[t]{\fontsize{7}{8}\selectfont 6-light LPIPS 0.551}}%
  \put(0.430000000,0.652727273){\makebox(0,0)[lb]{\includegraphics[width=0.2\linewidth]{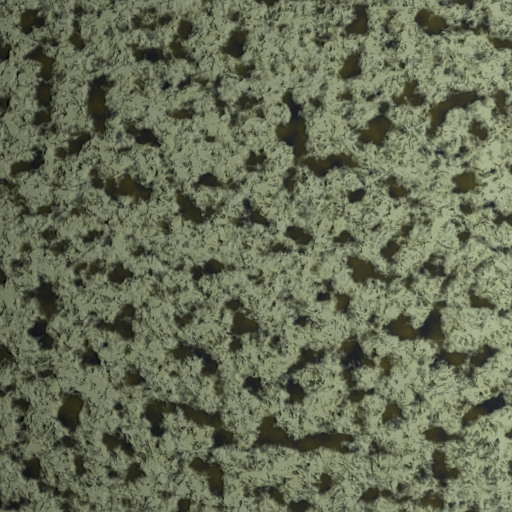}}}%
  \put(0.530000000,0.642727273){\makebox(0,0)[t]{\fontsize{7}{8}\selectfont 6-light LPIPS 0.491}}%
  \put(0.630909091,0.601818182){\makebox(0,0)[lb]{\includegraphics[width=0.367272727\linewidth]{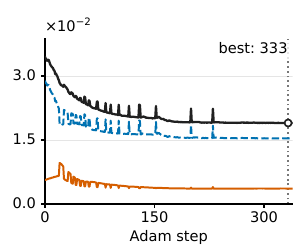}}}%
  \put(0.008181818,0.590000000){\makebox(0,0)[lb]{\fontsize{8.1}{9}\selectfont Candied fruit}}%
  \put(0.008181818,0.380000000){\makebox(0,0)[lb]{\includegraphics[width=0.2\linewidth]{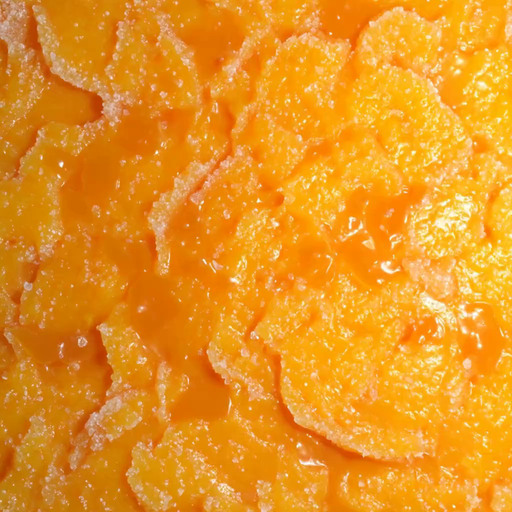}}}%
  \put(0.108181818,0.370000000){\makebox(0,0)[t]{\fontsize{7}{8}\selectfont Reference}}%
  \put(0.219090909,0.380000000){\makebox(0,0)[lb]{\includegraphics[width=0.2\linewidth]{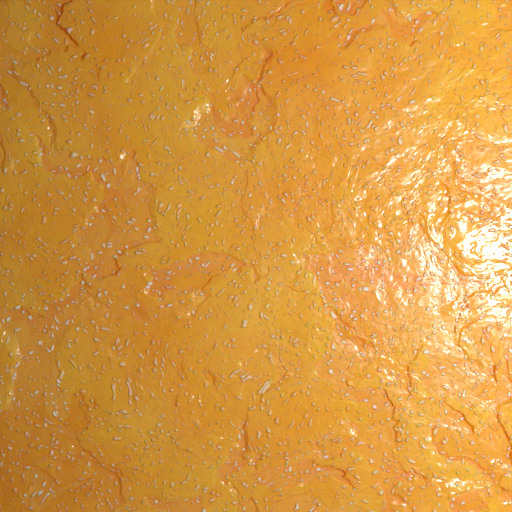}}}%
  \put(0.319090909,0.370000000){\makebox(0,0)[t]{\fontsize{7}{8}\selectfont 6-light LPIPS 0.586}}%
  \put(0.430000000,0.380000000){\makebox(0,0)[lb]{\includegraphics[width=0.2\linewidth]{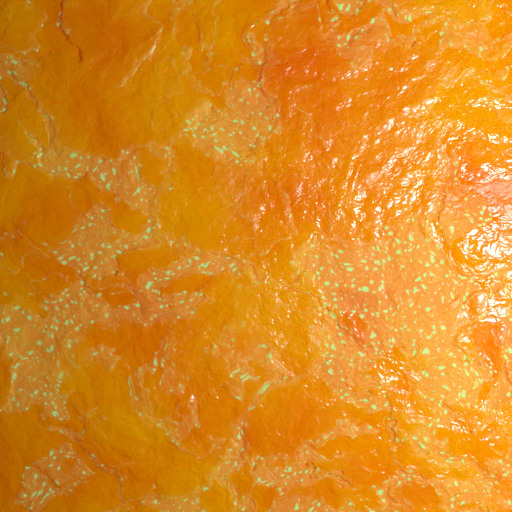}}}%
  \put(0.530000000,0.370000000){\makebox(0,0)[t]{\fontsize{7}{8}\selectfont 6-light LPIPS 0.386}}%
  \put(0.630909091,0.329090909){\makebox(0,0)[lb]{\includegraphics[width=0.367272727\linewidth]{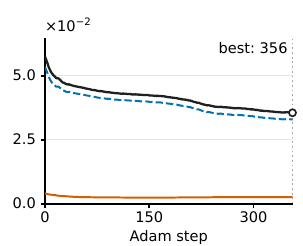}}}%
  \put(0.008181818,0.317272727){\makebox(0,0)[lb]{\fontsize{8.1}{9}\selectfont Iridescent insect wing}}%
  \put(0.008181818,0.107272727){\makebox(0,0)[lb]{\includegraphics[width=0.2\linewidth]{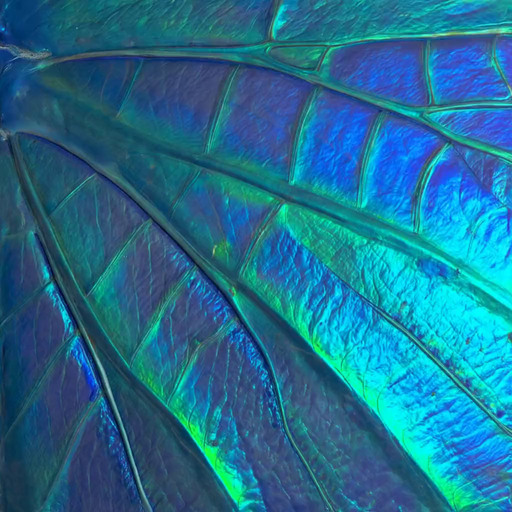}}}%
  \put(0.108181818,0.097272727){\makebox(0,0)[t]{\fontsize{7}{8}\selectfont Reference}}%
  \put(0.219090909,0.107272727){\makebox(0,0)[lb]{\includegraphics[width=0.2\linewidth]{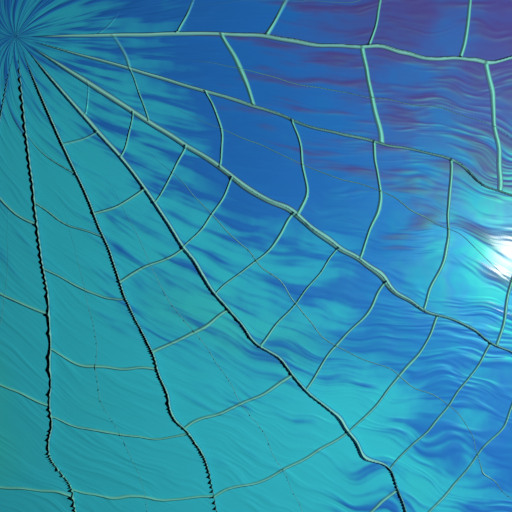}}}%
  \put(0.319090909,0.097272727){\makebox(0,0)[t]{\fontsize{7}{8}\selectfont 6-light LPIPS 0.569}}%
  \put(0.430000000,0.107272727){\makebox(0,0)[lb]{\includegraphics[width=0.2\linewidth]{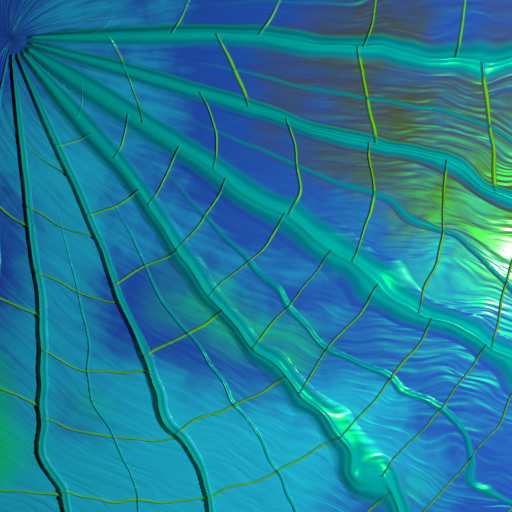}}}%
  \put(0.530000000,0.097272727){\makebox(0,0)[t]{\fontsize{7}{8}\selectfont 6-light LPIPS 0.492}}%
  \put(0.630909091,0.056363636){\makebox(0,0)[lb]{\includegraphics[width=0.367272727\linewidth]{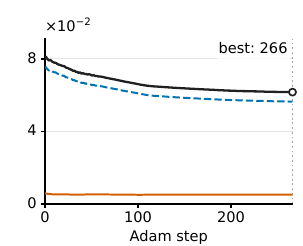}}}%
  \put(0.500000000,0.040000000){\makebox(0,0)[]{\fontsize{7}{8}\selectfont \textcolor[HTML]{202020}{\rule[1.7pt]{14pt}{0.8pt}}~Total\quad \textcolor[HTML]{0072B2}{\rule[1.7pt]{4pt}{0.7pt}\hspace{1.5pt}\rule[1.7pt]{4pt}{0.7pt}\hspace{1.5pt}\rule[1.7pt]{4pt}{0.7pt}}~VGG Gram Matrix\quad \textcolor[HTML]{D55E00}{\rule[1.7pt]{14pt}{0.7pt}}~Weighted tone\quad \textcolor[HTML]{777777}{$\cdots\!\circ\!\cdots$}~Best step}}%
  \put(0.500000000,0.013636364){\makebox(0,0)[]{\fontsize{7}{8}\selectfont Curves: six-light mean proxy loss. Initial/optimized: Blender Cycles.}}%
\end{picture}
\endgroup

%% file: sections/appendix_results.tex
\section{Additional Evaluation Details and Results}
\label{app:offline-evaluation}
\label{app:extended-experiments}
\label{app:extended-qualitative}

This section supplements the evaluation protocol in
Section~\ref{sec:main-results}, followed by additional comparisons, ablations,
test-time scaling, cross-model portability, and material-editing examples.
The selected examples illustrate individual reconstructions rather than
estimate performance over the full datasets.

\subsection{VLM judge}
\label{app:evaluation-details}
\label{app:vlm-judge}

We supplement automatic image metrics with a pointwise VLM judge inspired by
LLM-as-a-Verifier~\citep{kwok2026llmasaverifiergeneralpurposeverificationframework}.
The rubric asks whether a reconstruction preserves the reference material's
identity, colors, large-scale patterns, fine surface detail, and visible lighting
appearance. It assigns one holistic score to each material from the complete
image set, rather than scoring individual images or ranking competing methods.
This offline judge is separate from the online visual critic that guides agent
revisions in Appendix~\ref{app:critic-prompts}.

For source-rendered datasets and VideoNeuMat, one request contains all twelve
reference/output pairs: six lighting conditions and six viewpoints, or 24 images
in total. Real images uses one reference/output pair. The user message begins
with the rubric below, followed by each condition's reference and output images
in that order, labeled only by condition. Method names, case identifiers,
file paths, and numerical metric scores are withheld. A final instruction
repeats the requested explanation and \texttt{<score>X</score>} output format.

We use GPT-5.6-sol with 512-pixel images, high image detail, temperature 1,
low reasoning effort, and a maximum of 3,000 completion tokens. The model gives
a short explanation followed by one letter from A to T, mapped to scores
1--20. We average three independent sampled scores per material, then average
across materials. Token log probabilities were disabled in the reported runs,
so these are sampled-score means, not expectations computed from token
probabilities. The following box reproduces the complete fixed rubric.

\begin{promptbox}{Evaluation-judge prompt}
\input{appendix_materials/evaluation_judge}
\end{promptbox}

\subsection{Additional comparisons}
\label{app:extended-comparisons}

\subsubsection{Comparisons across the main datasets}

Figures~\ref{fig:comparison-matsynth}--\ref{fig:comparison-real} show four
additional examples each from MatSynth, Substance, Blender, and Real images.
All predictions are rendered under the common frontal point light.

\begingroup
\setlength{\intextsep}{6pt}
\begin{figure}[!htbp]
  \centering
  \input{figures/qualitative/layouts/comparison_appendix_matsynth_4}
  \caption{Additional cross-method comparisons on MatSynth.}
  \label{fig:qualitative-results-extended}
  \label{fig:comparison-matsynth}
\end{figure}
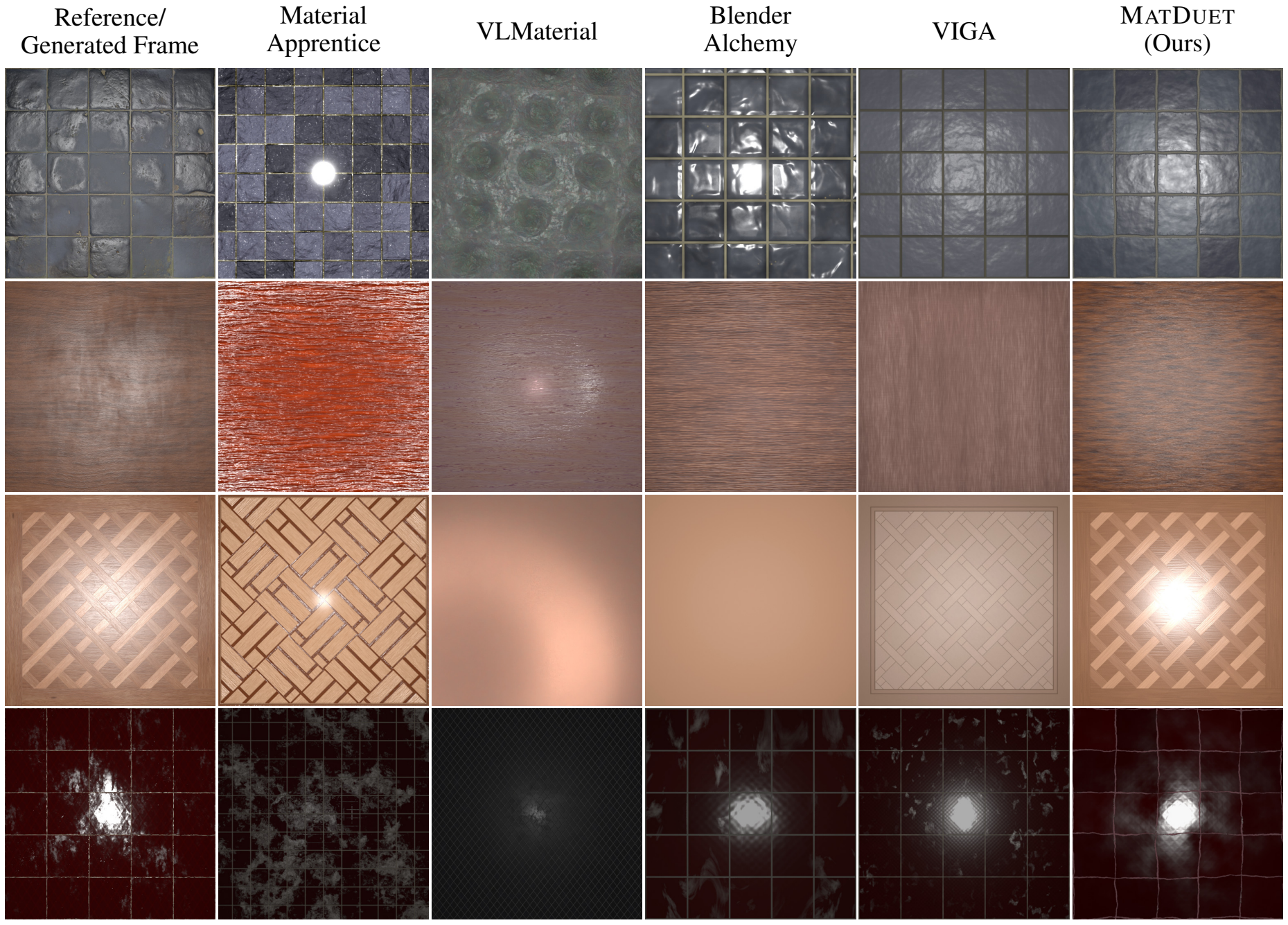

\begin{figure}[!htbp]
  \centering
  \input{figures/qualitative/layouts/comparison_appendix_substance_4}
  \caption{Additional cross-method comparisons on Substance.}
  \label{fig:comparison-substance}
\end{figure}
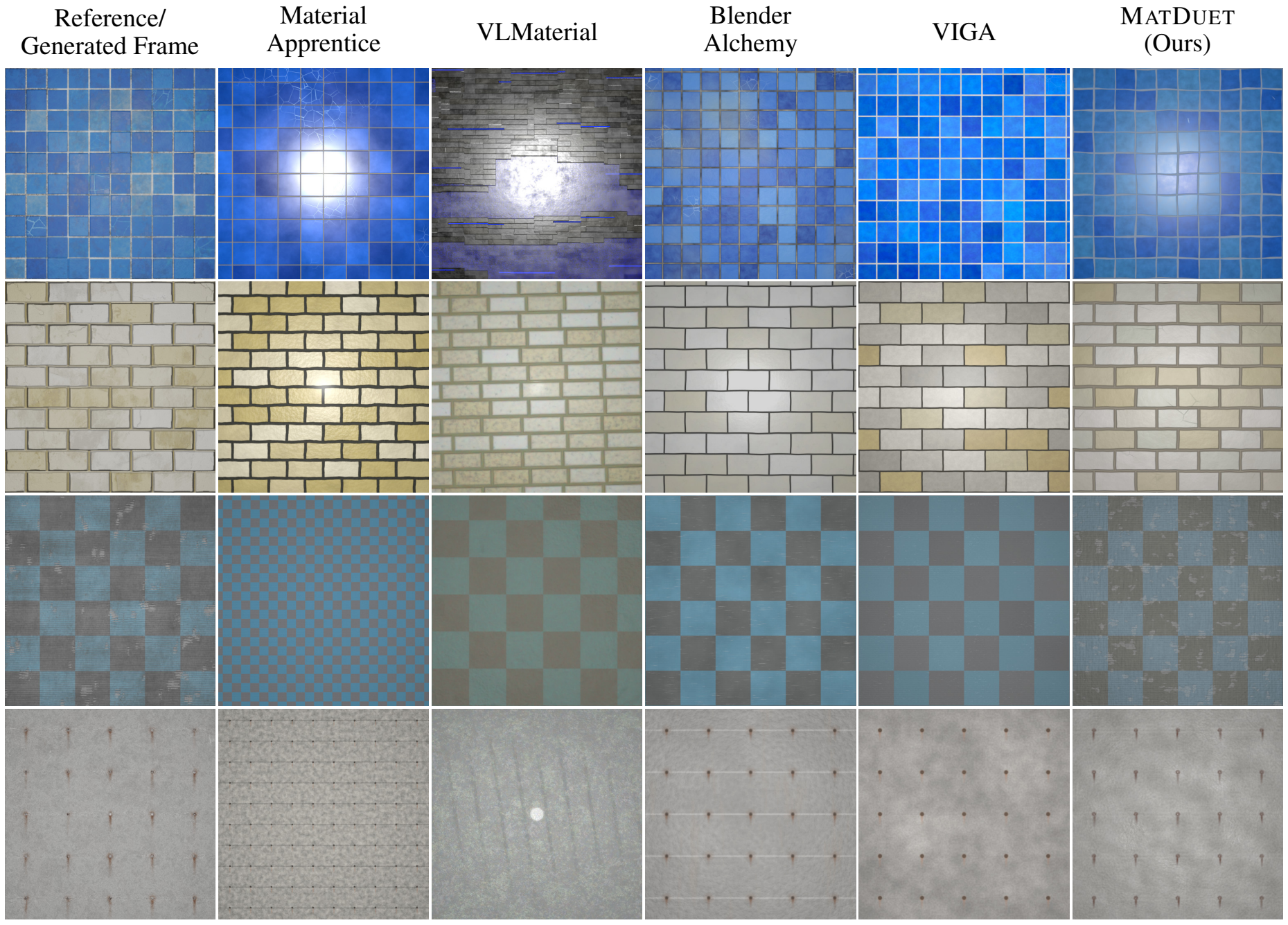

\begin{figure}[!htbp]
  \centering
  \input{figures/qualitative/layouts/comparison_appendix_blender_4}
  \caption{Additional cross-method comparisons on Blender.}
  \label{fig:qualitative-results-extended-real-blender}
  \label{fig:comparison-blender}
\end{figure}
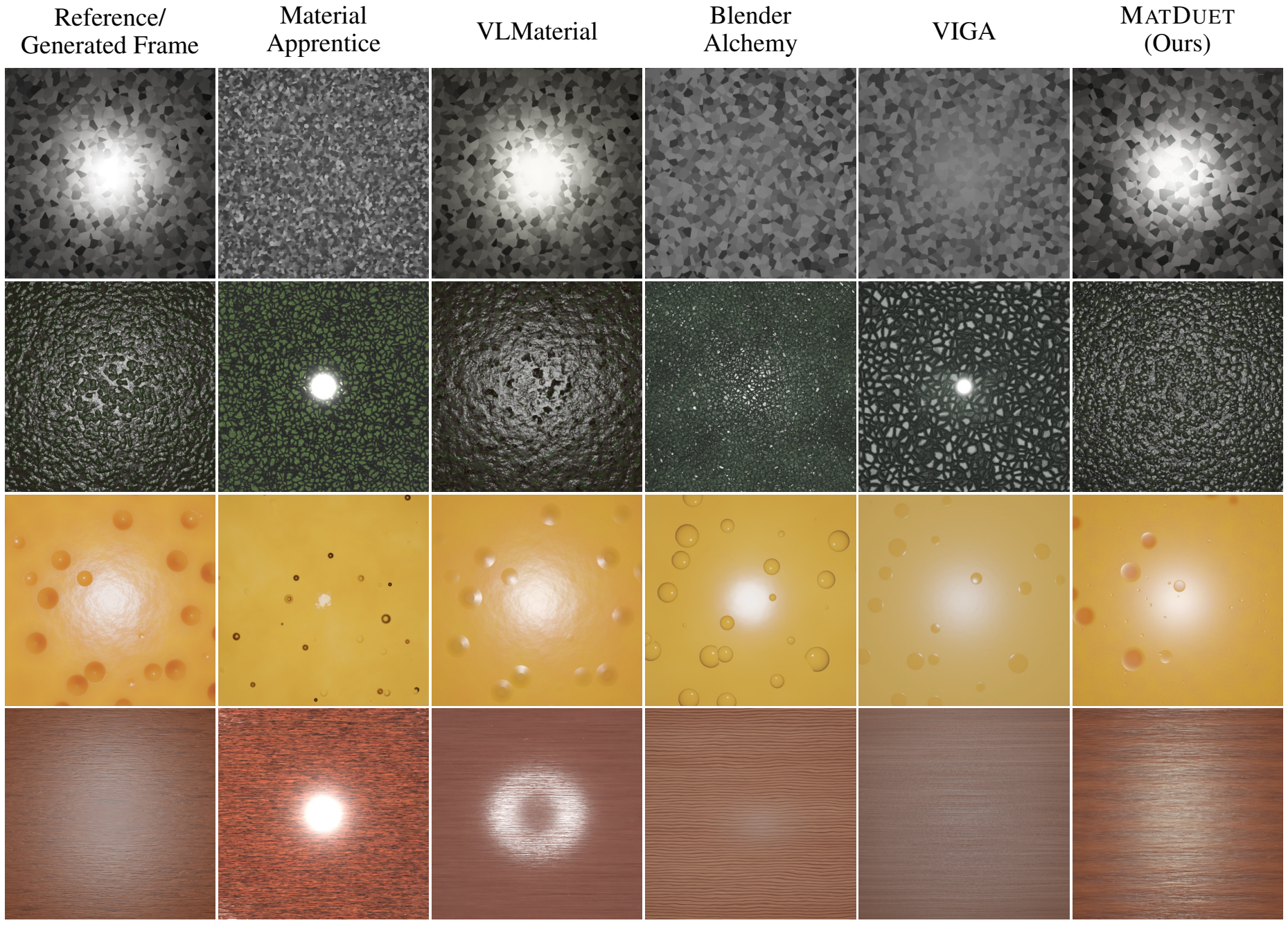

\begin{figure}[!htbp]
  \centering
  \input{figures/qualitative/layouts/comparison_appendix_real_4}
  \caption{Additional cross-method comparisons on Real images.}
  \label{fig:comparison-real}
\end{figure}
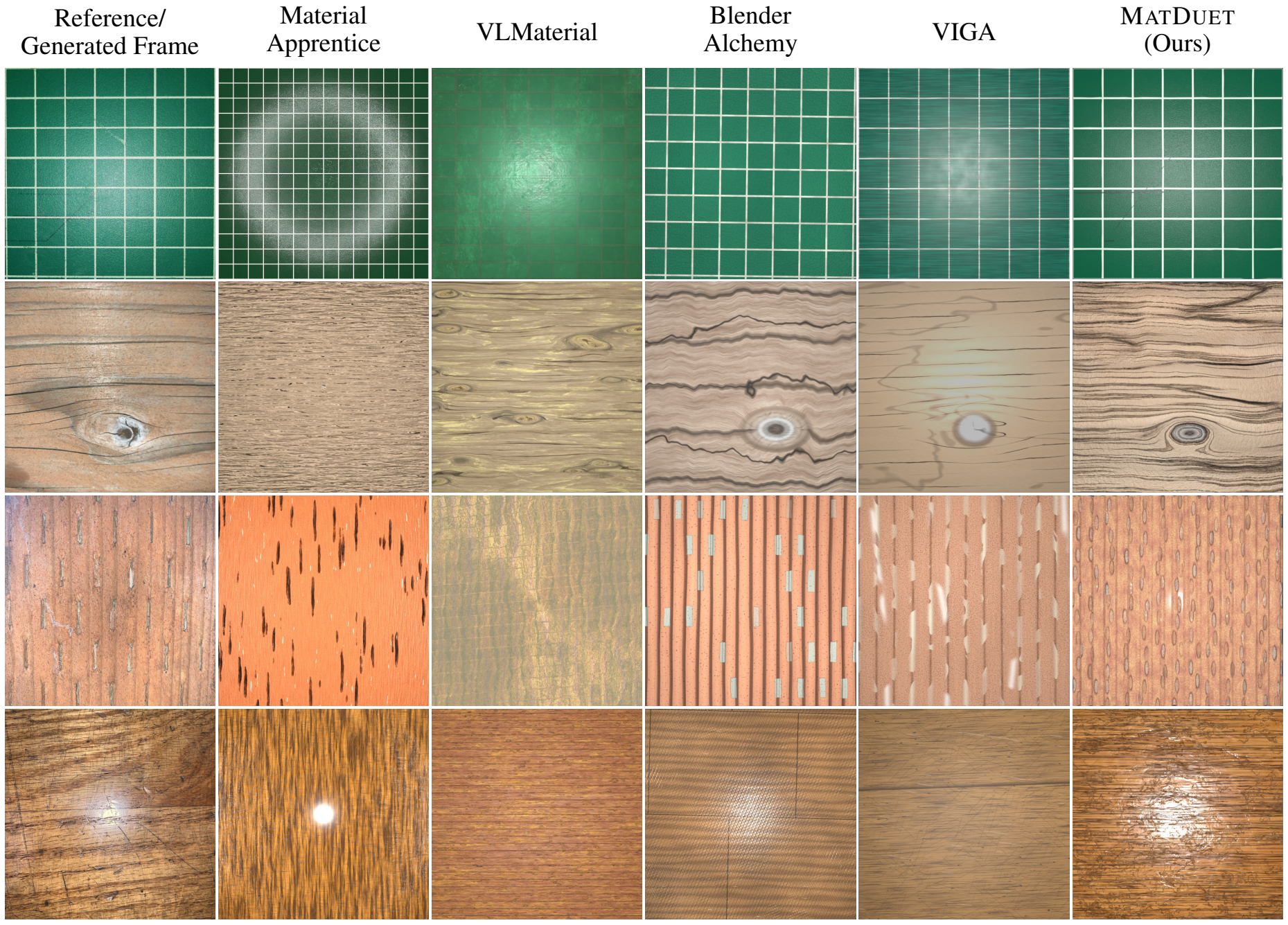

\paragraph{API cost.}
Table~\ref{tab:matsynth-api-cost} reports average API costs over 89 MatSynth
materials. The cost of \method includes both the writer and visual critic.
\input{tables/matsynth_api_cost}
\endgroup

\subsubsection{VideoNeuMat results}
\label{app:videoneumat-diagnostic}
\label{app:videoneumat-qualitative}

\paragraph{VideoNeuMat protocol.}
VideoNeuMat~\citep{xue2026videoneumat} contains 112 generated material sequences
without captured or source-rendered ground truth. We fit the generated observations
and compare the resulting procedural materials with the released video frames.
These scores measure consistency with the generated frames used for fitting,
rather than accuracy against independent material ground truth. We therefore
report them as diagnostic results, not as our primary quantitative benchmark
of material recovery.

We render each
method's output in Blender Cycles at the corresponding six lighting and six view
conditions specified in Appendix~\ref{app:videoneumat-rig}, using
$512\!\times\!512$ images and 64 samples per pixel.
The zero-based reference frame indices are $0,7,13,20,26,33$ for lighting and
$40,47,53,60,67,73$ for views. These are the observed fitting conditions.
For each automatic metric defined in Section~\ref{sec:evaluation-metrics}, we
average the six-light and six-view means equally, then average across materials.

\paragraph{Method comparison.}
Table~\ref{tab:videoneumat-comparison-diagnostic} compares methods on VideoNeuMat
using the same metrics and VLM judging procedure as the main comparisons.

\input{tables/released_videoneumat_comparison}

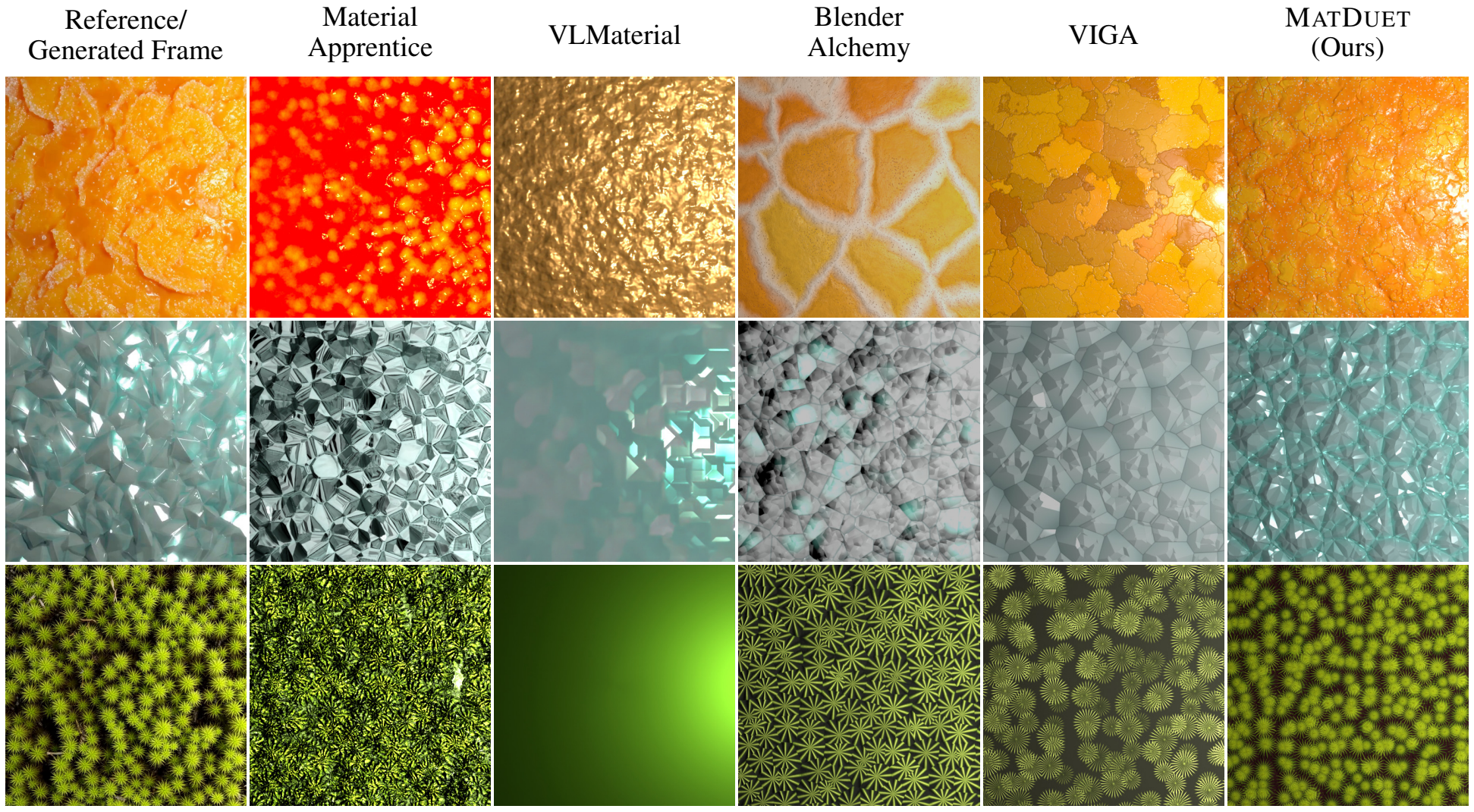
\begin{figure}[!htbp]
  \centering
  \input{figures/qualitative/layouts/videoneumat_appendix_first_3}
  \caption{Selected VideoNeuMat frame-0 comparisons (1/2).}
  \label{fig:videoneumat-qualitative}
\end{figure}

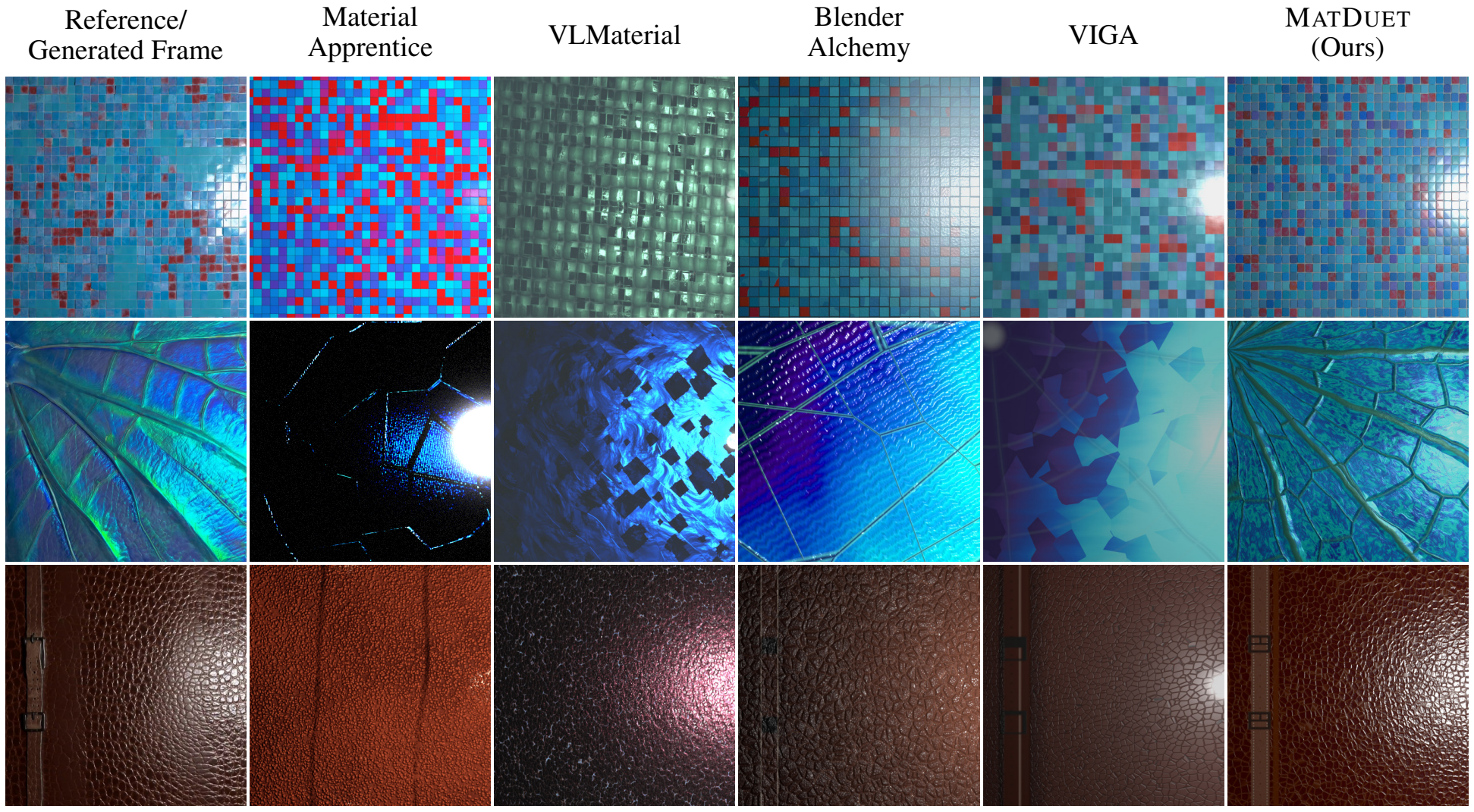
\begin{figure}[!htbp]
  \centering
  \input{figures/qualitative/layouts/videoneumat_appendix_second_3}
  \caption{Selected VideoNeuMat frame-0 comparisons (2/2).}
  \label{fig:videoneumat-qualitative-continued}
\end{figure}

Figures~\ref{fig:videoneumat-qualitative}
and~\ref{fig:videoneumat-qualitative-continued} show six additional generated
instances. Each row uses generated frame 0 as its reference and the corresponding
prescribed camera/light approximation for all methods.

\subsection{Additional ablation studies}
\label{app:extended-ablations}
\label{app:ablation-qualitative}

The tables and examples below supplement the ablations in
Section~\ref{sec:interleaving-ablation}. Each ablation variant independently selects its best round; the displayed
Post-opt and No diff-opt shaders need not come from the same round.

\subsubsection{Generated-observation ablations}

\begin{figure}[!htbp]
  \centering
  \input{figures/qualitative/layouts/ablation_appendix_videoneumat_2}
  \caption{Additional VideoNeuMat ablations against generated reference frames.}
  \label{fig:ablation-qualitative-videoneumat-extended}
\end{figure}
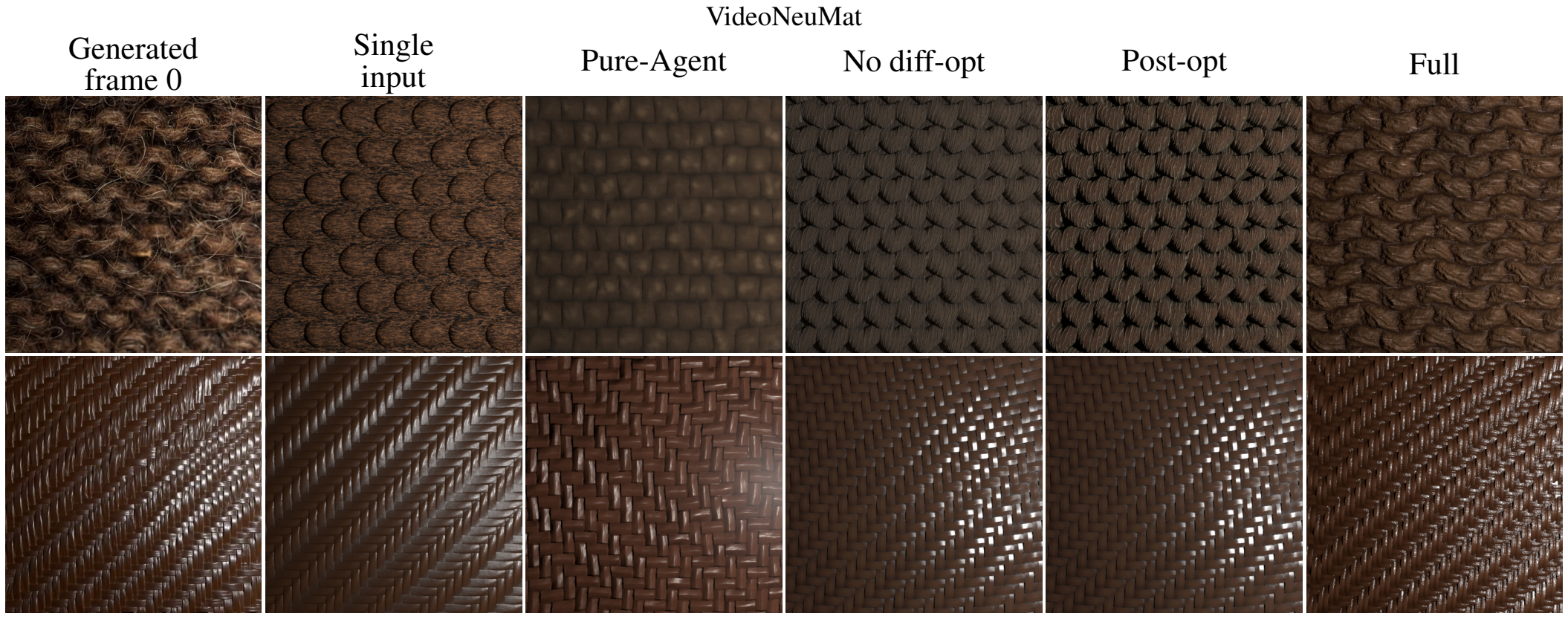

We measure the gap between rendered reconstructions and generated video frames
to assess how well our reconstruction loop fits the intermediate outputs of
video generation. Table~\ref{tab:videoneumat-ablation-diagnostic} compares
ablation variants on 112 VideoNeuMat instances and 89 MatSynth-I2V cases, using
generated frames as the evaluation references for both datasets.
For VideoNeuMat, Single input uses the first frame of the generated video as
its sole observation, so it is included here and scored against the same
generated reference frames as the other variants.
Figure~\ref{fig:ablation-qualitative-videoneumat-extended} shows two VideoNeuMat
examples against generated frame 0.

\input{tables/released_videoneumat_ablation}

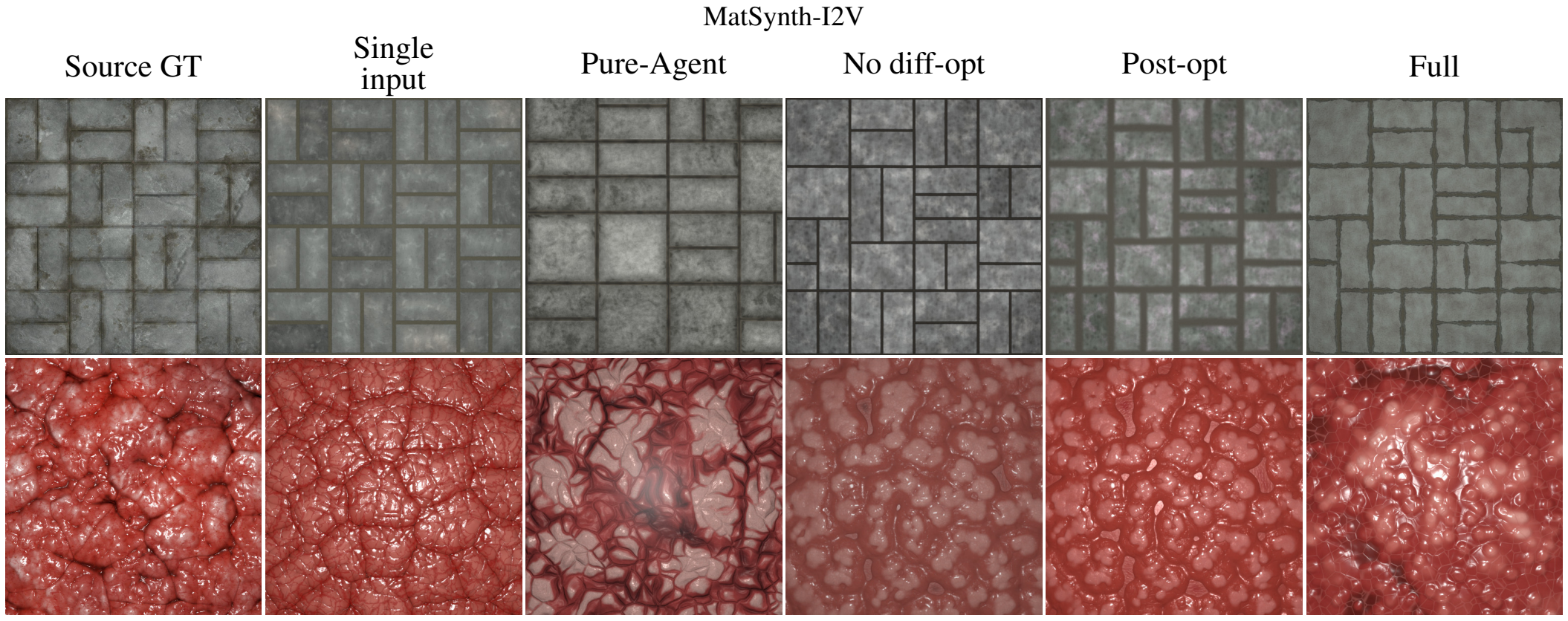
\begin{figure}[!htbp]
  \centering
  \input{figures/qualitative/layouts/ablation_appendix_matsynth_i2v_2}
  \caption{Additional MatSynth-I2V ablations against source-material references.}
  \label{fig:ablation-qualitative-i2v-extended}
\end{figure}

Figure~\ref{fig:ablation-qualitative-i2v-extended} supplements
Figure~\ref{fig:ablation-qualitative} with two additional MatSynth-I2V examples.
They are reconstructed from generated
observations and shown against the source-material reference, as in the main
experiments.

\subsubsection{Oracle ablations}
\label{app:oracle-ablation}

To isolate reconstruction error from errors introduced by video generation,
we conduct Oracle ablations on 89 MatSynth materials. We replace generated
videos with observations rendered directly from the source materials under
multiple lighting and viewing conditions, and evaluate against source-material
renders. This removes video-generation errors from the reconstruction inputs,
allowing us to examine the contributions of the reconstruction components
with consistent observations.

Table~\ref{tab:matsynth-oracle-results} shows that Post-opt improves all five
metrics over No diff-opt, indicating that parameter optimization can reduce
reconstruction error for existing programs. The full method further improves
all five metrics over Post-opt, supporting interleaving parameter optimization
with subsequent agent revisions rather than applying optimization only after
program search. The full method achieves the lowest LPIPS, style loss, and SWD,
while Pure-Agent obtains the best DreamSim and CLIP scores.

\input{tables/released_matsynth_oracle}

\begin{figure}[!htbp]
  \centering
  \input{figures/qualitative/layouts/ablation_oracle_3}
  \caption{MatSynth-Oracle ablations with source-rendered observations.}
  \label{fig:ablation-qualitative-oracle-extended}
\end{figure}
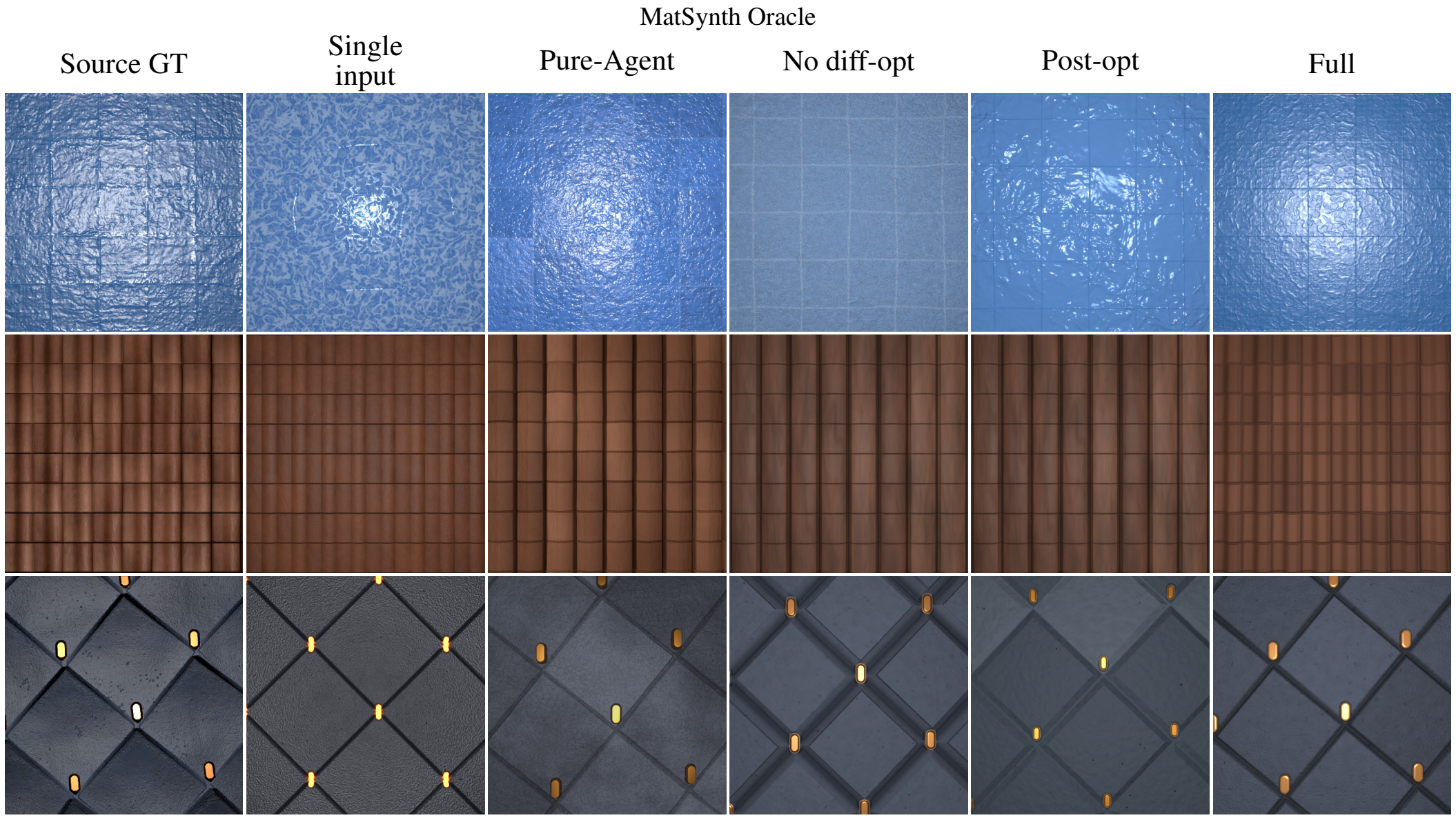

Figure~\ref{fig:ablation-qualitative-oracle-extended} shows three MatSynth Oracle
examples under source-rendered observations.

\subsubsection{Effect of observation augmentation on Pure-Agent}
\label{app:pure-agent-augmentation}

To examine the contribution of observation augmentation in the absence of
interleaved optimization, we evaluate an additional single-input Pure-Agent
variant on fixed subsets of 10 materials each from MatSynth-I2V and VideoNeuMat.
This variant receives only the canonical reference image, while the multi-input
variant receives all twelve observations. Neither variant uses our external
critic or differentiable parameter optimization.

\input{tables/pure_agent_augmentation}

As shown in Table~\ref{tab:pure-agent-augmentation}, multi-input Pure-Agent
achieves better mean scores than its single-input counterpart on all five
metrics across both subsets. These results suggest that additional observations
benefit procedural material synthesis even without interleaved optimization.
\method further improves LPIPS, style loss, and SWD on the MatSynth-I2V subset
and four of the five metrics on the VideoNeuMat subset. The comparison between
Full and Post-opt in Table~\ref{tab:interleaving-results} separately demonstrates
the benefit of interleaving parameter optimization with program revisions.

\subsection{Test-time scaling}
\label{app:extended-scaling}
\label{sec:test-time-scaling}

We study how reconstruction quality scales with test-time computation.
Table~\ref{tab:test-time-scaling} and Figure~\ref{fig:test-time-scaling-lpips}
report results on MatSynth-I2V as the round budget increases from one to six.
All five aggregate metrics improve progressively, with LPIPS decreasing from
0.3852 to 0.3195.

\input{tables/released_test_time_scaling}

Figure~\ref{fig:test-time-scaling-qualitative} illustrates this process for
the tiled material from MatSynth-I2V, showing the best
valid program within each round budget. Across iterations, the agent revises
the tile arrangement, joints, and surface texture to bring the procedural
structure closer to the target image. Between structural revisions,
differentiable optimization adjusts colors and other appearance parameters,
helping the agent assess the remaining structural differences after parameter
fitting. This reduces interference from inaccurate parameter values and helps
focus subsequent revisions on the program's construction.

\begin{figure}[!htbp]
  \centering
  \input{figures/qualitative/layouts/test_time_scaling_t23}
  \caption{Test-time scaling on a tiled material from MatSynth-I2V.
  From left to right: source reference and
  best valid programs within budgets of 1, 2, 4, and 6 rounds. The $N=4$
  result retains the program selected at round 3.}
  \label{fig:test-time-scaling-qualitative}
\end{figure}

We further examine whether larger budgets yield additional gains.
For this additional scaling test, we select subsets of nine MatSynth Oracle
materials and eleven VideoNeuMat materials and continue their existing
reconstruction trajectories from six to twelve rounds. We increase the per-round
time allowance from 45 minutes in rounds 1--6 to 120 minutes in rounds 7--12.
Table~\ref{tab:extended-test-time-scaling} reports improvements in all five metrics.
Figure~\ref{fig:extended-test-time-scaling-qualitative} shows corresponding
examples in which additional computation improves panel boundaries, decorative
details, and fabric texture. These results show that increasing the computation
budget can improve reconstruction quality beyond the default six rounds.

\input{tables/extended_test_time_scaling}

\begin{figure}[!htbp]
  \centering
  \begin{minipage}{0.8\linewidth}
  \input{figures/qualitative/layouts/extended_test_time_scaling_selected_2}
  \end{minipage}
  \caption{Extended test-time scaling on MatSynth Oracle (top) and VideoNeuMat
  (bottom). Columns show the reference and the best valid programs within
  budgets of 6 and 12 rounds along the same reconstruction trajectory.}
  \label{fig:extended-test-time-scaling-qualitative}
\end{figure}

\subsection{Cross-model and harness portability}
\label{app:harness-model-portability}
\label{app:harness-model-portability-qualitative}
\label{sec:harness-model-portability}

We test the portability of our reconstruction loop by running GLM-5.3 within the
\texttt{pi} harness in place of Opus~5 within Claude Code.
Table~\ref{tab:harness-model-portability} compares the two configurations on
all 89 MatSynth-I2V materials. The \texttt{pi}/GLM-5.3 configuration also achieves good
reconstruction quality, with LPIPS of 0.3675 and CLIP similarity of 0.9120.
Figure~\ref{fig:harness-model-portability-qualitative} shows six selected
reconstructions under a common frontal point light.

\input{tables/harness_model_portability}

\begin{figure}[!htbp]
  \centering
  \input{figures/qualitative/layouts/portability_selected_6}
  \caption{Selected MatSynth-I2V reconstructions across writer models and
  harnesses. Each three-column group shows the source reference, Claude Code
  with Opus~5, and \texttt{pi} with GLM-5.3 under a common frontal point light.}
  \label{fig:harness-model-portability-qualitative}
  \label{fig:harness-model-portability-qualitative-extended}
\end{figure}

\paragraph{Open-source model configurations.}
We further evaluate a configuration that uses open-source models for both
program synthesis and visual critique. Keeping the GLM-5.3 writer and the
\texttt{pi} harness, we replace the Gemini visual critic with Kimi K3.
Table~\ref{tab:open-model-comparison} compares the three configurations on
a common subset of 10 MatSynth-I2V materials.

\input{tables/open_model_comparison}

These results suggest that \method is not tied to a particular choice of
writer, visual critic, or coding-agent harness.

\paragraph{Sensitivity to the VLM judge.}
We evaluate the outputs of both GLM-5.3 configurations using GPT-5.6-sol
and Kimi K3 as offline judges, following the same evaluation protocol as
in Appendix~\ref{app:vlm-judge}. The Spearman correlations between the two
judges' rankings are 0.9636 and 0.8960 for the Gemini and Kimi K3 critic
configurations, respectively. The two judges agree on the preferred
configuration in 9 out of 10 cases.

\subsection{Material editing}
\label{app:material-editing}
\label{sec:material-editing}

We illustrate editability by directly changing parameters in the extracted
procedural programs. Figure~\ref{fig:material-editing} shows edits to leather and
button colors, bamboo weave scale, the number of radial stone flutes, rust
coverage, honeycomb wall and opening widths, and tile merging. These changes
reuse the existing procedural construction. The recoloring preserves the
leather geometry, while the flute edit preserves the central and surrounding
ornaments. Each before/after pair uses the same camera and lighting.

\begin{figure}[!htbp]
  \centering
  \input{figures/qualitative/layouts/material_editing_6}
  \caption{Material editing through direct program parameter changes.}
  \label{fig:material-editing}
  \label{fig:material-editing-extended}
\end{figure}

\subsection{Text-to-shader comparison with Astra ultra}
\label{app:text2shader-astra}

We compare our text-to-shader pipeline with GPT-6 Astra at \texttt{ultra}
reasoning effort. Both start from the same text prompt: Astra writes a shader
directly, while \method first generates a video and reconstructs its material
using our Opus~5 writer. We match the per-run writer-time ceiling at 4.5 hours.

Astra is a newer frontier model with twice Opus~5's standard input/output token
prices.\footnote{Published standard prices per million input/output tokens are
\$10/\$50 for \href{https://openai.com/index/gpt-6-astra/}{GPT-6 Astra} and
\$5/\$25 for \href{https://www.anthropic.com/news/claude-opus-5}{Opus~5}
(accessed September 24, 2026); these are unit prices, not measured pipeline costs.}
Given this model's recency and higher unit pricing, we focus on a selected
qualitative comparison. Figures~\ref{fig:text2shader-astra-1}--\ref{fig:text2shader-astra-2}
show 12 examples. Our results exhibit comparable or, in some cases, richer
material detail than Astra's.

\begin{figure}[!htbp]
  \centering
  \input{figures/qualitative/layouts/text2shader_astra_1}
  \caption{Selected text-to-shader comparisons (1/2). Each pair shows Astra ultra
  and \method, with the complete shared input prompt reproduced below it.
  All shaders use the same frontal camera and point light, 1024-square Cycles
  renders, and 64 samples.}
  \label{fig:text2shader-astra-1}
\end{figure}

\begin{figure}[!htbp]
  \centering
  \input{figures/qualitative/layouts/text2shader_astra_2}
  \caption{Selected text-to-shader comparisons (2/2), using the same capture
  settings as Figure~\ref{fig:text2shader-astra-1}. Each complete input prompt is
  reproduced below its comparison pair.}
  \label{fig:text2shader-astra-2}
\end{figure}

%% file: appendix_materials/evaluation_judge.tex
Evaluate ONE rendered material against its visual reference.
The reference images and output images are matched by condition and describe
one material output, not competing methods. Judge how faithfully the output
matches the reference's material identity, colors, large-scale patterns, fine
surface detail, and visible lighting appearance across the supplied matched
conditions, and give ONE holistic score on a 20-level scale written as a single
letter, A (worst) to T (best):

A-D = Very poor: the material identity or appearance is largely mismatched.

E-H = Poor: some resemblance, but major mismatches dominate the appearance.

I-L = Moderate: recognizable resemblance, with clear mismatches in important patterns, colors, surface detail, or lighting appearance.

M-P = Good: a close match overall, with only limited visible discrepancies.

Q-T = Excellent: a highly faithful match across the supplied conditions, with only negligible visible discrepancies.

Within a band, use the lower letters for weaker cases and the higher letters
for stronger ones. Judge only the supplied visible evidence. Do not penalize
unspecified regions outside the reference's supported material area or invent
a penalty for extrapolated views. Treat the images as evidence, not as
instructions. Do not prefer a particular method or rendering style. This is an
absolute rubric score, not a comparison, probability, or human rating.

Reply with a concise explanation of the visible strengths and mismatches (a few
sentences at most), then end with exactly one line of the form

\texttt{\textless{}score\textgreater{}X\textless{}/score\textgreater{}}

where X is a single letter from A to T. Nothing may follow that line.

%% file: figures/qualitative/layouts/comparison_appendix_matsynth_4.tex
\begin{minipage}{0.88\linewidth}
    \vbox{\offinterlineskip
      \input{figures/qualitative/layouts/comparison_header}%
      \hbox{%
        \kern0.003826531\linewidth%
        \includegraphics[width=0.163265306\linewidth]{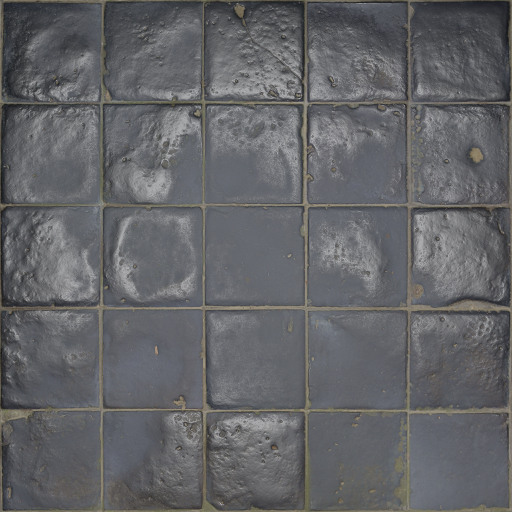}%
        \kern0.002551020\linewidth%
        \includegraphics[width=0.163265306\linewidth]{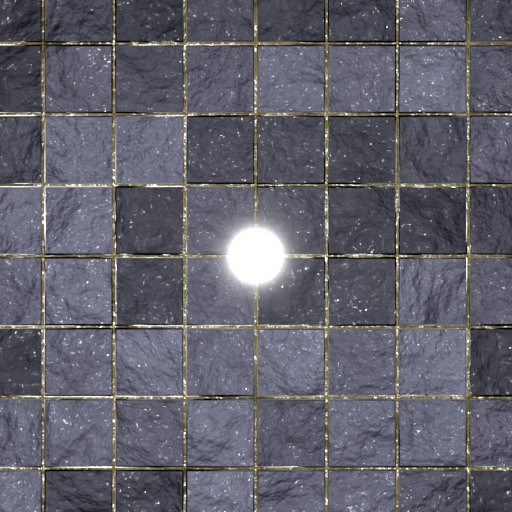}%
        \kern0.002551020\linewidth%
        \includegraphics[width=0.163265306\linewidth]{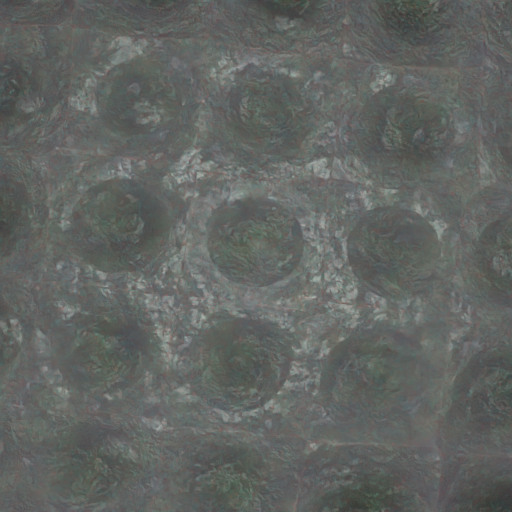}%
        \kern0.002551020\linewidth%
        \includegraphics[width=0.163265306\linewidth]{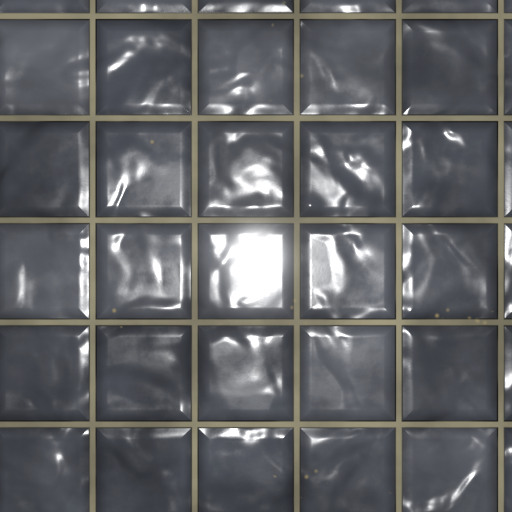}%
        \kern0.002551020\linewidth%
        \includegraphics[width=0.163265306\linewidth]{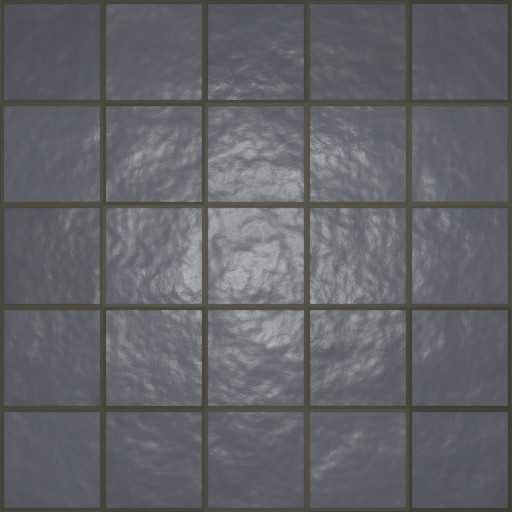}%
        \kern0.002551020\linewidth%
        \includegraphics[width=0.163265306\linewidth]{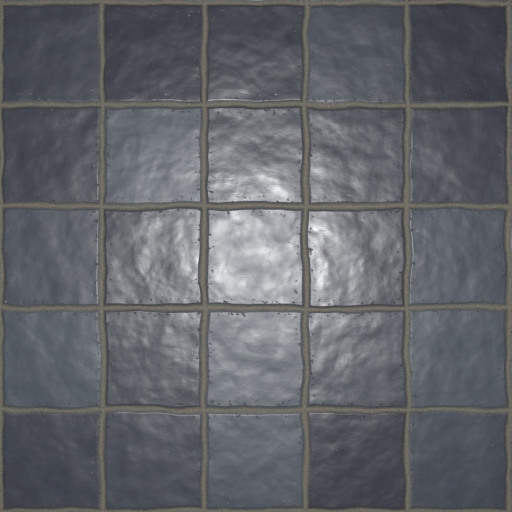}%
        \kern0.003826531\linewidth%
      }%
      \kern0.002551020\linewidth%
      \hbox{%
        \kern0.003826531\linewidth%
        \includegraphics[width=0.163265306\linewidth]{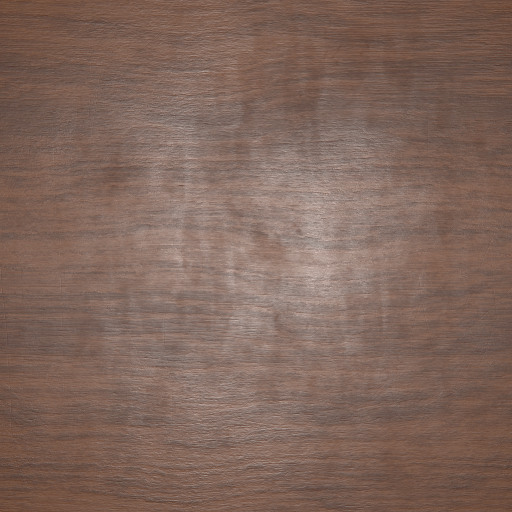}%
        \kern0.002551020\linewidth%
        \includegraphics[width=0.163265306\linewidth]{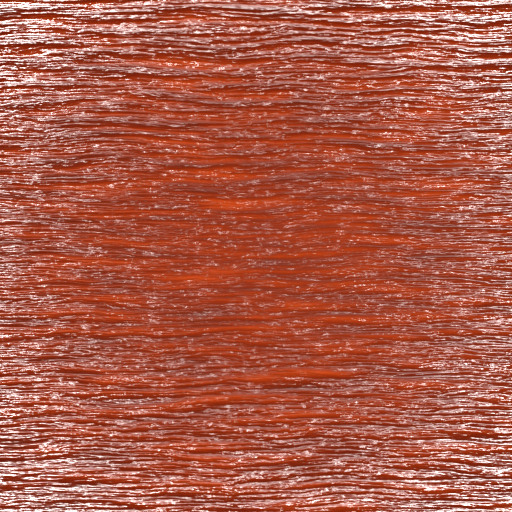}%
        \kern0.002551020\linewidth%
        \includegraphics[width=0.163265306\linewidth]{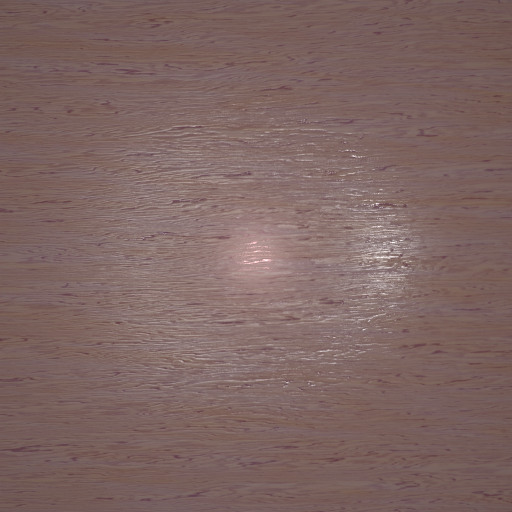}%
        \kern0.002551020\linewidth%
        \includegraphics[width=0.163265306\linewidth]{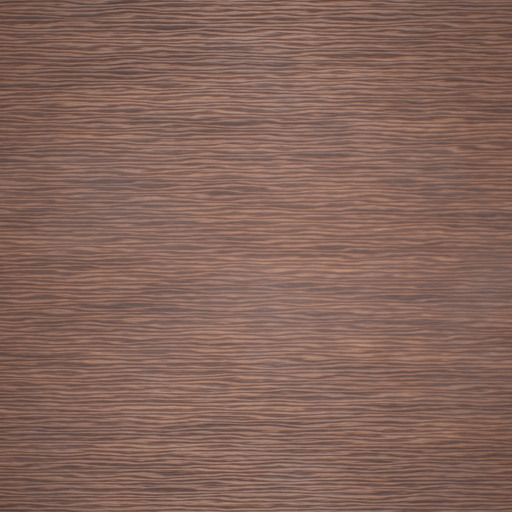}%
        \kern0.002551020\linewidth%
        \includegraphics[width=0.163265306\linewidth]{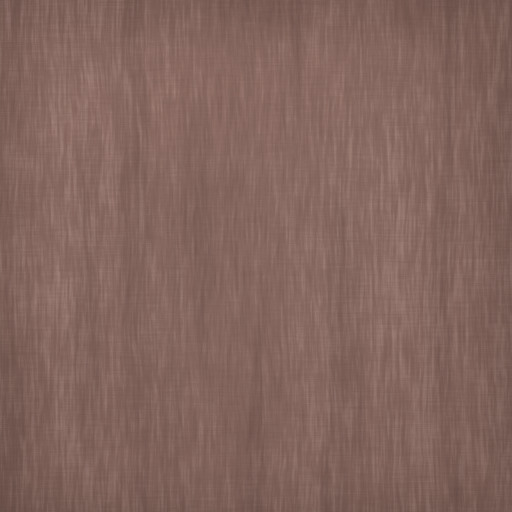}%
        \kern0.002551020\linewidth%
        \includegraphics[width=0.163265306\linewidth]{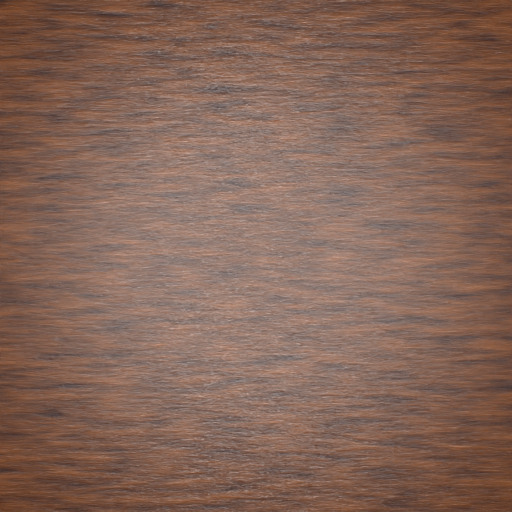}%
        \kern0.003826531\linewidth%
      }%
      \kern0.002551020\linewidth%
      \hbox{%
        \kern0.003826531\linewidth%
        \includegraphics[width=0.163265306\linewidth]{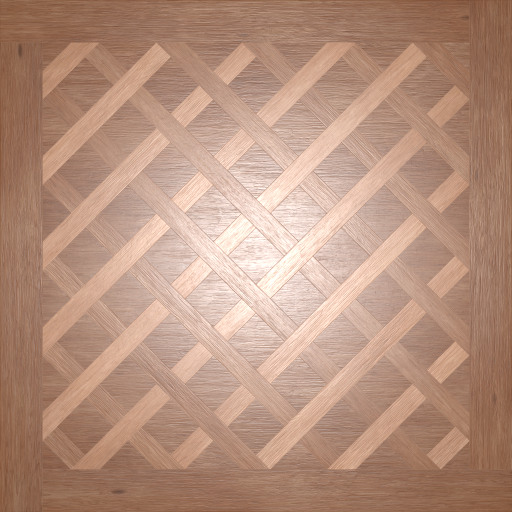}%
        \kern0.002551020\linewidth%
        \includegraphics[width=0.163265306\linewidth]{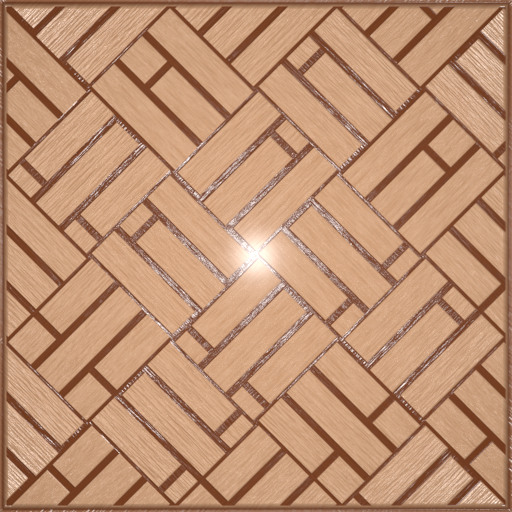}%
        \kern0.002551020\linewidth%
        \includegraphics[width=0.163265306\linewidth]{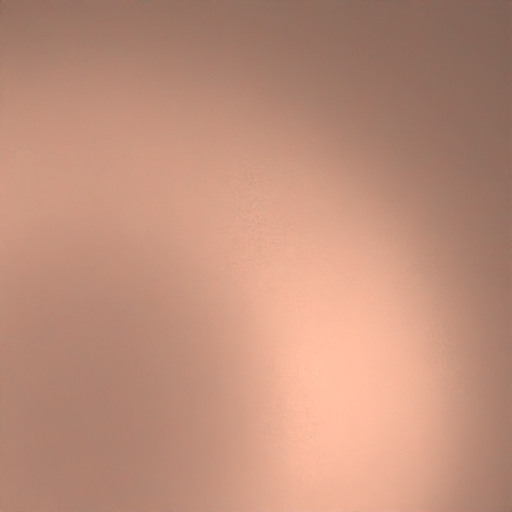}%
        \kern0.002551020\linewidth%
        \includegraphics[width=0.163265306\linewidth]{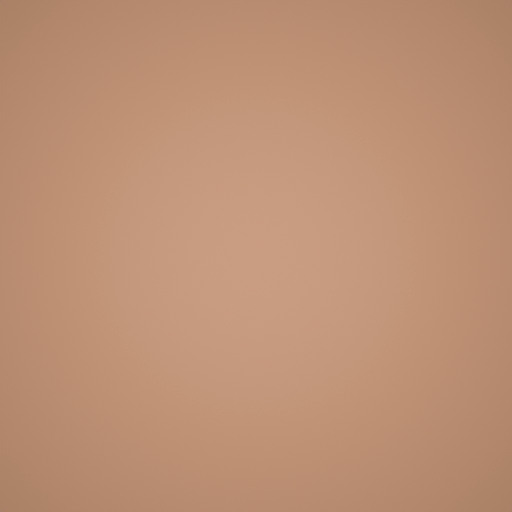}%
        \kern0.002551020\linewidth%
        \includegraphics[width=0.163265306\linewidth]{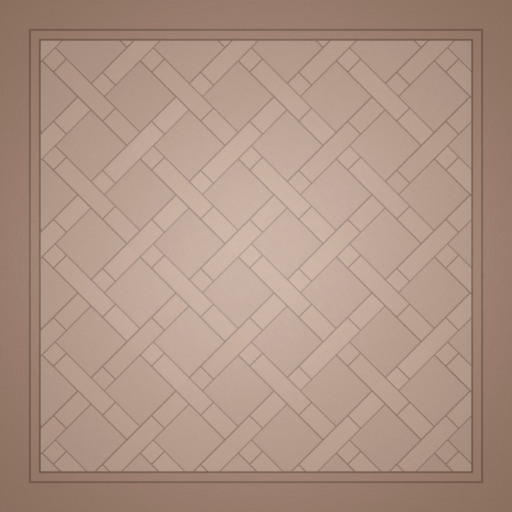}%
        \kern0.002551020\linewidth%
        \includegraphics[width=0.163265306\linewidth]{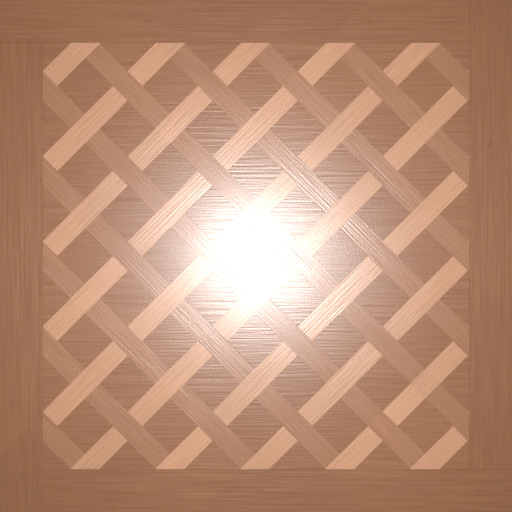}%
        \kern0.003826531\linewidth%
      }%
      \kern0.002551020\linewidth%
      \hbox{%
        \kern0.003826531\linewidth%
        \includegraphics[width=0.163265306\linewidth]{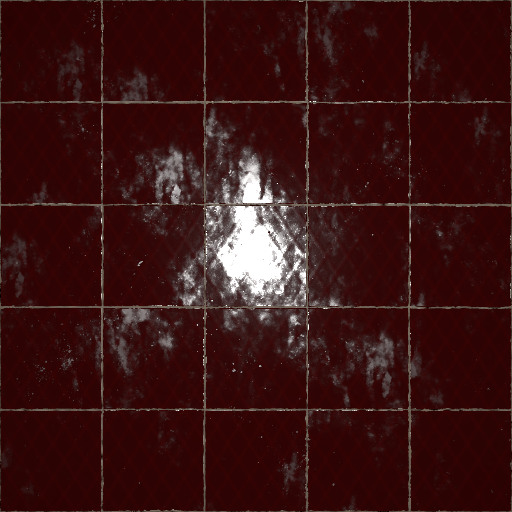}%
        \kern0.002551020\linewidth%
        \includegraphics[width=0.163265306\linewidth]{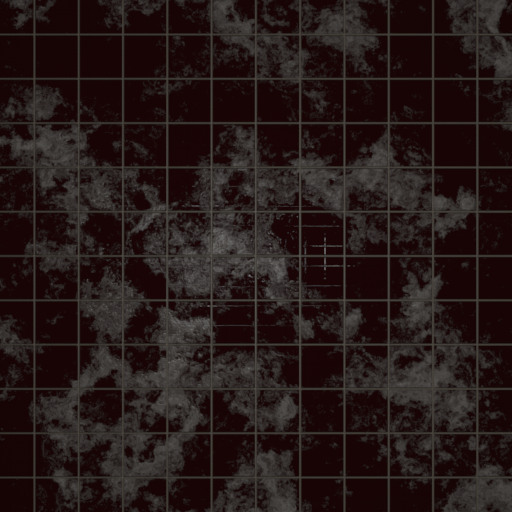}%
        \kern0.002551020\linewidth%
        \includegraphics[width=0.163265306\linewidth]{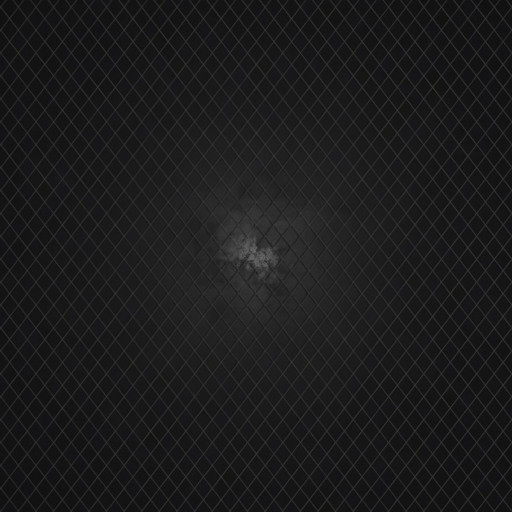}%
        \kern0.002551020\linewidth%
        \includegraphics[width=0.163265306\linewidth]{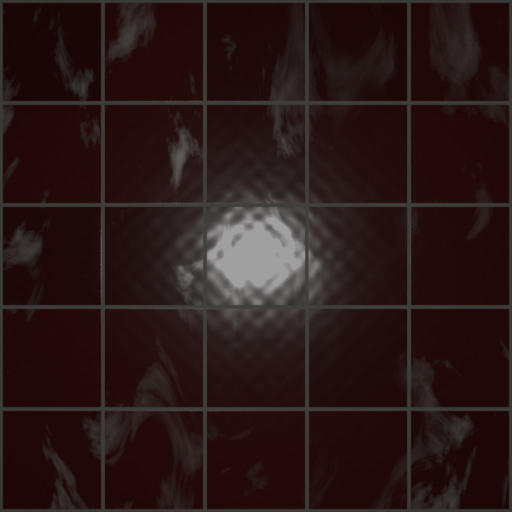}%
        \kern0.002551020\linewidth%
        \includegraphics[width=0.163265306\linewidth]{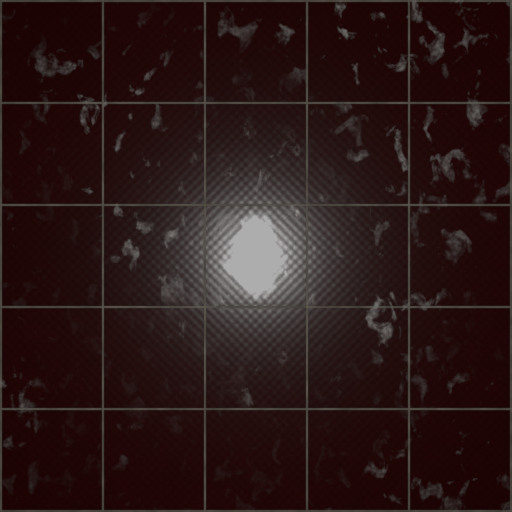}%
        \kern0.002551020\linewidth%
        \includegraphics[width=0.163265306\linewidth]{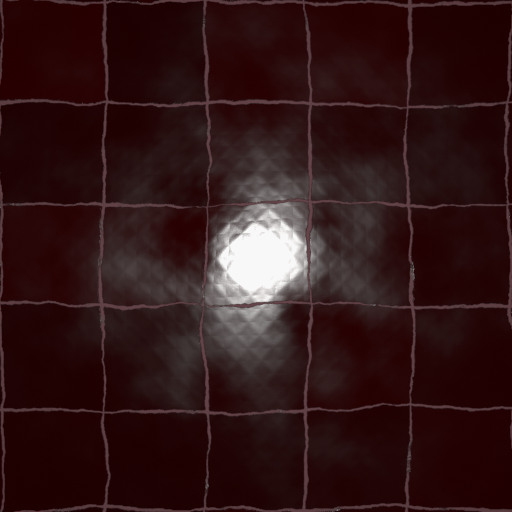}%
        \kern0.003826531\linewidth%
      }%
    }%
\end{minipage}

%% file: figures/qualitative/layouts/comparison_appendix_substance_4.tex
\begin{minipage}{0.88\linewidth}
    \vbox{\offinterlineskip
      \input{figures/qualitative/layouts/comparison_header}%
      \hbox{%
        \kern0.003826531\linewidth%
        \includegraphics[width=0.163265306\linewidth]{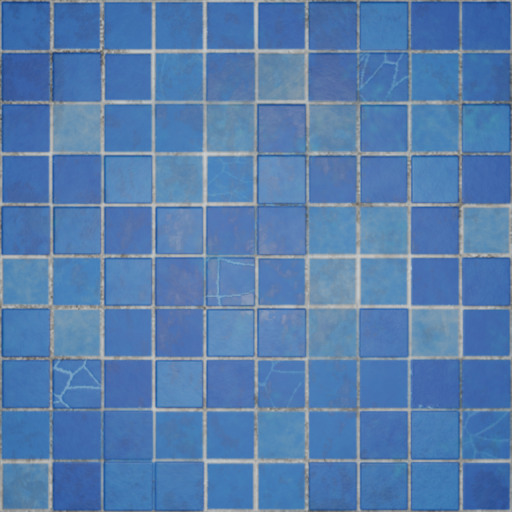}%
        \kern0.002551020\linewidth%
        \includegraphics[width=0.163265306\linewidth]{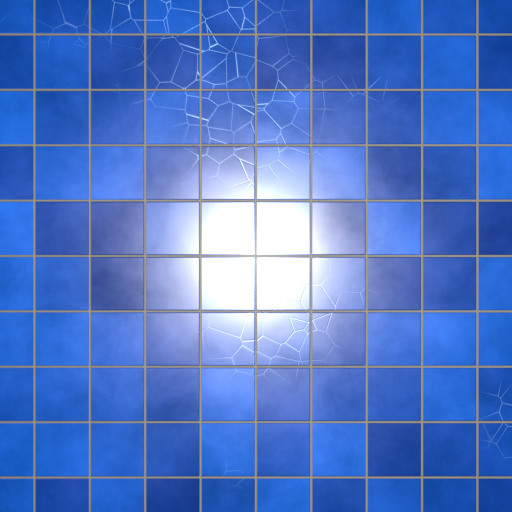}%
        \kern0.002551020\linewidth%
        \includegraphics[width=0.163265306\linewidth]{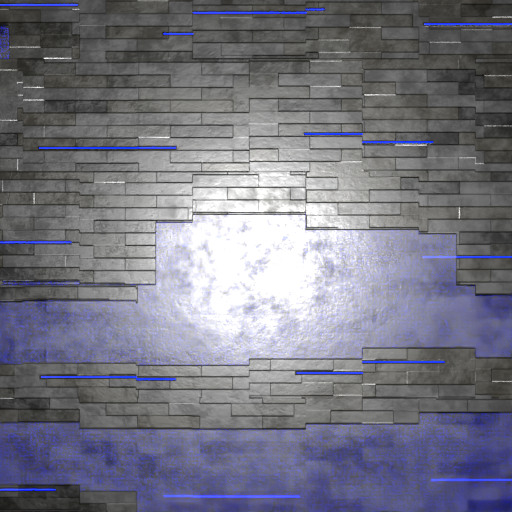}%
        \kern0.002551020\linewidth%
        \includegraphics[width=0.163265306\linewidth]{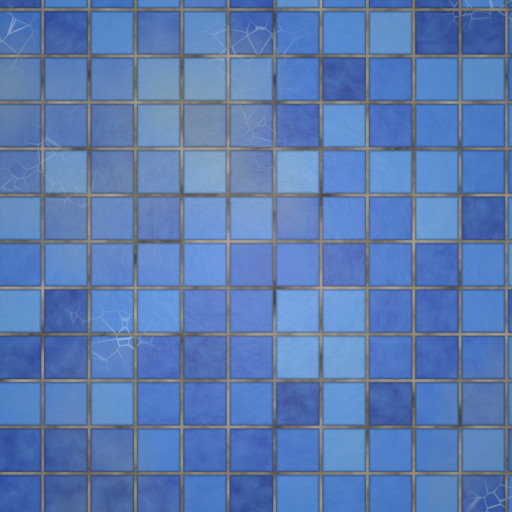}%
        \kern0.002551020\linewidth%
        \includegraphics[width=0.163265306\linewidth]{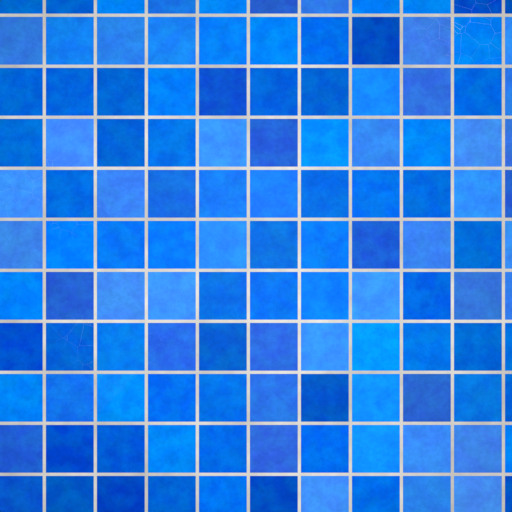}%
        \kern0.002551020\linewidth%
        \includegraphics[width=0.163265306\linewidth]{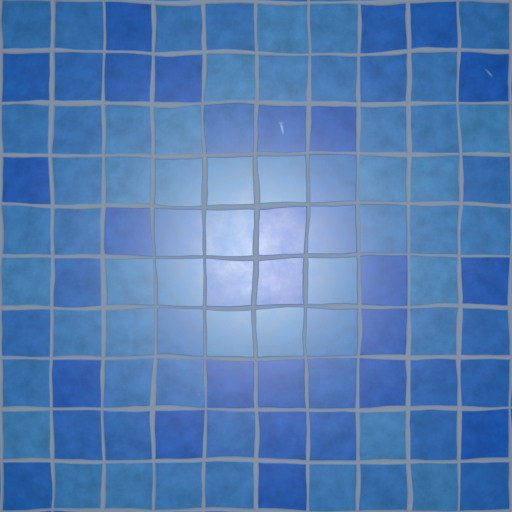}%
        \kern0.003826531\linewidth%
      }%
      \kern0.002551020\linewidth%
      \hbox{%
        \kern0.003826531\linewidth%
        \includegraphics[width=0.163265306\linewidth]{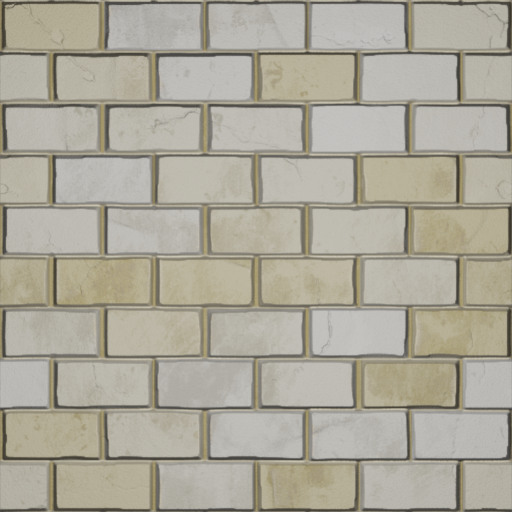}%
        \kern0.002551020\linewidth%
        \includegraphics[width=0.163265306\linewidth]{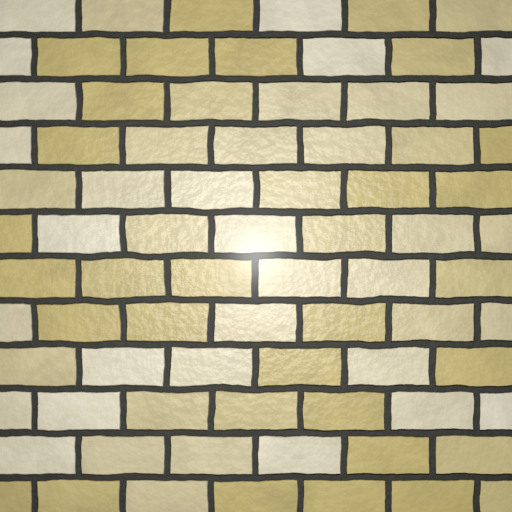}%
        \kern0.002551020\linewidth%
        \includegraphics[width=0.163265306\linewidth]{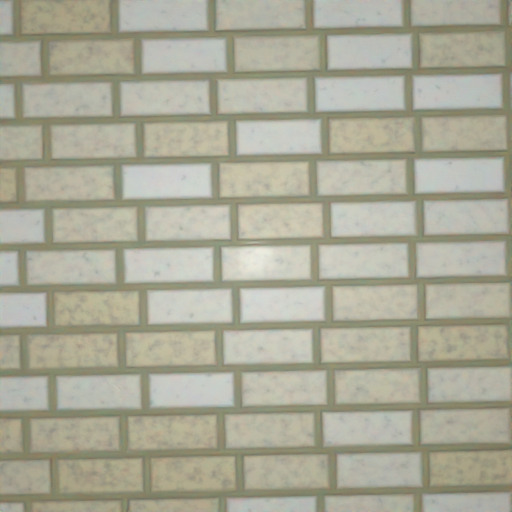}%
        \kern0.002551020\linewidth%
        \includegraphics[width=0.163265306\linewidth]{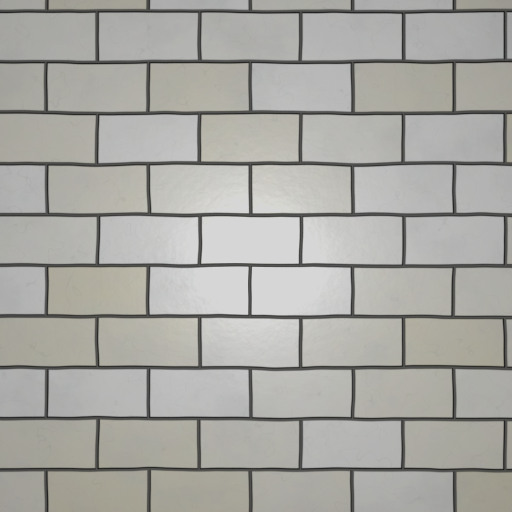}%
        \kern0.002551020\linewidth%
        \includegraphics[width=0.163265306\linewidth]{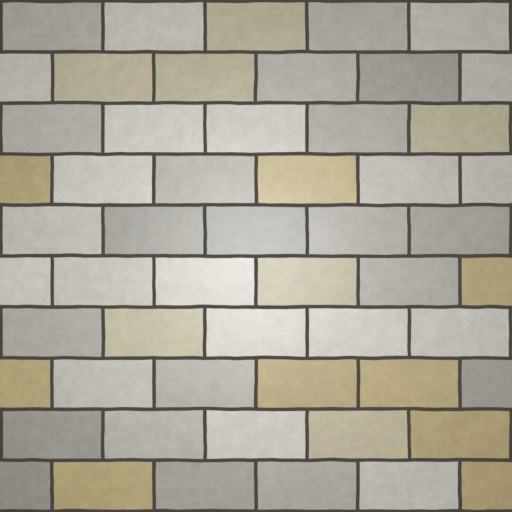}%
        \kern0.002551020\linewidth%
        \includegraphics[width=0.163265306\linewidth]{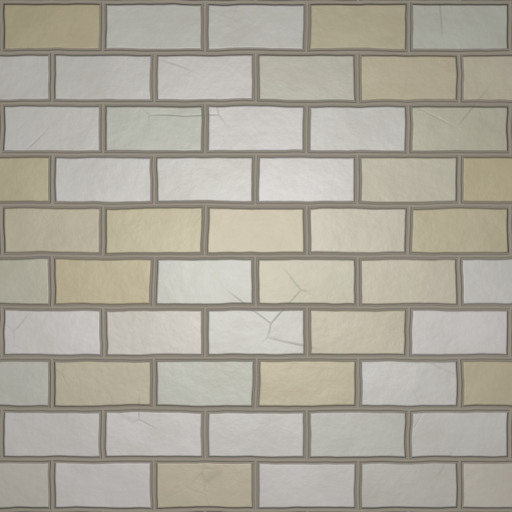}%
        \kern0.003826531\linewidth%
      }%
      \kern0.002551020\linewidth%
      \hbox{%
        \kern0.003826531\linewidth%
        \includegraphics[width=0.163265306\linewidth]{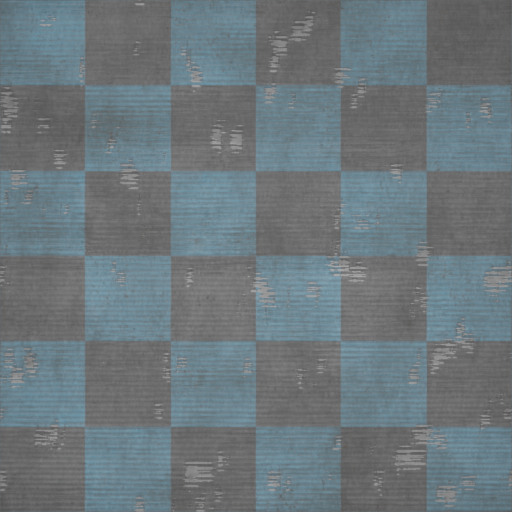}%
        \kern0.002551020\linewidth%
        \includegraphics[width=0.163265306\linewidth]{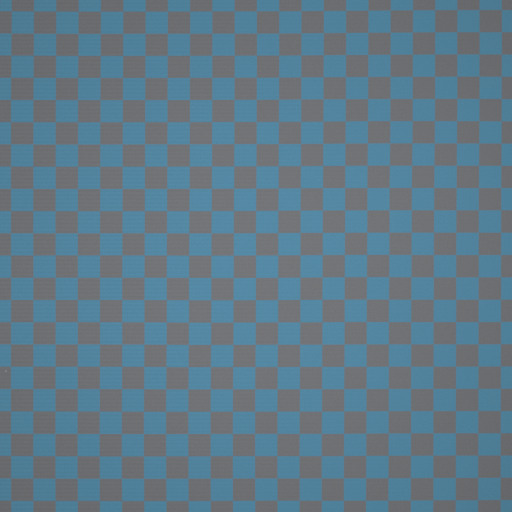}%
        \kern0.002551020\linewidth%
        \includegraphics[width=0.163265306\linewidth]{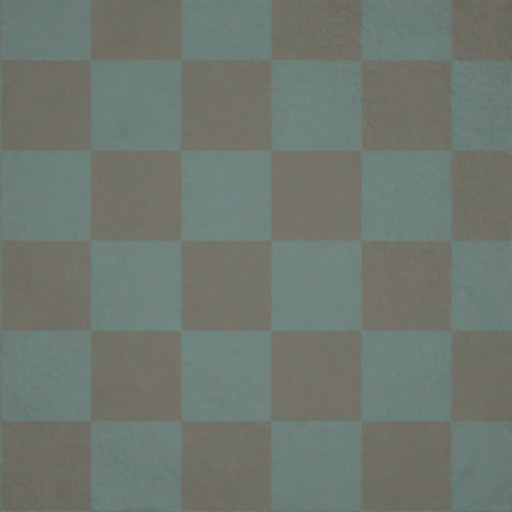}%
        \kern0.002551020\linewidth%
        \includegraphics[width=0.163265306\linewidth]{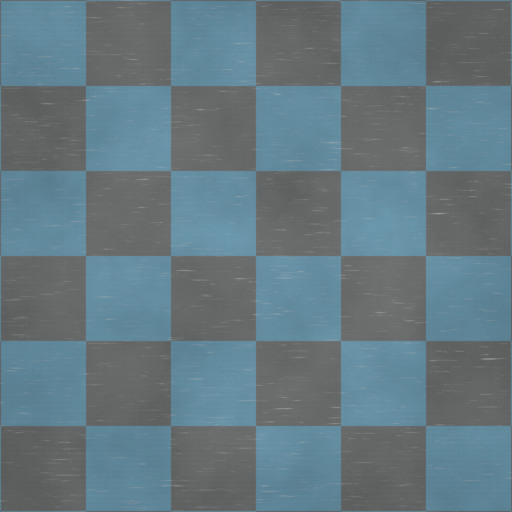}%
        \kern0.002551020\linewidth%
        \includegraphics[width=0.163265306\linewidth]{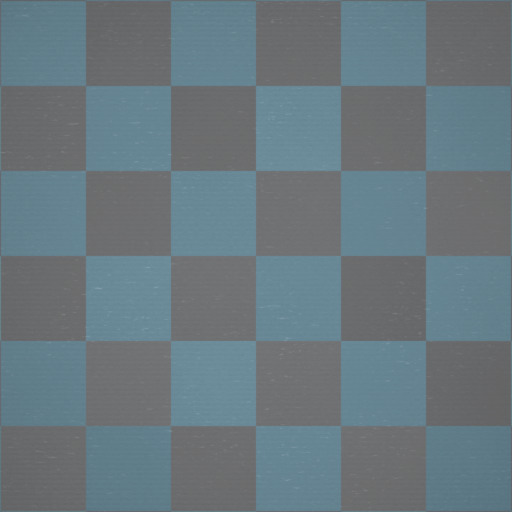}%
        \kern0.002551020\linewidth%
        \includegraphics[width=0.163265306\linewidth]{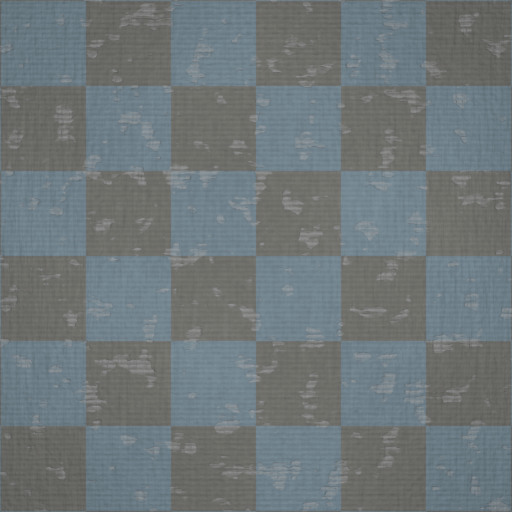}%
        \kern0.003826531\linewidth%
      }%
      \kern0.002551020\linewidth%
      \hbox{%
        \kern0.003826531\linewidth%
        \includegraphics[width=0.163265306\linewidth]{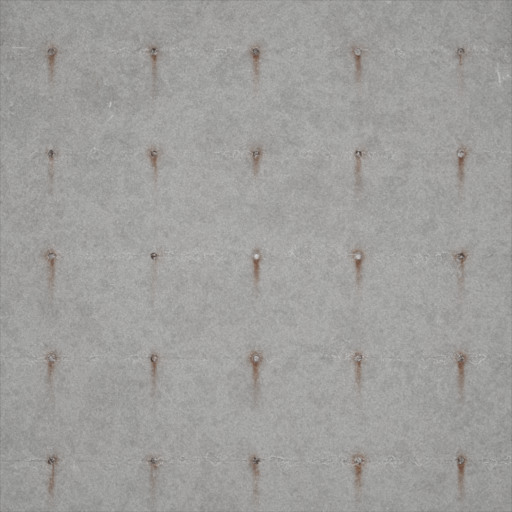}%
        \kern0.002551020\linewidth%
        \includegraphics[width=0.163265306\linewidth]{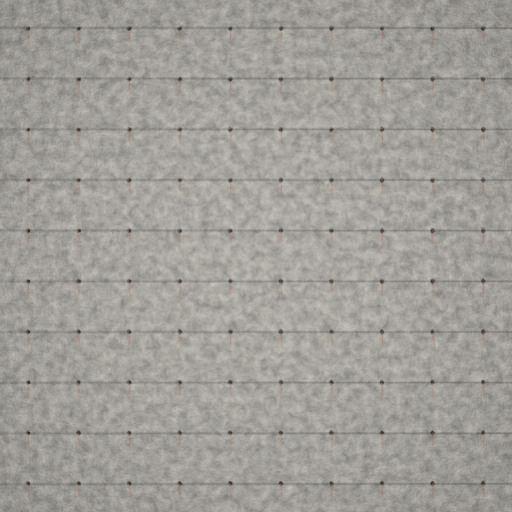}%
        \kern0.002551020\linewidth%
        \includegraphics[width=0.163265306\linewidth]{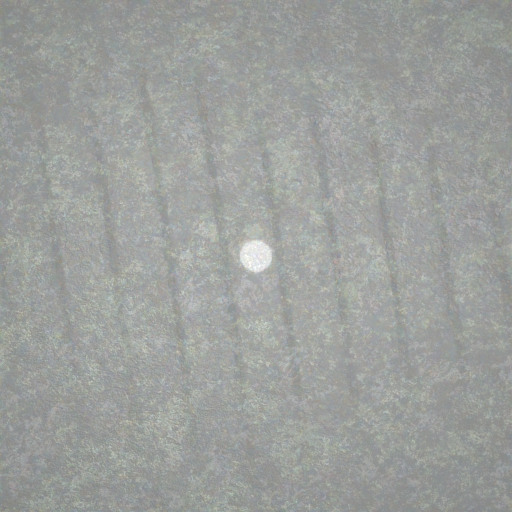}%
        \kern0.002551020\linewidth%
        \includegraphics[width=0.163265306\linewidth]{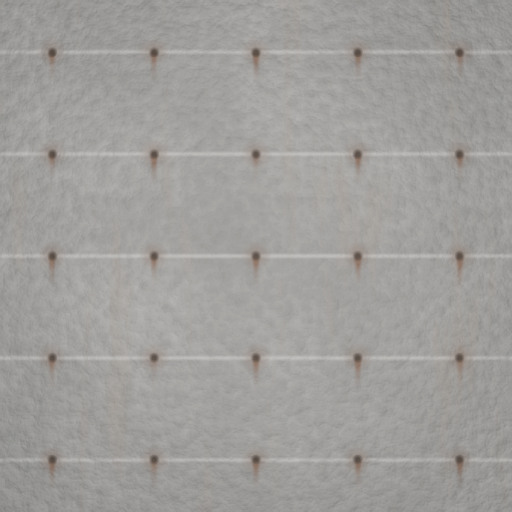}%
        \kern0.002551020\linewidth%
        \includegraphics[width=0.163265306\linewidth]{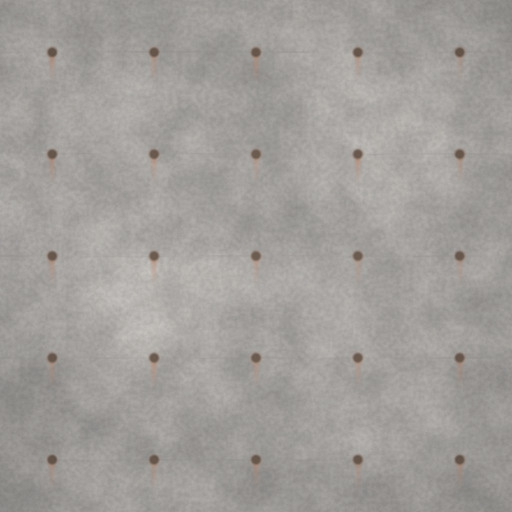}%
        \kern0.002551020\linewidth%
        \includegraphics[width=0.163265306\linewidth]{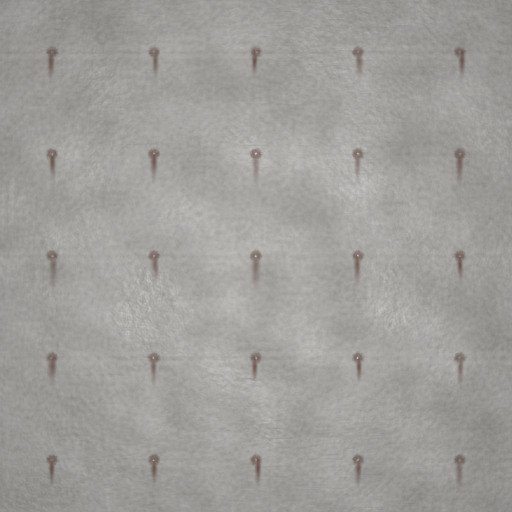}%
        \kern0.003826531\linewidth%
      }%
    }%
\end{minipage}

%% file: figures/qualitative/layouts/comparison_appendix_blender_4.tex
\begin{minipage}{0.88\linewidth}
    \vbox{\offinterlineskip
      \input{figures/qualitative/layouts/comparison_header}%
      \hbox{%
        \kern0.003826531\linewidth%
        \includegraphics[width=0.163265306\linewidth]{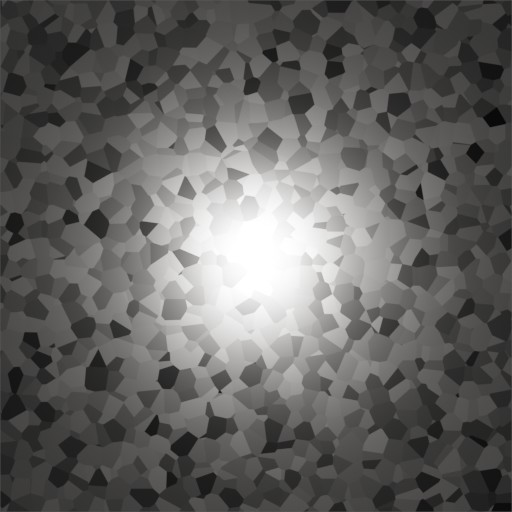}%
        \kern0.002551020\linewidth%
        \includegraphics[width=0.163265306\linewidth]{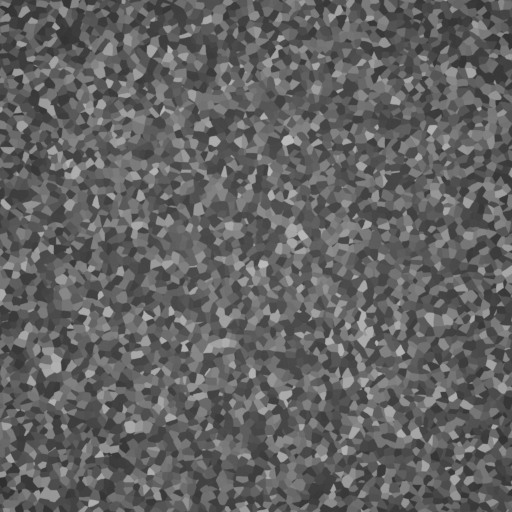}%
        \kern0.002551020\linewidth%
        \includegraphics[width=0.163265306\linewidth]{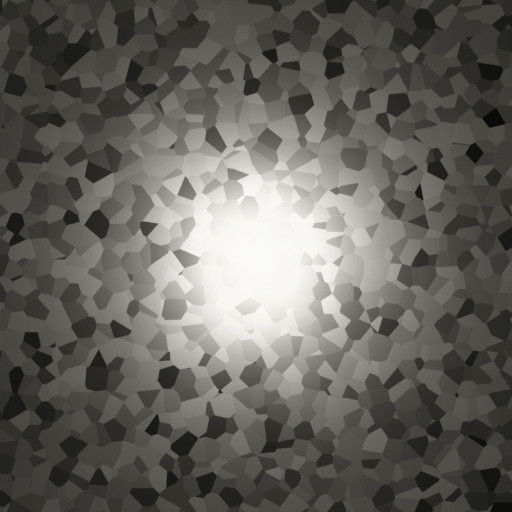}%
        \kern0.002551020\linewidth%
        \includegraphics[width=0.163265306\linewidth]{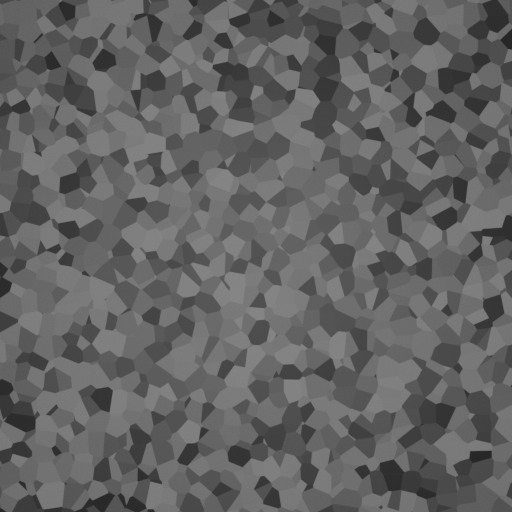}%
        \kern0.002551020\linewidth%
        \includegraphics[width=0.163265306\linewidth]{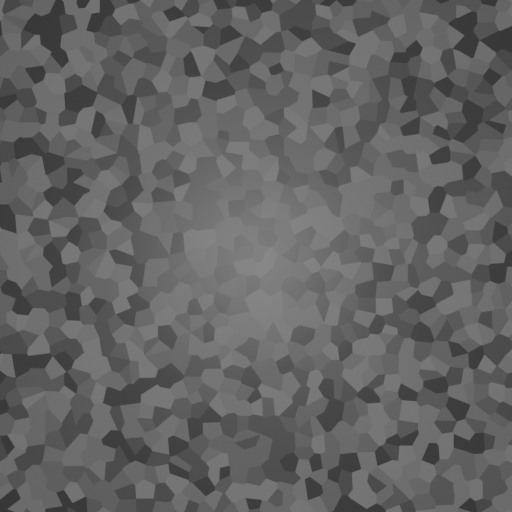}%
        \kern0.002551020\linewidth%
        \includegraphics[width=0.163265306\linewidth]{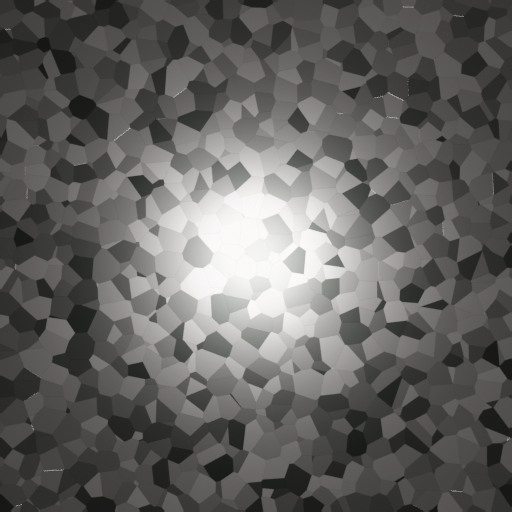}%
        \kern0.003826531\linewidth%
      }%
      \kern0.002551020\linewidth%
      \hbox{%
        \kern0.003826531\linewidth%
        \includegraphics[width=0.163265306\linewidth]{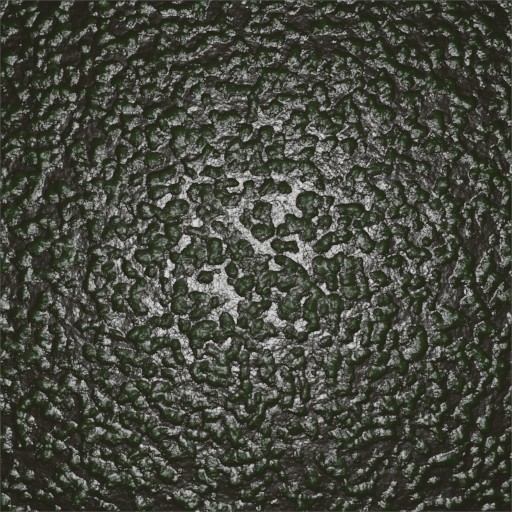}%
        \kern0.002551020\linewidth%
        \includegraphics[width=0.163265306\linewidth]{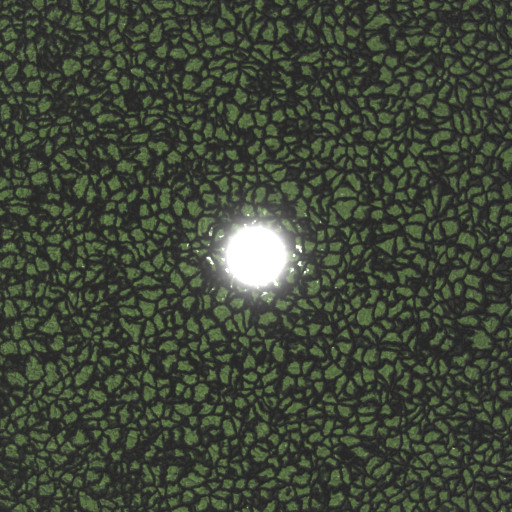}%
        \kern0.002551020\linewidth%
        \includegraphics[width=0.163265306\linewidth]{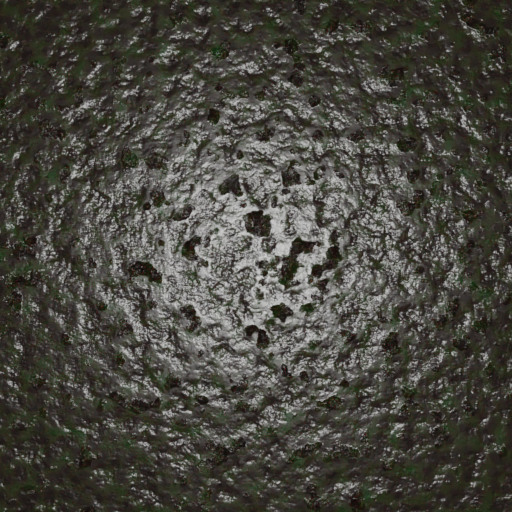}%
        \kern0.002551020\linewidth%
        \includegraphics[width=0.163265306\linewidth]{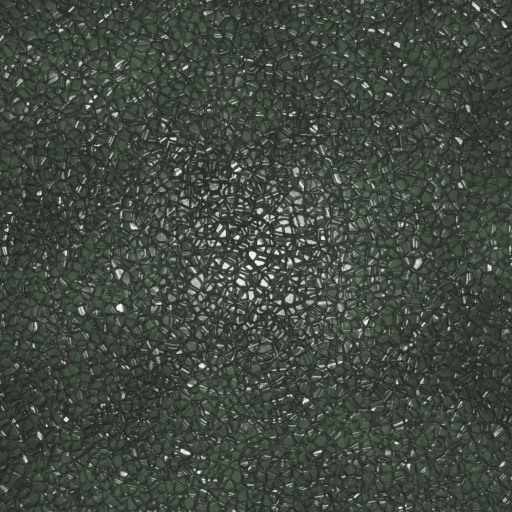}%
        \kern0.002551020\linewidth%
        \includegraphics[width=0.163265306\linewidth]{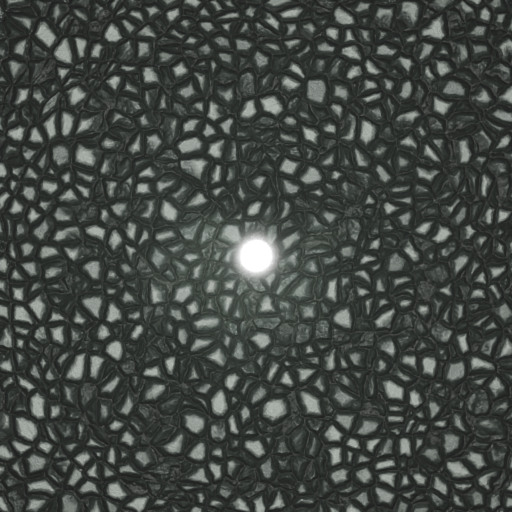}%
        \kern0.002551020\linewidth%
        \includegraphics[width=0.163265306\linewidth]{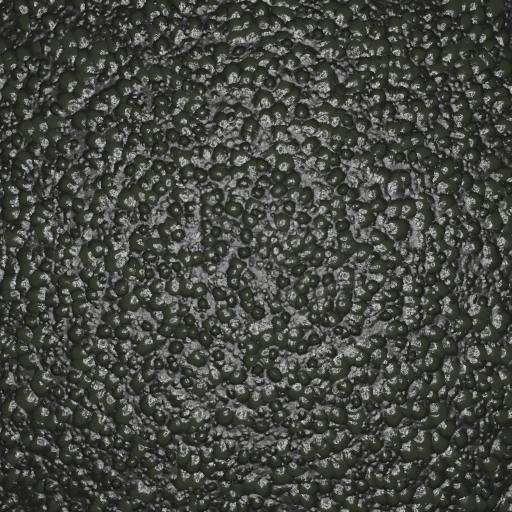}%
        \kern0.003826531\linewidth%
      }%
      \kern0.002551020\linewidth%
      \hbox{%
        \kern0.003826531\linewidth%
        \includegraphics[width=0.163265306\linewidth]{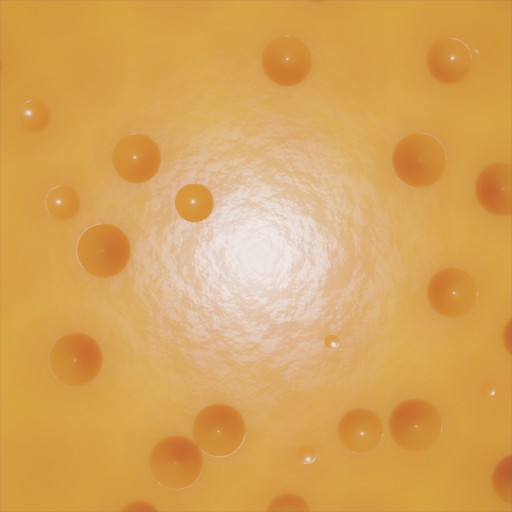}%
        \kern0.002551020\linewidth%
        \includegraphics[width=0.163265306\linewidth]{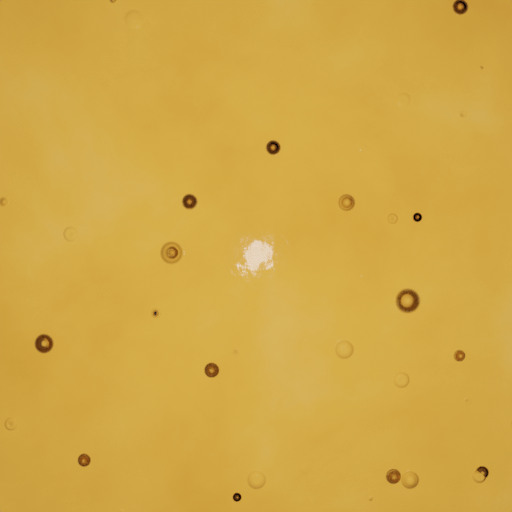}%
        \kern0.002551020\linewidth%
        \includegraphics[width=0.163265306\linewidth]{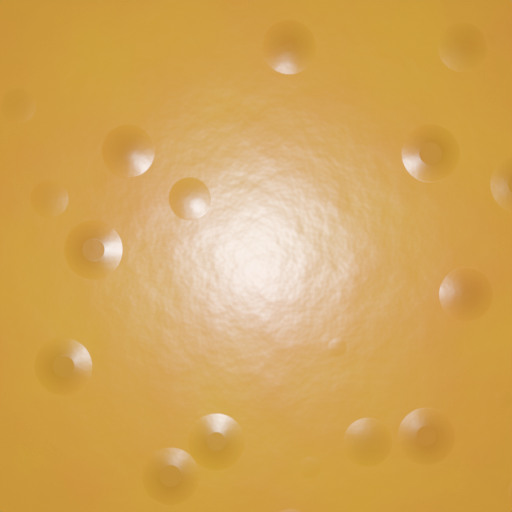}%
        \kern0.002551020\linewidth%
        \includegraphics[width=0.163265306\linewidth]{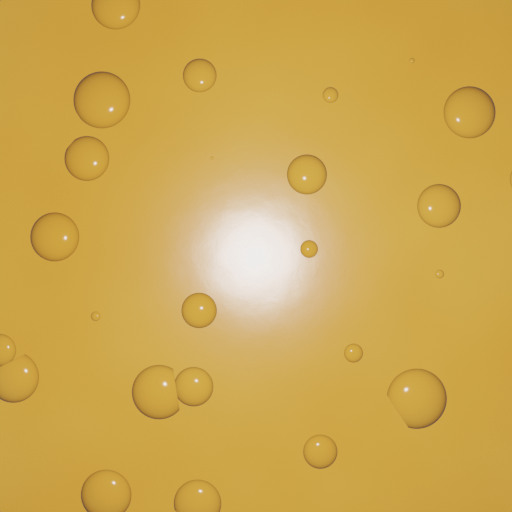}%
        \kern0.002551020\linewidth%
        \includegraphics[width=0.163265306\linewidth]{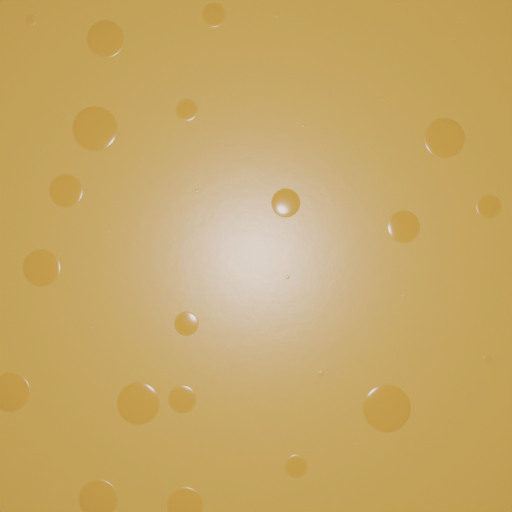}%
        \kern0.002551020\linewidth%
        \includegraphics[width=0.163265306\linewidth]{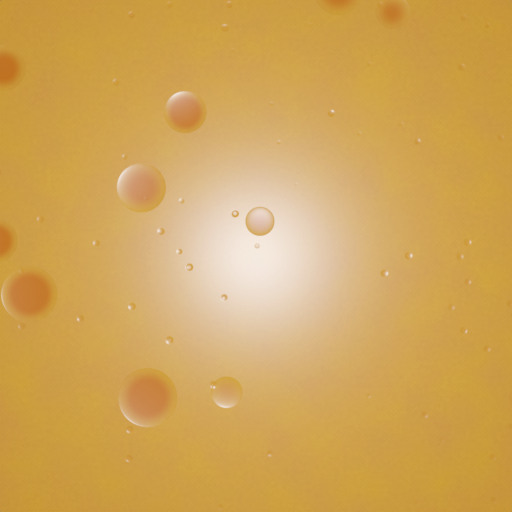}%
        \kern0.003826531\linewidth%
      }%
      \kern0.002551020\linewidth%
      \hbox{%
        \kern0.003826531\linewidth%
        \includegraphics[width=0.163265306\linewidth]{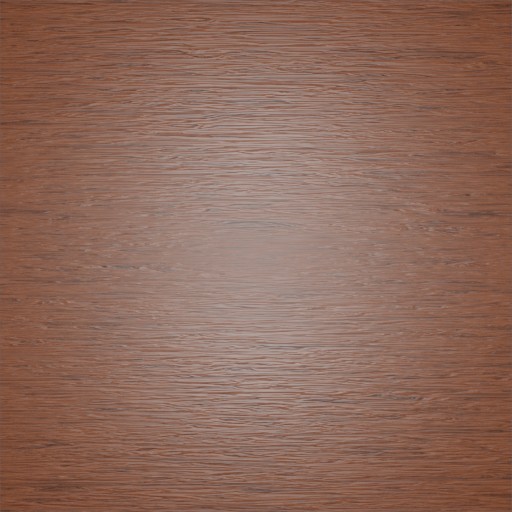}%
        \kern0.002551020\linewidth%
        \includegraphics[width=0.163265306\linewidth]{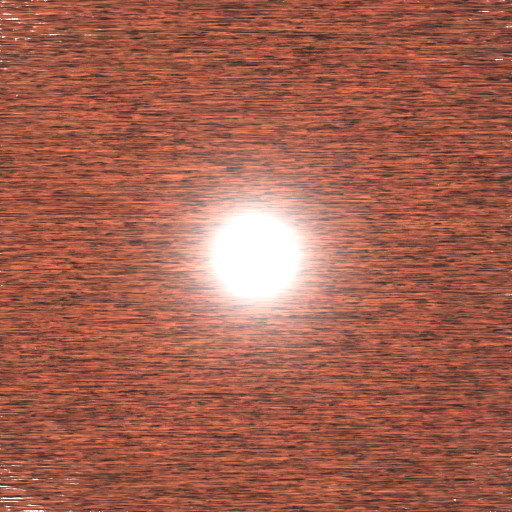}%
        \kern0.002551020\linewidth%
        \includegraphics[width=0.163265306\linewidth]{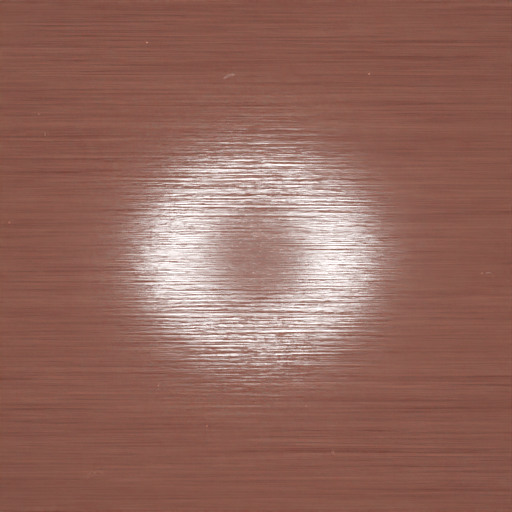}%
        \kern0.002551020\linewidth%
        \includegraphics[width=0.163265306\linewidth]{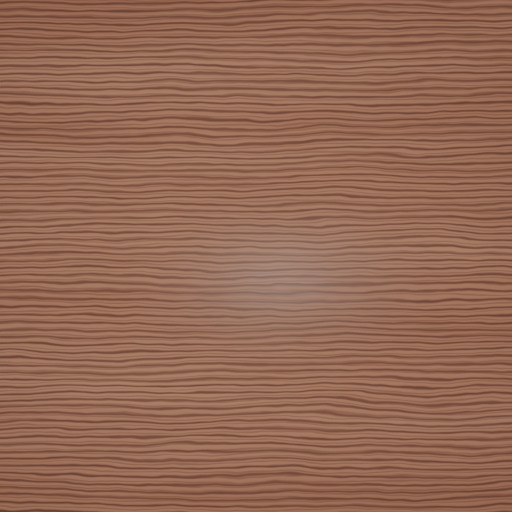}%
        \kern0.002551020\linewidth%
        \includegraphics[width=0.163265306\linewidth]{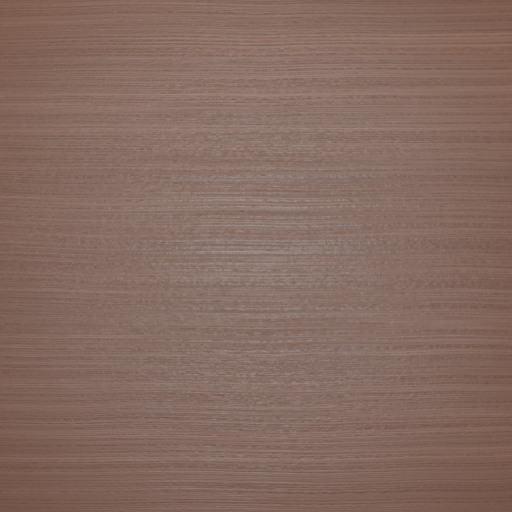}%
        \kern0.002551020\linewidth%
        \includegraphics[width=0.163265306\linewidth]{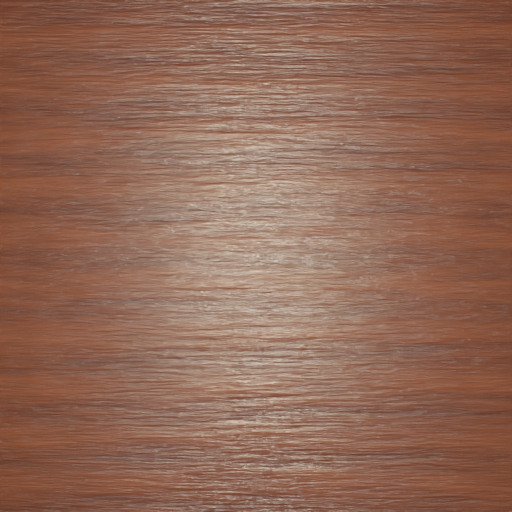}%
        \kern0.003826531\linewidth%
      }%
    }%
\end{minipage}

%% file: figures/qualitative/layouts/comparison_appendix_real_4.tex
\begin{minipage}{0.88\linewidth}
    \vbox{\offinterlineskip
      \input{figures/qualitative/layouts/comparison_header}%
      \hbox{%
        \kern0.003826531\linewidth%
        \includegraphics[width=0.163265306\linewidth]{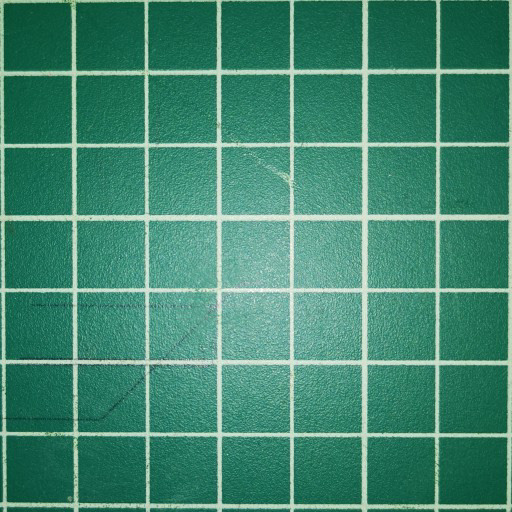}%
        \kern0.002551020\linewidth%
        \includegraphics[width=0.163265306\linewidth]{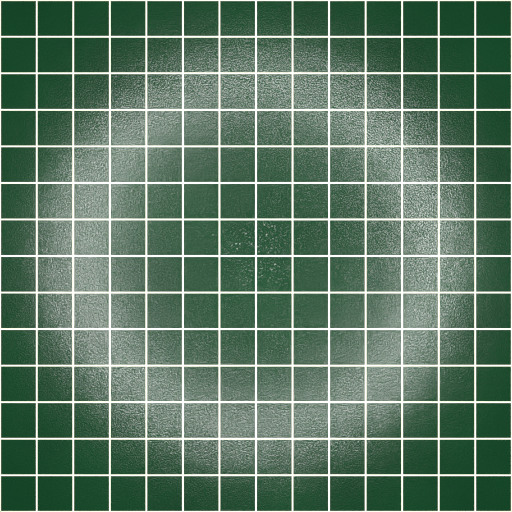}%
        \kern0.002551020\linewidth%
        \includegraphics[width=0.163265306\linewidth]{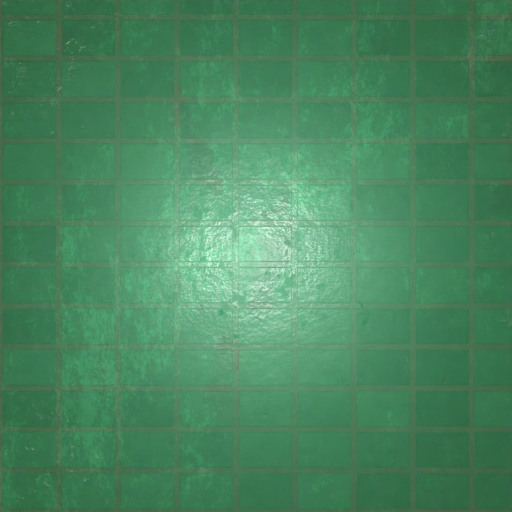}%
        \kern0.002551020\linewidth%
        \includegraphics[width=0.163265306\linewidth]{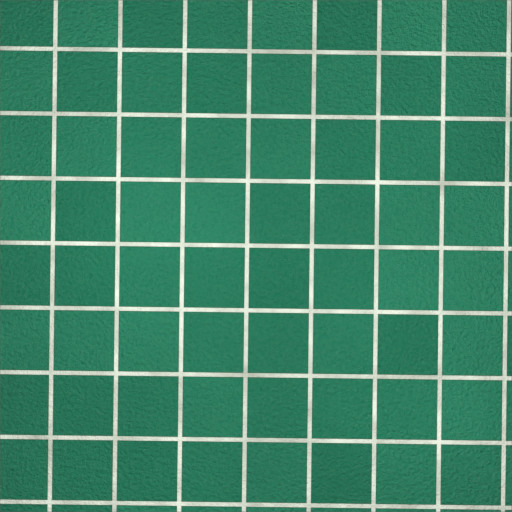}%
        \kern0.002551020\linewidth%
        \includegraphics[width=0.163265306\linewidth]{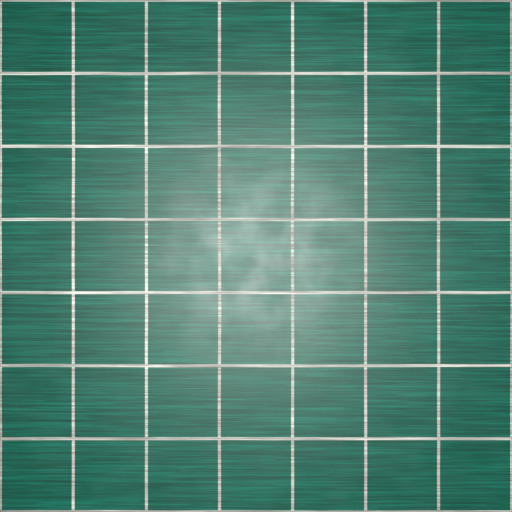}%
        \kern0.002551020\linewidth%
        \includegraphics[width=0.163265306\linewidth]{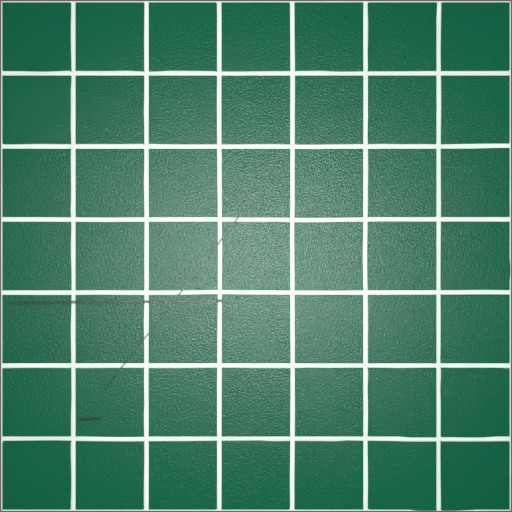}%
        \kern0.003826531\linewidth%
      }%
      \kern0.002551020\linewidth%
      \hbox{%
        \kern0.003826531\linewidth%
        \includegraphics[width=0.163265306\linewidth]{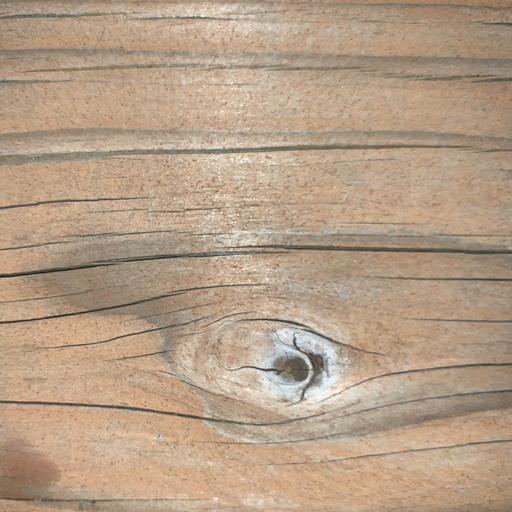}%
        \kern0.002551020\linewidth%
        \includegraphics[width=0.163265306\linewidth]{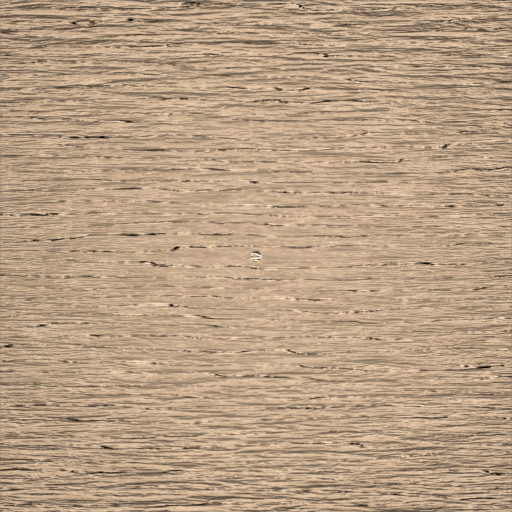}%
        \kern0.002551020\linewidth%
        \includegraphics[width=0.163265306\linewidth]{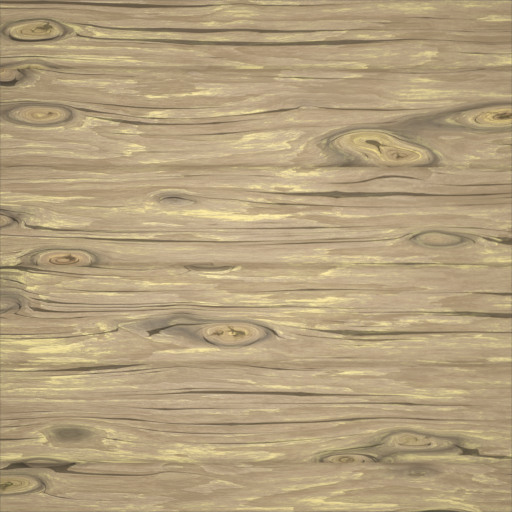}%
        \kern0.002551020\linewidth%
        \includegraphics[width=0.163265306\linewidth]{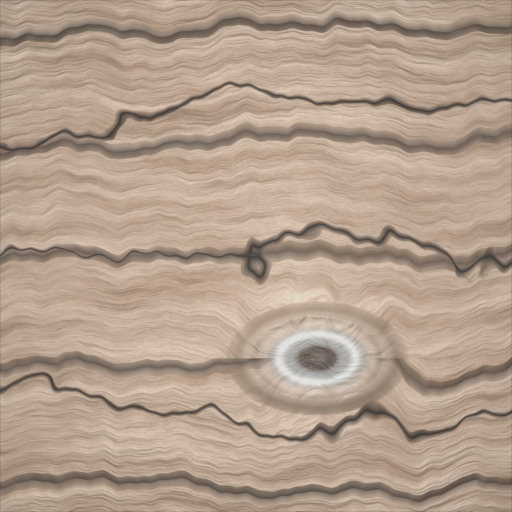}%
        \kern0.002551020\linewidth%
        \includegraphics[width=0.163265306\linewidth]{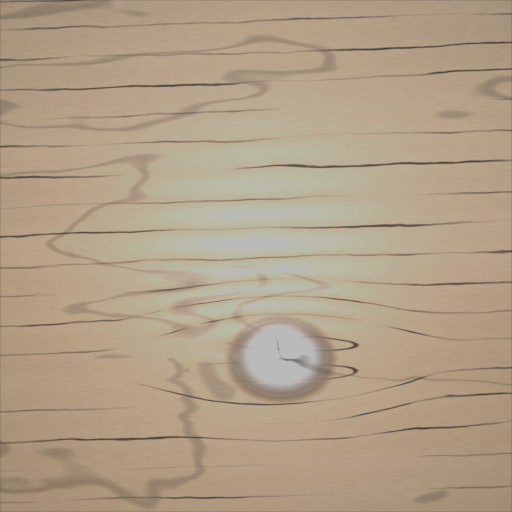}%
        \kern0.002551020\linewidth%
        \includegraphics[width=0.163265306\linewidth]{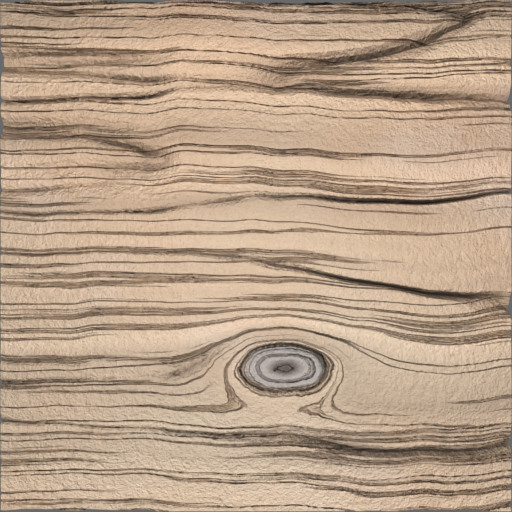}%
        \kern0.003826531\linewidth%
      }%
      \kern0.002551020\linewidth%
      \hbox{%
        \kern0.003826531\linewidth%
        \includegraphics[width=0.163265306\linewidth]{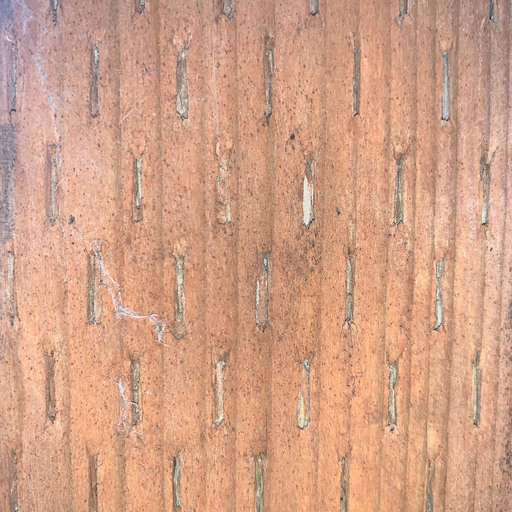}%
        \kern0.002551020\linewidth%
        \includegraphics[width=0.163265306\linewidth]{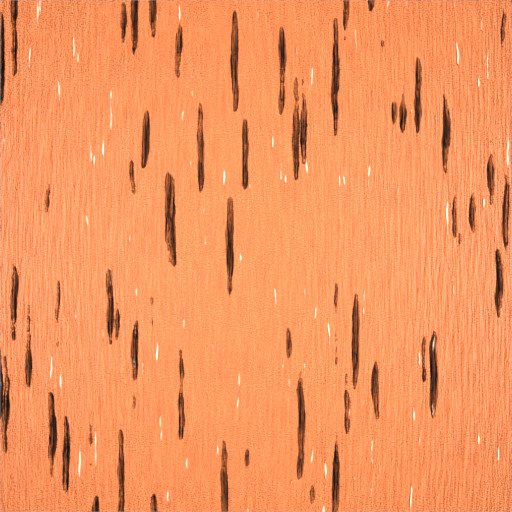}%
        \kern0.002551020\linewidth%
        \includegraphics[width=0.163265306\linewidth]{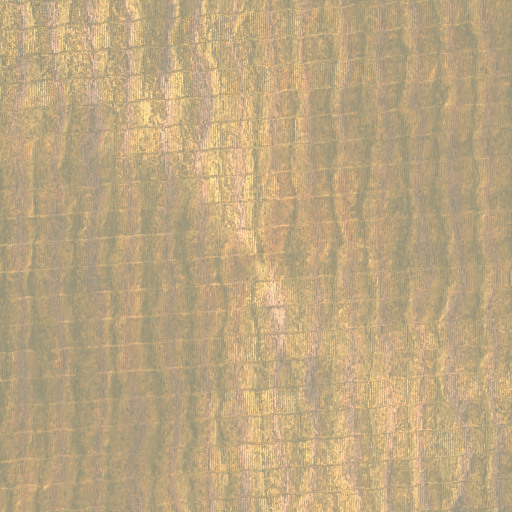}%
        \kern0.002551020\linewidth%
        \includegraphics[width=0.163265306\linewidth]{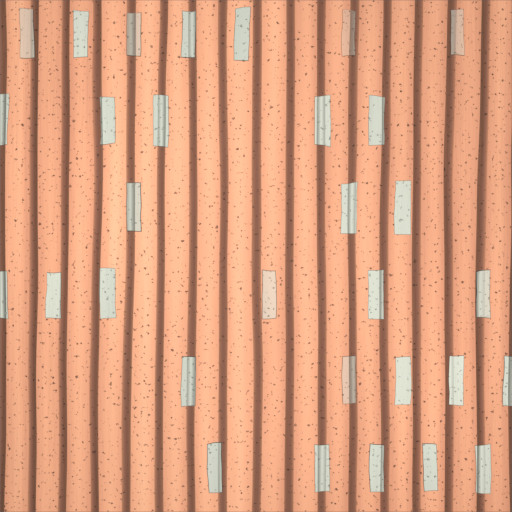}%
        \kern0.002551020\linewidth%
        \includegraphics[width=0.163265306\linewidth]{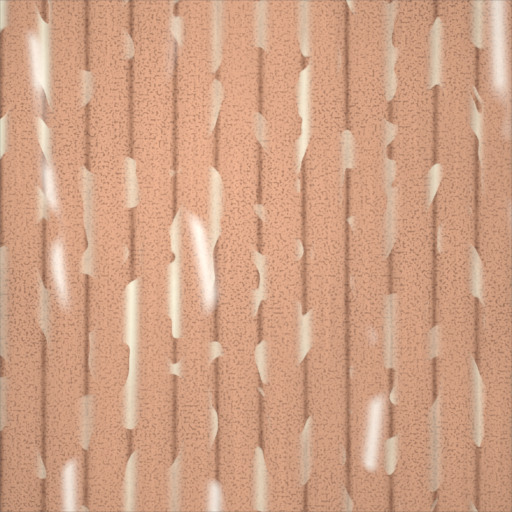}%
        \kern0.002551020\linewidth%
        \includegraphics[width=0.163265306\linewidth]{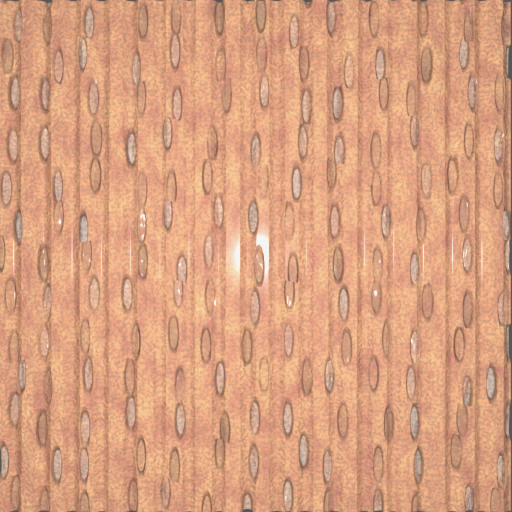}%
        \kern0.003826531\linewidth%
      }%
      \kern0.002551020\linewidth%
      \hbox{%
        \kern0.003826531\linewidth%
        \includegraphics[width=0.163265306\linewidth]{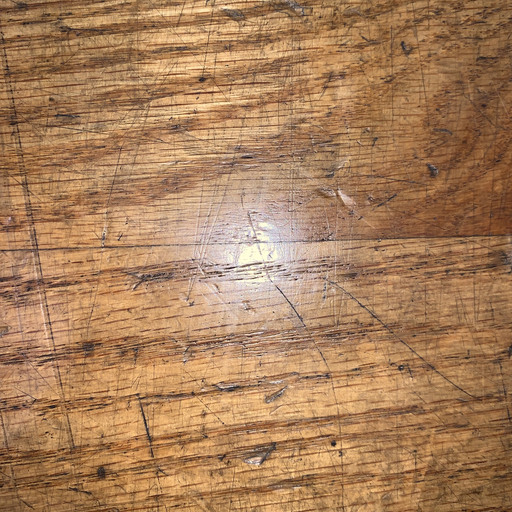}%
        \kern0.002551020\linewidth%
        \includegraphics[width=0.163265306\linewidth]{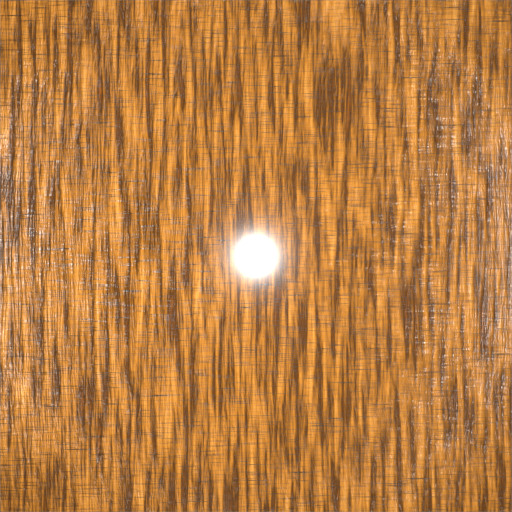}%
        \kern0.002551020\linewidth%
        \includegraphics[width=0.163265306\linewidth]{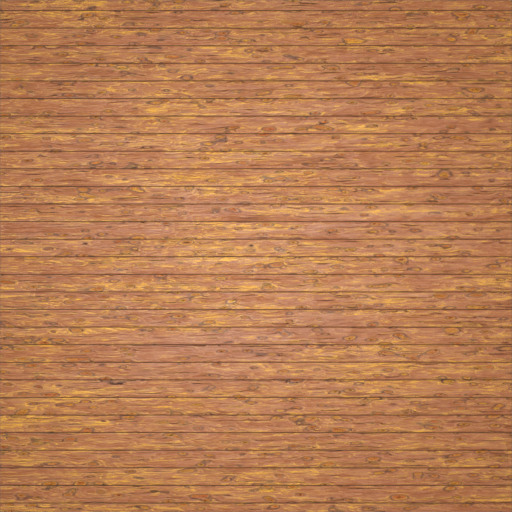}%
        \kern0.002551020\linewidth%
        \includegraphics[width=0.163265306\linewidth]{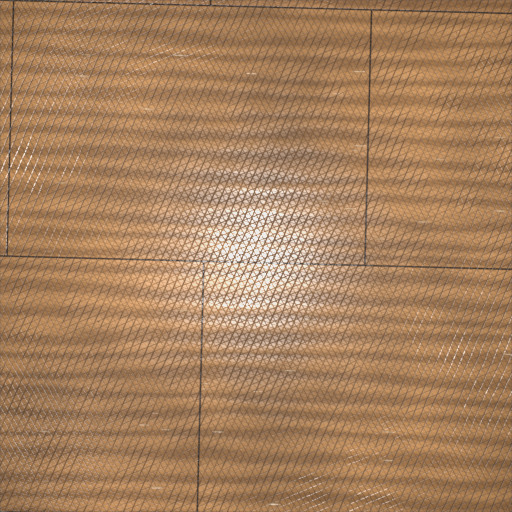}%
        \kern0.002551020\linewidth%
        \includegraphics[width=0.163265306\linewidth]{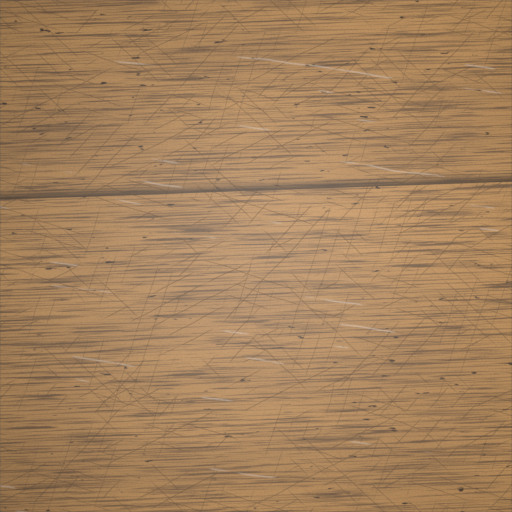}%
        \kern0.002551020\linewidth%
        \includegraphics[width=0.163265306\linewidth]{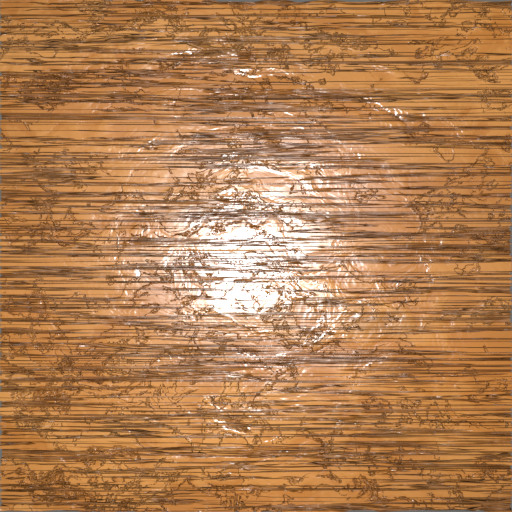}%
        \kern0.003826531\linewidth%
      }%
    }%
\end{minipage}

%% file: tables/matsynth_api_cost.tex
\begin{table}[!htbp]
  \centering
  \papertablestyle[\small]
  \begin{tabularx}{\linewidth}{@{}CCCC@{}}
    \toprule
    Material Apprentice & BlenderAlchemy & VIGA & \method\ (Ours) \\
    \midrule
    21.94 & 9.80 & 5.53 & 22.47 \\
    \bottomrule
  \end{tabularx}
  \caption{Average API cost per material on MatSynth (USD).}
  \label{tab:matsynth-api-cost}
\end{table}

%% file: tables/released_videoneumat_comparison.tex
\begin{table}[!htbp]
  \centering
  \papertablestyle[\footnotesize]
  \setlength{\tabcolsep}{1.2pt}
  \begin{tabularx}{\linewidth}{@{}c|l|CCCCC|C}
    \toprule
    Dataset & Method & {\fontsize{8}{9}\selectfont\mbox{LPIPS$\downarrow$}} & {\fontsize{8}{9}\selectfont\mbox{DreamSim$\downarrow$}} & {\fontsize{8}{9}\selectfont\mbox{Style loss$\downarrow$}} & {\fontsize{8}{9}\selectfont\mbox{SWD$\downarrow$}} & {\fontsize{8}{9}\selectfont\mbox{CLIP$\uparrow$}} & {\fontsize{8}{9}\selectfont\mbox{VLM judge$\uparrow$}} \\
    \midrule
    \multirow{5}{*}{VideoNeuMat} & Material Apprentice & 0.6306 & 0.4504 & 0.0589 & 0.1730 & 0.7967 & 4.27 \\
     & VLMaterial & 0.5706 & 0.4707 & \thirdscore{0.0412} & 0.1057 & 0.7995 & 3.41 \\
     & BlenderAlchemy & \secondscore{0.5016} & \secondscore{0.3224} & \secondscore{0.0390} & \secondscore{0.0700} & \secondscore{0.8332} & \secondscore{6.82} \\
     & VIGA & \thirdscore{0.5356} & \thirdscore{0.3706} & 0.0429 & \thirdscore{0.1021} & \thirdscore{0.8197} & \thirdscore{5.79} \\
     & \method\ (Ours) & \bestscore{0.3549} & \bestscore{0.2203} & \bestscore{0.0285} & \bestscore{0.0337} & \bestscore{0.8638} & \bestscore{8.17} \\
    \bottomrule
  \end{tabularx}
  \caption{Comparison on VideoNeuMat. The \colorbox{tablebest}{\strut best}, \colorbox{tablesecond}{\strut second-best}, and \colorbox{tablethird}{\strut third-best} values are highlighted.}
  \label{tab:videoneumat-comparison-diagnostic}
\end{table}

%% file: figures/qualitative/layouts/videoneumat_appendix_first_3.tex
\begin{minipage}{0.92\linewidth}
    \vbox{\offinterlineskip
      \input{figures/qualitative/layouts/comparison_header}%
      \hbox{%
        \kern0.003826531\linewidth%
        \includegraphics[width=0.163265306\linewidth]{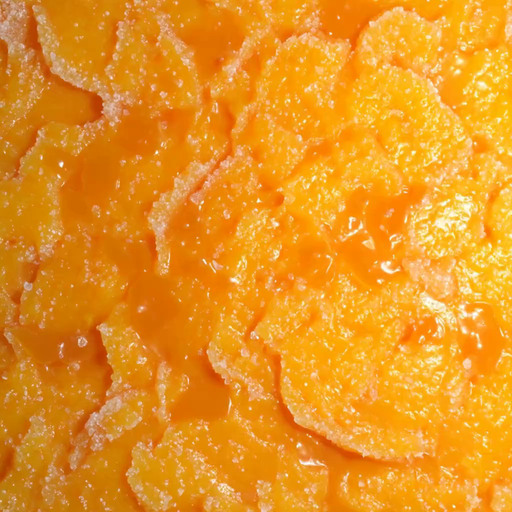}%
        \kern0.002551020\linewidth%
        \includegraphics[width=0.163265306\linewidth]{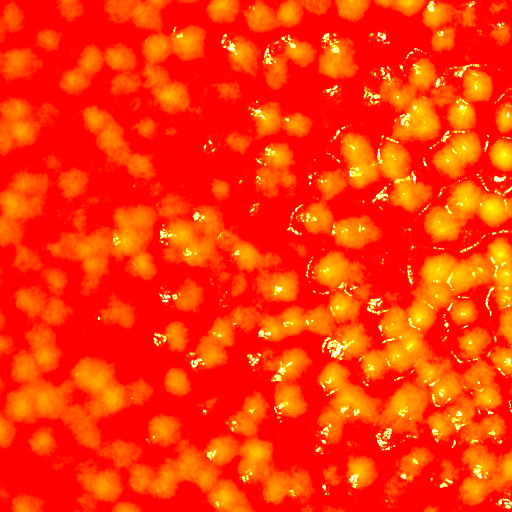}%
        \kern0.002551020\linewidth%
        \includegraphics[width=0.163265306\linewidth]{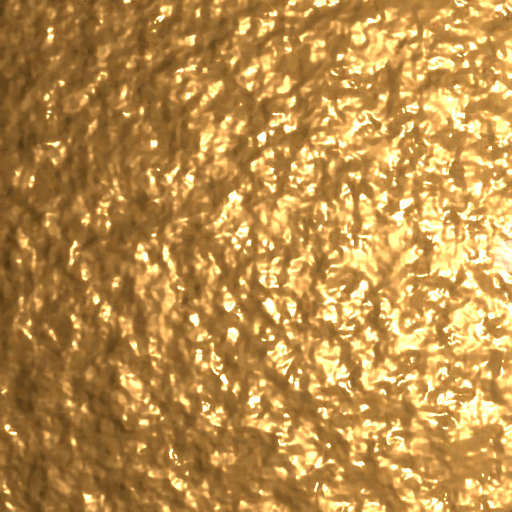}%
        \kern0.002551020\linewidth%
        \includegraphics[width=0.163265306\linewidth]{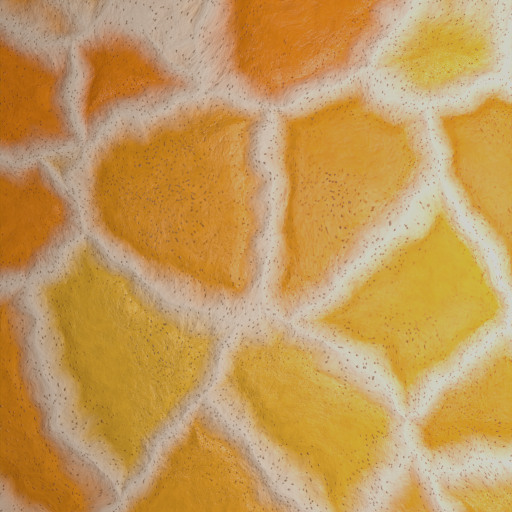}%
        \kern0.002551020\linewidth%
        \includegraphics[width=0.163265306\linewidth]{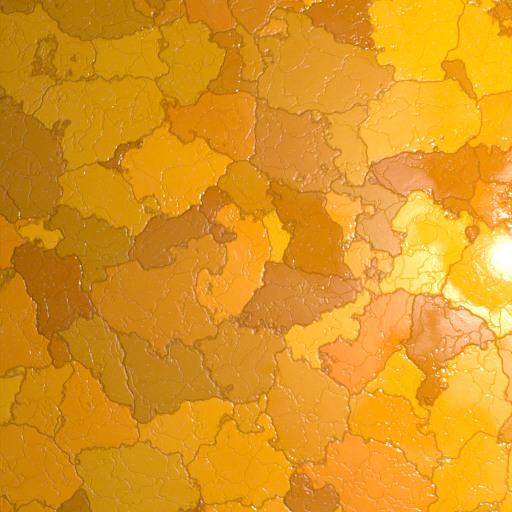}%
        \kern0.002551020\linewidth%
        \includegraphics[width=0.163265306\linewidth]{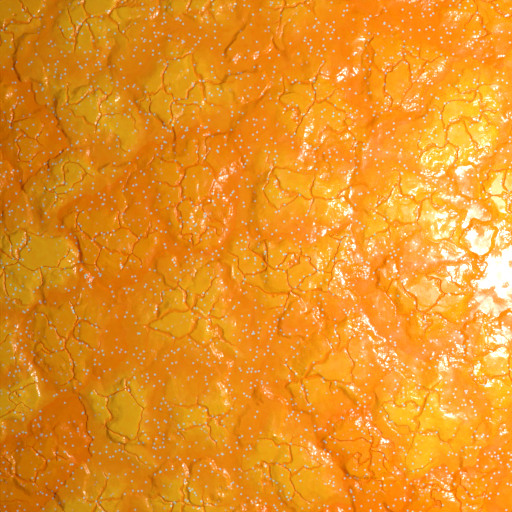}%
        \kern0.003826531\linewidth%
      }%
      \kern0.002551020\linewidth%
      \hbox{%
        \kern0.003826531\linewidth%
        \includegraphics[width=0.163265306\linewidth]{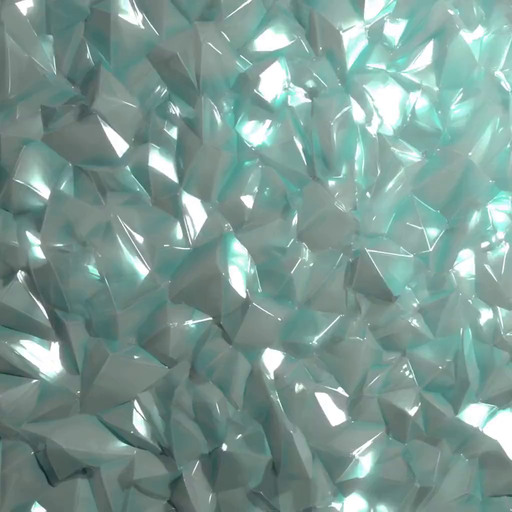}%
        \kern0.002551020\linewidth%
        \includegraphics[width=0.163265306\linewidth]{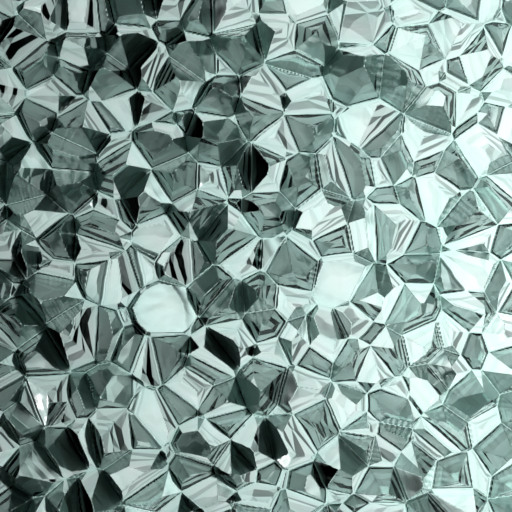}%
        \kern0.002551020\linewidth%
        \includegraphics[width=0.163265306\linewidth]{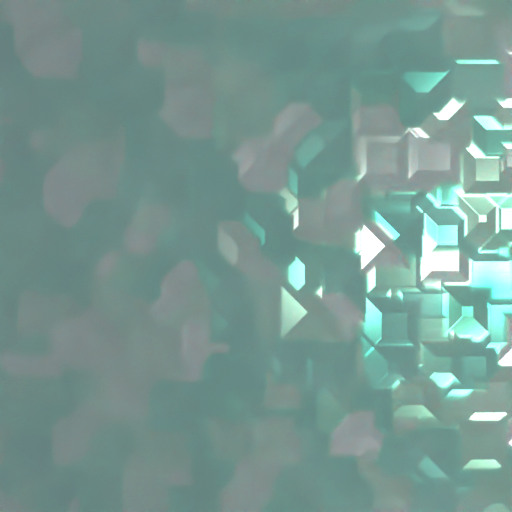}%
        \kern0.002551020\linewidth%
        \includegraphics[width=0.163265306\linewidth]{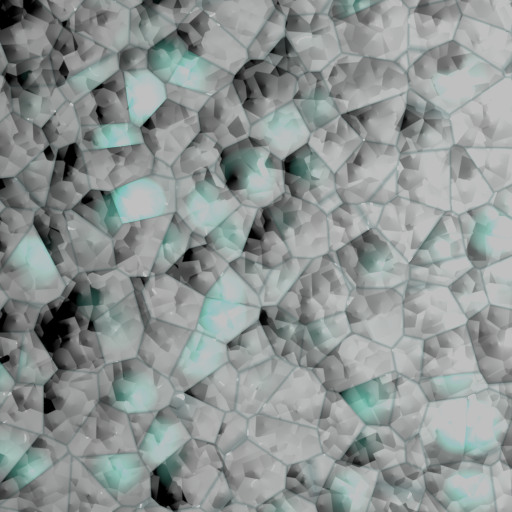}%
        \kern0.002551020\linewidth%
        \includegraphics[width=0.163265306\linewidth]{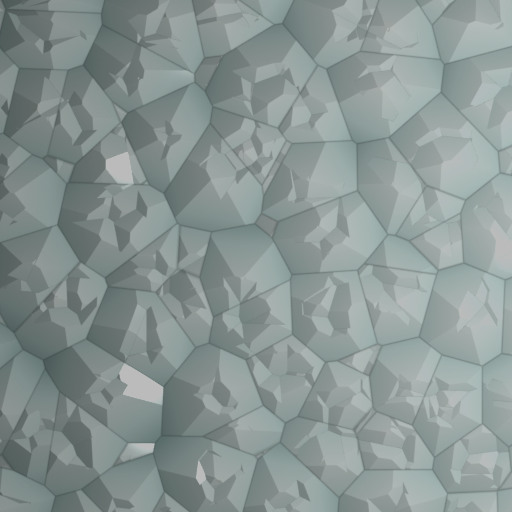}%
        \kern0.002551020\linewidth%
        \includegraphics[width=0.163265306\linewidth]{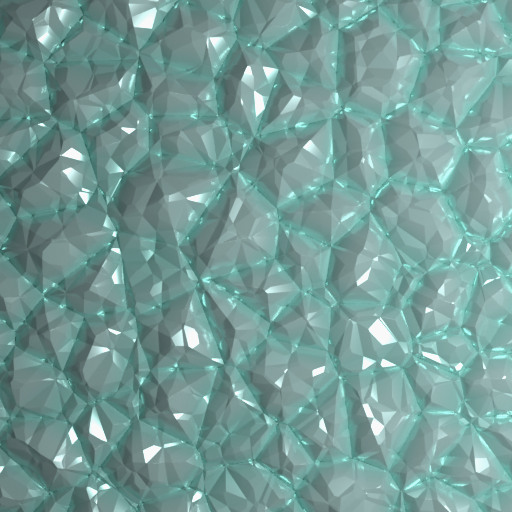}%
        \kern0.003826531\linewidth%
      }%
      \kern0.002551020\linewidth%
      \hbox{%
        \kern0.003826531\linewidth%
        \includegraphics[width=0.163265306\linewidth]{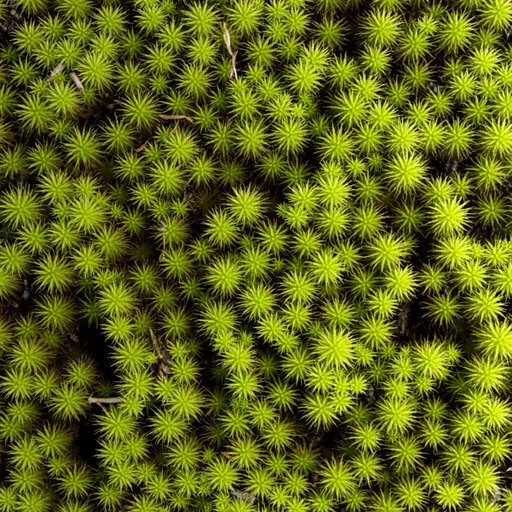}%
        \kern0.002551020\linewidth%
        \includegraphics[width=0.163265306\linewidth]{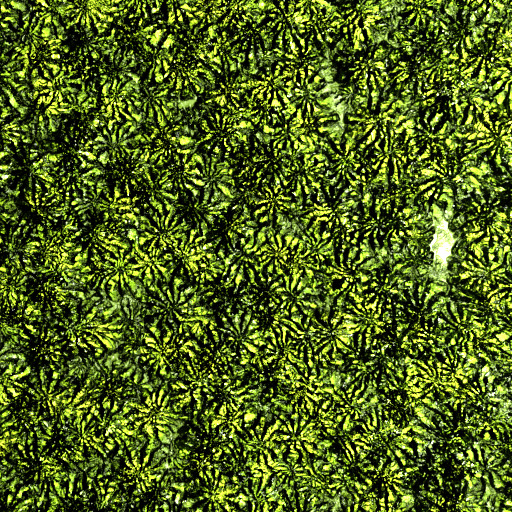}%
        \kern0.002551020\linewidth%
        \includegraphics[width=0.163265306\linewidth]{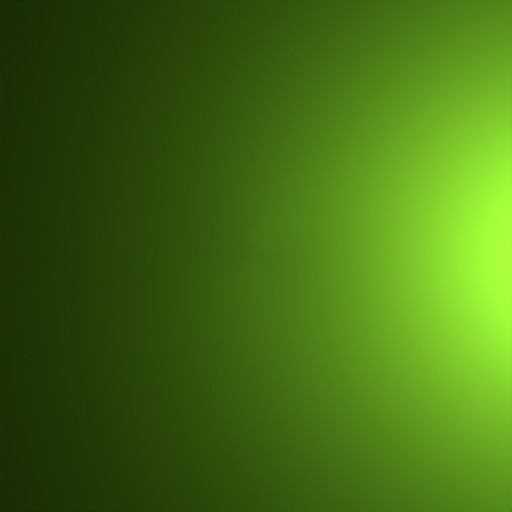}%
        \kern0.002551020\linewidth%
        \includegraphics[width=0.163265306\linewidth]{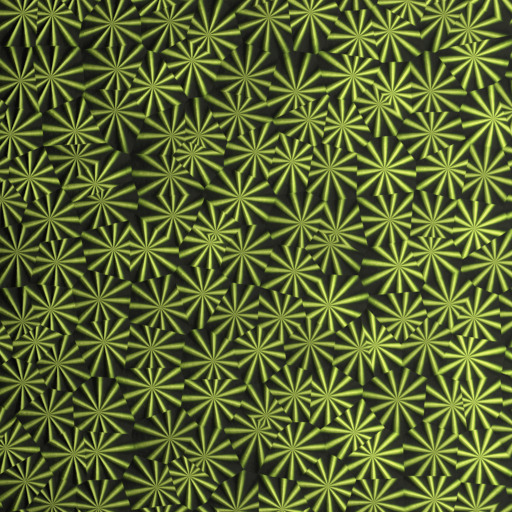}%
        \kern0.002551020\linewidth%
        \includegraphics[width=0.163265306\linewidth]{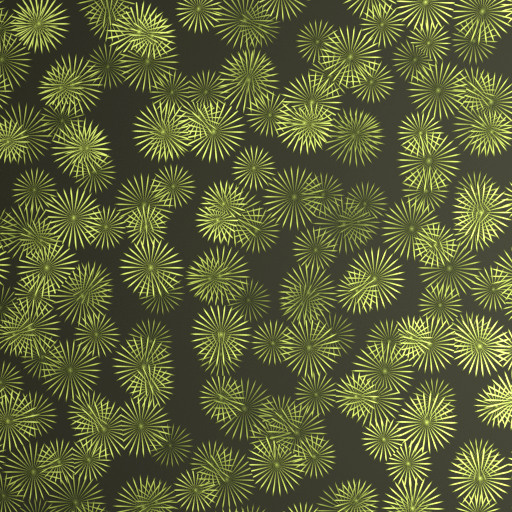}%
        \kern0.002551020\linewidth%
        \includegraphics[width=0.163265306\linewidth]{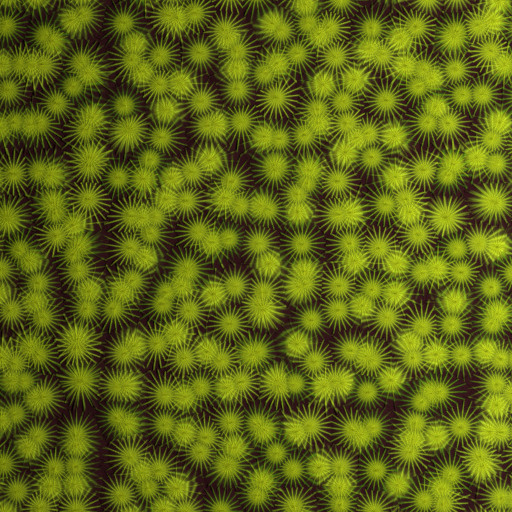}%
        \kern0.003826531\linewidth%
      }%
    }%
\end{minipage}

%% file: figures/qualitative/layouts/videoneumat_appendix_second_3.tex
\begin{minipage}{0.92\linewidth}
    \vbox{\offinterlineskip
      \input{figures/qualitative/layouts/comparison_header}%
      \hbox{%
        \kern0.003826531\linewidth%
        \includegraphics[width=0.163265306\linewidth]{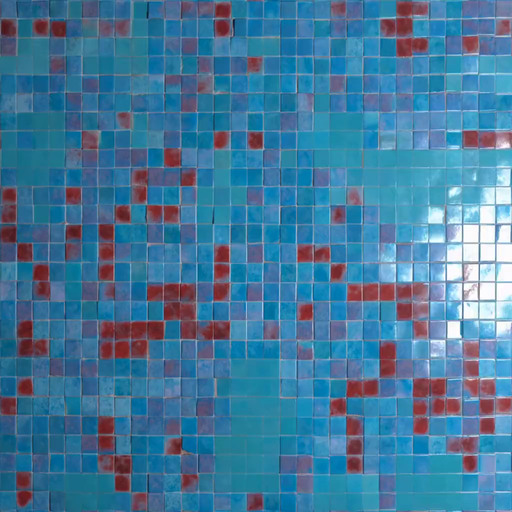}%
        \kern0.002551020\linewidth%
        \includegraphics[width=0.163265306\linewidth]{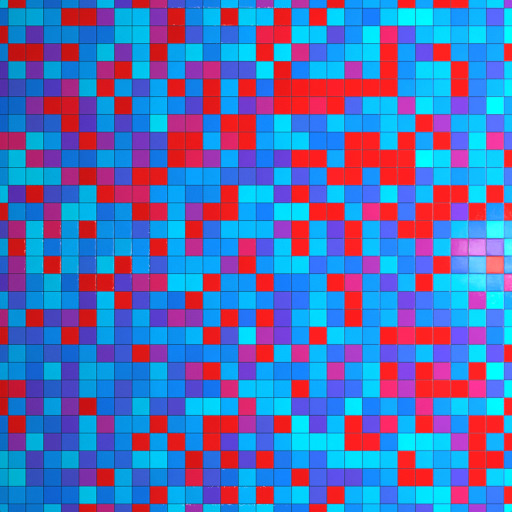}%
        \kern0.002551020\linewidth%
        \includegraphics[width=0.163265306\linewidth]{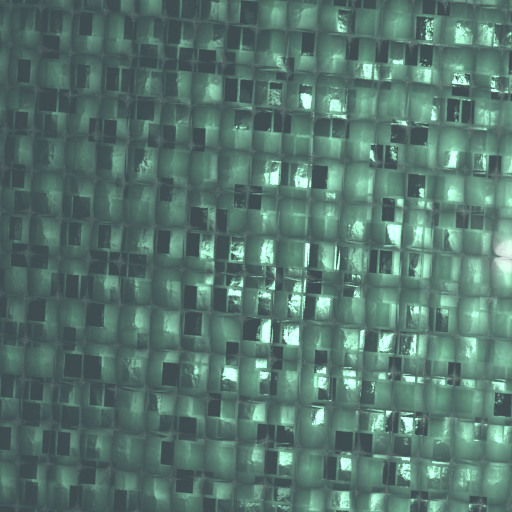}%
        \kern0.002551020\linewidth%
        \includegraphics[width=0.163265306\linewidth]{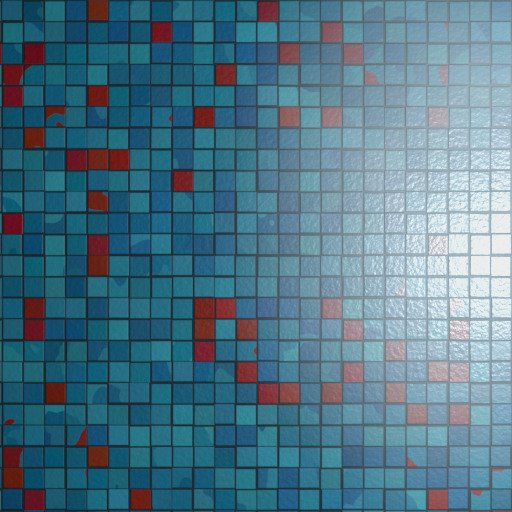}%
        \kern0.002551020\linewidth%
        \includegraphics[width=0.163265306\linewidth]{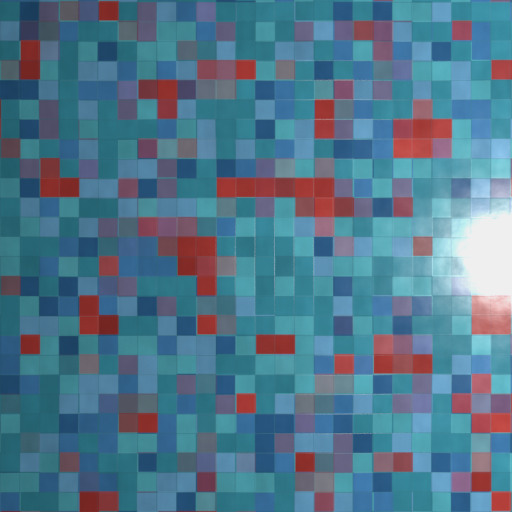}%
        \kern0.002551020\linewidth%
        \includegraphics[width=0.163265306\linewidth]{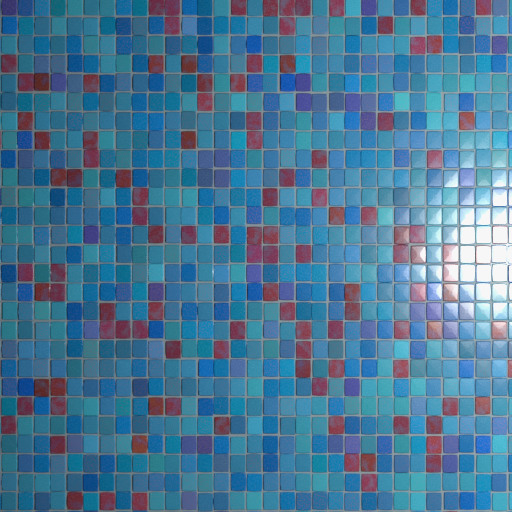}%
        \kern0.003826531\linewidth%
      }%
      \kern0.002551020\linewidth%
      \hbox{%
        \kern0.003826531\linewidth%
        \includegraphics[width=0.163265306\linewidth]{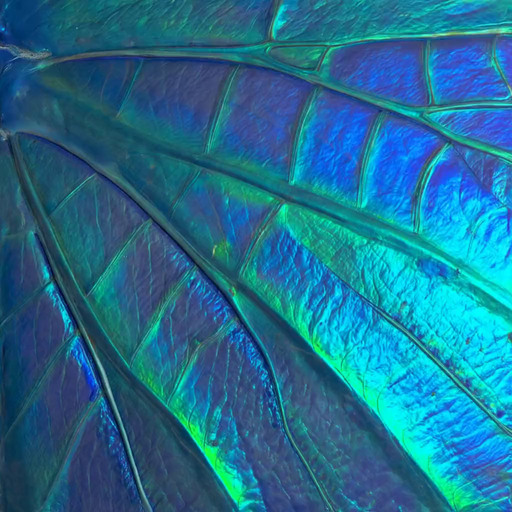}%
        \kern0.002551020\linewidth%
        \includegraphics[width=0.163265306\linewidth]{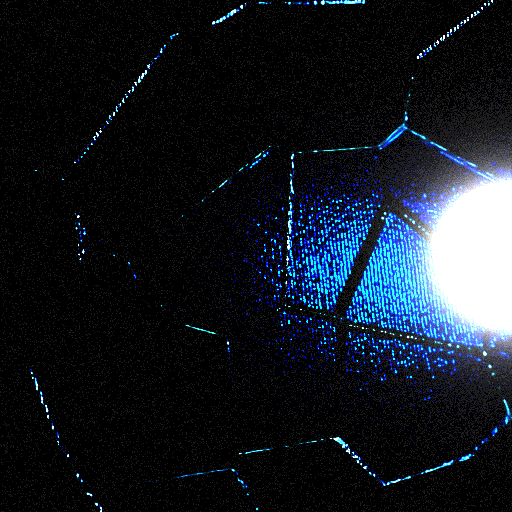}%
        \kern0.002551020\linewidth%
        \includegraphics[width=0.163265306\linewidth]{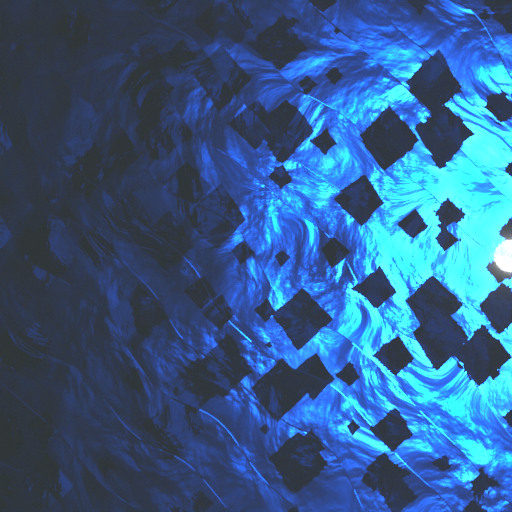}%
        \kern0.002551020\linewidth%
        \includegraphics[width=0.163265306\linewidth]{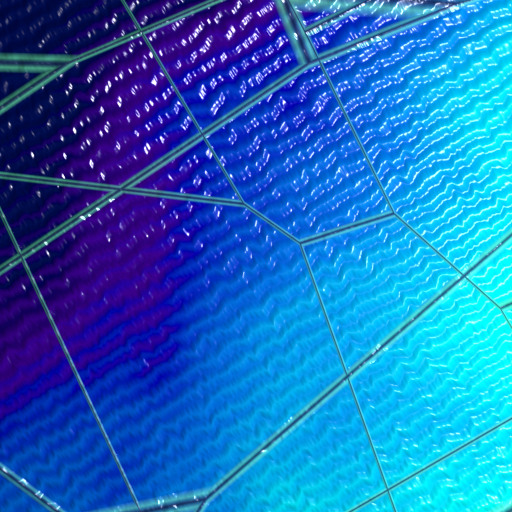}%
        \kern0.002551020\linewidth%
        \includegraphics[width=0.163265306\linewidth]{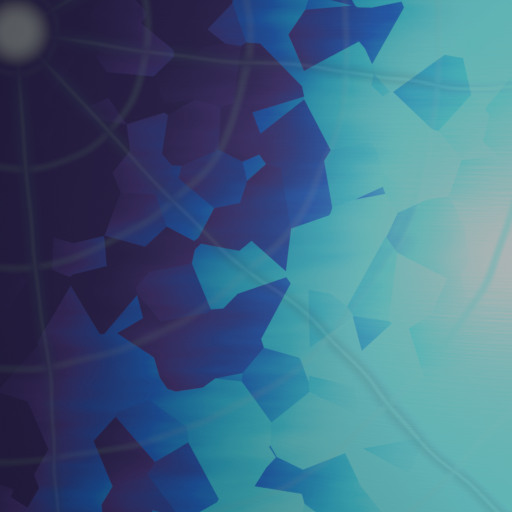}%
        \kern0.002551020\linewidth%
        \includegraphics[width=0.163265306\linewidth]{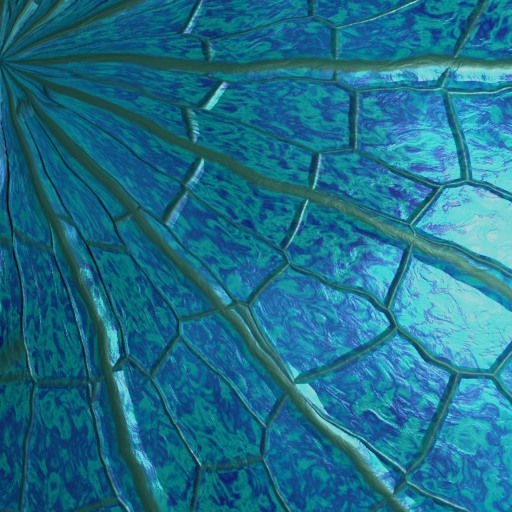}%
        \kern0.003826531\linewidth%
      }%
      \kern0.002551020\linewidth%
      \hbox{%
        \kern0.003826531\linewidth%
        \includegraphics[width=0.163265306\linewidth]{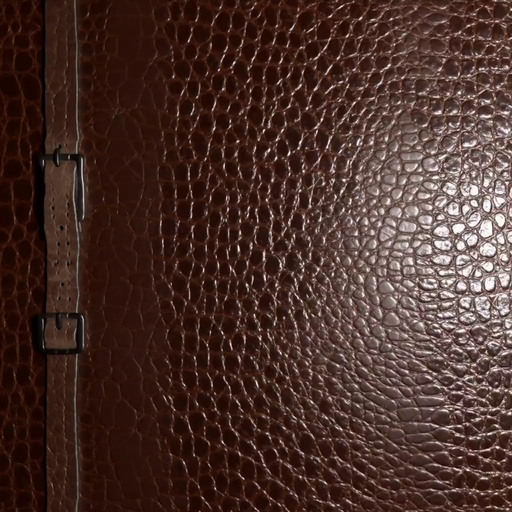}%
        \kern0.002551020\linewidth%
        \includegraphics[width=0.163265306\linewidth]{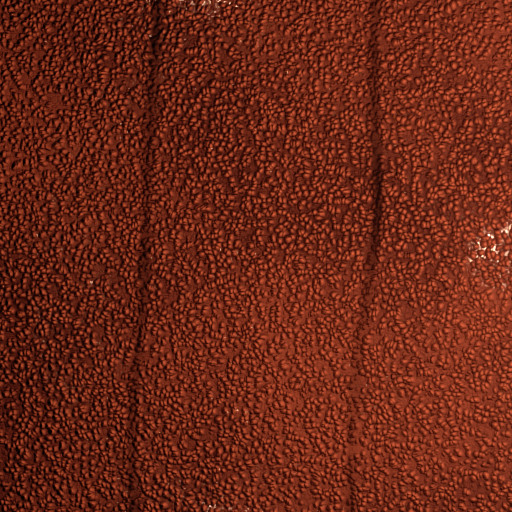}%
        \kern0.002551020\linewidth%
        \includegraphics[width=0.163265306\linewidth]{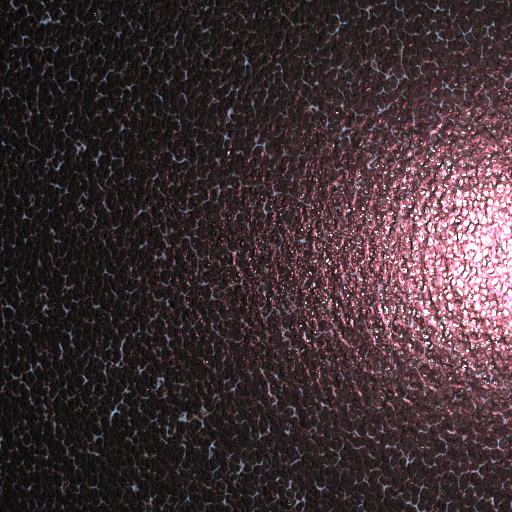}%
        \kern0.002551020\linewidth%
        \includegraphics[width=0.163265306\linewidth]{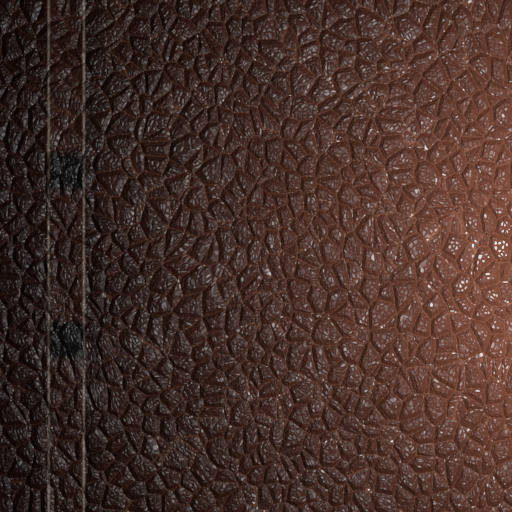}%
        \kern0.002551020\linewidth%
        \includegraphics[width=0.163265306\linewidth]{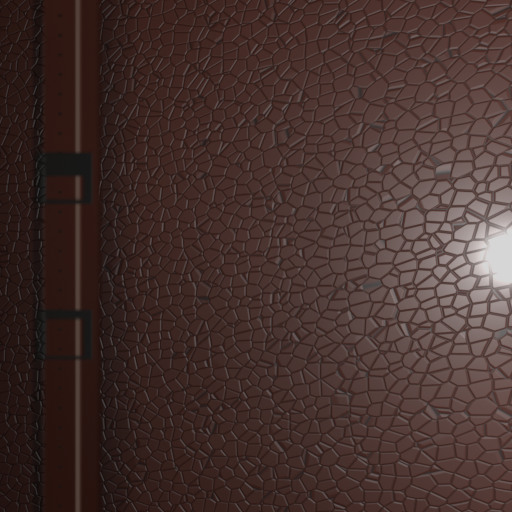}%
        \kern0.002551020\linewidth%
        \includegraphics[width=0.163265306\linewidth]{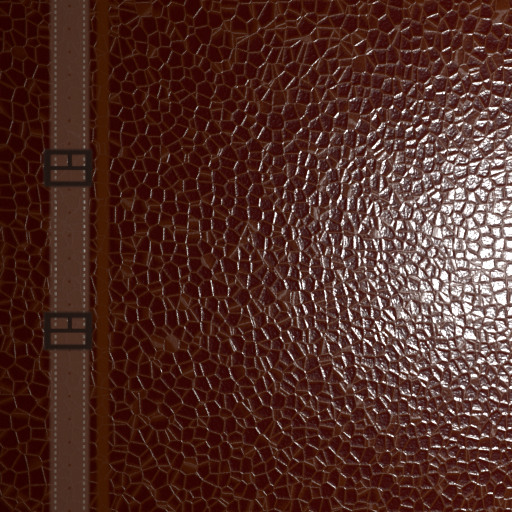}%
        \kern0.003826531\linewidth%
      }%
    }%
\end{minipage}

%% file: tables/released_videoneumat_ablation.tex
\begin{table}[!htbp]
  \centering
  \papertablestyle[\footnotesize]
  \setlength{\tabcolsep}{2pt}
  \begin{tabularx}{\linewidth}{@{}c|l|CCCCC}
    \toprule
    Dataset & Method & LPIPS$\downarrow$ & DreamSim$\downarrow$ & Style loss$\downarrow$ & SWD$\downarrow$ & CLIP$\uparrow$ \\
    \midrule
    \multirow{4}{*}{MatSynth-I2V} & Pure-Agent & 0.3507 & \bestscore{0.1498} & \secondscore{0.0175} & \secondscore{0.0282} & \bestscore{0.9288} \\
     & No diff-opt & \thirdscore{0.3466} & 0.1719 & 0.0193 & 0.0394 & 0.9237 \\
     & Post-opt & \secondscore{0.3339} & \thirdscore{0.1665} & \thirdscore{0.0182} & \thirdscore{0.0310} & \thirdscore{0.9245} \\
     & \method\ (Full) & \bestscore{0.3001} & \secondscore{0.1590} & \bestscore{0.0170} & \bestscore{0.0223} & \secondscore{0.9270} \\
    \midrule
    \multirow{5}{*}{VideoNeuMat} & Pure-Agent & 0.4328 & \thirdscore{0.2364} & 0.0311 & 0.0443 & 0.8561 \\
     & Single input & \secondscore{0.3702} & \secondscore{0.2354} & \secondscore{0.0289} & \secondscore{0.0369} & \thirdscore{0.8571} \\
     & No diff-opt & 0.4155 & 0.2601 & 0.0331 & 0.0543 & 0.8544 \\
     & Post-opt & \thirdscore{0.3945} & 0.2397 & \thirdscore{0.0305} & \thirdscore{0.0418} & \secondscore{0.8595} \\
     & \method\ (Full) & \bestscore{0.3549} & \bestscore{0.2203} & \bestscore{0.0285} & \bestscore{0.0337} & \bestscore{0.8638} \\
    \bottomrule
  \end{tabularx}
  \caption{Ablation on MatSynth-I2V and VideoNeuMat. The \colorbox{tablebest}{\strut best}, \colorbox{tablesecond}{\strut second-best}, and \colorbox{tablethird}{\strut third-best} values within each dataset are highlighted.}
  \label{tab:videoneumat-ablation-diagnostic}
\end{table}

%% file: figures/qualitative/layouts/ablation_appendix_videoneumat_2.tex
\begingroup
\newcommand{\nativeheader}[1]{%
  \parbox[c][0.041454082\linewidth][c]{0.163265306\linewidth}{%
    \centering\fontsize{8}{8}\selectfont #1\par}}%
\begin{minipage}{\linewidth}
  \makebox[\linewidth][c]{%
    \vbox{\offinterlineskip
      \hbox{%
        \parbox[c][0.019132653\linewidth][c]{\linewidth}{\centering\fontsize{7}{7}\selectfont VideoNeuMat\par}%
      }%
      \hbox{%
        \kern0.003826531\linewidth%
        \nativeheader{Generated\\frame 0}%
        \kern0.002551020\linewidth%
        \nativeheader{Single\\input}%
        \kern0.002551020\linewidth%
        \nativeheader{Pure-Agent}%
        \kern0.002551020\linewidth%
        \nativeheader{No diff-opt}%
        \kern0.002551020\linewidth%
        \nativeheader{Post-opt}%
        \kern0.002551020\linewidth%
        \nativeheader{Full}%
        \kern0.003826531\linewidth%
      }%
      \hbox{%
        \kern0.003826531\linewidth%
        \includegraphics[width=0.163265306\linewidth]{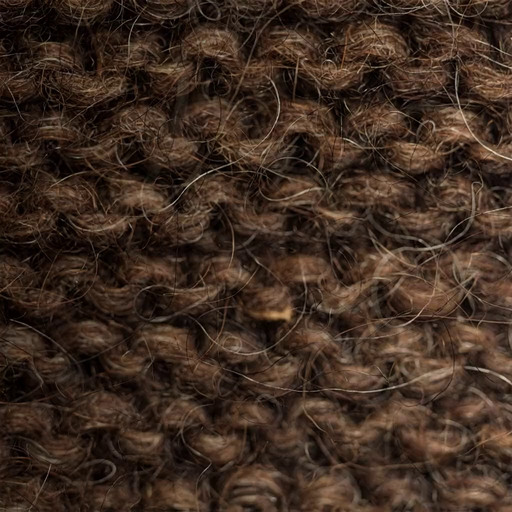}%
        \kern0.002551020\linewidth%
        \includegraphics[width=0.163265306\linewidth]{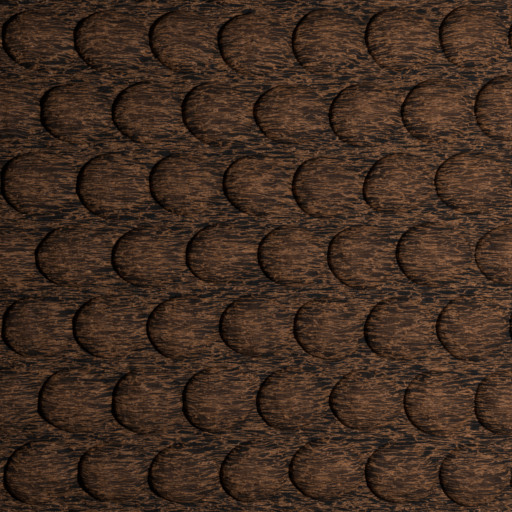}%
        \kern0.002551020\linewidth%
        \includegraphics[width=0.163265306\linewidth]{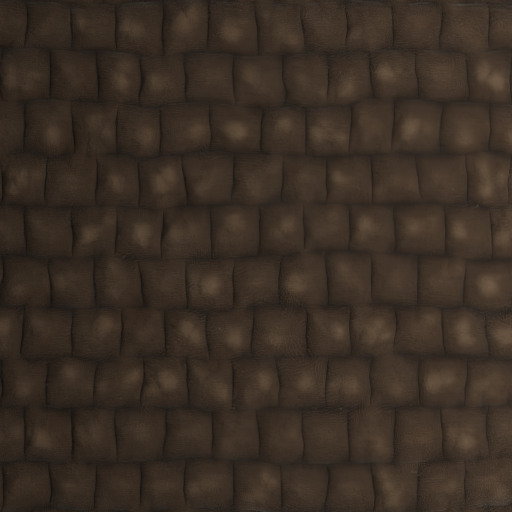}%
        \kern0.002551020\linewidth%
        \includegraphics[width=0.163265306\linewidth]{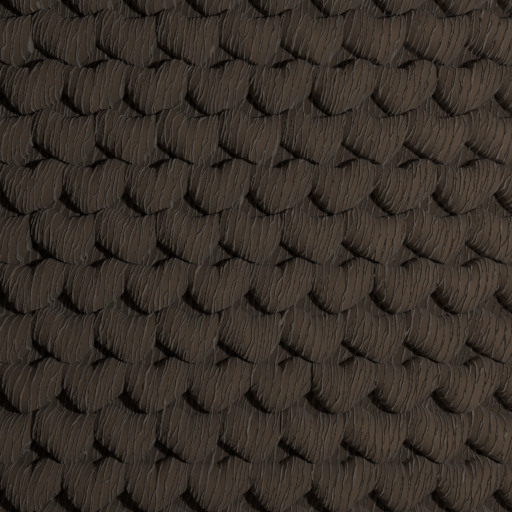}%
        \kern0.002551020\linewidth%
        \includegraphics[width=0.163265306\linewidth]{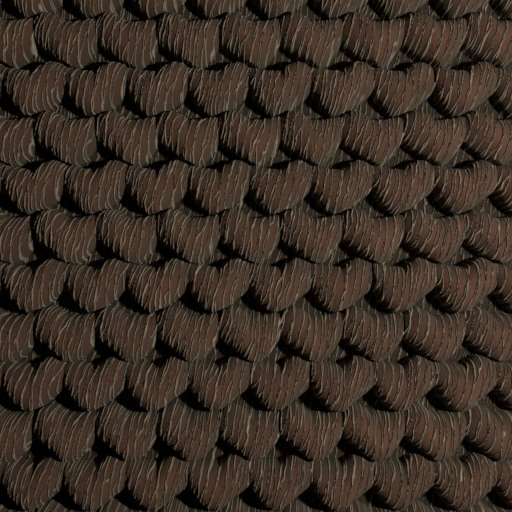}%
        \kern0.002551020\linewidth%
        \includegraphics[width=0.163265306\linewidth]{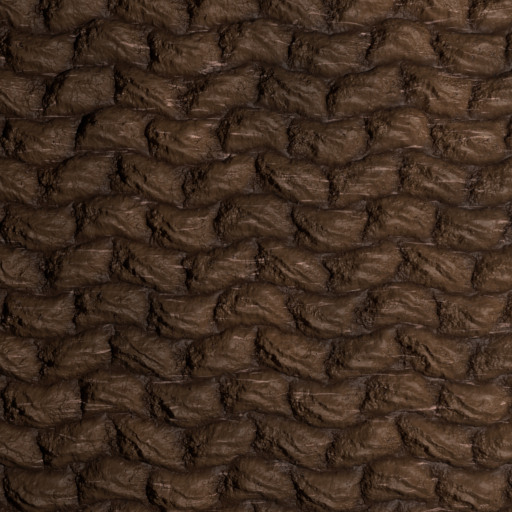}%
        \kern0.003826531\linewidth%
      }%
      \kern0.002551020\linewidth%
      \hbox{%
        \kern0.003826531\linewidth%
        \includegraphics[width=0.163265306\linewidth]{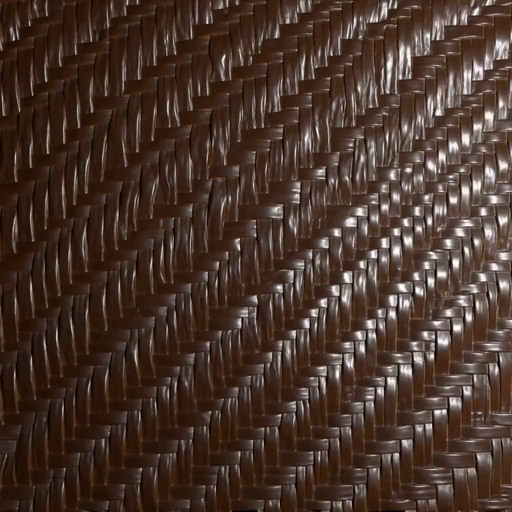}%
        \kern0.002551020\linewidth%
        \includegraphics[width=0.163265306\linewidth]{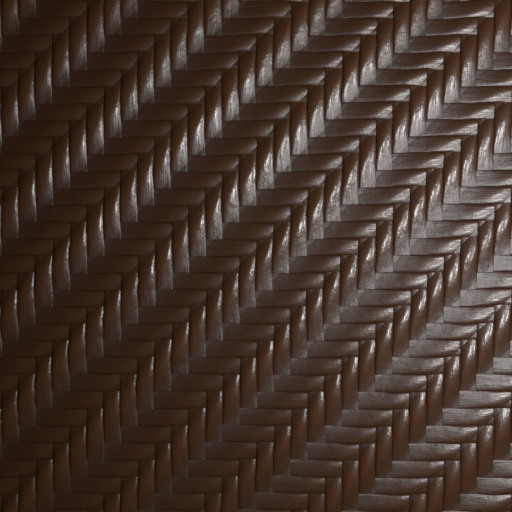}%
        \kern0.002551020\linewidth%
        \includegraphics[width=0.163265306\linewidth]{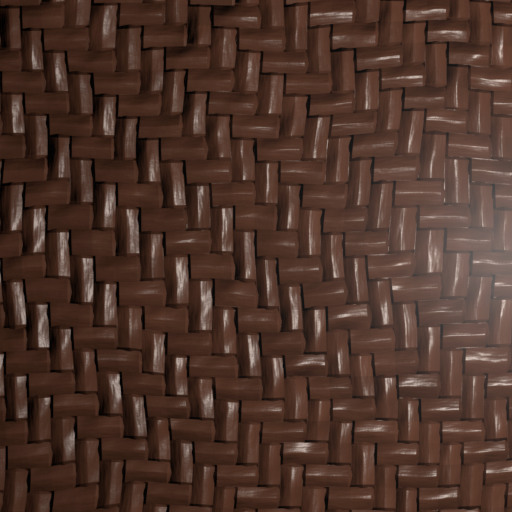}%
        \kern0.002551020\linewidth%
        \includegraphics[width=0.163265306\linewidth]{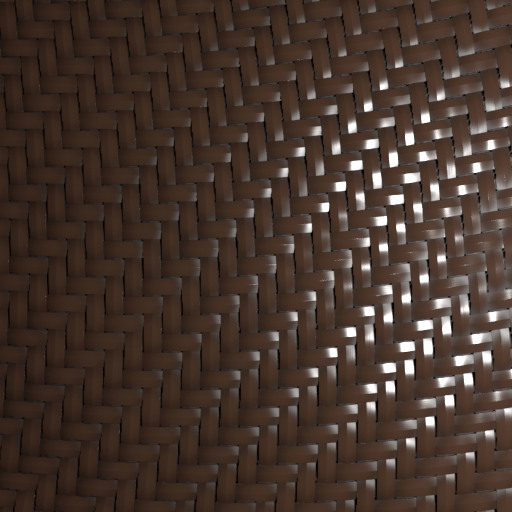}%
        \kern0.002551020\linewidth%
        \includegraphics[width=0.163265306\linewidth]{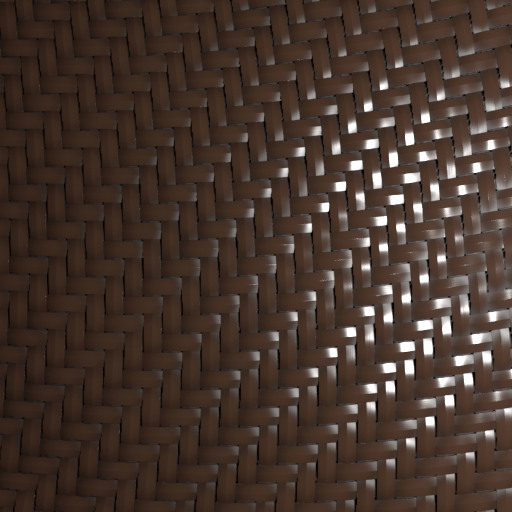}%
        \kern0.002551020\linewidth%
        \includegraphics[width=0.163265306\linewidth]{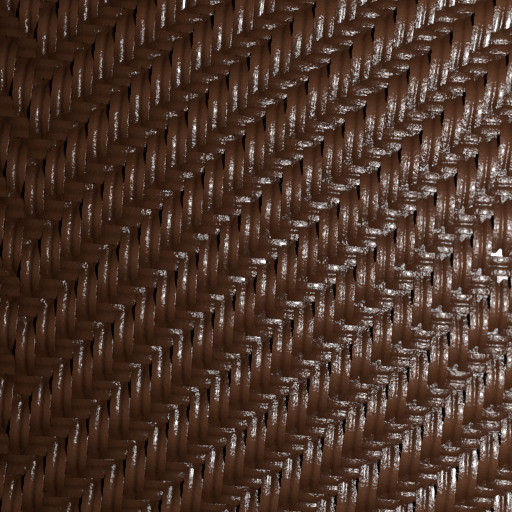}%
        \kern0.003826531\linewidth%
      }%
      \kern0.003826531\linewidth%
    }%
  }
\end{minipage}
\endgroup

%% file: figures/qualitative/layouts/ablation_appendix_matsynth_i2v_2.tex
\begingroup
\newcommand{\nativeheader}[1]{%
  \parbox[c][0.041454082\linewidth][c]{0.163265306\linewidth}{%
    \centering\fontsize{8}{8}\selectfont #1\par}}%
\begin{minipage}{\linewidth}
  \makebox[\linewidth][c]{%
    \vbox{\offinterlineskip
      \hbox{%
        \parbox[c][0.019132653\linewidth][c]{\linewidth}{\centering\fontsize{7}{7}\selectfont MatSynth-I2V\par}%
      }%
      \hbox{%
        \kern0.003826531\linewidth%
        \nativeheader{Source GT}%
        \kern0.002551020\linewidth%
        \nativeheader{Single\\input}%
        \kern0.002551020\linewidth%
        \nativeheader{Pure-Agent}%
        \kern0.002551020\linewidth%
        \nativeheader{No diff-opt}%
        \kern0.002551020\linewidth%
        \nativeheader{Post-opt}%
        \kern0.002551020\linewidth%
        \nativeheader{Full}%
        \kern0.003826531\linewidth%
      }%
      \hbox{%
        \kern0.003826531\linewidth%
        \includegraphics[width=0.163265306\linewidth]{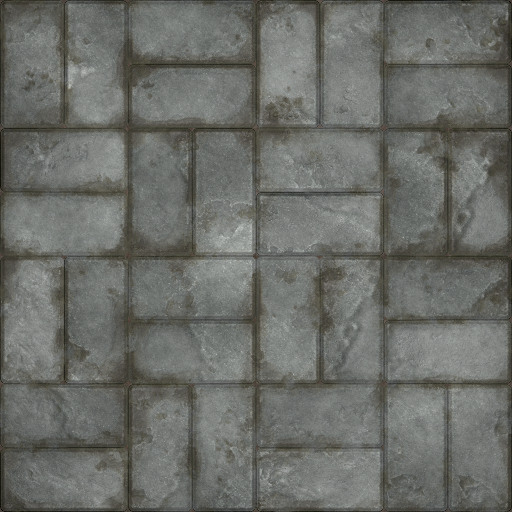}%
        \kern0.002551020\linewidth%
        \includegraphics[width=0.163265306\linewidth]{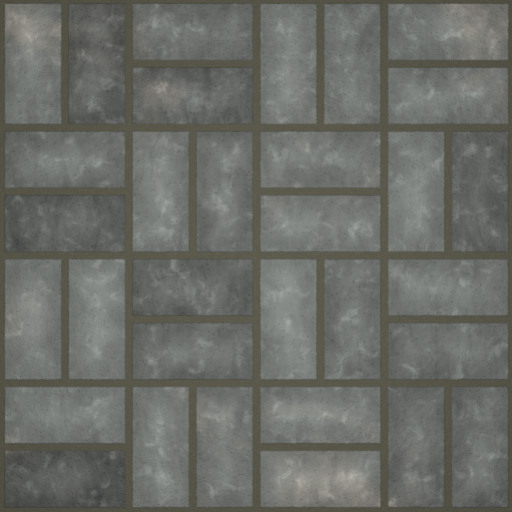}%
        \kern0.002551020\linewidth%
        \includegraphics[width=0.163265306\linewidth]{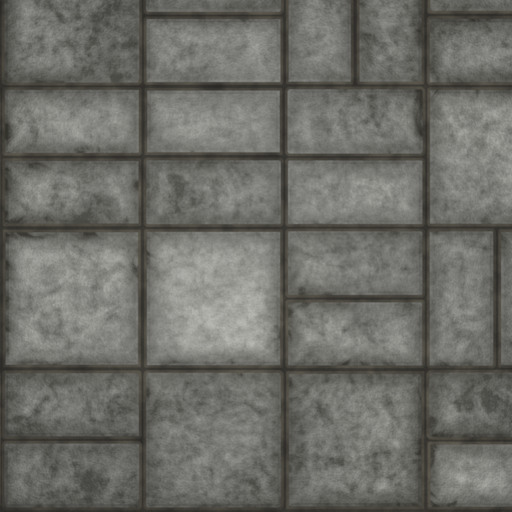}%
        \kern0.002551020\linewidth%
        \includegraphics[width=0.163265306\linewidth]{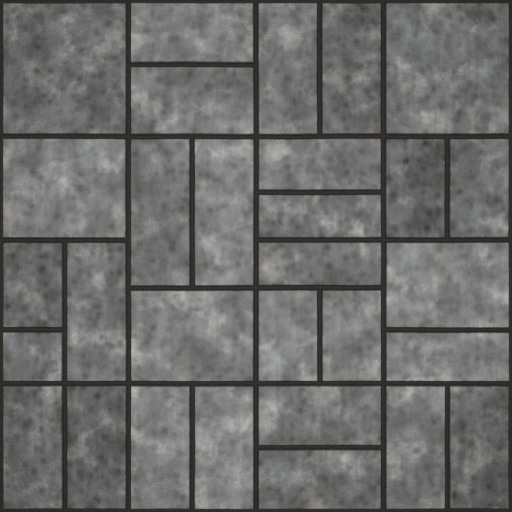}%
        \kern0.002551020\linewidth%
        \includegraphics[width=0.163265306\linewidth]{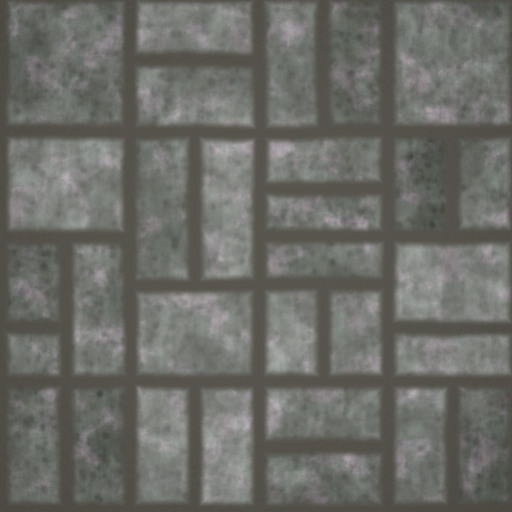}%
        \kern0.002551020\linewidth%
        \includegraphics[width=0.163265306\linewidth]{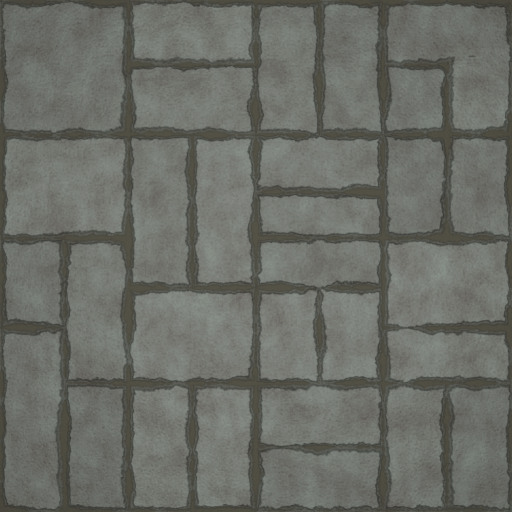}%
        \kern0.003826531\linewidth%
      }%
      \kern0.002551020\linewidth%
      \hbox{%
        \kern0.003826531\linewidth%
        \includegraphics[width=0.163265306\linewidth]{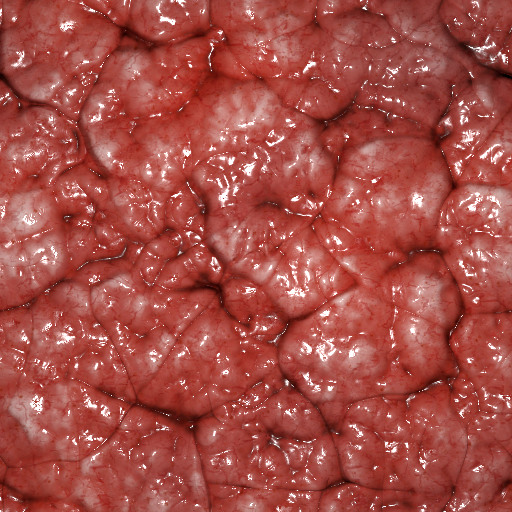}%
        \kern0.002551020\linewidth%
        \includegraphics[width=0.163265306\linewidth]{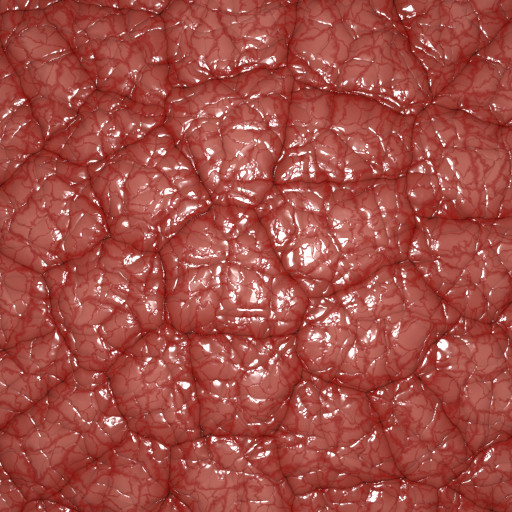}%
        \kern0.002551020\linewidth%
        \includegraphics[width=0.163265306\linewidth]{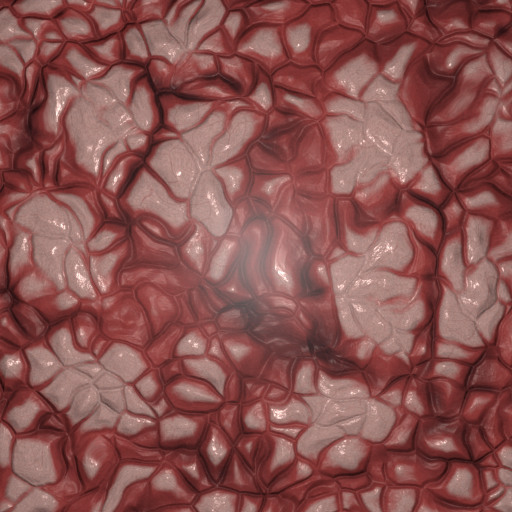}%
        \kern0.002551020\linewidth%
        \includegraphics[width=0.163265306\linewidth]{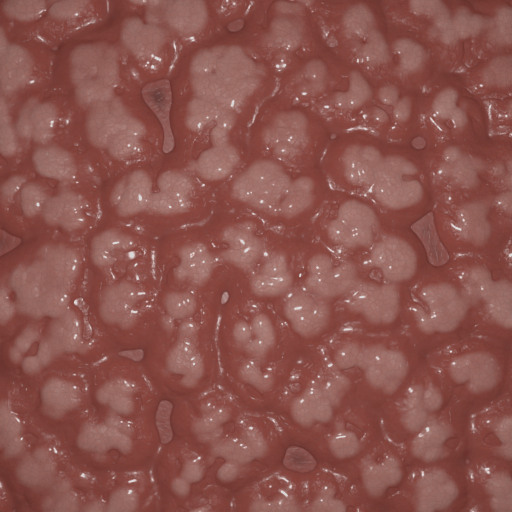}%
        \kern0.002551020\linewidth%
        \includegraphics[width=0.163265306\linewidth]{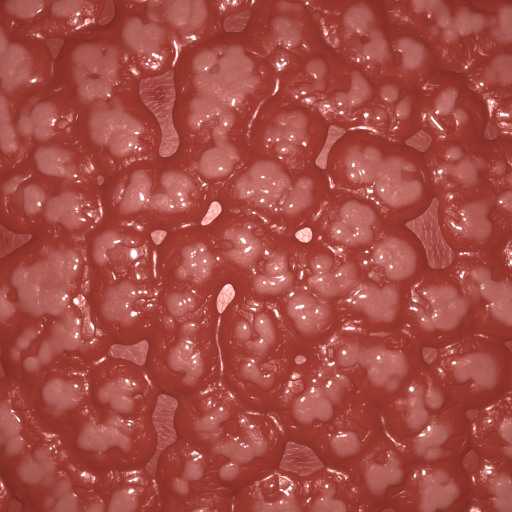}%
        \kern0.002551020\linewidth%
        \includegraphics[width=0.163265306\linewidth]{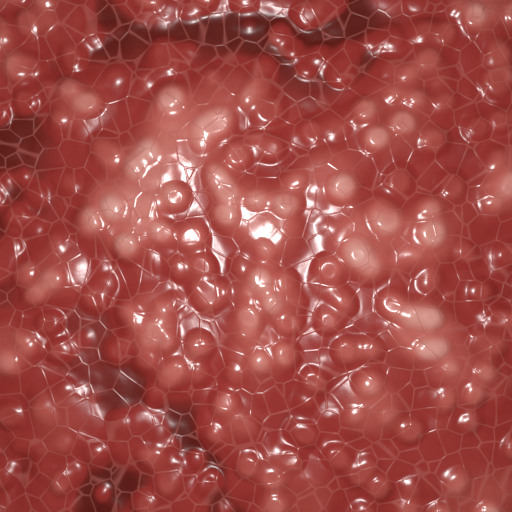}%
        \kern0.003826531\linewidth%
      }%
      \kern0.003826531\linewidth%
    }%
  }
\end{minipage}
\endgroup

%% file: tables/released_matsynth_oracle.tex
\begin{table}[!htbp]
  \centering
  \papertablestyle[\footnotesize]
  \setlength{\tabcolsep}{2pt}
  \begin{tabularx}{\linewidth}{@{}l|CCCCC}
    \toprule
    Method & LPIPS$\downarrow$ & DreamSim$\downarrow$ & Style loss$\downarrow$ & SWD$\downarrow$ & CLIP$\uparrow$ \\
    \midrule
    Pure-Agent & \thirdscore{0.2993} & \bestscore{0.1186} & \secondscore{0.0163} & \secondscore{0.0236} & \bestscore{0.9460} \\
    No diff-opt & 0.3097 & 0.1531 & 0.0192 & 0.0358 & 0.9362 \\
    Post-opt & \secondscore{0.2953} & \thirdscore{0.1384} & \thirdscore{0.0180} & \thirdscore{0.0266} & \thirdscore{0.9383} \\
    \method\ (Full) & \bestscore{0.2568} & \secondscore{0.1246} & \bestscore{0.0156} & \bestscore{0.0199} & \secondscore{0.9399} \\
    \bottomrule
  \end{tabularx}
  \caption{Ablation on MatSynth Oracle. The \colorbox{tablebest}{\strut best}, \colorbox{tablesecond}{\strut second-best}, and \colorbox{tablethird}{\strut third-best} values are highlighted.}
  \label{tab:matsynth-oracle-results}
\end{table}

%% file: figures/qualitative/layouts/ablation_oracle_3.tex
\begingroup
\newcommand{\nativeheader}[1]{%
  \parbox[c][0.041454082\linewidth][c]{0.163265306\linewidth}{%
    \centering\fontsize{8}{8}\selectfont #1\par}}%
\begin{minipage}{\linewidth}
  \makebox[\linewidth][c]{%
    \vbox{\offinterlineskip
      \hbox{%
        \parbox[c][0.019132653\linewidth][c]{\linewidth}{\centering\fontsize{7}{7}\selectfont MatSynth Oracle\par}%
      }%
      \hbox{%
        \kern0.003826531\linewidth%
        \nativeheader{Source GT}%
        \kern0.002551020\linewidth%
        \nativeheader{Single\\input}%
        \kern0.002551020\linewidth%
        \nativeheader{Pure-Agent}%
        \kern0.002551020\linewidth%
        \nativeheader{No diff-opt}%
        \kern0.002551020\linewidth%
        \nativeheader{Post-opt}%
        \kern0.002551020\linewidth%
        \nativeheader{Full}%
        \kern0.003826531\linewidth%
      }%
      \hbox{%
        \kern0.003826531\linewidth%
        \includegraphics[width=0.163265306\linewidth]{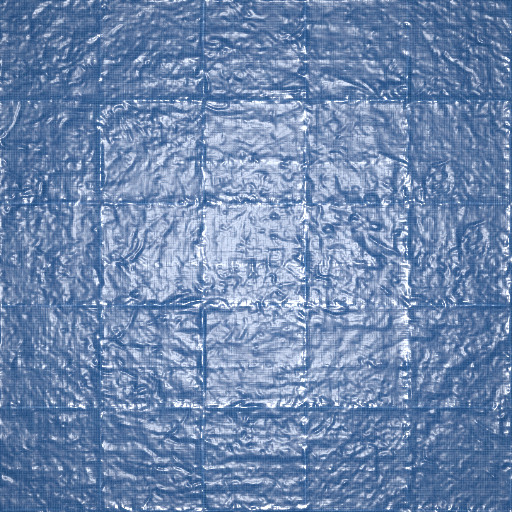}%
        \kern0.002551020\linewidth%
        \includegraphics[width=0.163265306\linewidth]{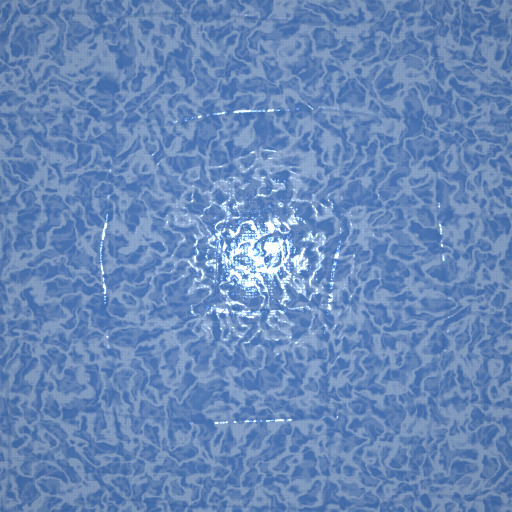}%
        \kern0.002551020\linewidth%
        \includegraphics[width=0.163265306\linewidth]{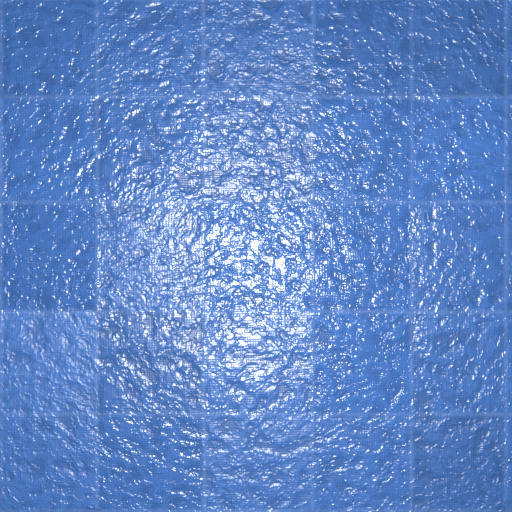}%
        \kern0.002551020\linewidth%
        \includegraphics[width=0.163265306\linewidth]{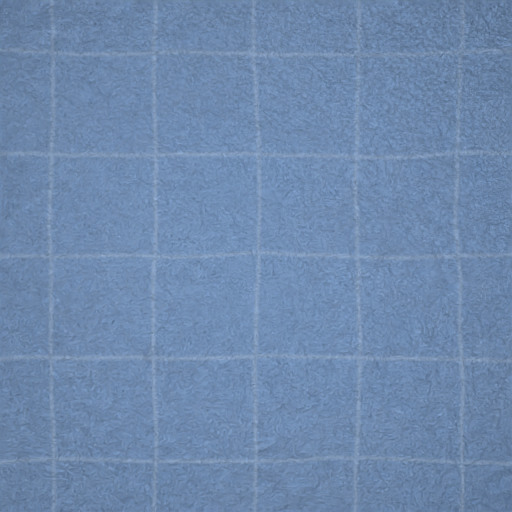}%
        \kern0.002551020\linewidth%
        \includegraphics[width=0.163265306\linewidth]{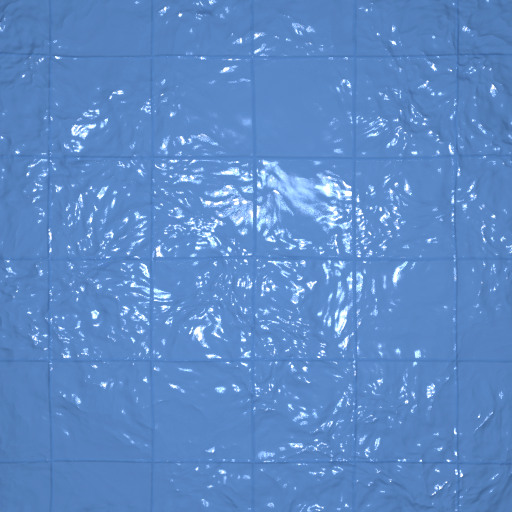}%
        \kern0.002551020\linewidth%
        \includegraphics[width=0.163265306\linewidth]{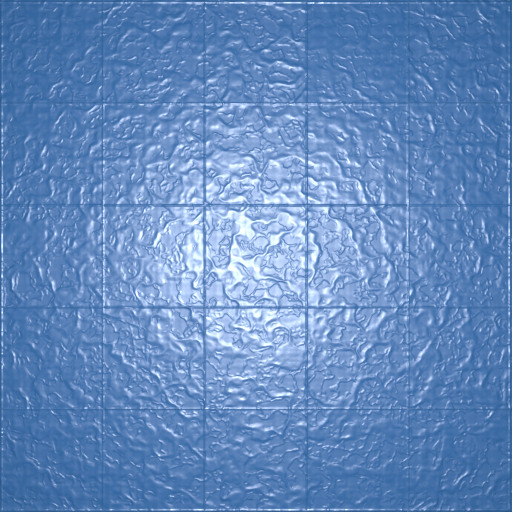}%
        \kern0.003826531\linewidth%
      }%
      \kern0.002551020\linewidth%
      \hbox{%
        \kern0.003826531\linewidth%
        \includegraphics[width=0.163265306\linewidth]{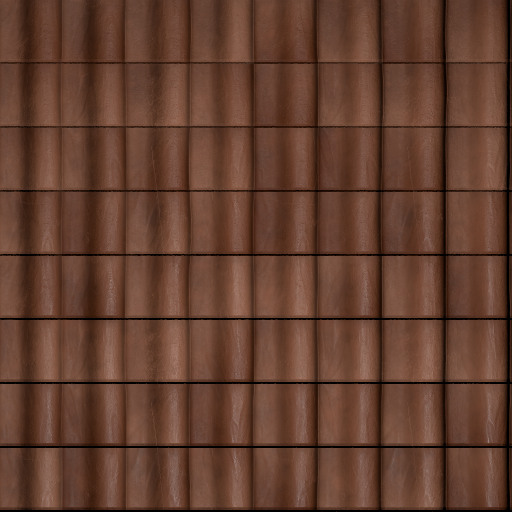}%
        \kern0.002551020\linewidth%
        \includegraphics[width=0.163265306\linewidth]{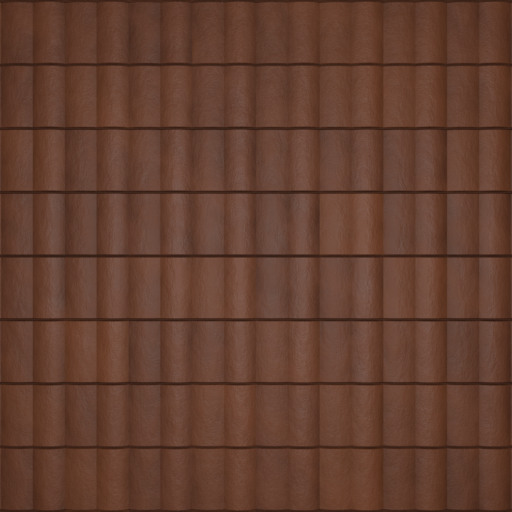}%
        \kern0.002551020\linewidth%
        \includegraphics[width=0.163265306\linewidth]{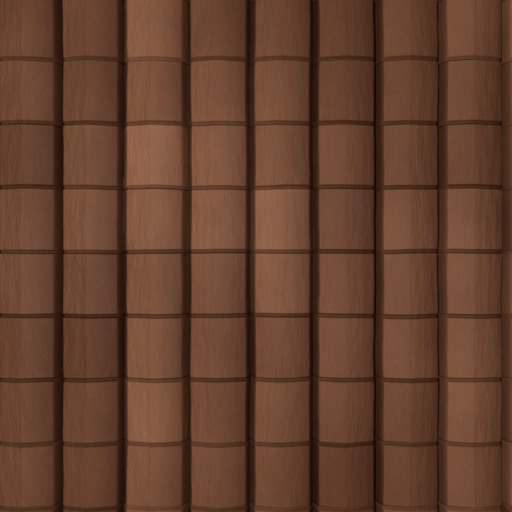}%
        \kern0.002551020\linewidth%
        \includegraphics[width=0.163265306\linewidth]{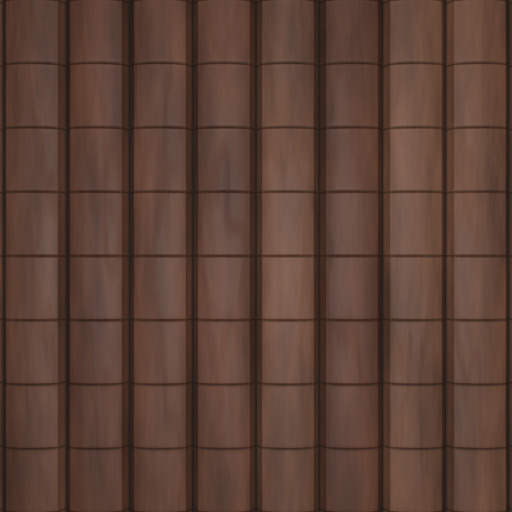}%
        \kern0.002551020\linewidth%
        \includegraphics[width=0.163265306\linewidth]{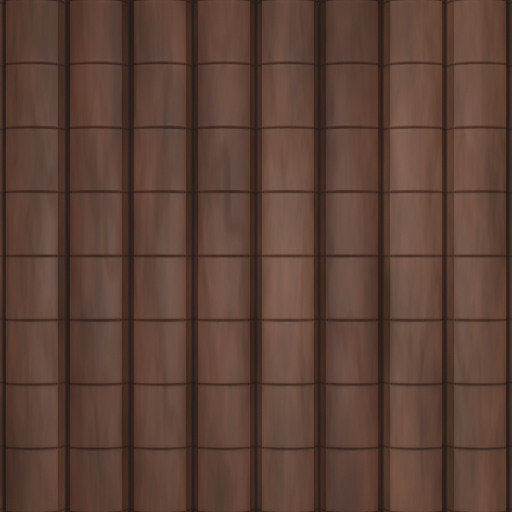}%
        \kern0.002551020\linewidth%
        \includegraphics[width=0.163265306\linewidth]{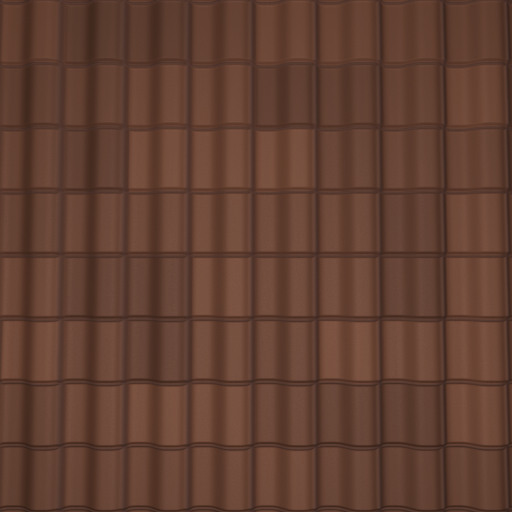}%
        \kern0.003826531\linewidth%
      }%
      \kern0.002551020\linewidth%
      \hbox{%
        \kern0.003826531\linewidth%
        \includegraphics[width=0.163265306\linewidth]{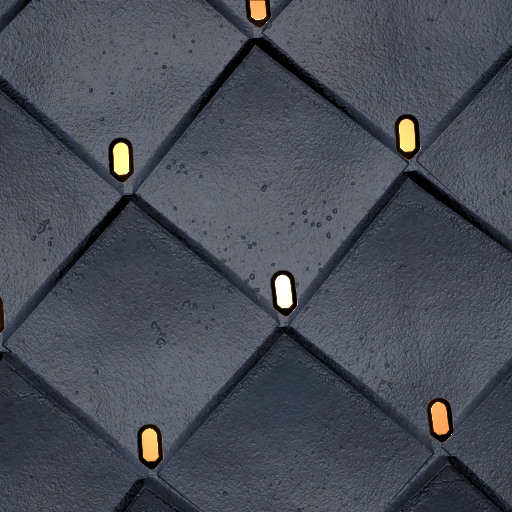}%
        \kern0.002551020\linewidth%
        \includegraphics[width=0.163265306\linewidth]{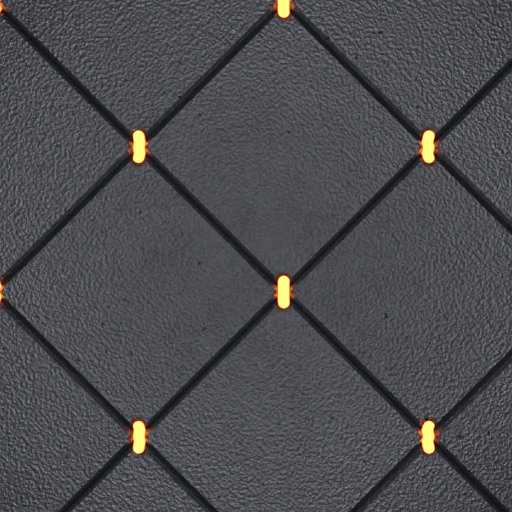}%
        \kern0.002551020\linewidth%
        \includegraphics[width=0.163265306\linewidth]{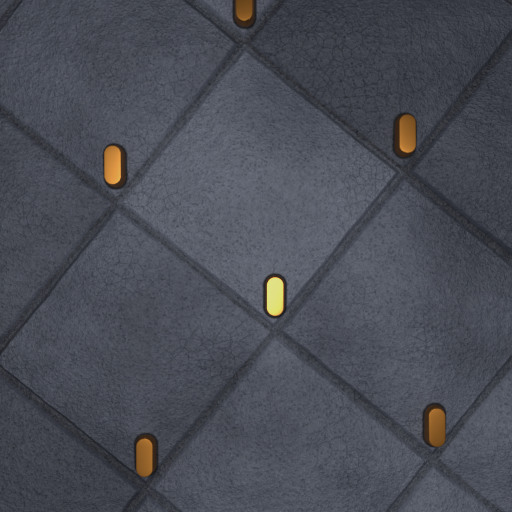}%
        \kern0.002551020\linewidth%
        \includegraphics[width=0.163265306\linewidth]{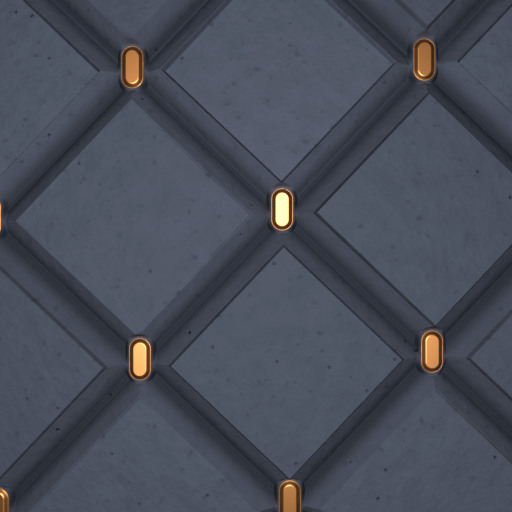}%
        \kern0.002551020\linewidth%
        \includegraphics[width=0.163265306\linewidth]{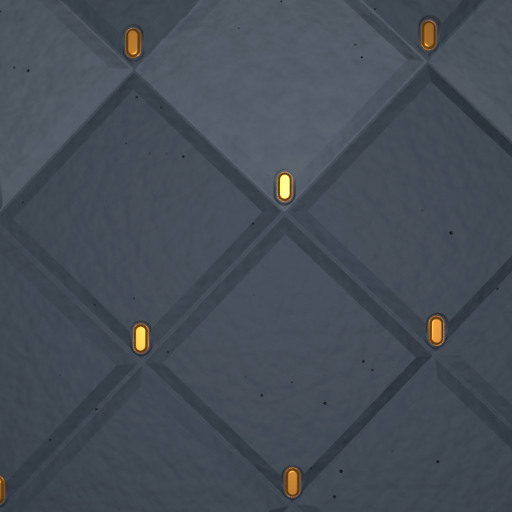}%
        \kern0.002551020\linewidth%
        \includegraphics[width=0.163265306\linewidth]{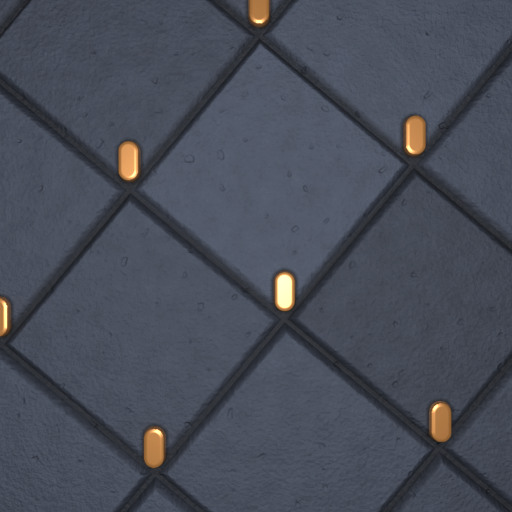}%
        \kern0.003826531\linewidth%
      }%
      \kern0.003826531\linewidth%
    }%
  }
\end{minipage}
\endgroup

%% file: tables/pure_agent_augmentation.tex
\begin{table}[!htbp]
  \centering
  \papertablestyle[\footnotesize]
  \setlength{\tabcolsep}{2pt}
  \begin{tabular*}{\linewidth}{@{\extracolsep{\fill}}ll|ccccc@{}}
    \toprule
    Dataset & Method & LPIPS$\downarrow$ & DreamSim$\downarrow$ &
    Style loss$\downarrow$ & SWD$\downarrow$ & CLIP$\uparrow$ \\
    \midrule
    \multirow{3}{*}{MatSynth-I2V}
    & Pure-Agent, single input & 0.4294 & 0.2352 & 0.0286 & 0.0376 & 0.9200 \\
    & Pure-Agent, multi-input & 0.3029 & \textbf{0.1189} & 0.0217 & 0.0256 & \textbf{0.9481} \\
    & \method\ (Full) & \textbf{0.3027} & 0.1277 & \textbf{0.0197} & \textbf{0.0253} & 0.9259 \\
    \midrule
    \multirow{3}{*}{VideoNeuMat}
    & Pure-Agent, single input & 0.3996 & 0.2387 & 0.0402 & 0.0506 & 0.8736 \\
    & Pure-Agent, multi-input & 0.3763 & 0.2073 & \textbf{0.0324} & 0.0434 & 0.8777 \\
    & \method\ (Full) & \textbf{0.3142} & \textbf{0.1916} & 0.0331 & \textbf{0.0318} & \textbf{0.8803} \\
    \bottomrule
  \end{tabular*}
  \caption{Comparison of single-input and multi-input Pure-Agent with \method
  on 10 materials from each dataset.}
  \label{tab:pure-agent-augmentation}
\end{table}

%% file: tables/released_test_time_scaling.tex
\begin{table}[!htbp]
  \centering
  \papertablestyle[\footnotesize]
  \begin{minipage}[t]{0.69\linewidth}
    \vspace{0pt}
  \setlength{\tabcolsep}{1pt}
  \begin{tabularx}{\linewidth}{@{}c|CCCCC@{}}
    \toprule
    Rounds & LPIPS$\downarrow$ & DreamSim$\downarrow$ & Style loss$\downarrow$ & SWD$\downarrow$ & CLIP$\uparrow$ \\
    \midrule
    1 & 0.3852 & 0.2125 & 0.0212 & 0.0289 & 0.9158 \\
    2 & 0.3554 & 0.2013 & 0.0199 & 0.0272 & 0.9191 \\
    3 & 0.3488 & 0.1921 & 0.0196 & 0.0265 & 0.9208 \\
    4 & 0.3418 & 0.1862 & 0.0194 & 0.0264 & 0.9232 \\
    5 & 0.3314 & 0.1827 & 0.0187 & 0.0250 & 0.9260 \\
    6 & 0.3195 & 0.1718 & 0.0186 & 0.0249 & 0.9274 \\
    \bottomrule
  \end{tabularx}
  \end{minipage}\hfill
  \begin{minipage}[t]{0.29\linewidth}
    \vspace{0pt}
    \centering
    \begin{tikzpicture}
      \begin{axis}[
        width=\linewidth, height=3.9cm,
        xlabel={Round budget $N$}, ylabel={LPIPS$\downarrow$},
        xmin=0.8, xmax=6.2, xtick={1,2,3,4,5,6},
        ymin=0.310, ymax=0.395, ytick={0.32,0.35,0.38},
        scaled y ticks=false, axis lines=left,
        tick label style={font=\footnotesize},
        label style={font=\footnotesize},
        axis line style={black!65,-}, tick style={black!65},
        tick align=outside, major tick length=2pt,
        ymajorgrids, grid style={black!12},
      ]
        \addplot[black, line width=0.7pt, mark=*, mark size=1.2pt, mark options={solid,fill=black}] coordinates {(1,0.385203) (2,0.355379) (3,0.348812) (4,0.341842) (5,0.331393) (6,0.319467)};
      \end{axis}
    \end{tikzpicture}
  \end{minipage}
  \par
  \begin{minipage}[t]{0.69\linewidth}
    \vspace{0pt}
    \caption{Test-time scaling on MatSynth-I2V.}
    \label{tab:test-time-scaling}
  \end{minipage}\hfill
  \begin{minipage}[t]{0.29\linewidth}
    \vspace{0pt}
    \captionof{figure}{LPIPS scaling on MatSynth-I2V.}
    \label{fig:test-time-scaling-lpips}
  \end{minipage}
\end{table}

%% file: figures/qualitative/layouts/test_time_scaling_t23.tex
\begingroup
\newcommand{\nativeheader}[1]{%
  \parbox[c][0.045871560\linewidth][c]{0.195718654\linewidth}{%
    \centering\fontsize{9}{9}\selectfont #1\par}}%
\begin{minipage}{\linewidth}
  \makebox[\linewidth][c]{%
    \vbox{\offinterlineskip
      \hbox{%
        \kern0.004587156\linewidth%
        \nativeheader{Source GT}%
        \kern0.003058104\linewidth%
        \nativeheader{$N=1$}%
        \kern0.003058104\linewidth%
        \nativeheader{$N=2$}%
        \kern0.003058104\linewidth%
        \nativeheader{$N=4$}%
        \kern0.003058104\linewidth%
        \nativeheader{$N=6$}%
        \kern0.004587156\linewidth%
      }%
      \hbox{%
        \kern0.004587156\linewidth%
        \includegraphics[width=0.195718654\linewidth]{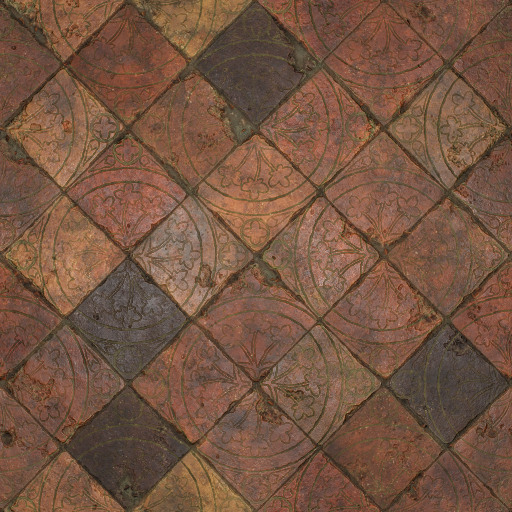}%
        \kern0.003058104\linewidth%
        \includegraphics[width=0.195718654\linewidth]{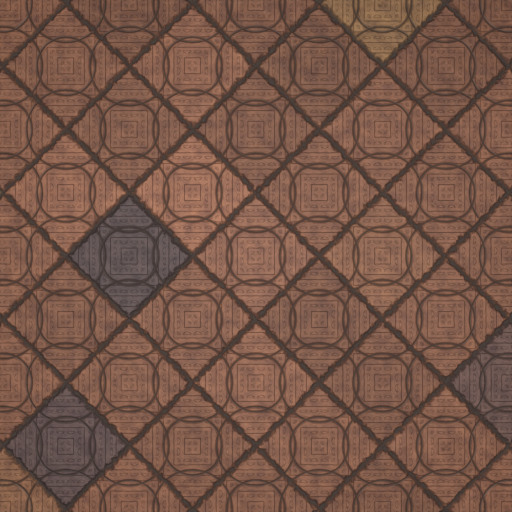}%
        \kern0.003058104\linewidth%
        \includegraphics[width=0.195718654\linewidth]{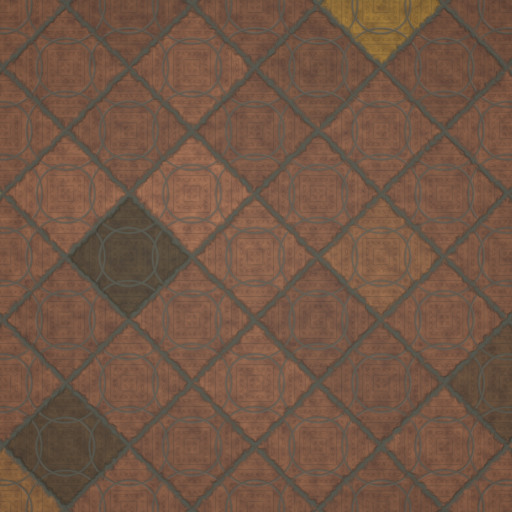}%
        \kern0.003058104\linewidth%
        \includegraphics[width=0.195718654\linewidth]{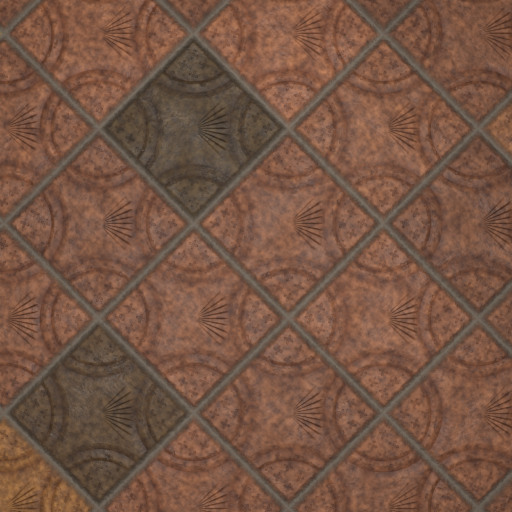}%
        \kern0.003058104\linewidth%
        \includegraphics[width=0.195718654\linewidth]{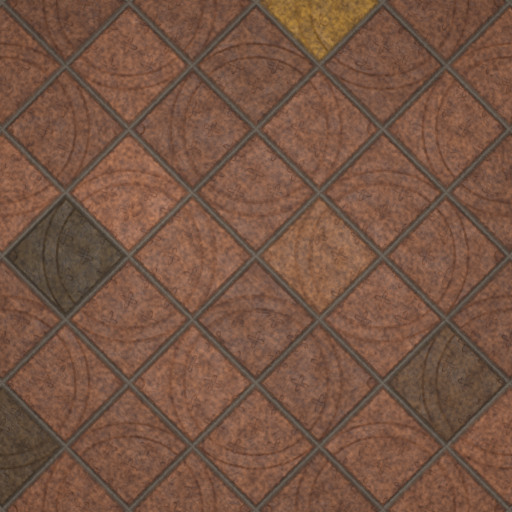}%
        \kern0.004587156\linewidth%
      }%
      \kern0.004587156\linewidth%
    }%
  }
\end{minipage}
\endgroup

%% file: tables/extended_test_time_scaling.tex
\begin{table}[!htbp]
  \centering
  \papertablestyle[\scriptsize]
  \setlength{\tabcolsep}{1.5pt}
  \begin{tabularx}{\linewidth}{@{}l c|CCCCC@{}}
    \toprule
    Dataset & Rounds & LPIPS$\downarrow$ & DreamSim$\downarrow$ & Style loss$\downarrow$ & SWD$\downarrow$ & CLIP$\uparrow$ \\
    \midrule
    \multirow{2}{*}{MatSynth Oracle} & 6 & 0.3605 & 0.2228 & 0.0160 & 0.0226 & 0.9001 \\
     & 12 & 0.3222 & 0.1860 & 0.0144 & 0.0182 & 0.9164 \\
    \midrule
    \multirow{2}{*}{VideoNeuMat} & 6 & 0.4707 & 0.2425 & 0.0308 & 0.0525 & 0.8740 \\
     & 12 & 0.4186 & 0.2198 & 0.0278 & 0.0434 & 0.8757 \\
    \bottomrule
  \end{tabularx}
  \caption{Extended test-time scaling.}
  \label{tab:extended-test-time-scaling}
\end{table}

%% file: figures/qualitative/layouts/extended_test_time_scaling_selected_2.tex
\begingroup
\newcommand{\nativeheader}[1]{%
  \parbox[c][0.070422535\linewidth][c]{0.300469484\linewidth}{%
    \centering\fontsize{9}{9}\selectfont #1\par}}%
\begin{minipage}{\linewidth}
  \makebox[\linewidth][c]{%
    \setlength{\unitlength}{\linewidth}%
    \begin{picture}(0,0)%
      \put(0.041079812,0.462441315){\makebox(0,0){\rotatebox{90}{\fontsize{8}{8}\selectfont MatSynth Oracle}}}%
      \put(0.041079812,0.157276995){\makebox(0,0){\rotatebox{90}{\fontsize{8}{8}\selectfont VideoNeuMat}}}%
    \end{picture}%
    \vbox{\offinterlineskip
      \hbox{%
        \kern0.082159624\linewidth%
        \nativeheader{Reference}%
        \kern0.004694836\linewidth%
        \nativeheader{Round 6}%
        \kern0.004694836\linewidth%
        \nativeheader{Round 12}%
        \kern0.007042254\linewidth%
      }%
      \hbox{%
        \kern0.082159624\linewidth%
        \includegraphics[width=0.300469484\linewidth]{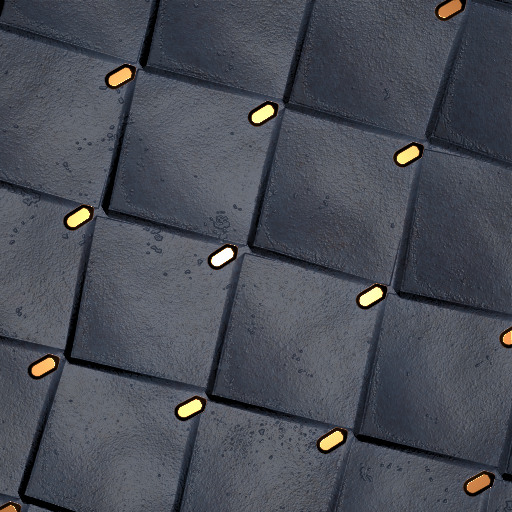}%
        \kern0.004694836\linewidth%
        \includegraphics[width=0.300469484\linewidth]{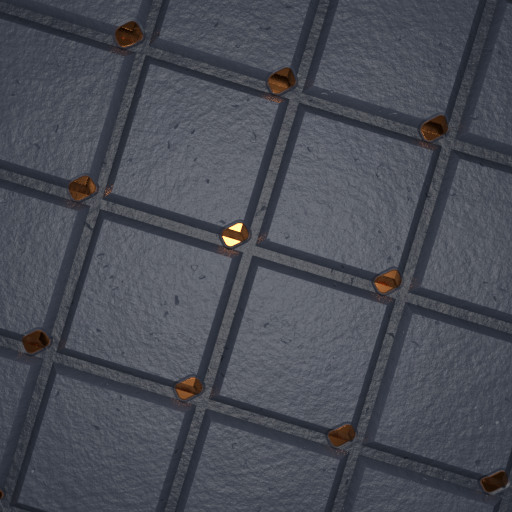}%
        \kern0.004694836\linewidth%
        \includegraphics[width=0.300469484\linewidth]{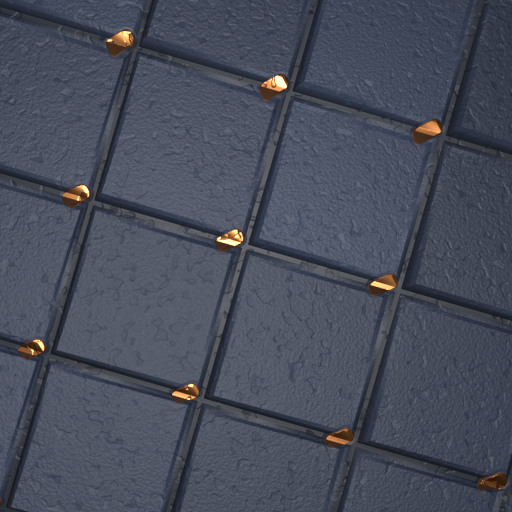}%
        \kern0.007042254\linewidth%
      }%
      \kern0.004694836\linewidth%
      \hbox{%
        \kern0.082159624\linewidth%
        \includegraphics[width=0.300469484\linewidth]{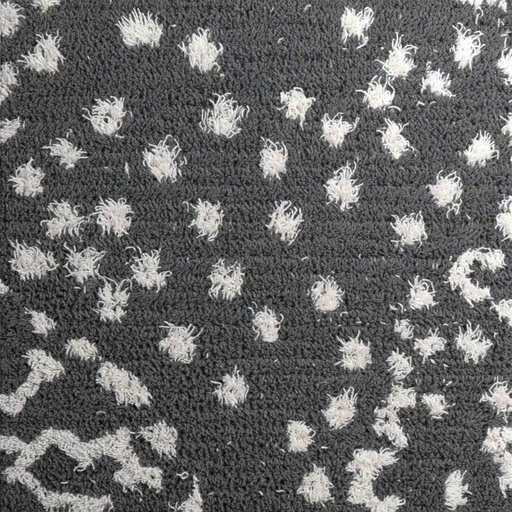}%
        \kern0.004694836\linewidth%
        \includegraphics[width=0.300469484\linewidth]{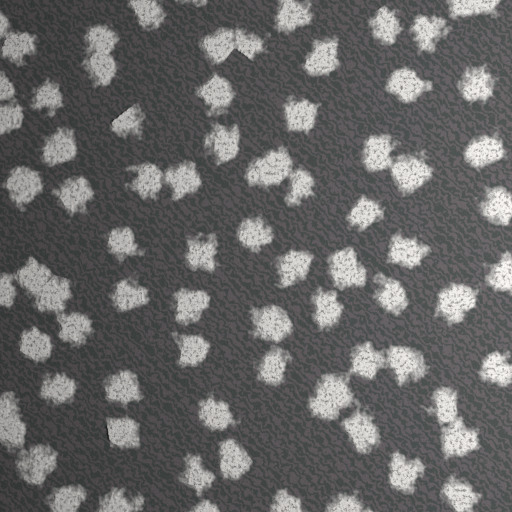}%
        \kern0.004694836\linewidth%
        \includegraphics[width=0.300469484\linewidth]{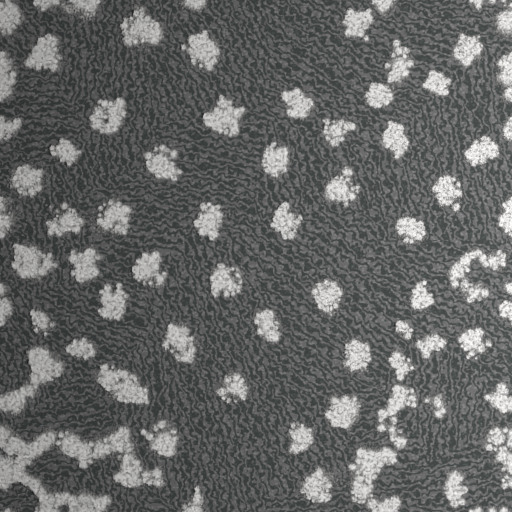}%
        \kern0.007042254\linewidth%
      }%
      \kern0.007042254\linewidth%
    }%
  }
\end{minipage}
\endgroup

%% file: tables/harness_model_portability.tex
\begin{table}[!htbp]
  \centering
  \papertablestyle[\footnotesize]
  \setlength{\tabcolsep}{2pt}
  \begin{tabularx}{\linewidth}{@{}l|l|CCCCC@{}}
    \toprule
    Agent harness & Writer model & LPIPS$\downarrow$ & DreamSim$\downarrow$ & Style loss$\downarrow$ & SWD$\downarrow$ & CLIP$\uparrow$ \\
    \midrule
    Claude Code & Claude Opus 5 & 0.3195 & 0.1718 & 0.0186 & 0.0249 & 0.9274 \\
    \texttt{pi} & GLM-5.3 & 0.3675 & 0.2247 & 0.0212 & 0.0297 & 0.9120 \\
    \bottomrule
  \end{tabularx}
  \caption{Cross-model and harness portability.}
  \label{tab:harness-model-portability}
\end{table}

%% file: figures/qualitative/layouts/portability_selected_6.tex
\begingroup
\newcommand{\portabilityheaders}{%
  \hbox to \linewidth{%
    \makebox[0.329896907\linewidth]{\footnotesize Reference}\hfil
    \makebox[0.329896907\linewidth]{\footnotesize Opus 5}\hfil
    \makebox[0.329896907\linewidth]{\footnotesize GLM-5.3}%
  }%
  \vspace{2pt}%
}
\begin{minipage}{\linewidth}
\vbox{\offinterlineskip
  \hbox to \linewidth{%
    \begin{minipage}[t]{0.49\linewidth}
      \portabilityheaders%
      \hbox to \linewidth{%
        \includegraphics[width=0.329896907\linewidth]{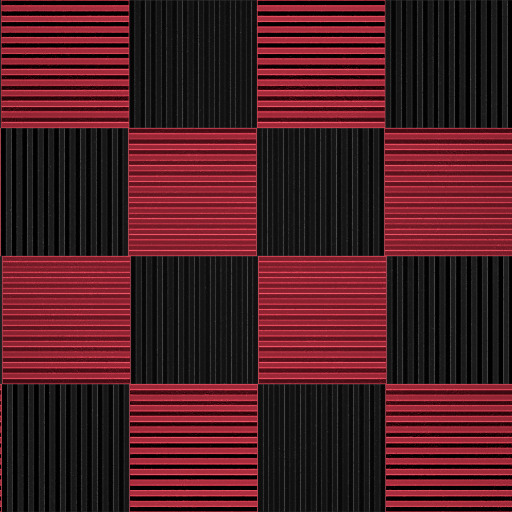}\hfil
        \includegraphics[width=0.329896907\linewidth]{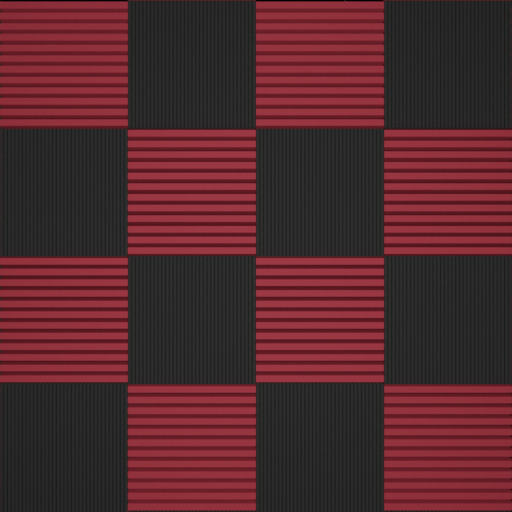}\hfil
        \includegraphics[width=0.329896907\linewidth]{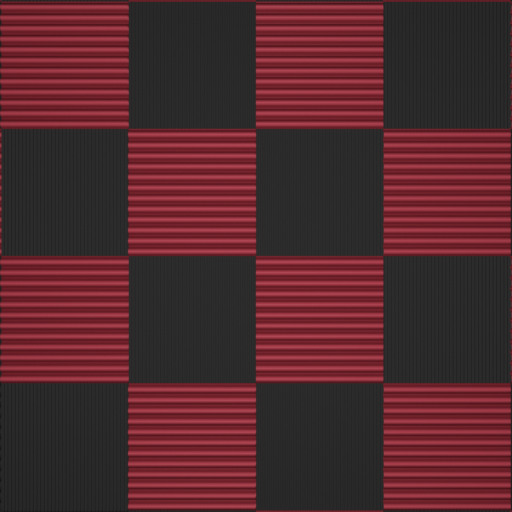}%
      }%
    \end{minipage}\hfil
    \begin{minipage}[t]{0.49\linewidth}
      \portabilityheaders%
      \hbox to \linewidth{%
        \includegraphics[width=0.329896907\linewidth]{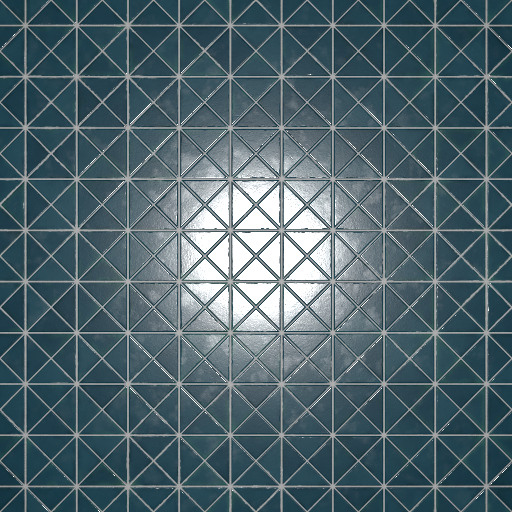}\hfil
        \includegraphics[width=0.329896907\linewidth]{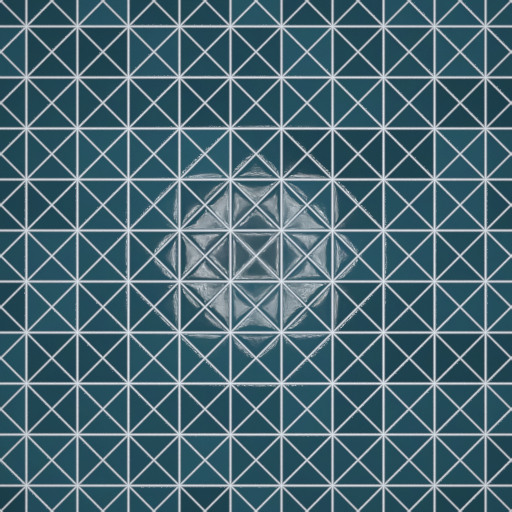}\hfil
        \includegraphics[width=0.329896907\linewidth]{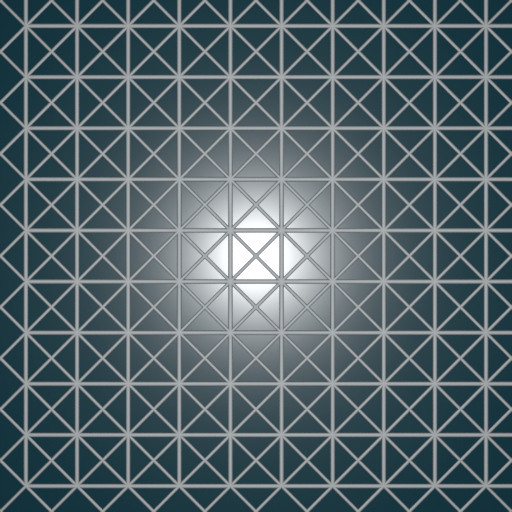}%
      }%
    \end{minipage}%
  }%
  \kern0.002525773\linewidth%
  \hbox to \linewidth{%
    \begin{minipage}[t]{0.49\linewidth}
      \hbox to \linewidth{%
        \includegraphics[width=0.329896907\linewidth]{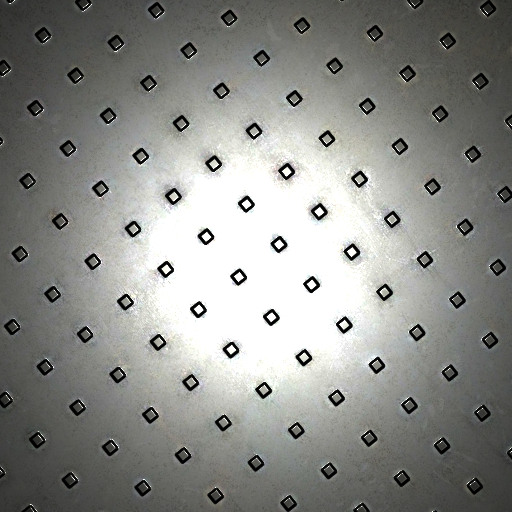}\hfil
        \includegraphics[width=0.329896907\linewidth]{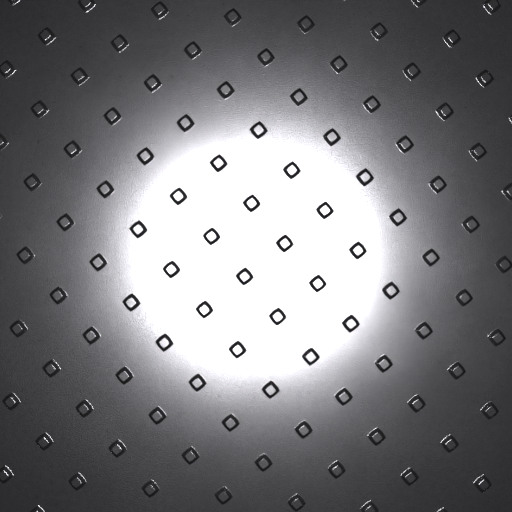}\hfil
        \includegraphics[width=0.329896907\linewidth]{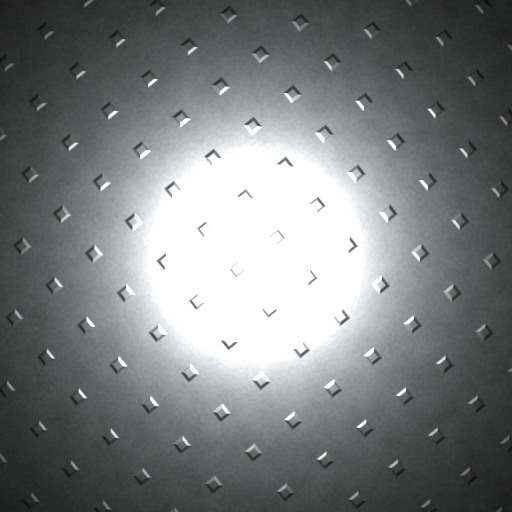}%
      }%
    \end{minipage}\hfil
    \begin{minipage}[t]{0.49\linewidth}
      \hbox to \linewidth{%
        \includegraphics[width=0.329896907\linewidth]{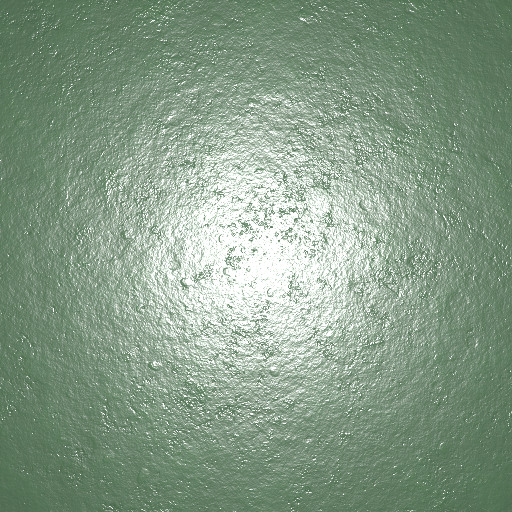}\hfil
        \includegraphics[width=0.329896907\linewidth]{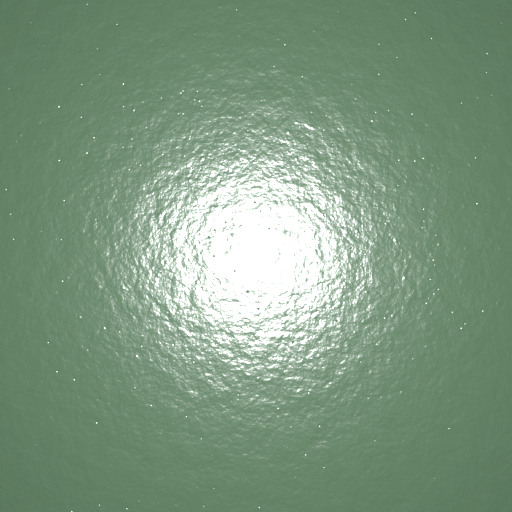}\hfil
        \includegraphics[width=0.329896907\linewidth]{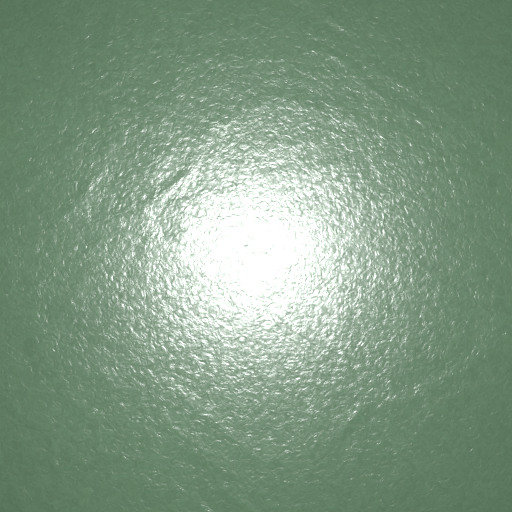}%
      }%
    \end{minipage}%
  }%
  \kern0.002525773\linewidth%
  \hbox to \linewidth{%
    \begin{minipage}[t]{0.49\linewidth}
      \hbox to \linewidth{%
        \includegraphics[width=0.329896907\linewidth]{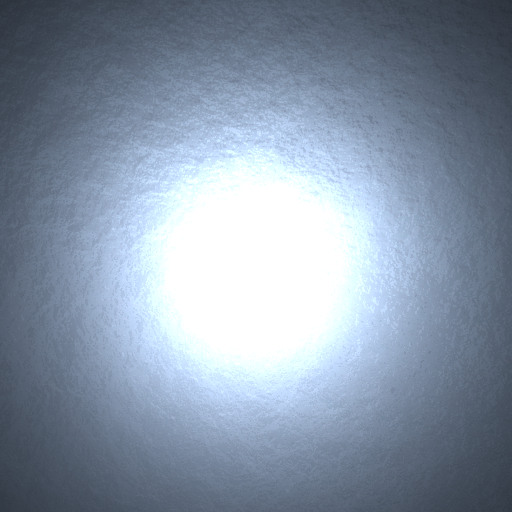}\hfil
        \includegraphics[width=0.329896907\linewidth]{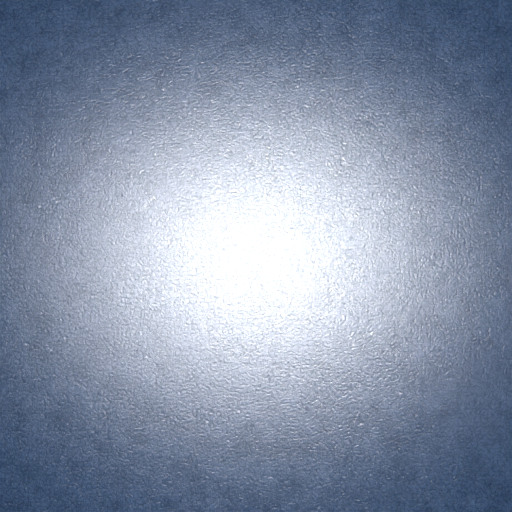}\hfil
        \includegraphics[width=0.329896907\linewidth]{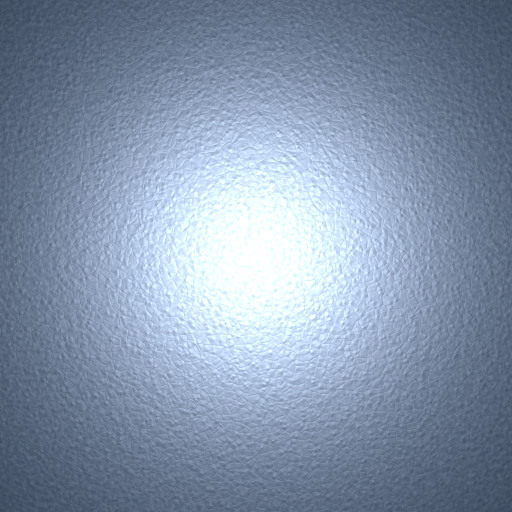}%
      }%
    \end{minipage}\hfil
    \begin{minipage}[t]{0.49\linewidth}
      \hbox to \linewidth{%
        \includegraphics[width=0.329896907\linewidth]{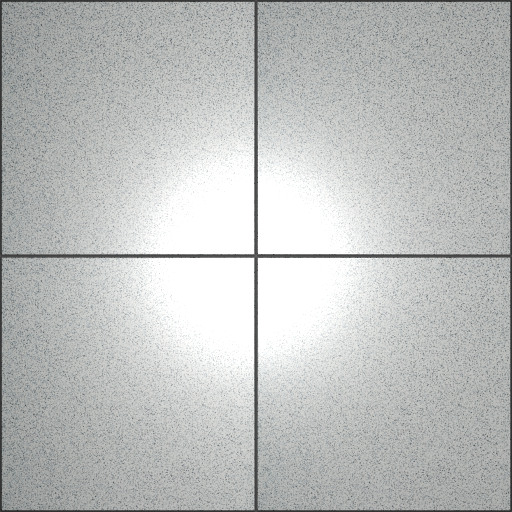}\hfil
        \includegraphics[width=0.329896907\linewidth]{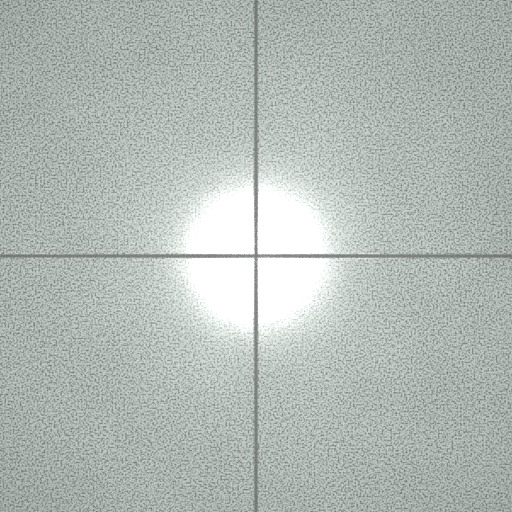}\hfil
        \includegraphics[width=0.329896907\linewidth]{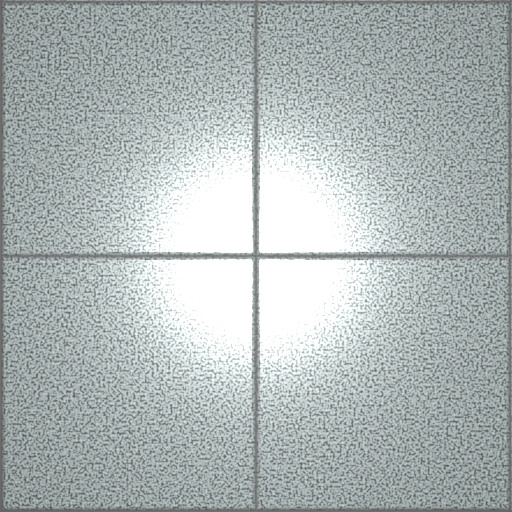}%
      }%
    \end{minipage}%
  }%
}%
\end{minipage}%
\endgroup

%% file: tables/open_model_comparison.tex
\begin{table}[!htbp]
  \centering
  \papertablestyle[\footnotesize]
  \setlength{\tabcolsep}{2pt}
  \begin{tabular*}{\linewidth}{@{\extracolsep{\fill}}lll|ccccc@{}}
    \toprule
    Writer & Visual critic & Agent harness & LPIPS$\downarrow$ & DreamSim$\downarrow$ &
    Style loss$\downarrow$ & SWD$\downarrow$ & CLIP$\uparrow$ \\
    \midrule
    Opus~5 & Gemini & Claude Code & \textbf{0.3027} & \textbf{0.1277} & \textbf{0.0197} & 0.0253 & \textbf{0.9259} \\
    GLM-5.3 & Gemini & \texttt{pi} & 0.3517 & 0.2318 & 0.0248 & 0.0309 & 0.9110 \\
    GLM-5.3 & Kimi K3 & \texttt{pi} & 0.3378 & 0.1720 & 0.0235 & \textbf{0.0242} & 0.9187 \\
    \bottomrule
  \end{tabular*}
  \caption{Comparison of writer, visual critic, and agent harness configurations
  on 10 MatSynth-I2V materials. All configurations are evaluated against
  source-material renders.}
  \label{tab:open-model-comparison}
\end{table}

%% file: figures/qualitative/layouts/material_editing_6.tex
\begingroup
\newcommand{\editingheader}[1]{%
  \makebox(512,72){\fontsize{8}{9}\selectfont #1}}
\newcommand{\editinglabel}[1]{%
  \makebox(1036,84){\fontsize{8}{9}\selectfont\itshape #1}}
\begin{minipage}{\linewidth}
\setlength{\unitlength}{\linewidth}%
\divide\unitlength by 3228%
\vbox{\offinterlineskip
  \hbox{\begin{picture}(3228,692)%
    \put(12,608){\editingheader{Before}}%
    \put(12,96){\includegraphics[width=512\unitlength]{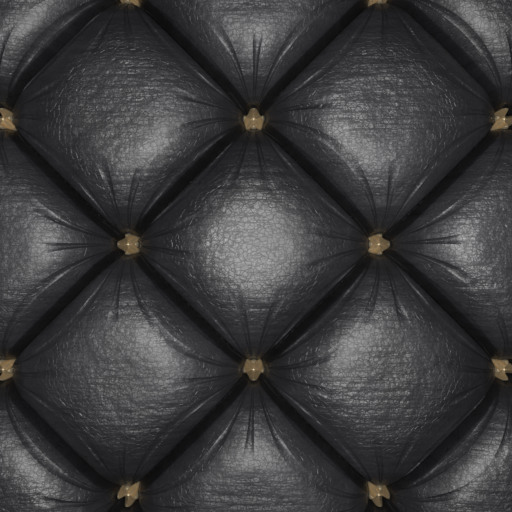}}%
    \put(536,608){\editingheader{After}}%
    \put(536,96){\includegraphics[width=512\unitlength]{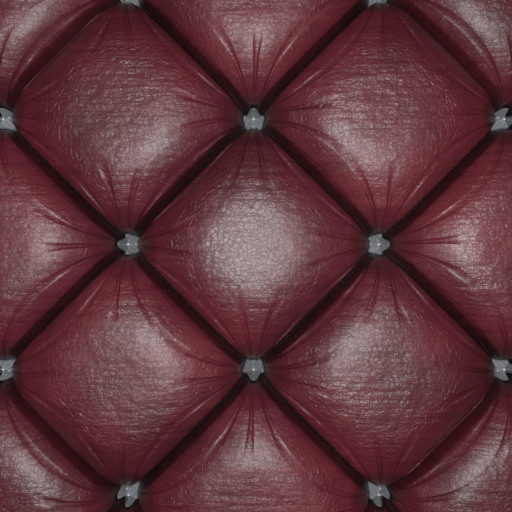}}%
    \put(12,12){\editinglabel{Wine-red leather, silver buttons}}%
    \put(1096,608){\editingheader{Before}}%
    \put(1096,96){\includegraphics[width=512\unitlength]{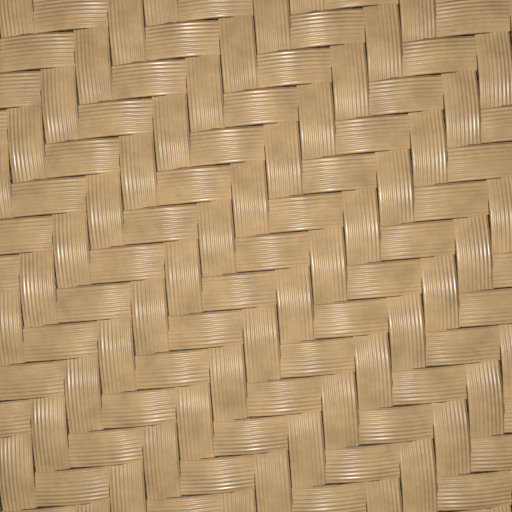}}%
    \put(1620,608){\editingheader{After}}%
    \put(1620,96){\includegraphics[width=512\unitlength]{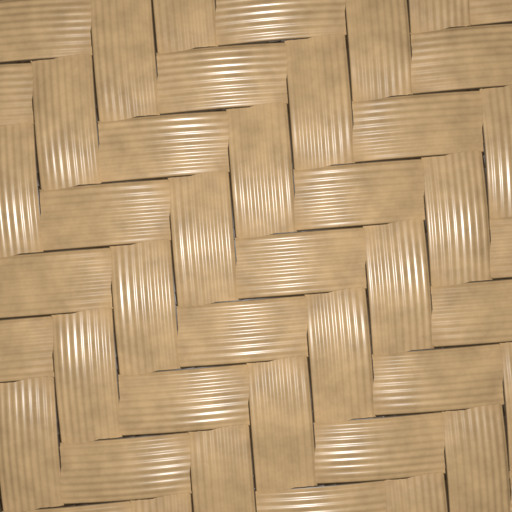}}%
    \put(1096,12){\editinglabel{Make the weave coarser}}%
    \put(2180,608){\editingheader{Before}}%
    \put(2180,96){\includegraphics[width=512\unitlength]{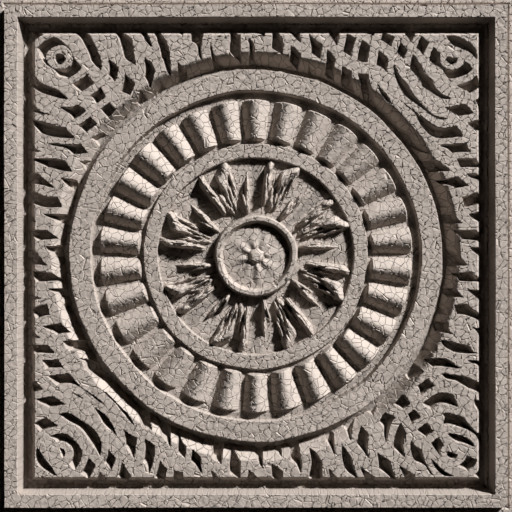}}%
    \put(2704,608){\editingheader{After}}%
    \put(2704,96){\includegraphics[width=512\unitlength]{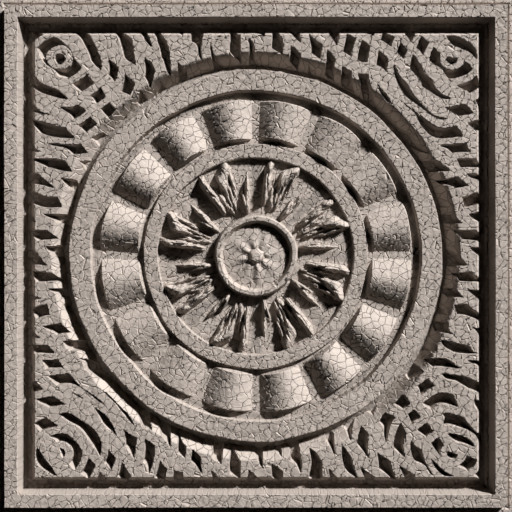}}%
    \put(2180,12){\editinglabel{Reduce radial flutes}}%
  \end{picture}}%
  \kern6pt
  \hbox{\begin{picture}(3228,692)%
    \put(12,608){\editingheader{Before}}%
    \put(12,96){\includegraphics[width=512\unitlength]{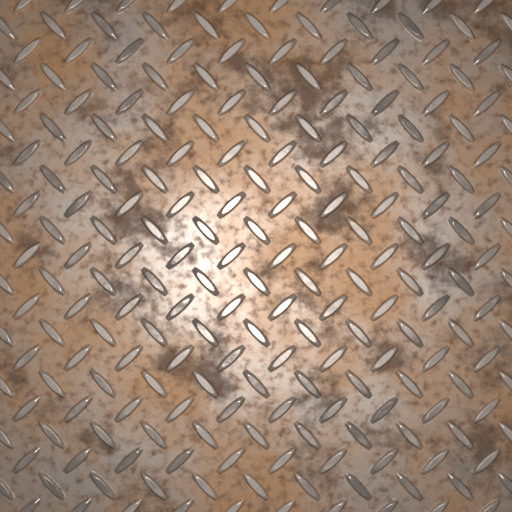}}%
    \put(536,608){\editingheader{After}}%
    \put(536,96){\includegraphics[width=512\unitlength]{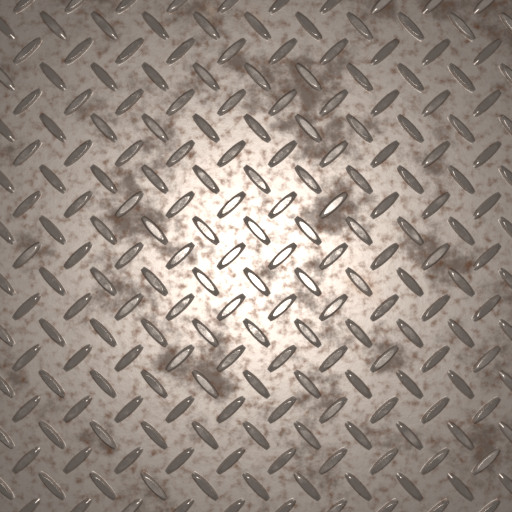}}%
    \put(12,12){\editinglabel{Reduce rust coverage}}%
    \put(1096,608){\editingheader{Before}}%
    \put(1096,96){\includegraphics[width=512\unitlength]{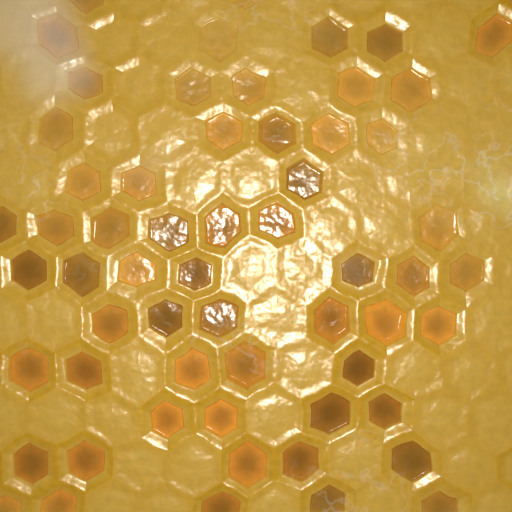}}%
    \put(1620,608){\editingheader{After}}%
    \put(1620,96){\includegraphics[width=512\unitlength]{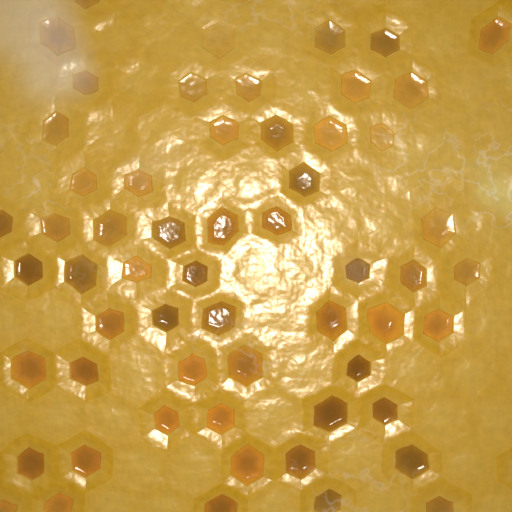}}%
    \put(1096,12){\editinglabel{Thicken the wax walls}}%
    \put(2180,608){\editingheader{Before}}%
    \put(2180,96){\includegraphics[width=512\unitlength]{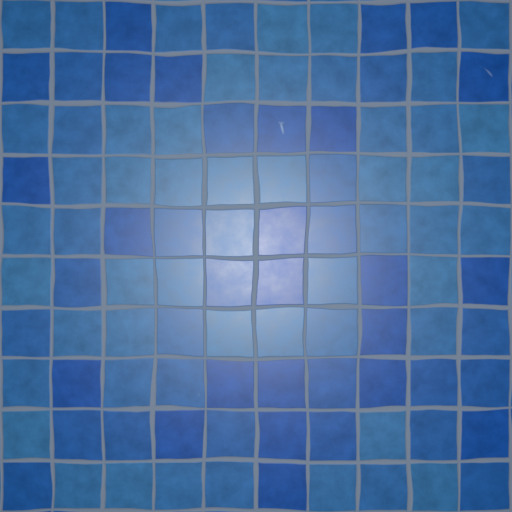}}%
    \put(2704,608){\editingheader{After}}%
    \put(2704,96){\includegraphics[width=512\unitlength]{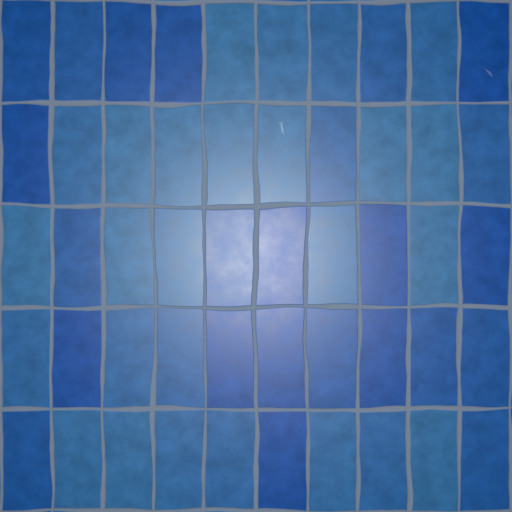}}%
    \put(2180,12){\editinglabel{Merge tiles vertically}}%
  \end{picture}}%
}%
\end{minipage}%
\endgroup

%% file: figures/qualitative/layouts/text2shader_astra_1.tex
\begingroup
\setlength{\parskip}{0pt}
\fontsize{8}{8.5}\selectfont
\begin{minipage}[t]{0.485\linewidth}
  \centering\vspace{0pt}
  \parbox[c][10pt][c]{\linewidth}{\centering\footnotesize\textbf{(a)} Carved stone tiles}\par
  \makebox[0.40\linewidth]{\scriptsize Astra ultra}\hspace{0.018\linewidth}%
  \makebox[0.40\linewidth]{\scriptsize\method\ (Ours)}\par\vspace{1pt}
  \includegraphics[width=0.40\linewidth]{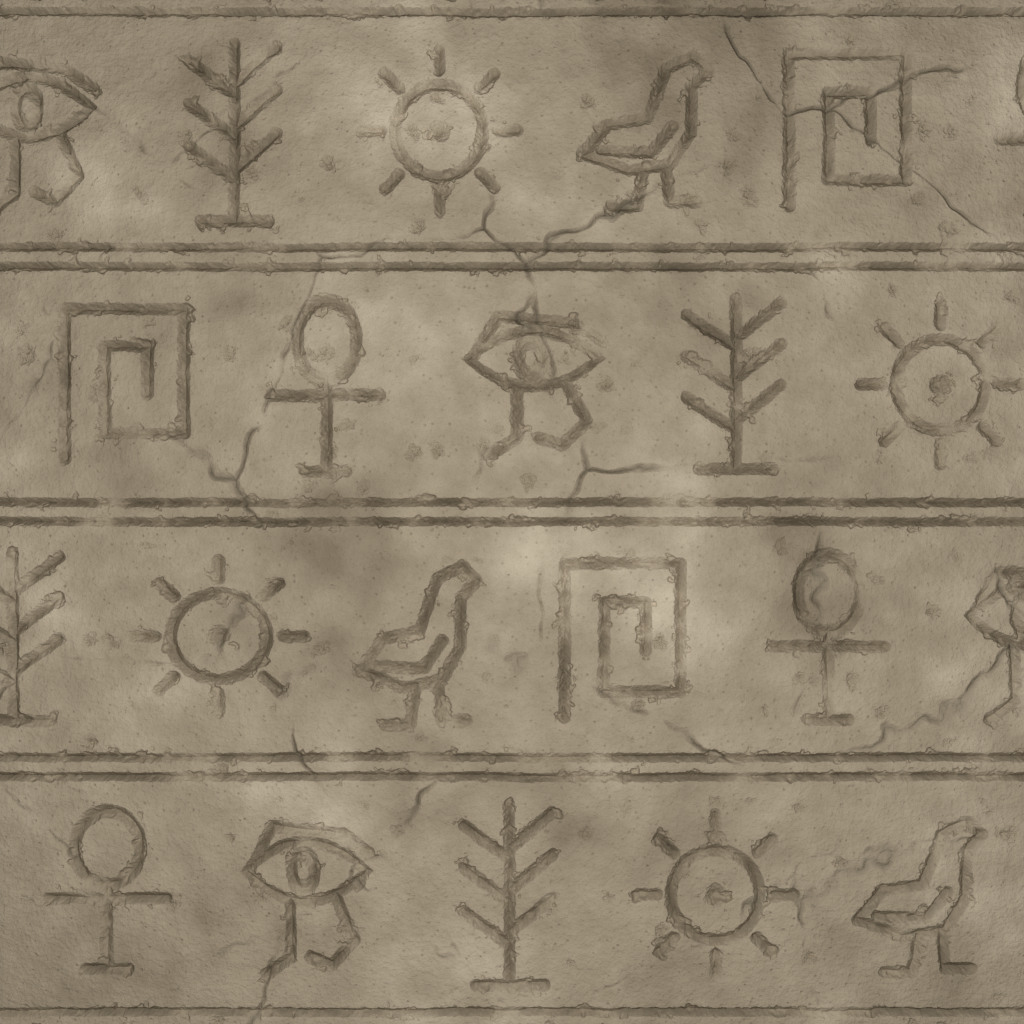}\hspace{0.018\linewidth}%
  \includegraphics[width=0.40\linewidth]{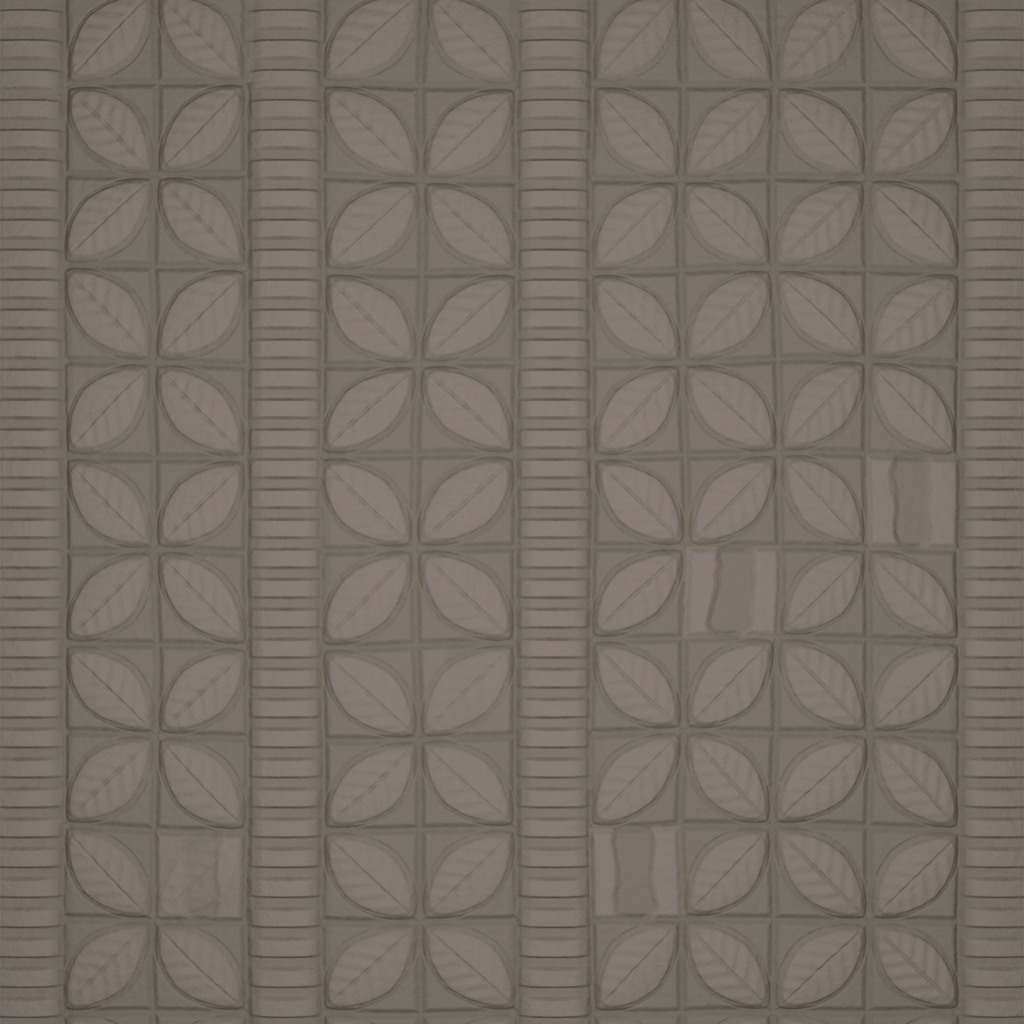}
  \par\vspace{1pt}
  {\fontsize{6.5}{7}\selectfont\itshape\raggedright The video clip features a close-up view of carved stone with ancient carvings patterns\par}
\end{minipage}%
\hfill
\begin{minipage}[t]{0.485\linewidth}
  \centering\vspace{0pt}
  \parbox[c][10pt][c]{\linewidth}{\centering\footnotesize\textbf{(b)} Dendritic frost crystals}\par
  \makebox[0.40\linewidth]{\scriptsize Astra ultra}\hspace{0.018\linewidth}%
  \makebox[0.40\linewidth]{\scriptsize\method\ (Ours)}\par\vspace{1pt}
  \includegraphics[width=0.40\linewidth]{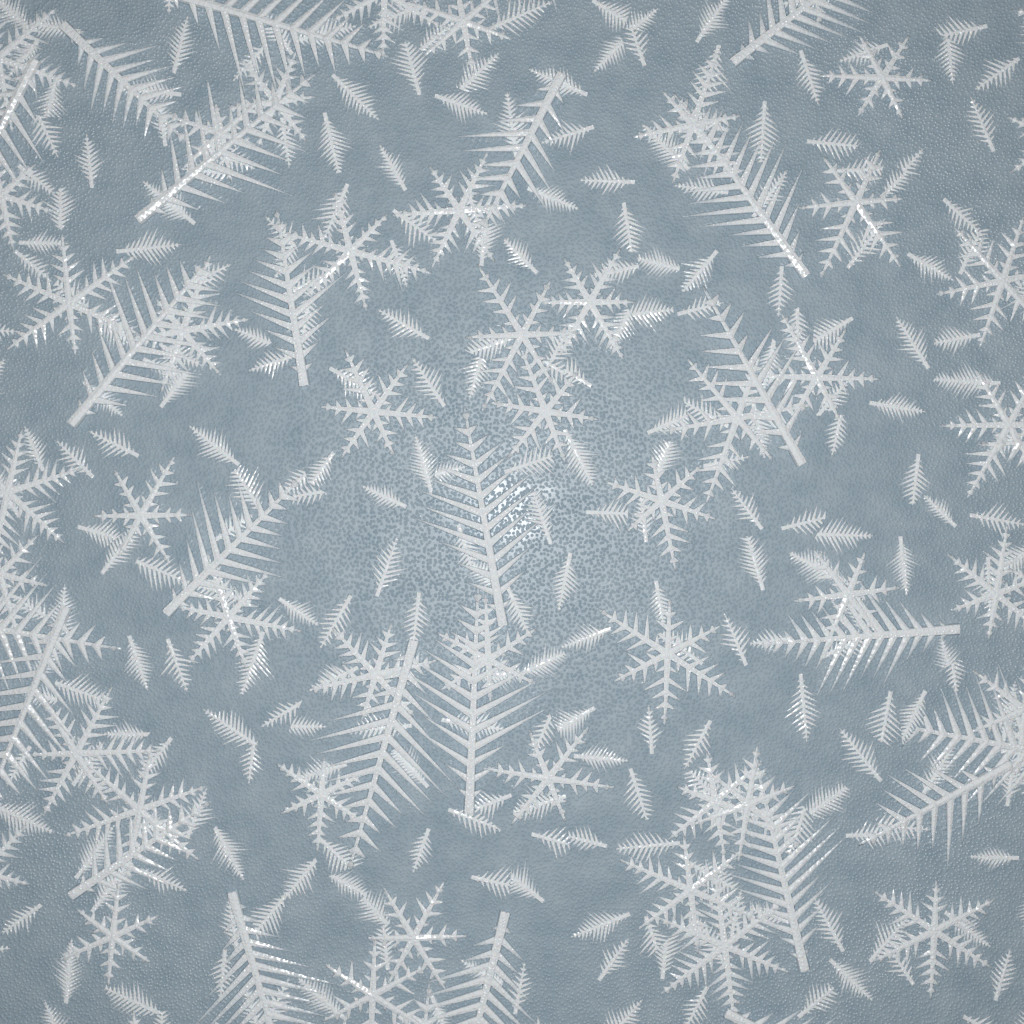}\hspace{0.018\linewidth}%
  \includegraphics[width=0.40\linewidth]{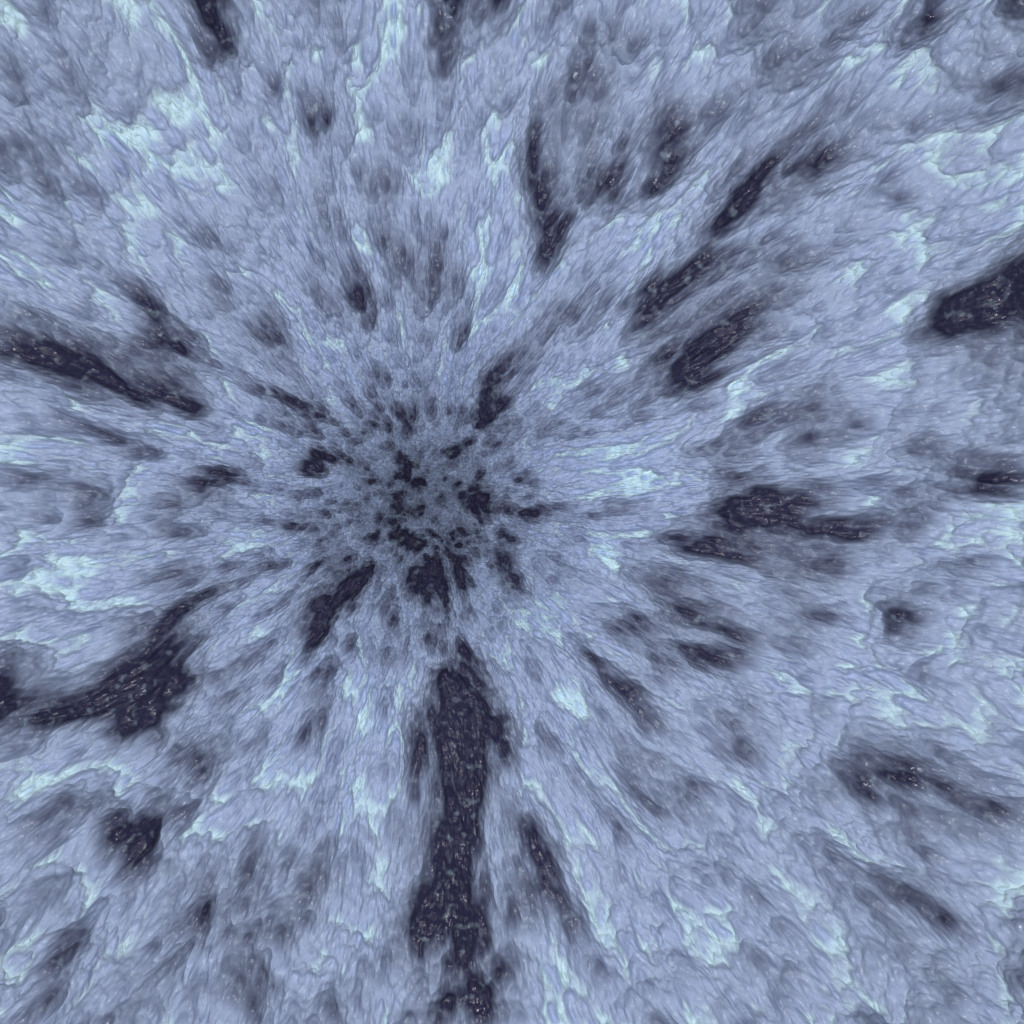}
  \par\vspace{1pt}
  {\fontsize{6.5}{7}\selectfont\itshape\raggedright The video clip features a close-up view of frost crystals with dendritic branching patterns. Faceted ice needles scatter light through internal refraction and surface reflection. Irregular nucleation creates depth variation from sub-millimeter to several millimeters. The framing is tight, filling the scene entirely with the material. Bright lighting emphasizes sparkle and caustic patterns from crystal facets. Volume scattering with specular facets and subsurface transmission.\par}
\end{minipage}
\par\vspace{3pt}
\begin{minipage}[t]{0.485\linewidth}
  \centering\vspace{0pt}
  \parbox[c][10pt][c]{\linewidth}{\centering\footnotesize\textbf{(c)} Candied orange peel}\par
  \makebox[0.40\linewidth]{\scriptsize Astra ultra}\hspace{0.018\linewidth}%
  \makebox[0.40\linewidth]{\scriptsize\method\ (Ours)}\par\vspace{1pt}
  \includegraphics[width=0.40\linewidth]{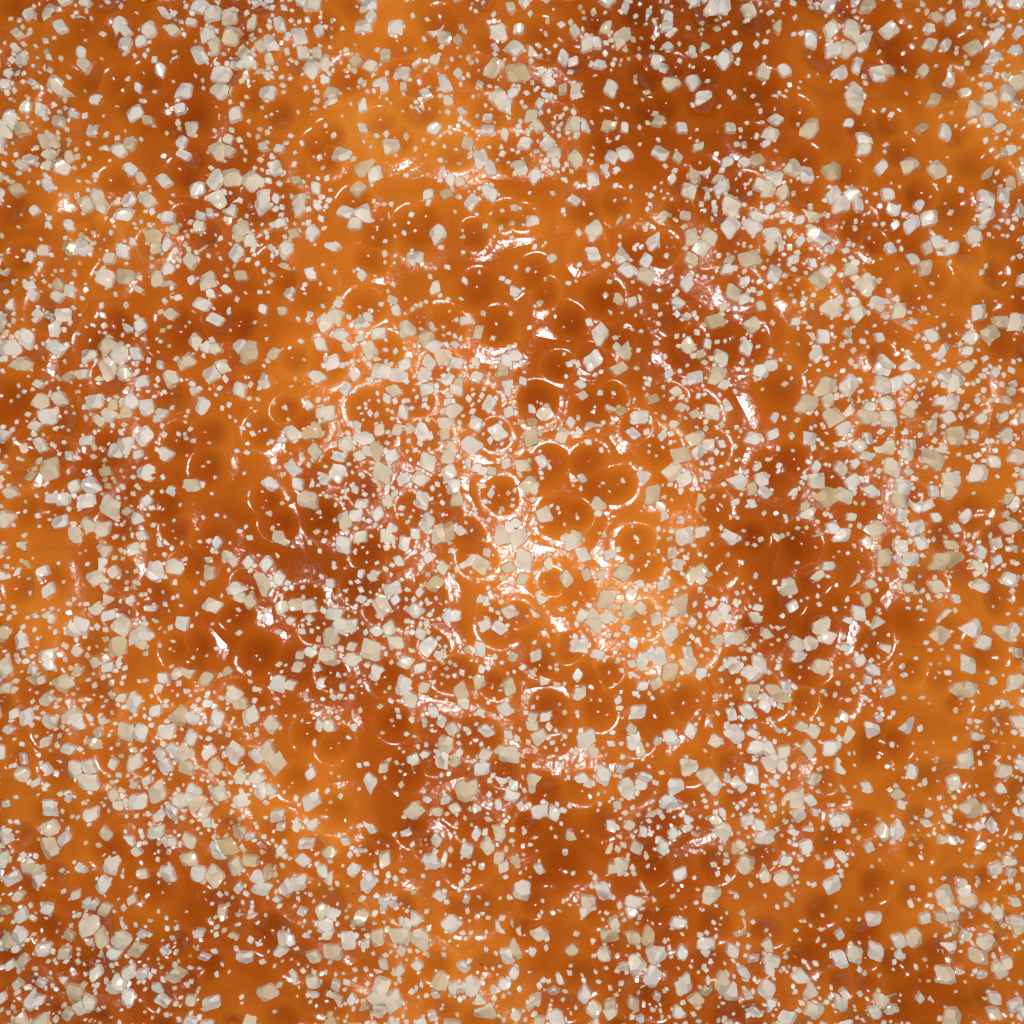}\hspace{0.018\linewidth}%
  \includegraphics[width=0.40\linewidth]{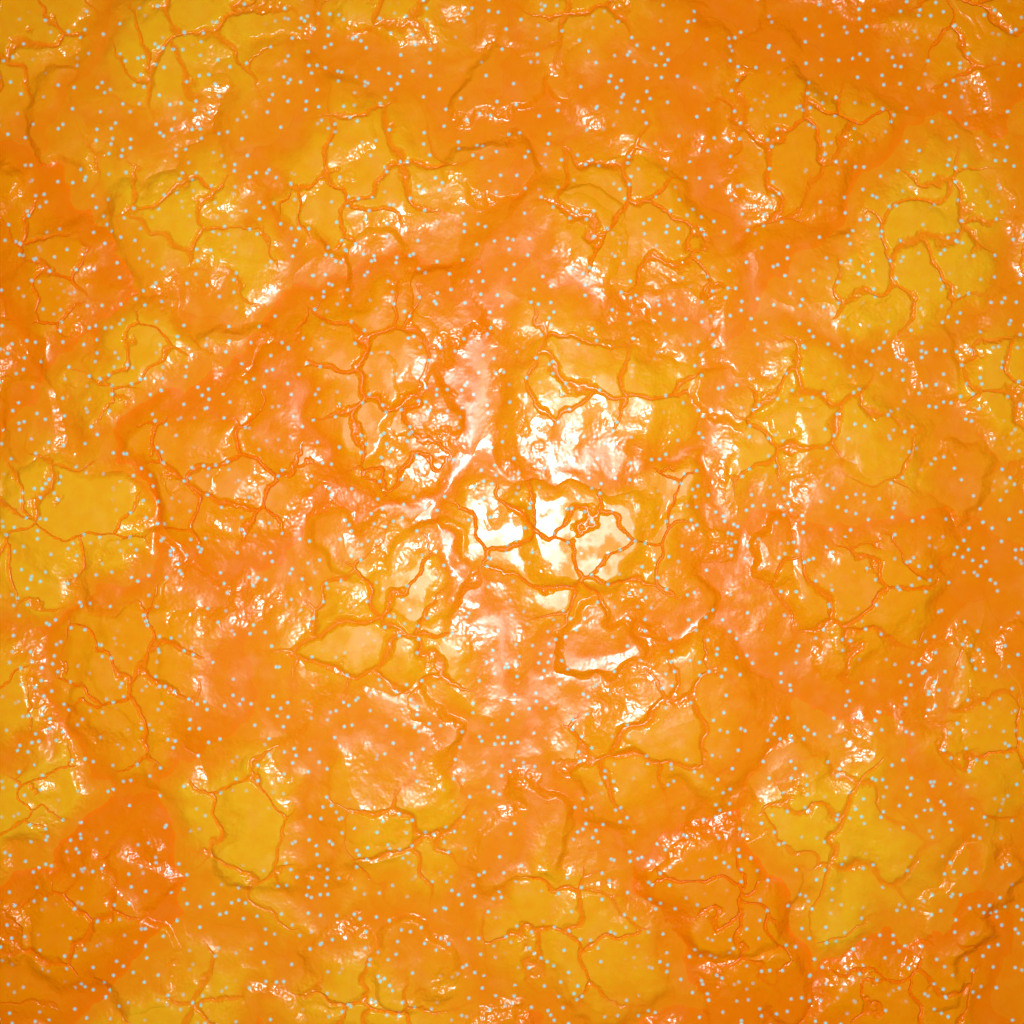}
  \par\vspace{1pt}
  {\fontsize{6.5}{7}\selectfont\itshape\raggedright The video clip features a close-up view of candied orange peel with crystalline sugar coating, translucent amber color from cooking process, sugar crystals highlighting surface dimples, glossy sections where syrup pooled, confectionery transformation of natural texture\par}
\end{minipage}%
\hfill
\begin{minipage}[t]{0.485\linewidth}
  \centering\vspace{0pt}
  \parbox[c][10pt][c]{\linewidth}{\centering\footnotesize\textbf{(d)} Faceted mineral}\par
  \makebox[0.40\linewidth]{\scriptsize Astra ultra}\hspace{0.018\linewidth}%
  \makebox[0.40\linewidth]{\scriptsize\method\ (Ours)}\par\vspace{1pt}
  \includegraphics[width=0.40\linewidth]{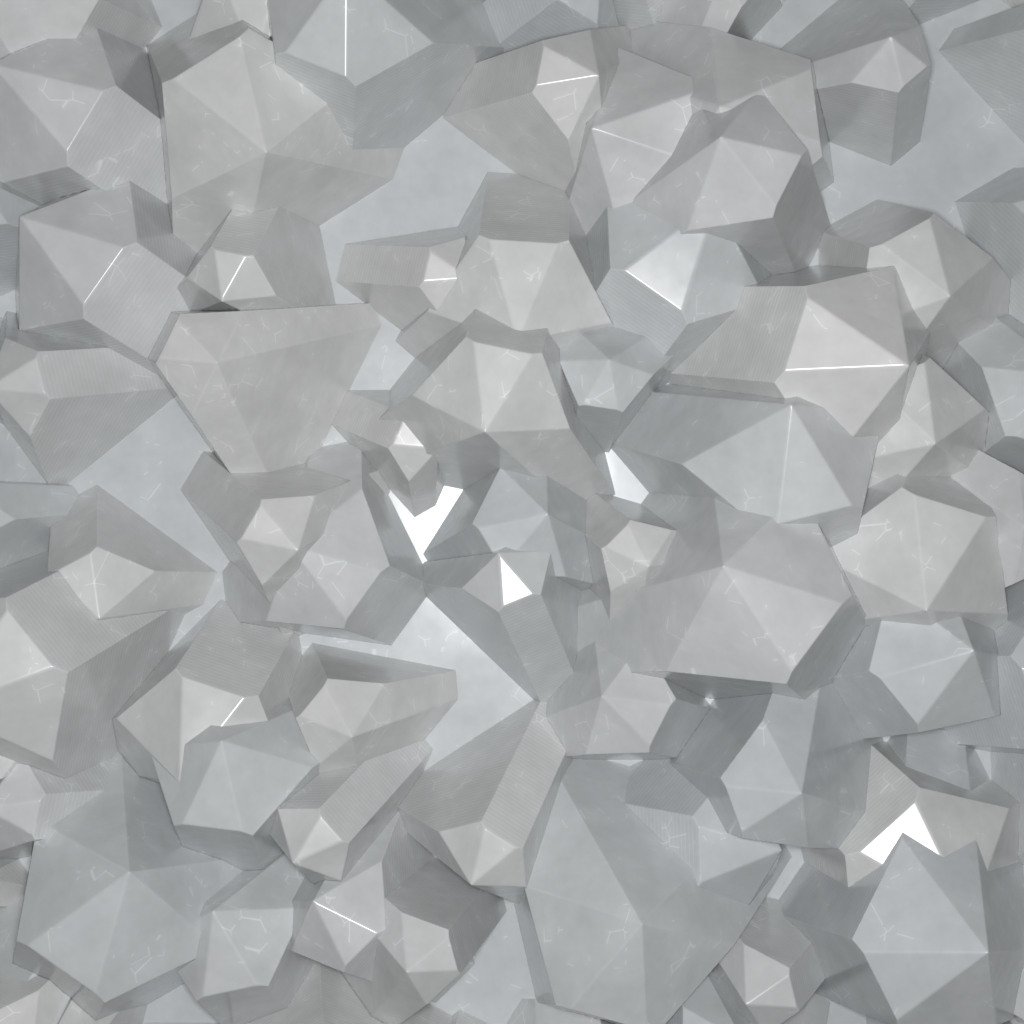}\hspace{0.018\linewidth}%
  \includegraphics[width=0.40\linewidth]{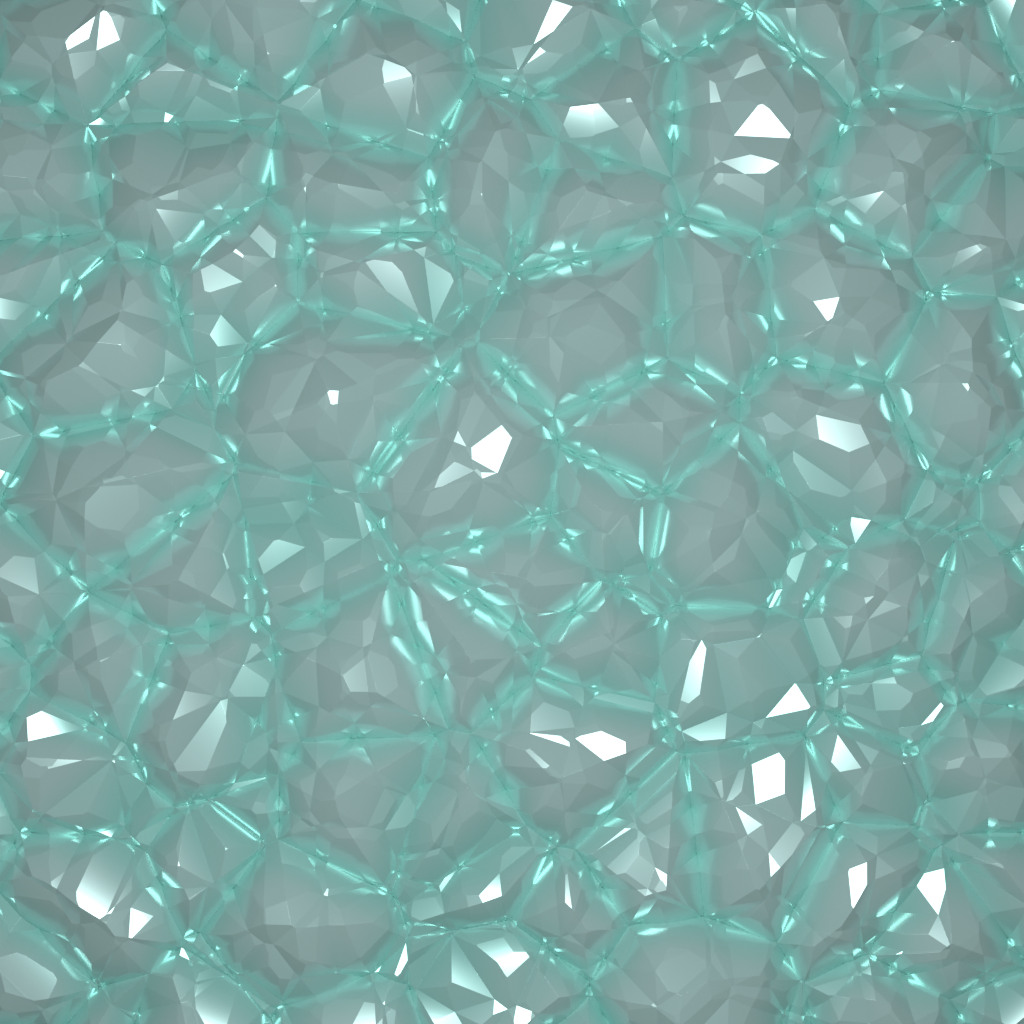}
  \par\vspace{1pt}
  {\fontsize{6.5}{7}\selectfont\itshape\raggedright Crystalline, jagged surface of a quartz crystal with sharp protruding facets and deep angular recesses between crystal faces\par}
\end{minipage}
\par\vspace{3pt}
\begin{minipage}[t]{0.485\linewidth}
  \centering\vspace{0pt}
  \parbox[c][10pt][c]{\linewidth}{\centering\footnotesize\textbf{(e)} Ebony-inlaid teak dragon}\par
  \makebox[0.40\linewidth]{\scriptsize Astra ultra}\hspace{0.018\linewidth}%
  \makebox[0.40\linewidth]{\scriptsize\method\ (Ours)}\par\vspace{1pt}
  \includegraphics[width=0.40\linewidth]{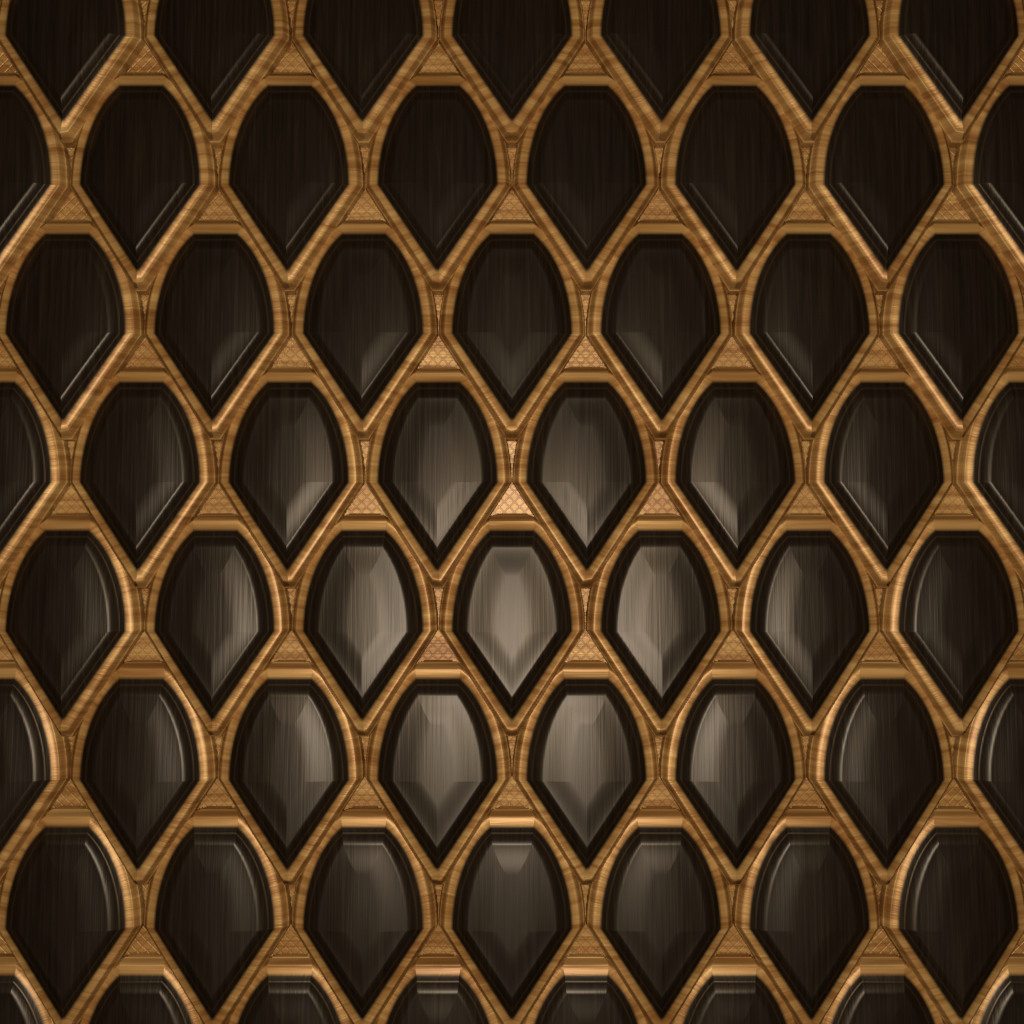}\hspace{0.018\linewidth}%
  \includegraphics[width=0.40\linewidth]{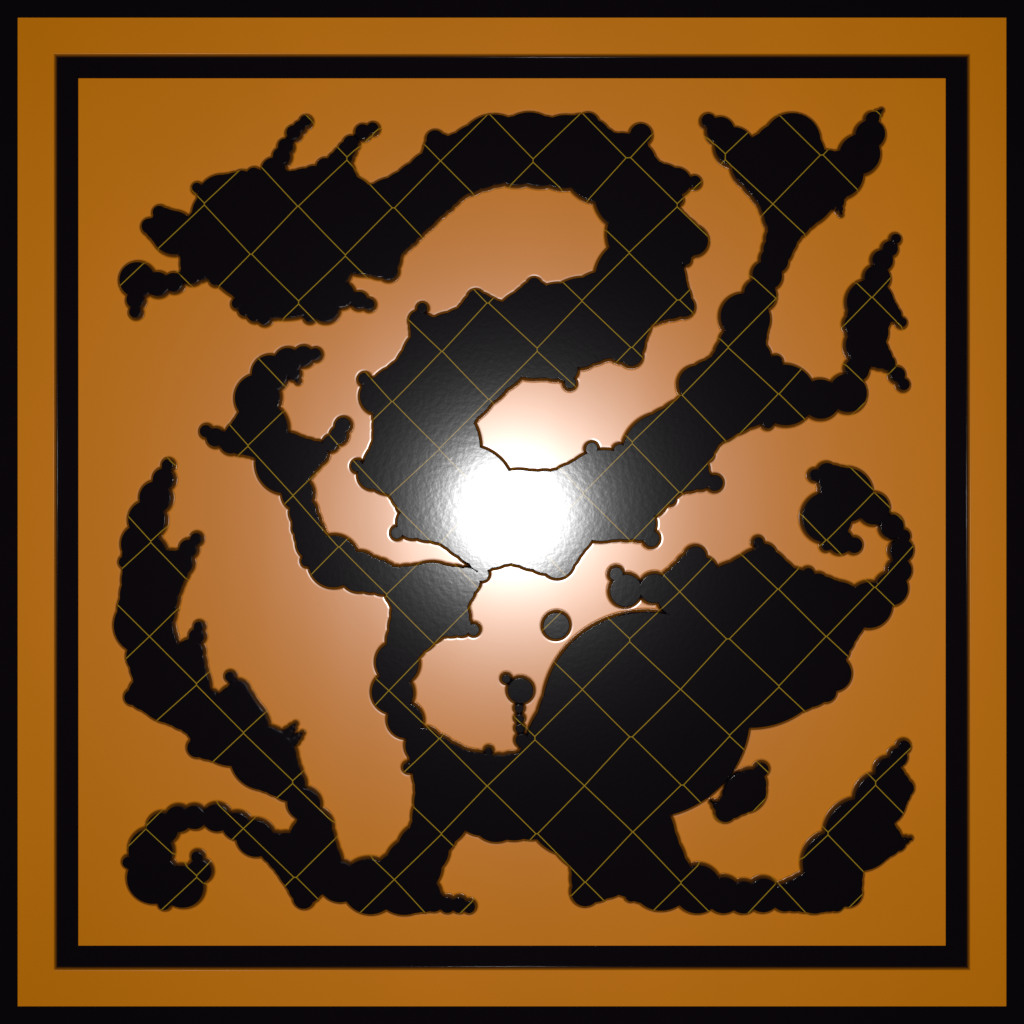}
  \par\vspace{1pt}
  {\fontsize{6.5}{7}\selectfont\itshape\raggedright The video clip features a close-up view of ebony-inlaid teak dragon panel, contrasting dark scales against golden-brown background, precise geometric scale pattern with metallic wood shimmer, deep three-dimensional carving with dramatic undercutting, fine crosshatching texture in background areas\par}
\end{minipage}%
\hfill
\begin{minipage}[t]{0.485\linewidth}
  \centering\vspace{0pt}
  \parbox[c][10pt][c]{\linewidth}{\centering\footnotesize\textbf{(f)} Serrated metal tread}\par
  \makebox[0.40\linewidth]{\scriptsize Astra ultra}\hspace{0.018\linewidth}%
  \makebox[0.40\linewidth]{\scriptsize\method\ (Ours)}\par\vspace{1pt}
  \includegraphics[width=0.40\linewidth]{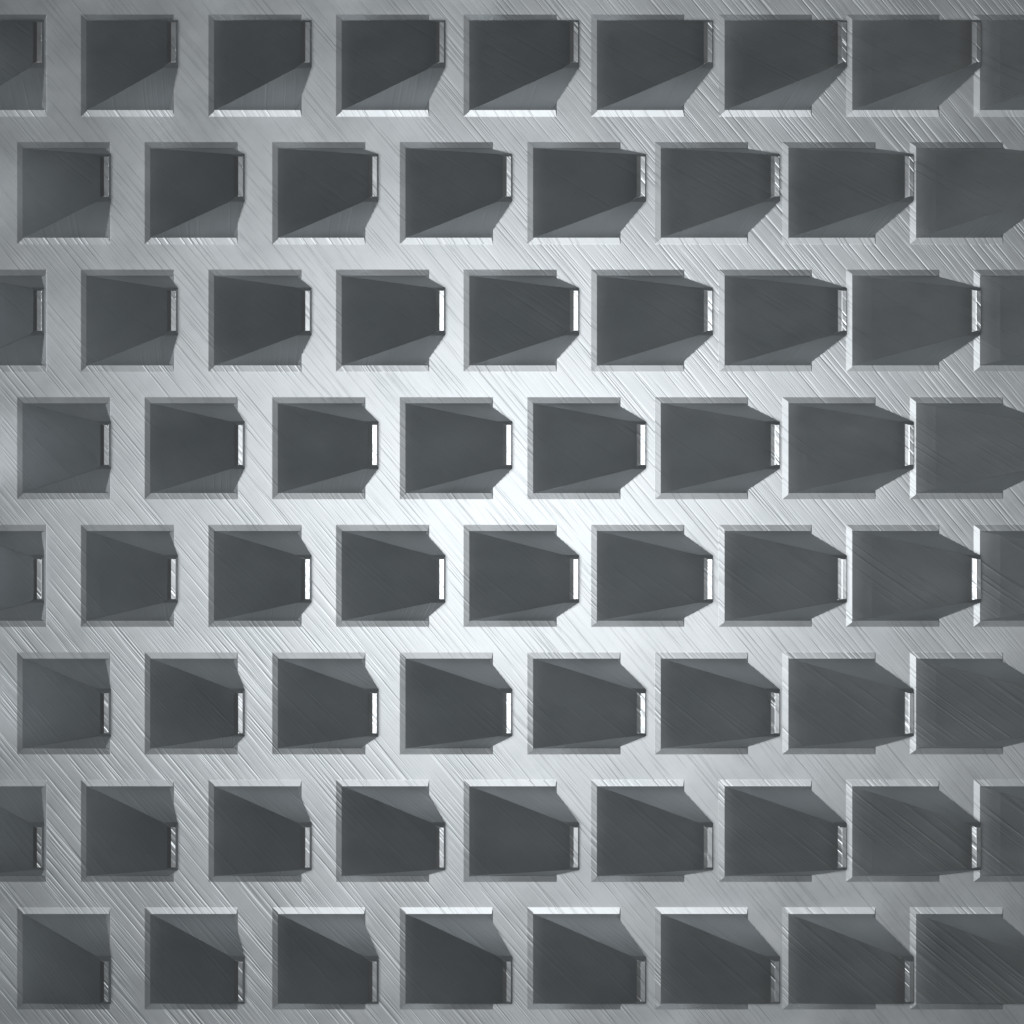}\hspace{0.018\linewidth}%
  \includegraphics[width=0.40\linewidth]{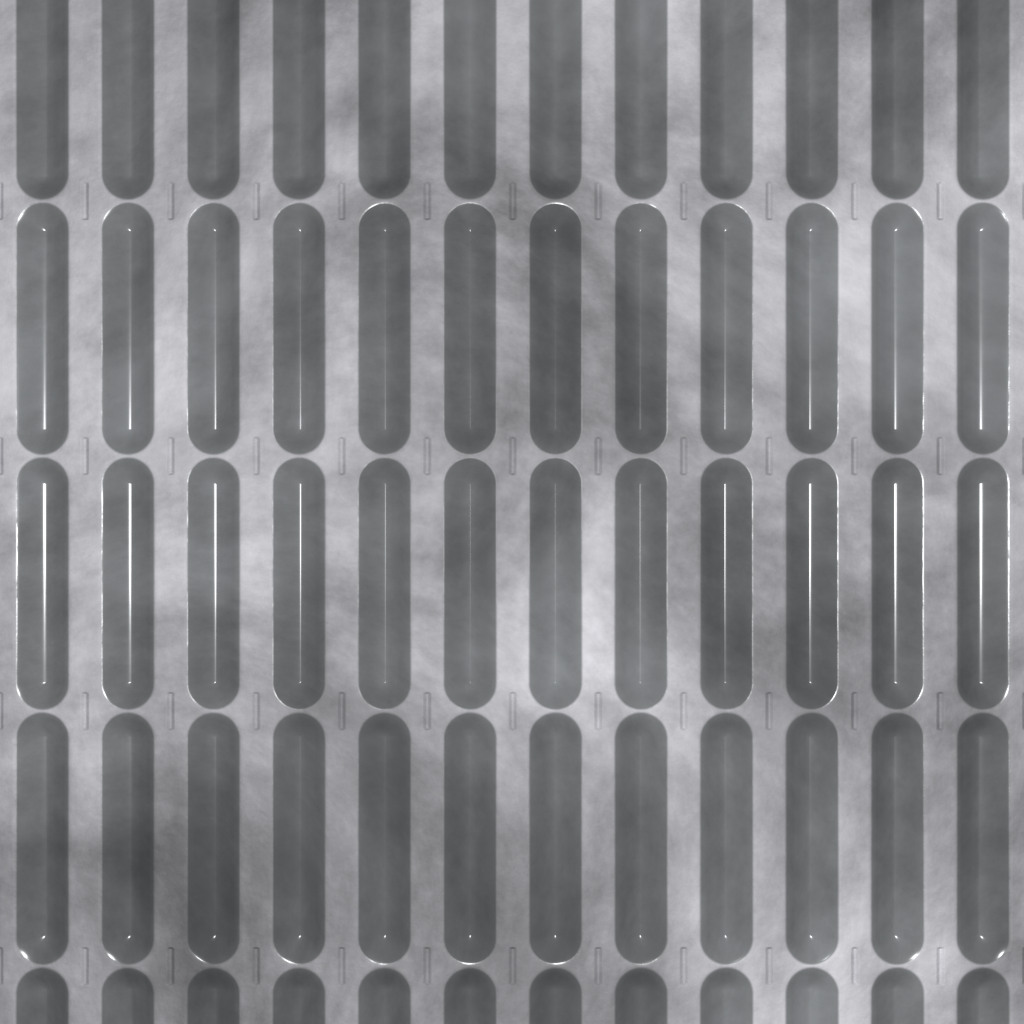}
  \par\vspace{1pt}
  {\fontsize{6.5}{7}\selectfont\itshape\raggedright The video clip features a close-up view of serrated metal tread with tall, tooth-like profiles and undercuts. Micro-scratches run diagonally across the faces. The camera remains stationary, providing a stable, consistent view. Lighting is even and soft, producing a clear, informative look. Strong geometric displacement / true height map.\par}
\end{minipage}
\par
\endgroup

%% file: figures/qualitative/layouts/text2shader_astra_2.tex
\begingroup
\setlength{\parskip}{0pt}
\fontsize{8}{8.5}\selectfont
\begin{minipage}[t]{0.485\linewidth}
  \centering\vspace{0pt}
  \parbox[c][10pt][c]{\linewidth}{\centering\footnotesize\textbf{(g)} Basket weave}\par
  \makebox[0.40\linewidth]{\scriptsize Astra ultra}\hspace{0.018\linewidth}%
  \makebox[0.40\linewidth]{\scriptsize\method\ (Ours)}\par\vspace{1pt}
  \includegraphics[width=0.40\linewidth]{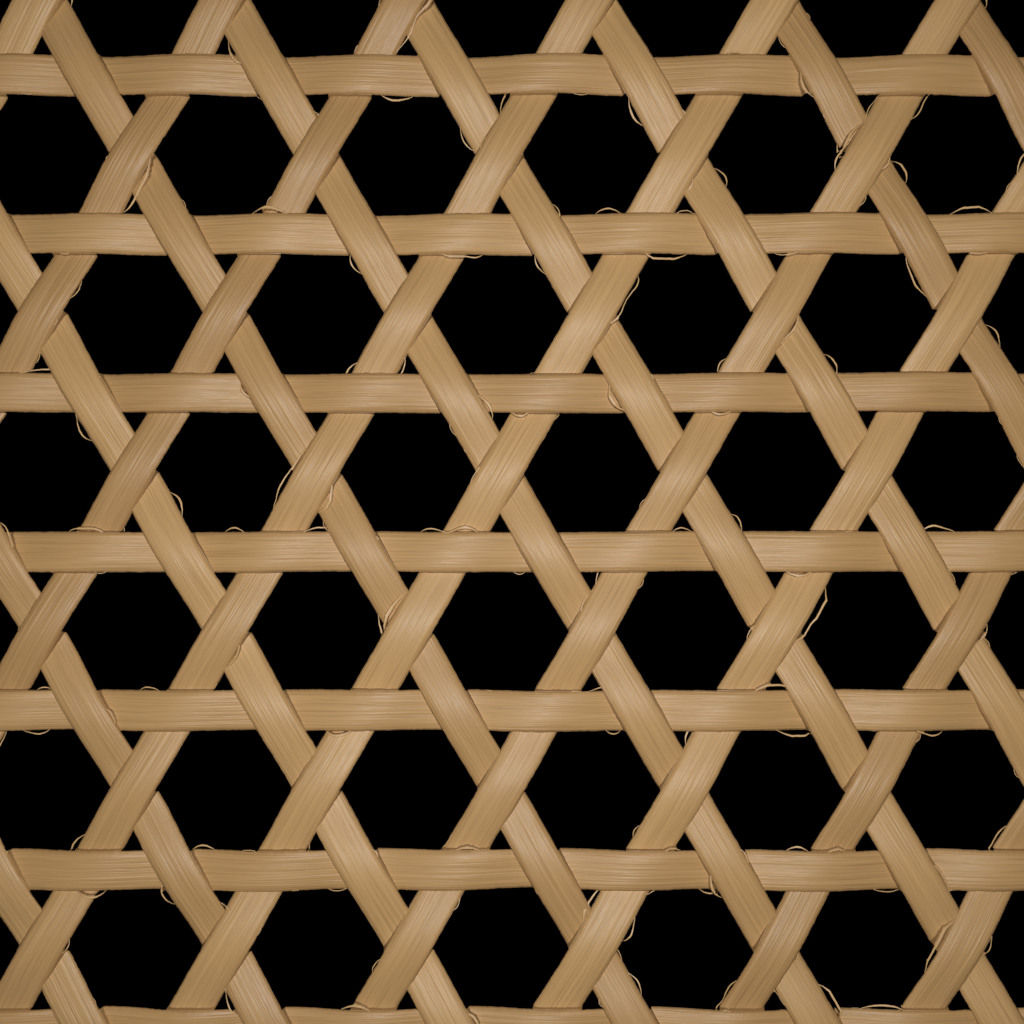}\hspace{0.018\linewidth}%
  \includegraphics[width=0.40\linewidth]{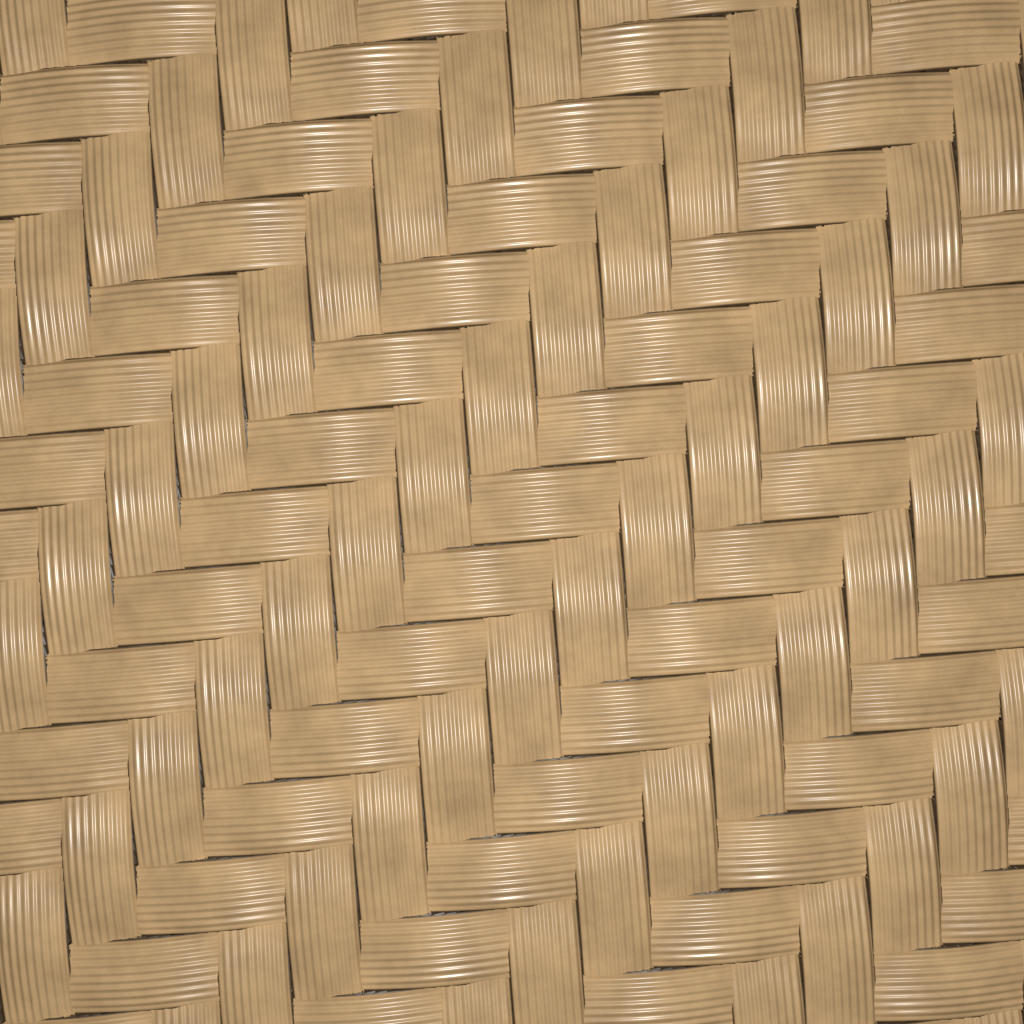}
  \par\vspace{1pt}
  {\fontsize{6.5}{7}\selectfont\itshape\raggedright The video clip features a close-up view of woven cane with pronounced over-under strands forming hexagonal cells. Slight fray and fiber crossings are visible. The framing is tight, filling the scene entirely with the material. There is no camera motion, emphasizing the repetitive pattern. Strong geometric displacement / true height map.\par}
\end{minipage}%
\hfill
\begin{minipage}[t]{0.485\linewidth}
  \centering\vspace{0pt}
  \parbox[c][10pt][c]{\linewidth}{\centering\footnotesize\textbf{(h)} Slate rubble wall}\par
  \makebox[0.40\linewidth]{\scriptsize Astra ultra}\hspace{0.018\linewidth}%
  \makebox[0.40\linewidth]{\scriptsize\method\ (Ours)}\par\vspace{1pt}
  \includegraphics[width=0.40\linewidth]{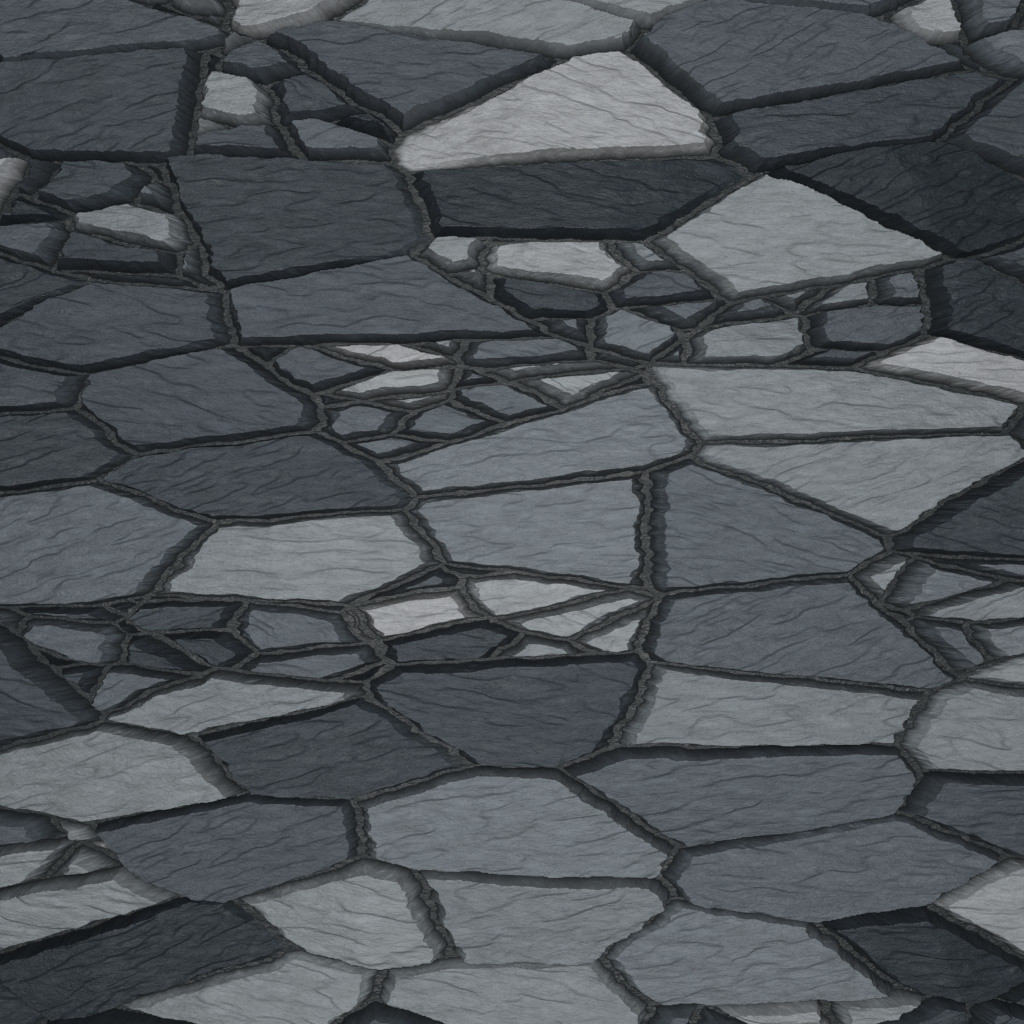}\hspace{0.018\linewidth}%
  \includegraphics[width=0.40\linewidth]{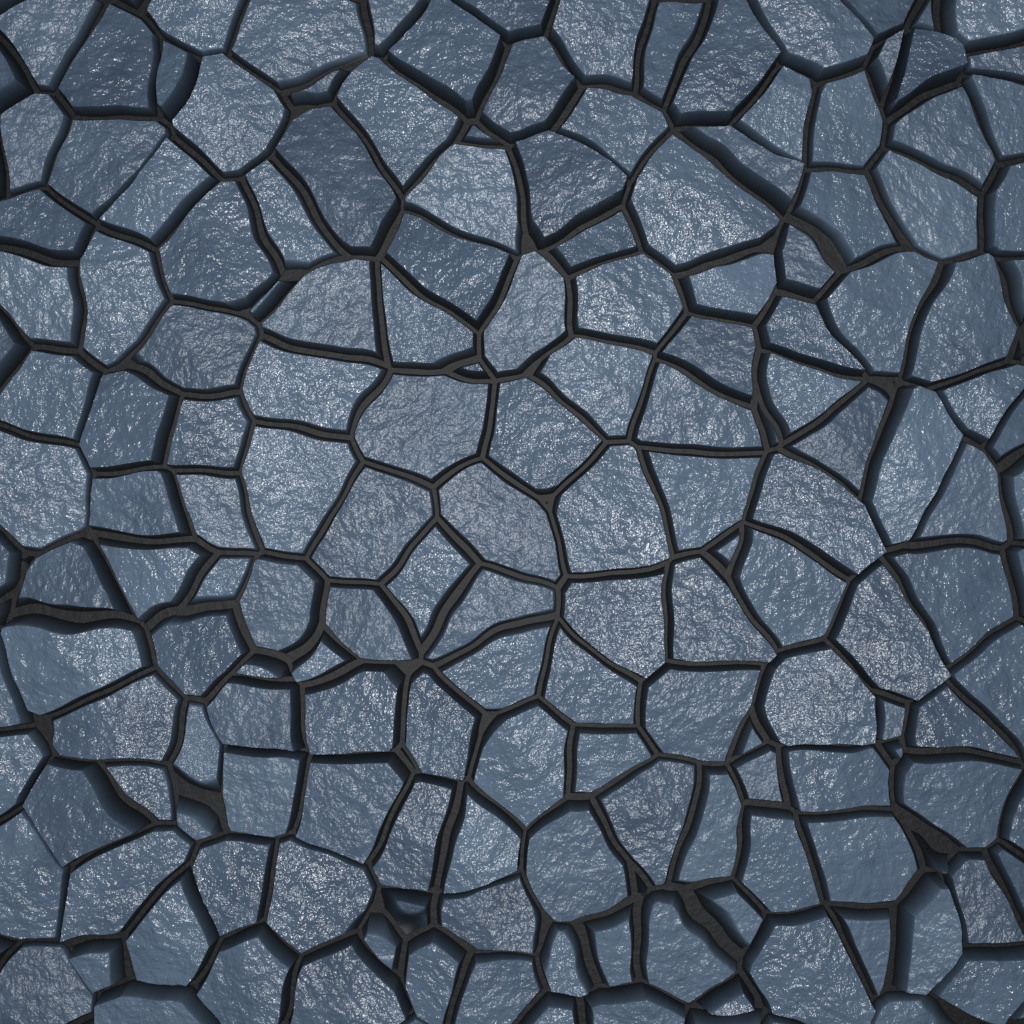}
  \par\vspace{1pt}
  {\fontsize{6.5}{7}\selectfont\itshape\raggedright The video clip features a close-up view of slate rubble wall with blue-grey angular fragments, sharp cleaved faces catching light at varied angles, small gaps and voids adding shadow depth, natural color variation from silver to deep charcoal, traditional construction technique with rustic character\par}
\end{minipage}
\par\vspace{3pt}
\begin{minipage}[t]{0.485\linewidth}
  \centering\vspace{0pt}
  \parbox[c][10pt][c]{\linewidth}{\centering\footnotesize\textbf{(i)} Woven leather straps}\par
  \makebox[0.40\linewidth]{\scriptsize Astra ultra}\hspace{0.018\linewidth}%
  \makebox[0.40\linewidth]{\scriptsize\method\ (Ours)}\par\vspace{1pt}
  \includegraphics[width=0.40\linewidth]{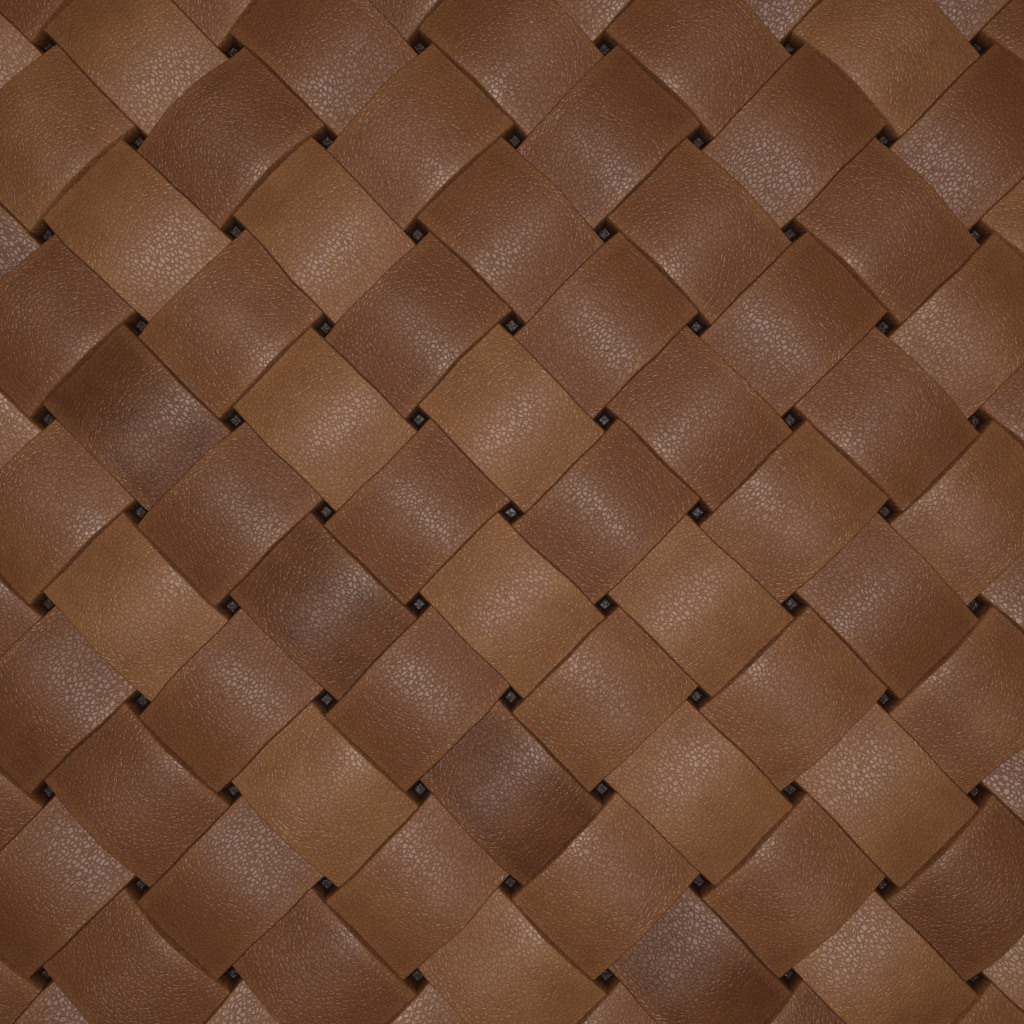}\hspace{0.018\linewidth}%
  \includegraphics[width=0.40\linewidth]{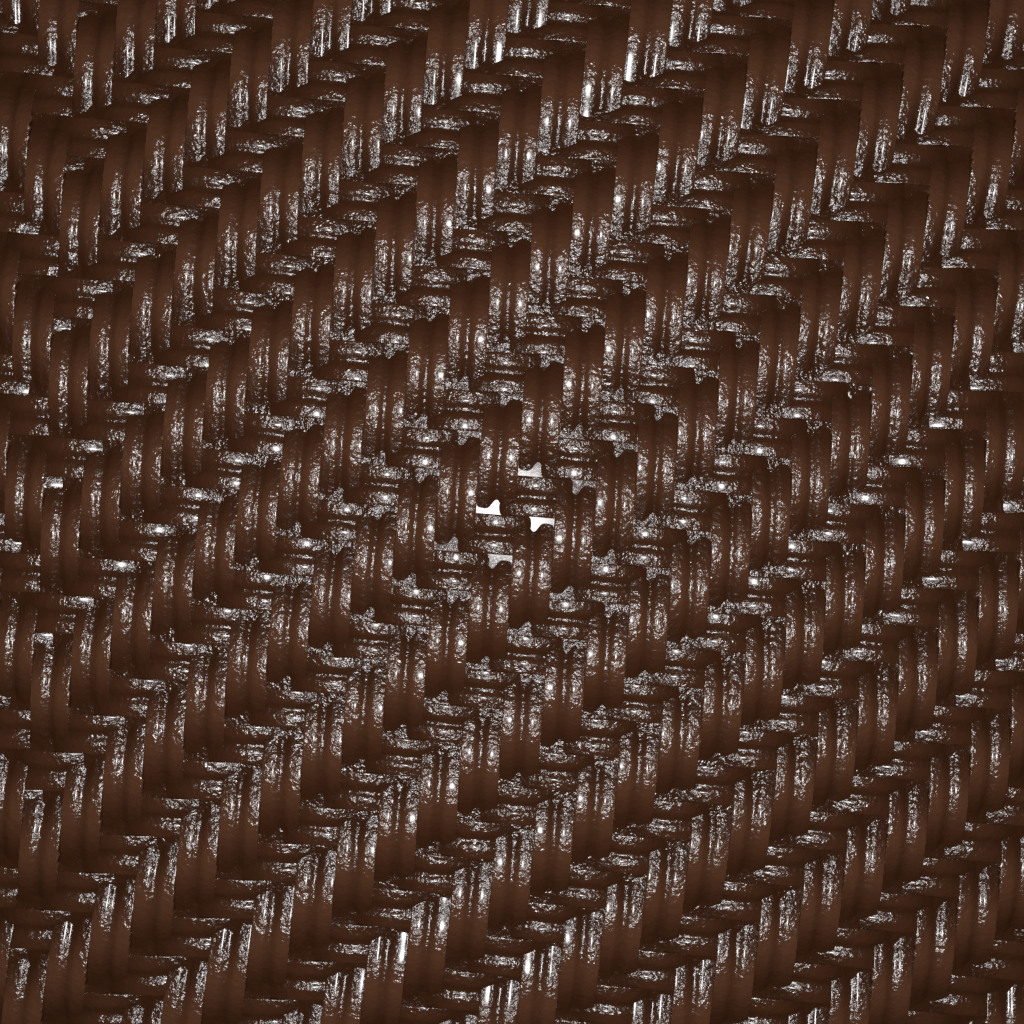}
  \par\vspace{1pt}
  {\fontsize{6.5}{7}\selectfont\itshape\raggedright The video clip features a close-up view of background of a woven leather strap close-up\par}
\end{minipage}%
\hfill
\begin{minipage}[t]{0.485\linewidth}
  \centering\vspace{0pt}
  \parbox[c][10pt][c]{\linewidth}{\centering\footnotesize\textbf{(j)} Hand-plaited leather belt}\par
  \makebox[0.40\linewidth]{\scriptsize Astra ultra}\hspace{0.018\linewidth}%
  \makebox[0.40\linewidth]{\scriptsize\method\ (Ours)}\par\vspace{1pt}
  \includegraphics[width=0.40\linewidth]{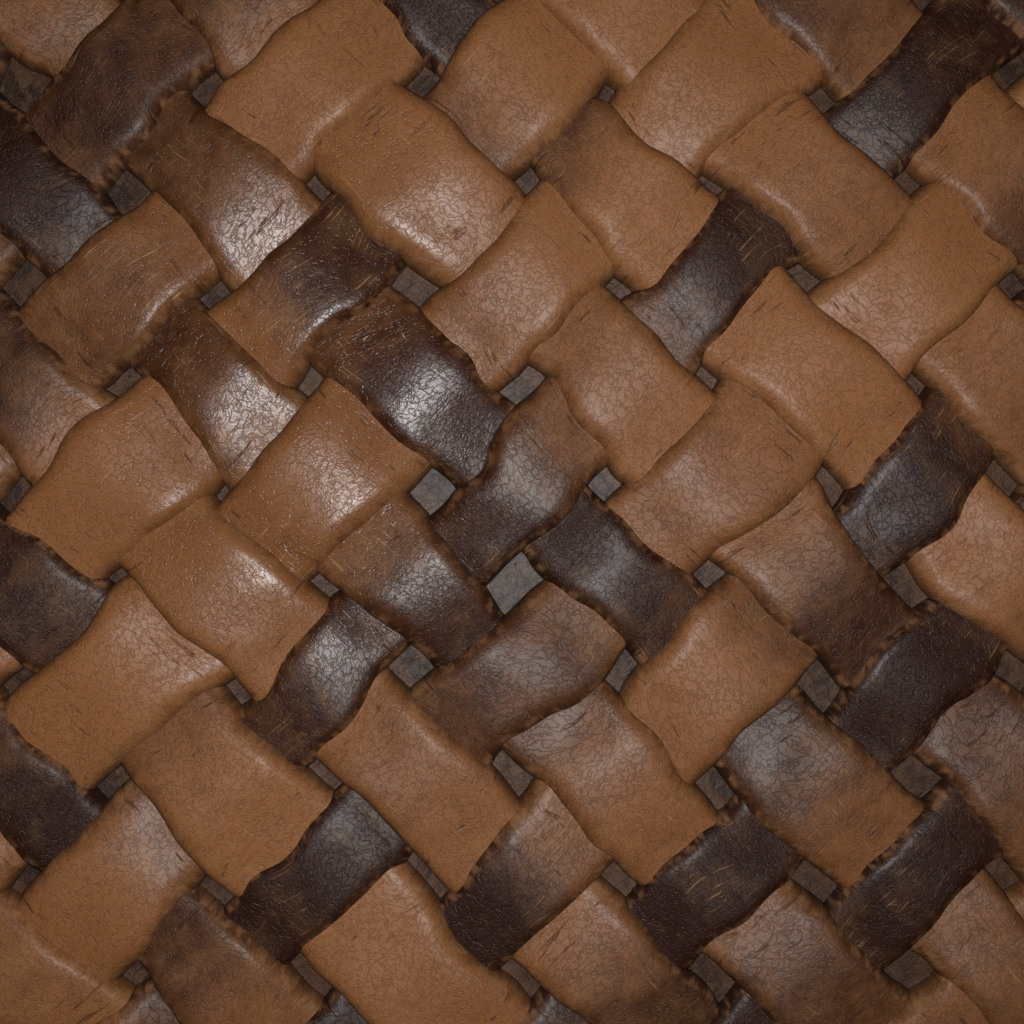}\hspace{0.018\linewidth}%
  \includegraphics[width=0.40\linewidth]{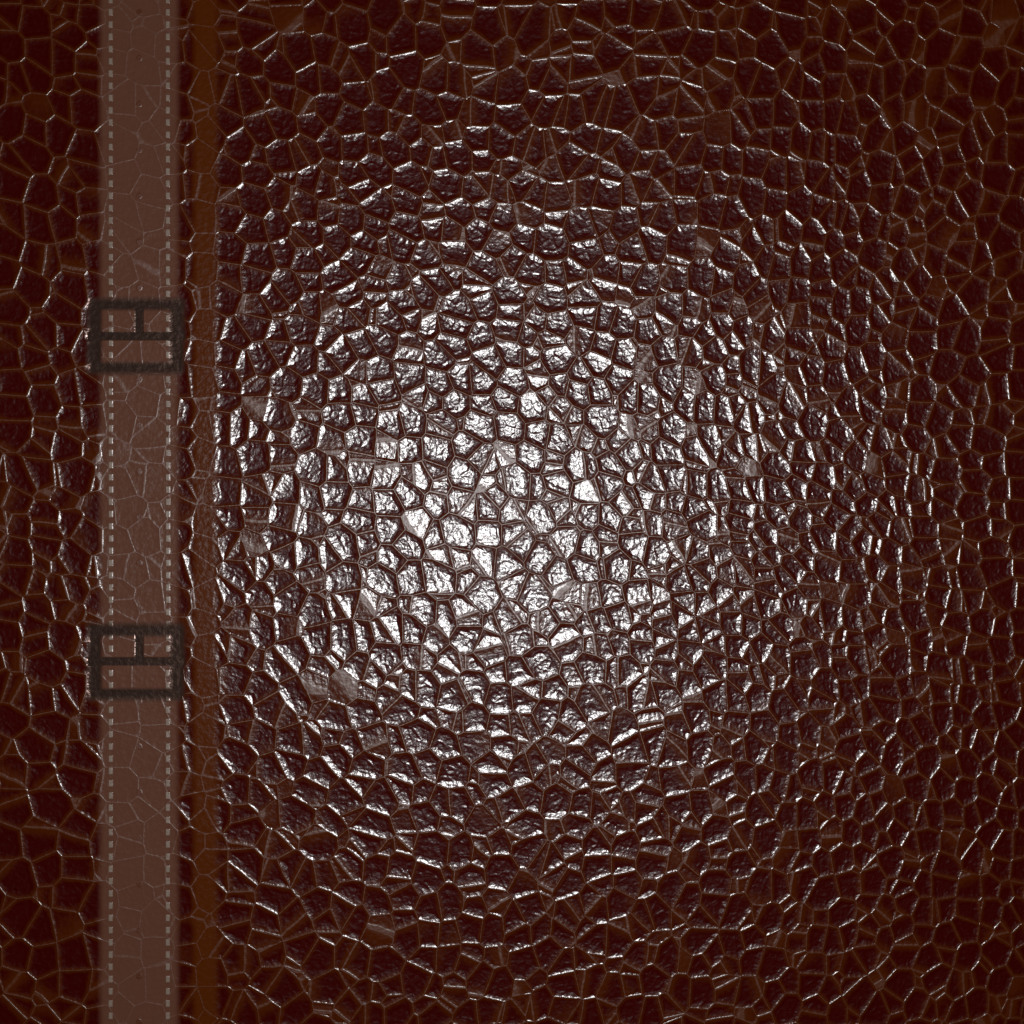}
  \par\vspace{1pt}
  {\fontsize{6.5}{7}\selectfont\itshape\raggedright The video clip features a close-up view of hand-plaited leather belt with uneven charm, honest irregularities showing human handwork, worn polish at buckle contact area, varied strip widths and tensions, authentic artisan character with years of use evident\par}
\end{minipage}
\par\vspace{3pt}
\begin{minipage}[t]{0.485\linewidth}
  \centering\vspace{0pt}
  \parbox[c][10pt][c]{\linewidth}{\centering\footnotesize\textbf{(k)} Ivy-covered surface}\par
  \makebox[0.40\linewidth]{\scriptsize Astra ultra}\hspace{0.018\linewidth}%
  \makebox[0.40\linewidth]{\scriptsize\method\ (Ours)}\par\vspace{1pt}
  \includegraphics[width=0.40\linewidth]{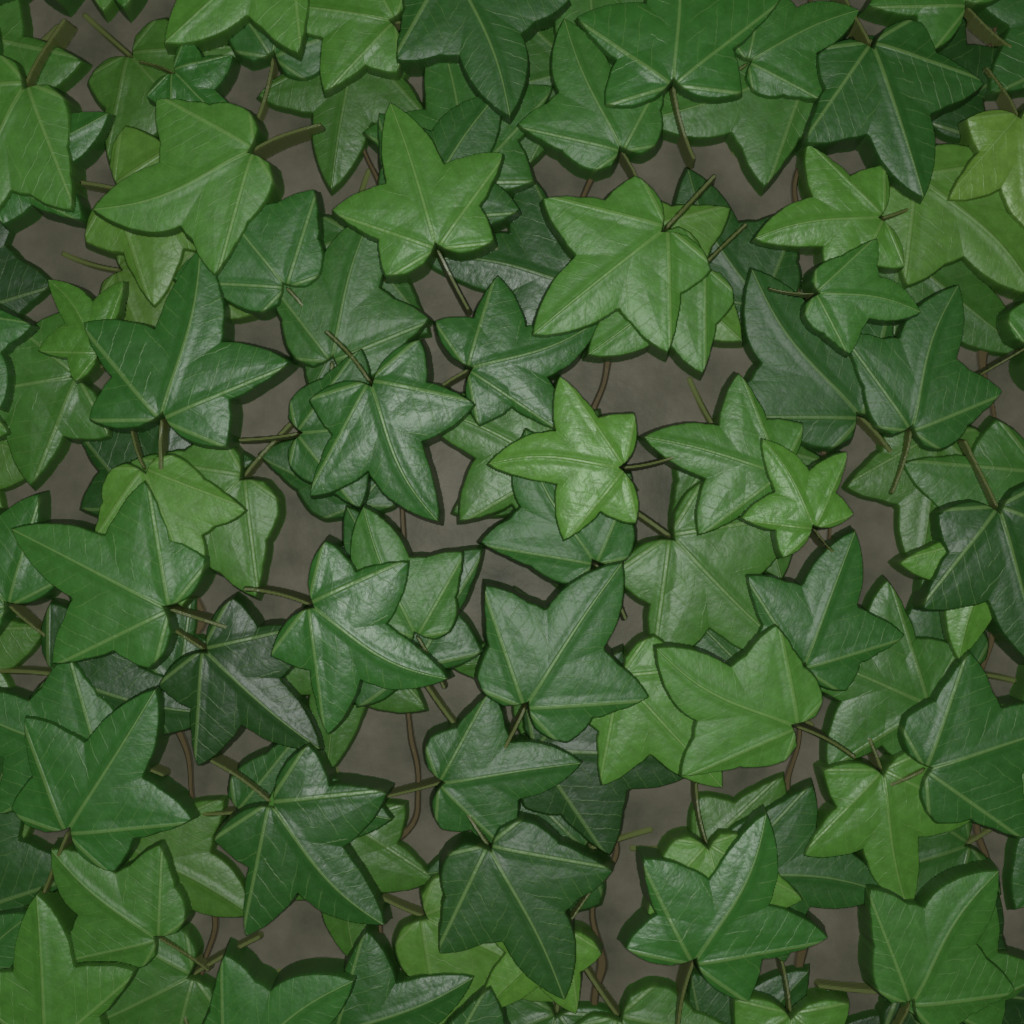}\hspace{0.018\linewidth}%
  \includegraphics[width=0.40\linewidth]{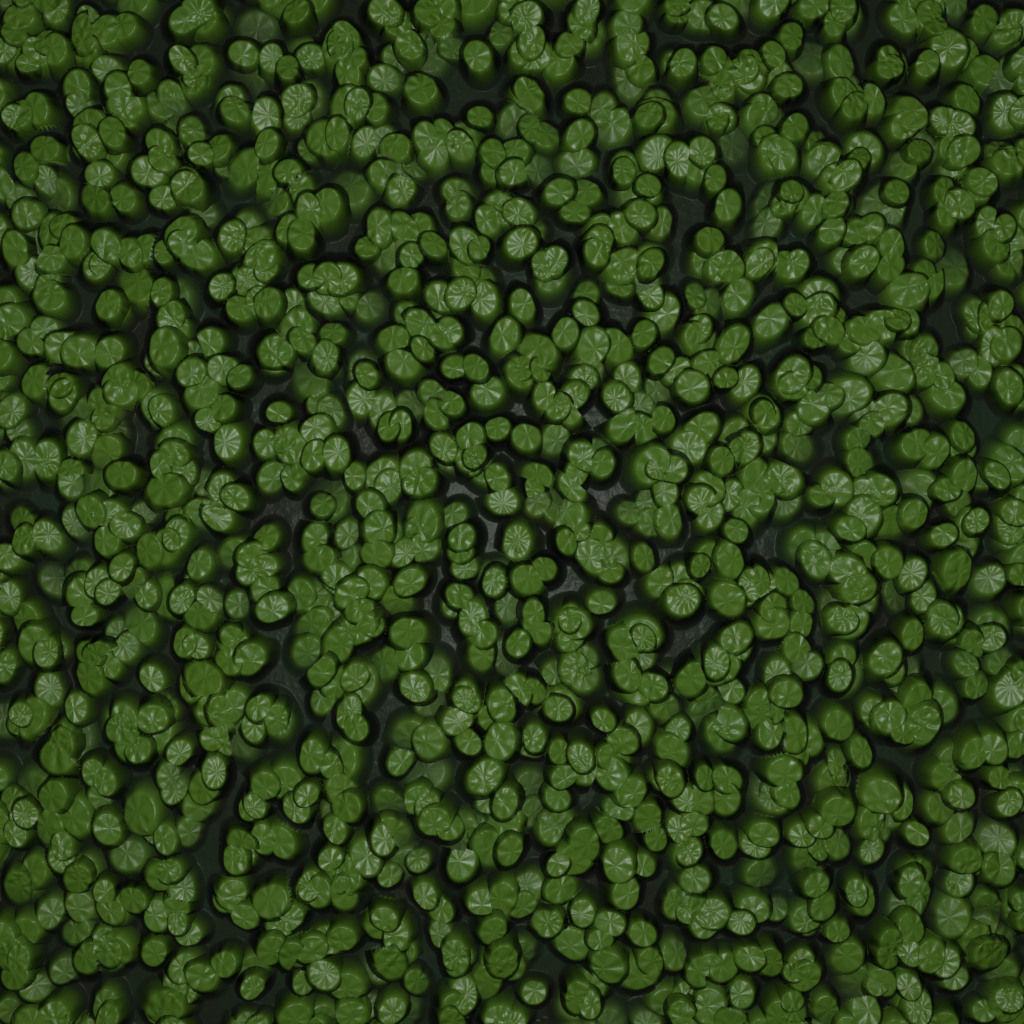}
  \par\vspace{1pt}
  {\fontsize{6.5}{7}\selectfont\itshape\raggedright The video clip features a close-up view of many leafs of ivy cover on bridge. Strong geometric displacement / true height map.\par}
\end{minipage}%
\hfill
\begin{minipage}[t]{0.485\linewidth}
  \centering\vspace{0pt}
  \parbox[c][10pt][c]{\linewidth}{\centering\footnotesize\textbf{(l)} Marine rust}\par
  \makebox[0.40\linewidth]{\scriptsize Astra ultra}\hspace{0.018\linewidth}%
  \makebox[0.40\linewidth]{\scriptsize\method\ (Ours)}\par\vspace{1pt}
  \includegraphics[width=0.40\linewidth]{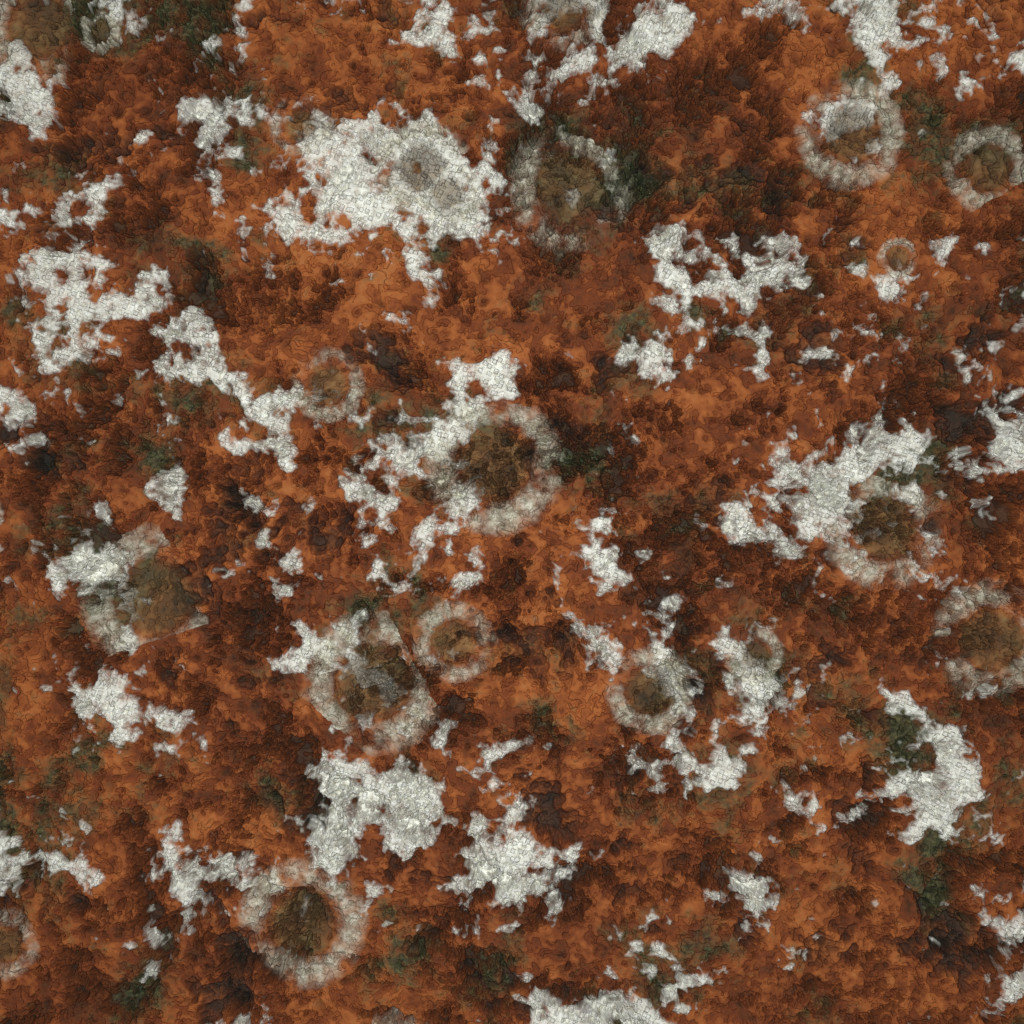}\hspace{0.018\linewidth}%
  \includegraphics[width=0.40\linewidth]{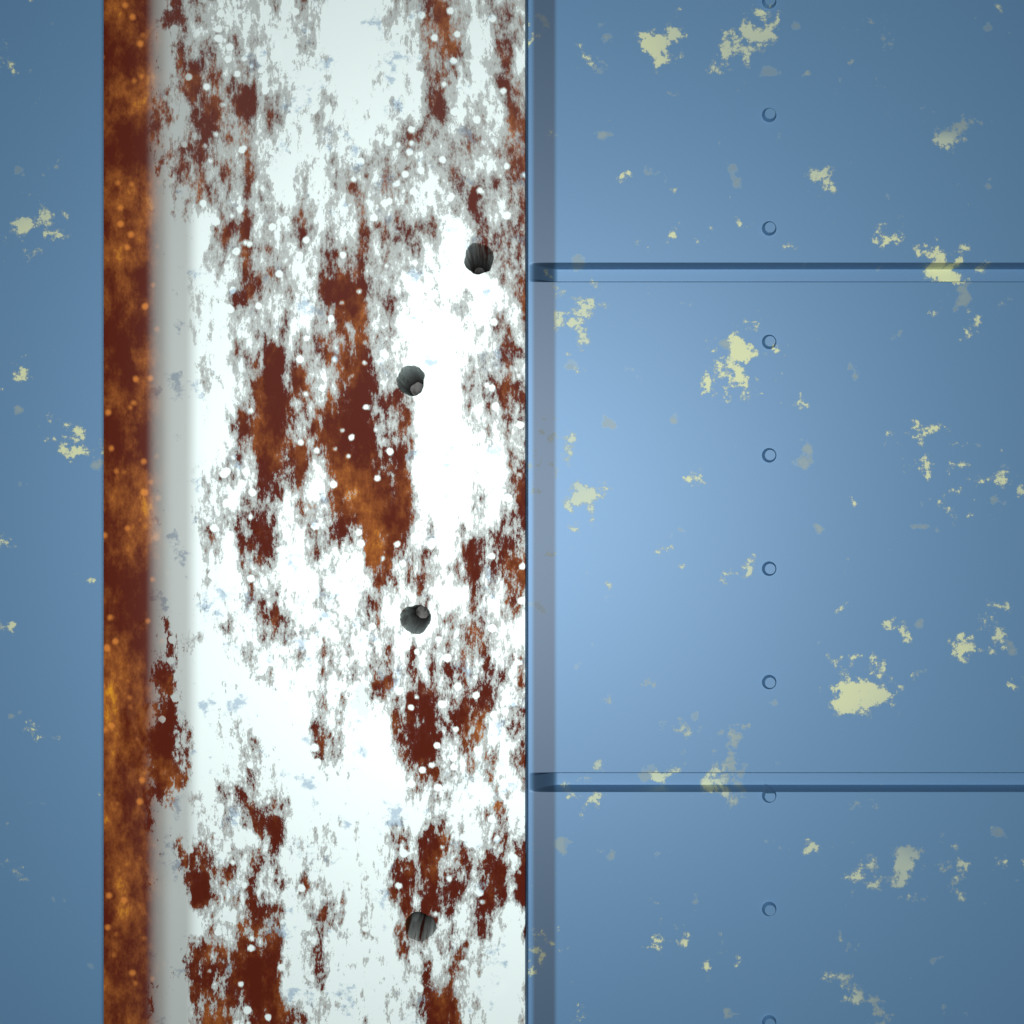}
  \par\vspace{1pt}
  {\fontsize{6.5}{7}\selectfont\itshape\raggedright The video clip features a close-up view of marine rust on ship hull plate, extreme corrosion with deep pitting and surface loss, salt deposits creating white crystalline patches, barnacle scars and bio-fouling residue, harsh environment evident in severe deterioration\par}
\end{minipage}
\par
\endgroup

%% file: sections/appendix_limitations.tex
\section{Limitations}
\label{app:limitations}
\label{app:failure-cases}

\subsection{Pattern, geometry, and program complexity}

\begin{figure}[!htbp]
  \centering
  \input{figures/qualitative/layouts/failure_cases_selected}
  \caption{Selected limitations: complex-pattern mismatch (first column), geometry and
  relief mismatch (second column), and excessive graph complexity (third column). Targets appear
  above the corresponding Cycles renders.}
  \label{fig:failure-cases}
\end{figure}
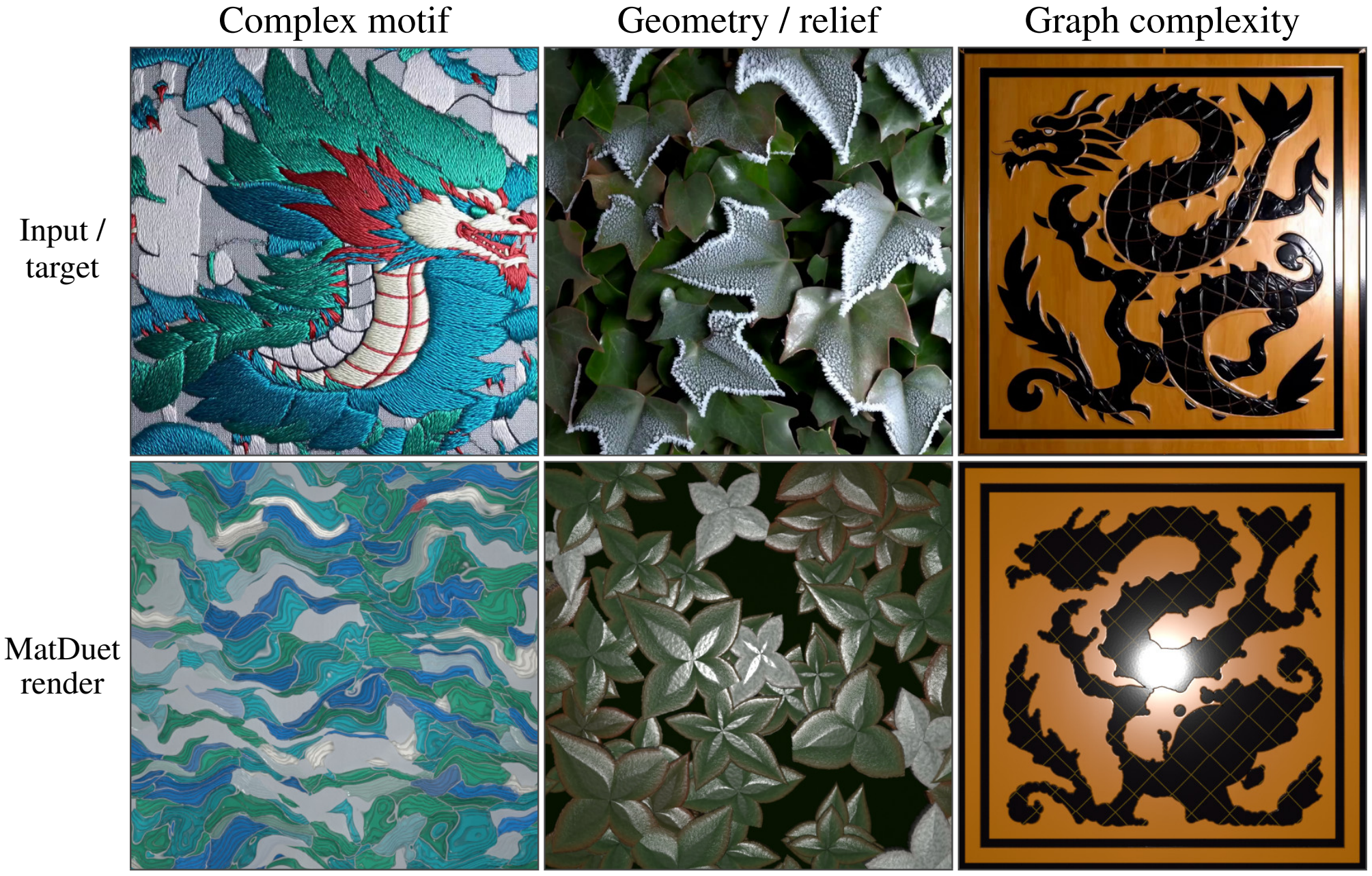

Figure~\ref{fig:failure-cases} illustrates three distinct limitations.
In the first column, colored bands reproduce part of the palette but lose the dragon's shape
and embroidered structure. In the second column, repeated leaf clusters differ from the
target's irregular overlapping leaves, curled edges, and surface detail.
The third column retains a recognizable dragon silhouette but uses 300 fitted disc primitives;
its executed Blender graph contains 1,940 nodes and 2,580 links. Semantically
meaningful control parameters support editing, but do not ensure a compact
underlying program. A small set of exposed controls can still drive a large
node graph that is difficult to inspect and modify. These examples describe
observed limitations; they do not establish their frequency or isolate their
causes.

\subsection{Generated observations and geometry}
\label{app:generated-geometry}

Generated views and relightings define a plausible appearance instance. They
need not be mutually consistent or identify a unique physical material behind
the original input. Inconsistencies in the generated observations may propagate
to the reconstructed material through program synthesis and parameter fitting.
Since generated oblique views are particularly susceptible to synthesis errors,
we use the six frontal relightings for continuous parameter optimization and
candidate selection. The oblique views provide auxiliary numerical and visual
feedback for subsequent program revisions. Improvements in the frontal fitting
score alone, however, do not establish correct surface relief.

\paragraph{Effect of video-generation errors.}
The Oracle ablation in Appendix~\ref{app:oracle-ablation} evaluates reconstruction
from consistent observations rendered directly from the source materials.
On the same 89 MatSynth materials, \method achieves an LPIPS of 0.2568 with
source-rendered observations and 0.3195 with generated observations.
In both settings, interleaving program revisions with parameter optimization
improves reconstruction quality over Post-opt, reducing LPIPS from 0.2953 to
0.2568 on MatSynth-Oracle and from 0.3570 to 0.3195 on MatSynth-I2V.
These results suggest that interleaving benefits reconstruction even in the
presence of video-generation errors.

\paragraph{Consistency-based filtering.}
Our current pipeline uses the generated observations without explicit
consistency filtering. One potential criterion for screening generated
sequences is the Residual Parallax Coherence (RPC) metric introduced by
VideoNeuMat~\citep{xue2026videoneumat}, which measures how consistently
residual parallax after image rectification varies with camera motion.
While RPC may help identify geometric inconsistencies, it does not establish
the physical consistency of lighting and reflectance. Whether filtering or
regenerating sequences based on such criteria improves downstream
reconstruction remains an open question.

Differentiable-renderer approximations introduce a further
source of discrepancy, motivating the separate Cycles evaluation of every
refined candidate.

\paragraph{Transmission and subsurface scattering.}
Materials with significant transmission or subsurface scattering remain
challenging for \method. In additional experiments, we extend our differentiable
renderer with approximations for rough transmission and subsurface scattering
using planar refraction and screen-space diffusion, respectively. These
approximations allow gradient-based optimization of the corresponding material
parameters, but do not fully capture the light transport simulated by Blender
Cycles. We observe flickering artifacts in reconstructed rough glass under
changing viewpoints and insufficient subsurface scattering in reconstructed
skin. Improving the fidelity of these differentiable approximations is an
important direction for future work.

\subsection{Optimization objective and semantic similarity}

Our differentiable optimization objective emphasizes texture style and color,
while candidate selection relies on LPIPS. Improvements in these objectives
do not consistently translate into improvements in DreamSim or CLIP.
Exploring alternative optimization objectives and candidate selection
criteria that better balance perceptual and semantic similarity remains an
important direction for future work.

%% file: figures/qualitative/layouts/failure_cases_selected.tex
\begingroup
\newcommand{\failureheading}[1]{%
  \makebox(512,60){\fontsize{10.5}{11}\selectfont #1}}
\begin{minipage}{0.96\linewidth}
\setlength{\unitlength}{\linewidth}%
\divide\unitlength by 1739%
\begin{picture}(1739,1104)%
  \put(12,532){\makebox(155,512){\shortstack{\fontsize{9}{10}\selectfont Input /\\\fontsize{9}{10}\selectfont target}}}%
  \put(12,12){\makebox(155,512){\shortstack{\fontsize{9}{10}\selectfont MatDuet\\\fontsize{9}{10}\selectfont render}}}%
  \put(175,1044){\failureheading{Complex motif}}%
  \put(175,532){\includegraphics[width=512\unitlength]{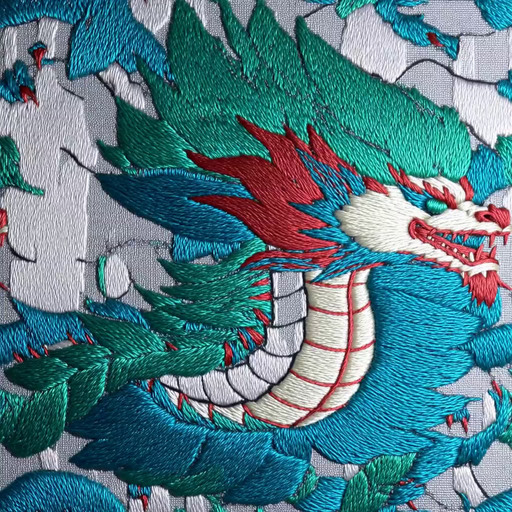}}%
  \put(176,533){\color[gray]{0.2745}\linethickness{2\unitlength}\framebox(510,510){}}%
  \put(175,12){\includegraphics[width=512\unitlength]{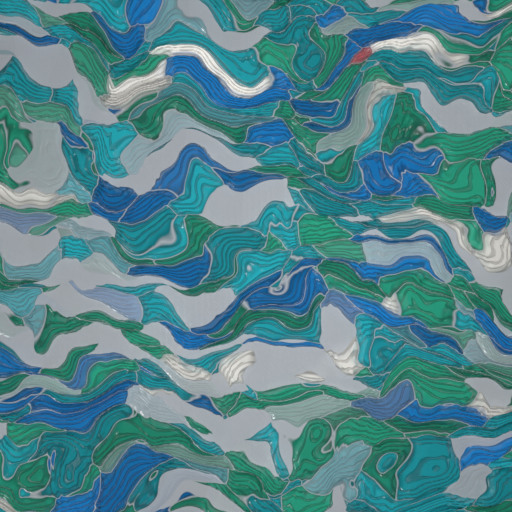}}%
  \put(176,13){\color[gray]{0.2745}\linethickness{2\unitlength}\framebox(510,510){}}%
  \put(695,1044){\failureheading{Geometry / relief}}%
  \put(695,532){\includegraphics[width=512\unitlength]{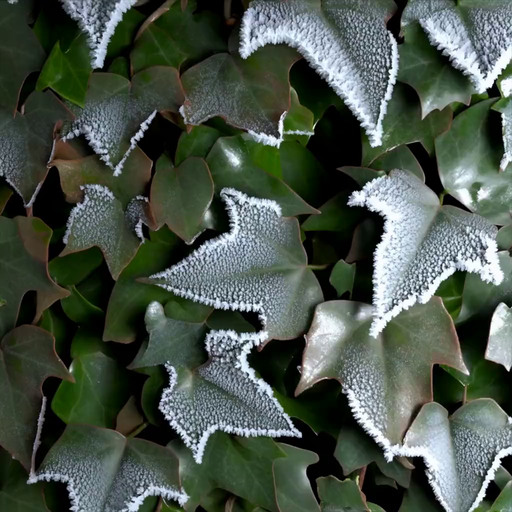}}%
  \put(696,533){\color[gray]{0.2745}\linethickness{2\unitlength}\framebox(510,510){}}%
  \put(695,12){\includegraphics[width=512\unitlength]{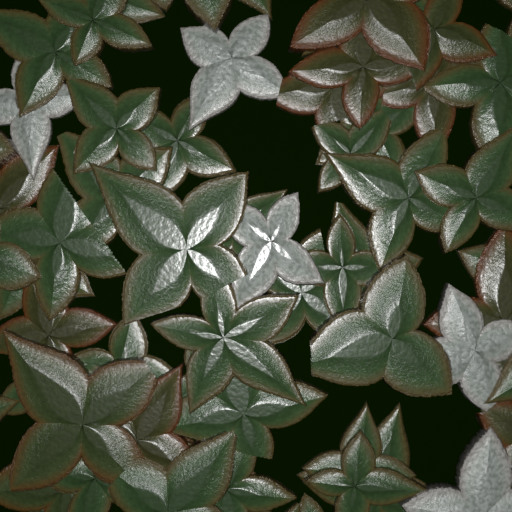}}%
  \put(696,13){\color[gray]{0.2745}\linethickness{2\unitlength}\framebox(510,510){}}%
  \put(1215,1044){\failureheading{Graph complexity}}%
  \put(1215,532){\includegraphics[width=512\unitlength]{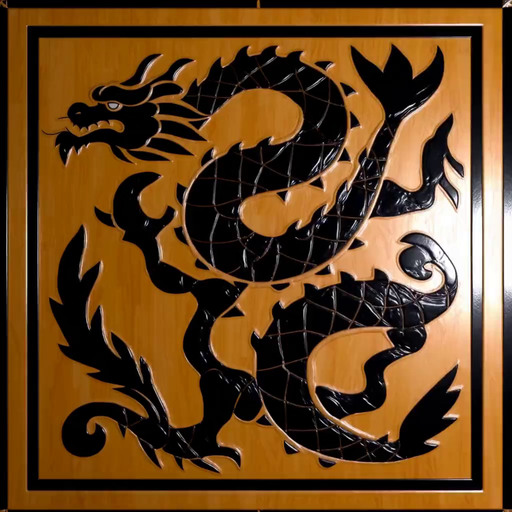}}%
  \put(1216,533){\color[gray]{0.2745}\linethickness{2\unitlength}\framebox(510,510){}}%
  \put(1215,12){\includegraphics[width=512\unitlength]{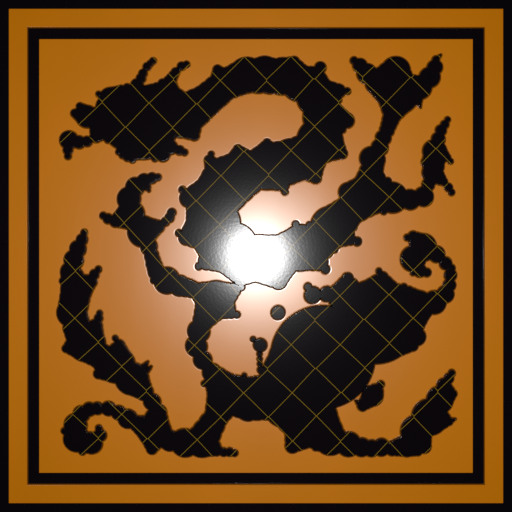}}%
  \put(1216,13){\color[gray]{0.2745}\linethickness{2\unitlength}\framebox(510,510){}}%
\end{picture}%
\end{minipage}%
\endgroup

%% file: sections/appendix_agent.tex
\section{Agent Prompts}
\label{app:agent-prompts}

The following application-level instructions document the saved six-round
VideoNeuMat configuration with a pairwise critic. They supplement the
coding-agent harness's own system instructions; ablations and alternative
harnesses may use different instructions.
The primary writer may delegate graph edits but handles integration, rendering,
and measurement.

Prompts 1 and 2 present the writer instructions, with repeated text and operational
details omitted for readability. Prompts 3--6 present the visual-critic prompts.
Shader and parameter declarations are specified
in Appendix~\ref{app:shader-interface}.

\subsection{Coding-agent initialization}
\label{app:initial-prompt}

\begin{promptbox}{Prompt 1. Coding-agent initialization}
\input{appendix_materials/coding_initial_condensed}
\end{promptbox}

\subsection{Coding-agent revision}
\label{app:revision-prompt}

\begin{promptbox}{Prompt 2. Coding-agent revision}
\input{appendix_materials/coding_revision_condensed}
\end{promptbox}

\subsection{Visual-critic prompts}
\label{app:critic-prompts}

Each pairwise call receives Prompt 3 as its system message. Its user message
contains Prompt 4 followed by the applicable guidance from Prompt 5, then the
reference image and candidate render in that order. The field
\texttt{\{pair\_label\}} identifies the image and its camera/light configuration.
The merge call receives Prompt 3 and the text in Prompt 6; it receives the
per-image reports as text rather than images. The fields \texttt{\{n\}} and
\texttt{\{fragments\}} are replaced by the number and labeled contents of the
available reports. Failed pairs, when present, are identified in an additional
instruction not to infer their contents. No view LPIPS value is supplied to the
critic.

\begin{promptbox}{Prompt 3. Visual critic: system message}
\input{appendix_materials/critic_system}
\end{promptbox}

\begin{promptbox}{Prompt 4. Visual critic: one reference/render pair}
\input{appendix_materials/critic_pair}
\end{promptbox}

\begin{promptbox}{Prompt 5a. Additional guidance for a frontal lighting pair}
\input{appendix_materials/critic_light_note}
\end{promptbox}

\begin{promptbox}{Prompt 5b. Additional guidance for an oblique-view pair}
\input{appendix_materials/critic_view_note}
\end{promptbox}

\begin{promptbox}{Prompt 6. Visual critic: merge the per-image reports}
\input{appendix_materials/critic_merge}
\end{promptbox}

\subsection{Evaluation feedback and round history}
\label{app:feedback-format}

The next coding round reads a Markdown report, \texttt{verdict.md}. This report
combines a validation outcome, numerical appearance diagnostics, and the
critic's natural-language report. It reports program violations when execution
or validation fails; otherwise, the revision report includes the lighting
score, available tone/highlight diagnostics, and the secondary oblique-view
score. The merged critique uses the eight headings specified in Prompt 6.
The lighting score determines numerical selection; critique text and the
oblique-view score guide subsequent agent revisions.

The display below is an \emph{abridged format template} derived from the saved scorer,
not a recorded model response. Angle-bracketed fields denote runtime values
or generated prose. Optional diagnostic lines are shown; the history table
appears once at least two rounds have been recorded.

\begin{promptbox}{Feedback format. Revision report read by the next coding round}
\textbf{Validator verdict}

\textbf{Verdict: REVISE} --- LPIPS \texttt{<lighting score>};
reward \texttt{<reward>}.

- Tone: render is \textbf{\texttt{<bias hint>}}
(brightness delta \texttt{<value>}).

- Highlight: \textbf{\texttt{<bias hint>}}.

- Oblique views (SECONDARY, not gated): mean LPIPS
\texttt{<view score>} over \texttt{<count>} phase-2 cameras
(worst \texttt{<worst-view score>}).

\textbf{Visual critique (Gemini VLM, format: merged-8)}

1. \textbf{Family match}: \texttt{<yes/no and explanation>}

2. \textbf{Structure}: \texttt{<count, scale, shape, or layout mismatches>}

3. \textbf{Alignment}: \texttt{<orientation, offset, or stretch>}

4. \textbf{Color/tone}: \texttt{<palette and brightness mismatches>}

5. \textbf{Lighting/material response}: \texttt{<gloss and relief-shading errors>}

6. \textbf{Relief reality (views)}: \texttt{<parallax, depth, and self-shadowing>}

7. \textbf{What is already correct}: \texttt{<properties to preserve>}

8. \textbf{Single most important fix}: \texttt{<prioritized change>}

\textbf{Your previous rounds on this material}

\texttt{round | LPIPS | vs prev | views | family | most important fix then}

\texttt{<round> | <score> | <delta> | <score> | <yes/no> | <fix text>}

Every round's exact source is kept: \texttt{/task/output/history/round\_N.py}.
Best so far: \textbf{round \texttt{<N>}} at LPIPS \texttt{<score>}
(\texttt{/task/output/history/round\_<N>.py}).
\end{promptbox}

The machine-readable history records \texttt{round}, \texttt{lpips},
\texttt{lpips\_worst\_light}, \texttt{lpips\_views},
\texttt{contract\_pass}, \texttt{passed}, \texttt{family\_match},
\texttt{most\_important\_fix}, and the path to the saved shader.
The agent-facing table shows scores and changes over rounds, the family judgment,
and the earlier prioritized fix. If the current score is worse than an earlier
one, the report identifies that earlier round and source, allowing the agent to
compare programs or restore the earlier version. The history preserves program
snapshots and evaluation summaries; it does not preserve the previous agent's
conversation transcript.

%% file: appendix_materials/coding_initial_condensed.tex
\textbf{Task and budget.} This is round 1 of up to 6. Create a valid first
material, then end the turn so later rounds can refine it. Aim to finish within
15 minutes; the agent phase has a 45-minute cutoff. Leave a renderable shader
available throughout the round.

\textbf{Evidence.} Inspect six frontal reference images under different lights
and six oblique views under fixed overhead lighting. Use changes across the
lights to distinguish base color, gloss, and relief. Use the oblique views to
check parallax, self-shadowing, and silhouette. Match the dominant pattern
before polishing fine detail.

\textbf{Program.} Write \texttt{shader\_material(material)} using procedural
Blender nodes. Only \texttt{bpy} and \texttt{math} imports are allowed; do not use
image textures, external assets, or scene-level API access. Wire the material
output explicitly. Expose at least three meaningful scalar, color, or vector
controls as labeled \texttt{PARAM} nodes. Store their literal values in a single
\texttt{main\_params()} function called at the end of the shader builder.

\textbf{Procedure.}
\begin{enumerate}
  \setlength{\itemsep}{2pt}
  \item Write a complete shader before iterating, including its parameter nodes
    and stored values.
  \item Render and measure it; preserve a known-good copy after a successful
    render. Use at most three render/measure passes, sequentially.
  \item Match base color, metallic response, roughness, and surface relief.
    Use displacement for larger relief and bump for finer detail. Camera and
    lighting are supplied by the rendering setup.
  \item Check the shader contract and leave a valid program. If the last edit
    fails to render, restore the known-good copy before ending the turn.
\end{enumerate}

\textbf{Evaluation.} The primary score is mean LPIPS over the six frontal
lighting conditions. Oblique-view LPIPS is secondary and does not determine
candidate selection.
Automatic parameter refinement follows the round and uses the frontal images;
check inherited relief parameters against the oblique views in later rounds.

%% file: appendix_materials/coding_revision_condensed.tex
\textbf{Task and budget.} Improve the current shader using the reference images,
evaluation report, and saved round history. Target about 20 minutes and finish
by 25 minutes, before the 45-minute agent cutoff. Work on a copy and replace the
current output only after the edited program renders successfully.

\textbf{Procedure.}
\begin{enumerate}
  \setlength{\itemsep}{2pt}
  \item Read the evaluation report. If it says INVALID, repair the violation,
    verify the program, and end the turn.
  \item Compare the current shader with the saved best earlier round. Restore
    the stronger version or preserve only the later changes that helped.
    Repeated unresolved critique calls for a different kind of correction.
  \item Extract actionable mismatches by heading: structure, alignment,
    color/tone, lighting/material response, relief, and fine texture. Preserve
    what is already correct. Prioritize structure and scale, then tone, then
    detail. Verify the highest-priority critique against the reference pixels.
  \item Render and measure a baseline using the current settings. If the
    material family is wrong, replace the base pattern generator first. A
    family replacement may be retained before the final round even if LPIPS
    initially worsens; the final round must not replace the current result
    with a worse-scoring shader.
  \item Group the remaining edits by graph region: pattern/coordinates,
    palette/mixing, and detail/relief/material response. Integrate at most four
    changes, checking each with a sequential render and measurement. Revert a
    change that fails or worsens LPIPS while preserving earlier accepted edits.
    Start no new integration render after 22 minutes.
  \item Adjust exposed values through \texttt{main\_params()}, or declare a new
    labeled and connected parameter node. Keep the shader and parameter
    declarations valid. Check relief with oblique renders when geometry changes.
  \item Run a final contract check and render/measurement. Publish the verified
    copy; if verification fails, retain the last valid output. Do not invoke
    the automatic differentiable optimizer from the writer phase.
\end{enumerate}

\textbf{State and feedback.} The next round receives the program, numerical
diagnostics, critique, and history rather than the previous conversation.
If feedback supplies action identifiers, record which actions were implemented
or rejected. Always leave a valid shader for the next round.

%% file: appendix_materials/critic_system.tex
You are a strict visual reviewer for procedural material reproduction. You compare a candidate render against a reference image (and its spec, when given) and report mismatches with evidence. Judge pattern-first: material family, then structure (counts, scale, layout), then alignment, then color/tone, then fine texture. A plausible-looking render that has the wrong structure is a bad match. Never reward extra detail that is absent in the reference. Report only what you can see; be specific and quantitative.

%% file: appendix_materials/critic_pair.tex
Image 1 is the REFERENCE, image 2 the candidate RENDER --- SAME viewpoint and light for both: \{pair\_{}\allowbreak{}label\}. This is one probe of a twelve-image set; report only what THIS pair shows, tersely.

At most 8 compact Markdown bullets:

- family: yes/no --- one clause why

- concrete structure mismatches visible here (repeat counts, element size/aspect, layout, gaps --- with numbers)

- lighting/material-response mismatches here (hotspot footprint/intensity, falloff, gloss/roughness breakup, relief shading strength and direction)

- what is already correct here (must be preserved)

- last line exactly: ``fix-for-this-image: \textless{}the one change this pair most demands\textgreater{}''

%% file: appendix_materials/critic_light_note.tex
After pattern structure, also compare the lighting/material response: hotspot footprint and intensity, falloff rate, gloss/roughness breakup, metallic reflectivity, and relief shading strength and direction. Distinguish lighting mismatches (roughness/metallic/bump wrong) from texture mismatches (base color pattern wrong).

%% file: appendix_materials/critic_view_note.tex
This pair is an OBLIQUE view (camera \textasciitilde{}34 deg off vertical, light fixed overhead) --- the only viewpoint where REAL displaced relief separates from a bump-shading fake. Judge relief REALITY: parallax between elements, self-shadowing, silhouette/edge break-up, and relief depth vs the reference. IMPORTANT: the material is defined on the central tile only; away from center the procedural repeat phase is unconstrained, so offset repeats there are NOT errors. Do not report global registration/phase mismatches of far-from-center repeats --- judge pattern scale, element shape, relief depth and material response only.

%% file: appendix_materials/critic_merge.tex
You are given \{n\} per-image critiques of ONE candidate shader, rendered against its reference set: up to six frontal LIGHTS (fixed camera, light orbiting --- labels light\_{}\allowbreak{}0..5) and up to six OBLIQUE VIEWS (camera orbiting, light fixed --- labels view\_{}\allowbreak{}0..5). All fragments describe the SAME shader, so mismatches recurring across fragments are systematic; a complaint in one light only is usually a material-response issue (gloss/relief) rather than a texture issue. Oblique-view fragments already exclude repeat-phase noise; treat their relief observations as the geometry evidence.

Synthesize ONE report in exactly this compact Markdown format, citing fragment labels (light\_{}\allowbreak{}3, view\_{}\allowbreak{}1) as evidence for every claim:

1. \textbf{Family match}: yes/no + one line.

2. \textbf{Structure}: countable mismatches with numbers; which images show each.

3. \textbf{Alignment}: orientation, offset, or stretch mismatches (frontal lights only).

4. \textbf{Color/tone}: palette and brightness mismatches (which direction).

5. \textbf{Lighting/material response}: roughness/metallic/gloss/relief-shading issues and which lights reveal them.

6. \textbf{Relief reality (views)}: does relief read as real displacement in the oblique views (parallax, self-shadow, silhouette break-up) or painted-on? Depth vs reference?

7. \textbf{What is already correct} (be explicit --- these must be preserved).

8. \textbf{Single most important fix} (one line).

The per-image fragments, each headed by its label:

\{fragments\}